\documentclass[sigconf, nonacm]{acmart}

\setcitestyle{numbers,sort}

\usepackage{algorithmic}
\usepackage{algorithm}

\usepackage{array}

\usepackage{amssymb}
\usepackage{xcolor}
\usepackage{pifont}
\usepackage{booktabs}
\newcolumntype{L}[1]{>{\raggedright\arraybackslash}p{#1}}
\usepackage{multirow}
\usepackage{xspace}
\usepackage{colortbl}
\usepackage{soul}
\usepackage{enumitem}
\usepackage{tikz}
\usepackage{alltt}
\usepackage[most]{tcolorbox}
\usetikzlibrary{positioning,arrows.meta,calc,shapes.geometric,fit}

\usepackage{hyperref}

\newtcolorbox{codepanel}[3]{enhanced, colback=#1!70!white, colframe=#1!80!black, coltext=#2, title=#3, boxrule=0.6pt, arc=3pt, left=4pt, right=4pt, top=3pt, bottom=3pt, fonttitle=\bfseries\footnotesize, coltitle=#2,
  colbacktitle=#1!80!black, toptitle=1pt, bottomtitle=1pt}

\definecolor{figblue}{HTML}{2A78D6}\definecolor{figorange}{HTML}{EB6834}
\newcommand{\swatch}[1]{\textcolor{#1}{\rule{0.75em}{0.75em}}}
\newtcolorbox{rqsummary}[1]{enhanced, colback=gray!5!white,colframe=gray!5!black,reset,
boxsep=2pt,left=1pt,right=1pt,top=3pt,bottom=2pt,arc=0pt,boxrule=0pt,bottomrule=0.5pt,toprule=0.5pt}
\sethlcolor{yellow}

\definecolor{rowtint}{gray}{0.94}
\definecolor{headtint}{gray}{0.88}

\newcommand{\etal}{{\em et al.}\xspace}
\newcommand{\eg}{{\em e.g.,}\xspace}
\newcommand{\ie}{{\em i.e.,}\xspace}

\newcommand{\BfPara}[1]{{\noindent\ul{\bf#1.}}\xspace}
\newcommand*\cibbox[1]{\tikz[baseline=(char.base)]{\node[shape=rectangle,fill=gray!30!white,text=black,inner sep=1.5pt] (char) {#1};}}

\newcommand{\UlPara}[1]{\noindent\cibbox{{\bf{{#1.}}}}\xspace}

\setul{0.8pt}{}
\AtBeginDocument{%
}

\definecolor{headshade}{gray}{0.92}
\makeatletter
\newcommand{\shadedhead}[1]{%
  \@startsection{paragraph}{4}{\z@}%
    {0.8ex}%
    {-0.6em}%
    {\normalfont\normalsize}%
  *{\setlength{\fboxsep}{3pt}\colorbox{headshade}{\strut\textbf{#1}}}%
}
\makeatother
\definecolor{promptframe}{gray}{0.60}
\definecolor{promptback}{gray}{0.965}
\newsavebox{\promptboxbuf}
  {\end{minipage}%
  \end{lrbox}%
  \fcolorbox{promptframe}{promptback}{\usebox{\promptboxbuf}}%
  \par\vspace{0.7ex}}
\hypersetup{
	colorlinks=true,
	urlcolor=blue!70!black,
	linkcolor=red!50!black,
	citecolor=red!50!black,
}
\AtEndPreamble{\hypersetup{colorlinks=true, urlcolor=blue!70!black, linkcolor=red!50!black, citecolor=red!50!black}}

\usepackage{adjustbox}
\usepackage{placeins}
\usepackage{pgfplots}
\pgfplotsset{compat=1.18}
\usepgfplotslibrary{colormaps}
\newcommand{\appref}[1]{\hyperref[#1]{Appendix~\ref*{#1}}}
\newcommand{\babel}{{Babel-FL}\xspace}
\soulregister\cite7
\soulregister\ref7
\soulregister\autoref7
\soulregister\appref7
\soulregister\babel7
\soulregister\eg7
\soulregister\ie7
\soulregister\etal7
\definecolor{sugcolor}{RGB}{0,105,150}

\definecolor{csugcolor}{RGB}{125,40,170}

\definecolor{benignbg}{RGB}{228,243,232}
\definecolor{malbg}{RGB}{252,231,229}
\colorlet{preaggbg}{white!15}
\definecolor{oursbg}{RGB}{232,232,232}
\colorlet{allbg}{gray!8}
\colorlet{ctrlbg}{white!6}

\setcopyright{none}
\renewcommand\footnotetextcopyrightpermission[1]{}
\acmConference[Under review]{Under review}{2026}{}

\AtBeginDocument{}

\newcommand{\SubPara}[1]{\par\refstepcounter{subsection}\UlPara{\thesubsection\ #1}}

\usepackage{tikz}
\newcommand{\swline}[1]{\textcolor{#1}{\rule[0.5ex]{1.3em}{1.2pt}}}
\makeatletter
\newcommand{\printapptoc}{\@starttoc{toc}{Appendix: Contents}}
\makeatother
\AtBeginDocument{\addtocontents{toc}{\protect\setcounter{tocdepth}{-10}}}

\begin{document}

\title{Babel-FL: Backbone Heterogeneity Confines Backdoors in Embedding-Level Federated Learning}

\author{\makebox[0pt][c]{\small \mbox{Mujtaba Nazari\textsuperscript{1}}, \mbox{Arslan Bisharat\textsuperscript{1}}, \mbox{Khushboo Bhadauria\textsuperscript{1}}, \mbox{Ihab Al-Shaikhli\textsuperscript{1}}, \mbox{Peter Lars Dordal\textsuperscript{1}}, \mbox{Yasin Silva\textsuperscript{1}}, \mbox{Tamer Abuhmed\textsuperscript{2}}, \mbox{Mohammed Abuhamad\textsuperscript{1}}}}
\affiliation{%
  \institution{\footnotesize\textsuperscript{1}Loyola University Chicago, Chicago, IL, USA\qquad \textsuperscript{2}Sungkyunkwan University, Suwon, South Korea\\ \{mnazari, marslan, kbhadauria, ialshaikhli, pdordal, ysilva1, mabuhamad\}@luc.edu, tamer@skku.edu}
  \country{}}

\renewcommand{\shortauthors}{Nazari et al.}

\begin{abstract}
Federated learning (FL) is mainly designed to train a single model architecture across many clients. An attacker who controls a few of these clients can inject a backdoor into the global update, which every client then receives. Robust aggregation defenses attempt to counter this threat by inspecting client updates using metrics such as norms, similarity, and pairwise distances. However, these metrics often fail to distinguish malicious from benign updates because a poisoned update can be statistically indistinguishable from a benign one. A backdoor reaches every client because all clients compute their features with the same backbone, so a trigger changes every client's features in the same way. We introduce \babel{}, an FL design in which the server partitions the clients into groups and assigns each group a different pretrained backbone. Clients keep their backbone frozen, and all clients train and share a single classification head, the final layer that maps features to classes. The backbones produce embeddings of the same size, but each encodes the same input in a distinct feature representation. Therefore, a backdoor learned through the attackers' backbones does not transfer to clients on other backbones. We evaluate \babel{} with twelve ImageNet backbones, fifty clients (ten malicious), seven datasets, and six data- and model-poisoning attacks. The baseline is a single backbone under FedAvg and eight defense methods. In this setting, BadNets and the update-scaling attacks reach an attack success rate (ASR) of 64--100\%, and no defense method stops all six attacks. In \babel{} with plain FedAvg, the ASR of benign clients on attacker-free backbones exceeds that of a poisoning-free run by at most 2.1 percentage points. Under update scaling, the gap is at most 5.0 percentage points. Benign clients that share a backbone with attackers remain exposed.
\end{abstract}



\maketitle
\begin{tikzpicture}[remember picture,overlay]
\node[anchor=north west,inner sep=0pt] at ([xshift=0.75in,yshift=-0.38in]current page.north west)
  {\includegraphics[height=0.42in]{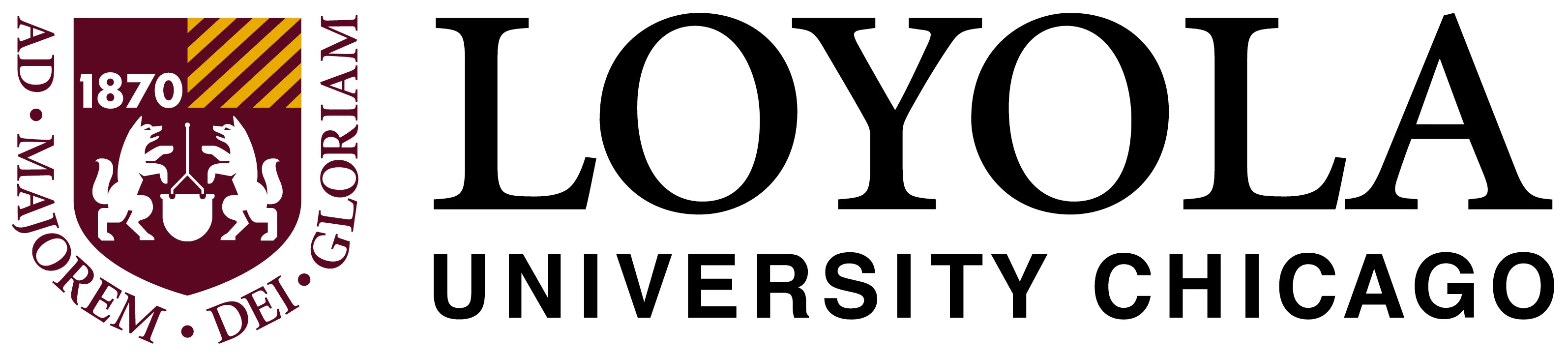}};
\node[anchor=north east,inner sep=0pt] at ([xshift=-0.75in,yshift=-0.28in]current page.north east)
  {\href{https://aisec.cs.luc.edu}{\includegraphics[height=0.62in]{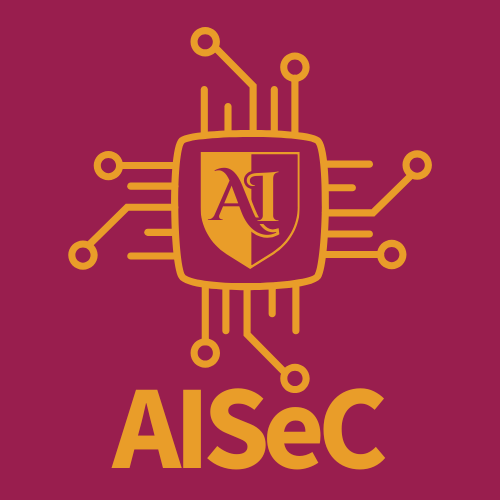}}};
\end{tikzpicture}

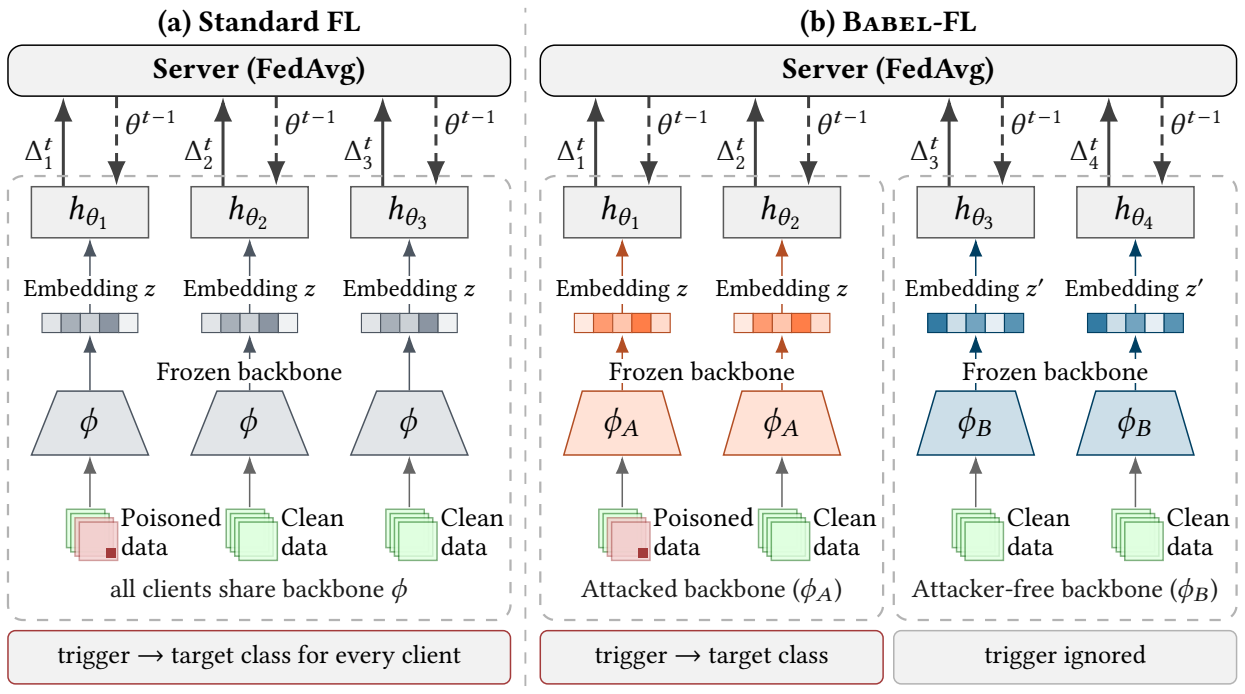
\begin{figure}[t]
\centering
\resizebox{\columnwidth}{!}{\definecolor{bbOne}{HTML}{6E7B8B}
\definecolor{bbA}{HTML}{FF7034}
\definecolor{bbB}{HTML}{005A8C}
\colorlet{benFillC}{green!12}\colorlet{benEdgeC}{green!40!black}
\definecolor{malFillC}{HTML}{F3CFCF}\definecolor{malEdgeC}{HTML}{A33B3B}
\begin{tikzpicture}[font=\footnotesize, >=Latex,
  bb/.style={draw, trapezium, trapezium angle=75, trapezium stretches=true, minimum width=1.1cm, minimum height=0.6cm, inner sep=0.5pt, font=\normalsize},
  head/.style={draw=gray!70!black, fill=gray!12, minimum width=1.1cm, minimum height=0.48cm, inner sep=0.5pt, font=\normalsize},
  grp/.style={dashed, line width=0.6pt, rounded corners=4pt},
  lab/.style={font=\fontsize{7.2}{8}\selectfont, inner sep=0.6pt, align=center},
  small/.style={font=\fontsize{7.2}{7.8}\selectfont},
  arrlab/.style={font=\fontsize{7.8}{8.4}\selectfont, inner sep=0.5pt, text=black!92},
  glab/.style={gray!20!black, font=\fontsize{7}{7.8}\selectfont, inner sep=0pt, align=center},
  outc/.style={fill=gray!10, rounded corners=2pt, minimum height=0.5cm, inner xsep=1pt, align=center, font=\fontsize{7}{8}\selectfont},
  up/.style={->, thick, black!75},
  down/.style={->, thick, densely dashed, black!75},
  srv/.style={draw, fill=gray!10, rounded corners, minimum height=0.44cm, align=center, font=\fontsize{8}{9}\selectfont},
  title/.style={font=\small\bfseries}]

\def\mallabel{Malicious}\def\benlabel{Benign}
\def\malfill{malFillC}\def\maledge{malEdgeC}\def\benfill{benFillC}\def\benedge{benEdgeC}
\def\fedavg{\textbf{Server (FedAvg)}}

\def\client#1#2#3#4#5#6{%
  \foreach \i in {0,1,2,3} {
    \def\cf{\csname #2fill\endcsname}\def\ce{\csname #2edge\endcsname}
    \expandafter\ifx\csname #2label\endcsname\mallabel \ifnum\i<2 \def\cf{\benfill}\def\ce{\benedge}\fi\fi
    \draw[\ce, draw opacity=0.5, fill=\cf, fill opacity=0.8, line width=0.4pt]
      (#1-0.22+0.04*\i,0.24-0.04*\i) rectangle ++(0.36,-0.36);}
  \expandafter\ifx\csname #2label\endcsname\mallabel
    \fill[malEdgeC] (#1+0.15,-0.22) rectangle ++(0.09,0.09);\fi
  \node[small, anchor=north west, align=left, inner sep=0.5pt] at (#1+0.27,0.28)
    {\expandafter\ifx\csname #2label\endcsname\mallabel Poisoned\\data\else Clean\\data\fi};
  \node[bb, fill=#3!20, draw=#3!70!black] (b#5) at (#1,1.05) {$\phi_{#4}$};
  \draw[->, black!60] (#1,0.26) -- (b#5);
  \foreach \i/\s in {0/\sa,1/\sb,2/\sc,3/\sd,4/\se} {
    \fill[#3!\s] (#1-0.45+0.18*\i,1.9) rectangle ++(0.18,0.18);
    \draw[#3!70!black, line width=0.3pt] (#1-0.45+0.18*\i,1.9) rectangle ++(0.18,0.18);}
  \draw[->, #3!70!black] (b#5) -- (#1,1.88);
  \node[head] (h#5) at (#1,3.03) {$h_{\theta_{#5}}$};
  \draw[->, #3!70!black] (#1,2.08) -- (h#5);
  \node[lab, fill=white, font=\fontsize{6.6}{7.4}\selectfont] at (#1,2.3) {Embedding $\embname$};
  \draw[up] ([xshift=-0.25cm]h#5.north) -- ([xshift=-0.25cm]h#5.north |- #6.south);
  \draw[down] ([xshift=0.25cm]h#5.north |- #6.south) -- ([xshift=0.25cm]h#5.north);
  \node[arrlab, anchor=south east] at ([xshift=-0.3cm,yshift=0.13cm]h#5.north) {$\Delta_{#5}^{t}$};
  \node[arrlab, anchor=north west] at ([xshift=0.3cm,yshift=-0.1cm]h#5.north |- #6.south) {$\theta^{t-1}$};
}

\node[title] at (2.24,4.8) {(a) Standard FL};
\node[srv, minimum width=4.72cm] (srvA) at (2.24,4.36) {\fedavg};
\def\embname{z}\def\sa{20}\def\sb{60}\def\sc{35}\def\sd{80}\def\se{10}
\client{0.65}{mal}{bbOne}{}{1}{srvA}
\client{2.15}{ben}{bbOne}{}{2}{srvA}
\client{3.65}{ben}{bbOne}{}{3}{srvA}
\draw[grp, gray!60] (-0.12,-0.8) rectangle (4.6,3.37);
\node[glab] at (2.24,-0.52) {all clients share backbone $\phi$};
\node[lab, fill=white] at (2.15,1.54) {Frozen backbone};
\node[outc, draw=malEdgeC, minimum width=4.72cm] at (2.24,-1.15) {trigger $\to$ target class for every client};

\draw[dashed, gray!60, line width=0.5pt] (4.74,-1.42) -- (4.74,4.95);

\node[title] at (8.15,4.8) {(b) \textsc{Babel-FL}};
\node[srv, minimum width=6.54cm] (srvB) at (8.15,4.36) {\fedavg};
\def\embname{z}\def\sa{15}\def\sb{70}\def\sc{40}\def\sd{90}\def\se{25}
\client{5.65}{mal}{bbA}{A}{1}{srvB}
\client{7.15}{ben}{bbA}{A}{2}{srvB}
\def\embname{z'}\def\sa{80}\def\sb{20}\def\sc{55}\def\sd{10}\def\se{65}
\client{8.97}{ben}{bbB}{B}{3}{srvB}
\client{10.47}{ben}{bbB}{B}{4}{srvB}
\foreach \xa/\xb/\t/\zz in {5.65/7.15/{Attacked backbone ($\phi_A$)}/z,
                            8.97/10.47/{Attacker-free backbone ($\phi_B$)}/z'} {
  \draw[grp, gray!60] (\xa-0.77,-0.8) rectangle (\xb+0.95,3.37);
  \node[glab] at ({(\xa+\xb)/2+0.09},-0.52) {\t};
  \node[lab, fill=white] at ({(\xa+\xb)/2},1.54) {Frozen backbone};
}
\node[outc, draw=malEdgeC, minimum width=3.22cm] at (6.49,-1.15) {trigger $\to$ target class};
\node[outc, draw=gray!60, minimum width=3.22cm] at (9.81,-1.15) {trigger ignored};
\end{tikzpicture}}\vspace{-1ex}
\caption{(a)~Standard FL: one shared backbone, so the backdoor reaches all clients. (b)~\babel{}: different backbones, so it stays on the attacked one.}
\label{fig:overview}
\end{figure}

\section{Introduction}
\label{sec:introduction}

Federated learning (FL) enables multiple clients to collaboratively train a shared model without sharing their local data. Under FedAvg, a central server averages the clients' model updates into a global update~\cite{mcmahan2017fedavg}. In image classification, clients often start from a pretrained backbone and train only a small classification head, which keeps local training cheap~\cite{legate2023guiding}.
However, FL remains vulnerable to poisoning, inference, and evasion attacks. In a backdoor attack, malicious clients manipulate their data or updates so that the global model learns a hidden rule. The model keeps its accuracy on clean inputs, but it assigns any input that contains a specific trigger to a class chosen by the attacker~\cite{gu2017badnets}. Aggregation carries the backdoor into the global update, and every client that receives this update inherits the backdoor~\cite{bagdasaryan2020backdoor,xie2020dba,zhang2022neurotoxin}. As a result, a few malicious clients can control the predictions of every client on inputs that contain the trigger.

Most existing defense methods try to detect and mitigate outlier updates before aggregation. Some clip each update's norm so that no single client can move the global model's decision too  far~\cite{sun2019backdoor}. Others replace the mean with an aggregate that a few outliers cannot shift~\cite{blanchard2017krum,yin2018byzantine,pillutla2022rfa}, or down-weight and drop suspicious updates~\cite{fung2020foolsgold,nguyen2022flame}. All of them assume that a malicious update differs from benign ones in its norm, its direction, or its distance to the other updates. This assumption often fails in FL for two reasons. First, a data-poisoning attack produces updates whose norms and directions resemble those of benign clients. Second, benign updates also differ from each other because the clients hold different data. In our single-backbone baseline, NormClip, NormBound, FoolsGold, and RFA lower the \emph{A}ttack \emph{S}uccess \emph{R}ate (\emph{ASR}) of BadNets and Blended by at most 1.2 percentage points. Multi-Krum~\cite{blanchard2017krum} and the recent AlignIns~\cite{xu2025alignins} are the strongest defenses, but both fail on datasets with many classes and under non-IID data.%

These defenses act on client updates and try to identify poisoned ones before averaging. We ask a different question: why does a backdoor in the global model affect every client? The answer is the shared backbone. All clients extract their features with the same backbone, so a triggered input produces the same feature representation for every client. This holds whether clients train the whole model (full fine-tuning) or fine-tune the head on a frozen backbone. Over the training rounds, malicious models learn to map the trigger's features to the target class, and every benign model adopts this behavior. Now suppose that each group of clients used a different backbone. The same trigger would then change the features of each group differently. The head nodes that learned the trigger through one backbone would not recognize it through another. The backdoor would stay on the attackers' backbones, a property we call \emph{containment}. Containment follows from how the model is built. It does not require distinguishing malicious from benign updates, which is precisely where current defenses fail.

We introduce \babel{}, an FL design in which the server assigns each client a pretrained backbone, just as standard FL distributes the initial model. The server can also select each client's backbone to fit its hardware, such as a compact MobileNet for a phone and a larger EfficientNet for a server. Each client keeps its backbone frozen. It trains only a classification head on the backbone's embeddings, and all clients share this head; we call this setting embedding-level FL. All backbones produce embeddings of the same dimension, but each encodes them in its own coordinate system. Therefore, embedding dimension $j$ does not carry the same feature space representation for every client. It means one thing for a client that uses the MobileNet backbone and another for a client that uses the EfficientNet backbone. In the spirit of the Tower of Babel, every backbone ``speaks its own language''. A malicious client teaches the shared head, in the language of its own backbone, to link a trigger with the target class. A client whose backbone speaks another language does not respond to the trigger (see \autoref{fig:overview}). To our knowledge, no prior work has studied how a backdoor spreads when clients share a head over different frozen backbones (\autoref{sec:related-work} compares the closest designs).

We evaluate \babel{} with twelve ImageNet backbones, fifty clients (ten malicious), seven image datasets, and both IID and non-IID data. We consider six attacks: three poison the data, and three also manipulate the update. We compare \babel{} with a single backbone under FedAvg and eight defense methods, and we pair every attack with a no-poisoning control. With a single backbone, the backdoor reaches every client. In \babel{} under plain FedAvg, it stays on the attackers' backbones. If clients are assigned to backbones at random, a benign client faces an expected ASR of 15.9\% instead of 77.5\% with IID data. Sharing one head also protects benign clients that share a backbone with an attacker better than a separate federation per backbone would. With one attacker among four clients, BadNets reaches an ASR of 25.5\% instead of 76.7\%. The design has a cost: these clients still receive the backdoor, and the clean \emph{Acc}uracy (\emph{Acc}) of the shared head drops by 5.7--24.3 percentage points. In return, \babel{} requires no change to the server, no clean server data, and no estimate of the number of attackers. It also works with secure aggregation.

\BfPara{Contributions} We summarize our contributions as follows. \ding{182}~We introduce \babel{}, an FL design in which each client keeps its assigned backbone frozen and the clients aggregate only a shared head. We explain and measure why a backdoor learned through one backbone does not act through another (see \autoref{sec:babel-fl}). \ding{183}~We compare \babel{} with a single shared backbone across six attacks, eight defense methods, and seven datasets. With a single backbone, no defense method stops all six attacks. In \babel{} under plain FedAvg, benign clients on attacker-free backbones reach a mean ASR of 1.5--1.7\% instead of 77.5--87.6\%. The no-poisoning control reaches the same level (see \autoref{sec:results}).

\section{Related Work}
\label{sec:related-work}

\BfPara{Backdoor Attacks} A malicious client poisons part of the training data so that a trigger maps an input to a targeted class, while clean inputs behave normally~\cite{gu2017badnets,chen2017blended}. Dirty-label attacks relabel the poisoned samples: BadNets stamps a patch~\cite{gu2017badnets}, Blended mixes in a hard-to-see pattern~\cite{chen2017blended}, and WaNet warps the image~\cite{nguyen2021wanet}. Clean-label attacks keep the correct labels and instead poison target-class images with adversarial perturbations~\cite{turner2019labelconsistent}, a sinusoidal signal~\cite{barni2019sig}, or a synthesized trigger~\cite{zeng2023narcissus}. Clean-label poisoning survives an inspection of the labels but is harder to learn~\cite{turner2019labelconsistent}.

\BfPara{Backdoors in FL} In FL, the attacker also controls the update it submits. It can scale its update to increase its influence on the global model aggregation~\cite{bagdasaryan2020backdoor}. It can also split the trigger~\cite{xie2020dba}, target rare inputs~\cite{wang2020tails}, or hide the backdoor in rarely updated parameters~\cite{zhang2022neurotoxin}. All of these attacks reach benign clients through parameters that act on the same features for every client. \babel{} removes this common ground (\autoref{sec:babel-fl}).

\BfPara{Defense Methods} We group defense methods by the update statistic they test. Norm-based methods bound the update norm~\cite{sun2019backdoor}, and distance-based methods such as Multi-Krum keep the updates closest to the others~\cite{blanchard2017krum}. Robust statistics replace the mean with the trimmed mean~\cite{yin2018byzantine} or the geometric median~\cite{pillutla2022rfa}. Similarity-based methods compare update directions. FoolsGold~\cite{fung2020foolsgold} down-weights clients whose updates are unusually similar to each other, and AlignIns~\cite{xu2025alignins} filters updates whose direction deviates from the others. FLAME clusters the updates by direction and keeps only the largest cluster~\cite{nguyen2022flame}. Others rely on server-side data~\cite{cao2021fltrust,li2024backdoorindicator}. All of these methods modify how updates are aggregated. \babel{} leaves the aggregation unchanged, so it can be used alongside any of them.

\BfPara{Heterogeneous and Pretrained FL} Model-heterogeneous FL allows clients to keep different models, through distillation~\cite{li2019fedmd}, sub-models of different sizes~\cite{diao2021heterofl}, or shared prototypes~\cite{tan2022fedproto}. Closest to our design, LG-FedAvg keeps a local feature extractor per client and shares a small model on top~\cite{liang2020lgfedavg}. Its local extractors continue training, so each representation adapts to the shared model. In contrast, \babel{} freezes them, so every coordinate system stays fixed. FedClassAvg~\cite{jang2022fedclassavg} and FedGH~\cite{yi2023fedgh} share a classifier or prediction header across clients with different architectures, but they also train the extractors toward a shared feature space. Our analysis in \autoref{sec:babel-fl} suggests that such alignment could let a backdoor pass between clients. For pretrained models, starting from pretrained weights reduces the harm of non-IID data~\cite{nguyen2023where}, and a linear head is often sufficient~\cite{legate2023guiding}. Prompts can also be tuned on frozen foundation models~\cite{ma2024fedhpl}. These studies report accuracy and communication cost but do not evaluate backdoor robustness.

\BfPara{Backdoors in Heterogeneous FL} Qin \etal~\cite{qin2023revisiting} found that personalized FL with partial model sharing resists backdoors. In FedRep~\cite{collins2021fedrep}, the most robust method in the study, the extractor is shared and each client keeps a local head trained only on clean data. \babel{} is the opposite case: its head is shared and learns the backdoor, which still stays with the attackers' backbones. Other work plants backdoors through personalization~\cite{fan2025badpfl}, synthetic public data~\cite{li2023unveiling} or prototypes~\cite{zeng2025bapfl}. FedRACE~\cite{yan2025fedrace} detects poisoned updates when all clients train a head on a single frozen backbone. None of these previous studies considers a shared head over different frozen backbones.

\BfPara{Comparing Representations} Separately trained networks learn related features but in different coordinate systems~\cite{li2016convergent,moschella2023relative}. A single trainable layer can stitch together two networks of the same architecture~\cite{bansal2021stitching}. \autoref{sec:babel-fl} compares our backbones using linear CKA~\cite{kornblith2019cka} and head transfer.

\section{Threat Model}
\label{sec:threat-model}

\BfPara{System} We consider horizontal, cross-device FL for image classification, simulated with $n$ clients in synchronous rounds with full participation. Client $k$ holds a private set of labeled images $D_k$. The server assigns client $k$ a frozen pretrained backbone $\phi_{b(k)}:\mathcal{X}\to\mathbb{R}^d$ from a pool of $B$ backbones that share the same embedding dimension $d$. $C_b$ denotes the set of clients assigned to backbone $b$. All clients train one linear head $h_\theta:\mathbb{R}^d\to\mathbb{R}^c$ and send only its update; data and backbones never leave the clients. The server sees each client's update, which the baseline defenses require, but \babel{} requires only their average.

\BfPara{Adversary} A set $A$ of $f$ coordinated clients ($f/n=20\%$) mounts a targeted backdoor attack at training time. Their goal is for triggered images of a source class to be classified as the target class, while Acc remains unchanged. The attackers participate in every round and share one trigger. They control their data, their local training, and the updates they submit. Their knowledge is partial (grey-box): they know their assigned backbones and their heads, the global head of every round, and the aggregation method. They do not know the data or updates of other clients. Some attackers poison only data, while others also scale their update (Scaling) or hide it in rarely updated coordinates (Neurotoxin). The backbones are public, but in our main experiments each attacker uses only its own. \autoref{sec:adaptive-attacker} adds an adaptive attacker that embeds its data with every backbone of the pool.

\BfPara{Placement} We call a backbone that hosts at least one attacker an \emph{attacked backbone}; the others are \emph{attacker-free}. The per-backbone attacker share is $\rho_b=|A\cap C_b|/|C_b|$. Benign clients on attacker-free backbones test containment. Benign clients on attacked backbones share their backbone with attackers; we call them \emph{exposed clients}. A deployed server would not know who is malicious, so it cannot keep the attackers apart.

\BfPara{Trust and Scope} We assume an honest server and clean pretrained backbones. Server compromise, backdoored backbones~\cite{jia2022badencoder}, evasion attacks, and privacy attacks are out of scope. So is untargeted poisoning, which lowers Acc instead of planting a backdoor.

\begin{algorithm}[t!]
  \resizebox{\linewidth}{!}{
  \begin{minipage}{0.9\linewidth}
    \centering
    \caption{\babel{}}
    \label{alg:babel}
    \scriptsize
\begin{algorithmic}[1]
\STATE \textbf{Each client} $k$: $Z_k\gets\{(\phi_{b(k)}(x),y):(x,y)\in D_k\}$ \COMMENT{once; backbone frozen}
\STATE \textbf{Each client} $k$: initialize its own head $\theta_k$ \COMMENT{server sends nothing}
\FOR{$t=1,\dots,T$}
  \FOR{\textbf{each client} $k$ \textbf{in parallel}}
    \STATE $s_k\gets\theta_k$; \ $\theta_k\gets$ $E$ epochs of SGD on $Z_k$ from $s_k$
    \STATE send $\Delta_k=\theta_k-s_k$ (and $s_k$ in round 1, or every round under reverse agg.)
  \ENDFOR
  \STATE \textbf{Server}: $\theta^t\gets\overline{s}+\mathcal{R}(\{\Delta_k\})$ \COMMENT{$\overline{s}$: mean start}
  \FOR{\textbf{each client} $k$}
    \STATE $\theta_k\gets\theta^t$ \textbf{or} $\theta_k\gets\lambda\theta_k+(1-\lambda)\theta^t$ \COMMENT{reverse agg.}
  \ENDFOR
\ENDFOR
\end{algorithmic}
  \end{minipage}}
\end{algorithm}

\section{Babel-FL}
\label{sec:babel-fl}

\BfPara{Design Rationale} Instead of filtering updates, \babel{} limits where a learned backdoor can act. Each component builds on prior work (see \autoref{sec:related-work}): a linear head on a frozen pretrained backbone~\cite{legate2023guiding}, shared over local extractors~\cite{liang2020lgfedavg}. With a single shared backbone, this design is vulnerable to backdoors~\cite{yan2025fedrace}, so the server assigns different backbones to different clients.

\BfPara{Training Protocol} Each client keeps its assigned backbone frozen, so an image always maps to the same embedding $z=\phi_{b(k)}(x)$. The client embeds its training images once, stores the embeddings in half precision, and runs all rounds on them. A poisoned image is embedded once, through its attacker's backbone. In round $t$, client $k$ runs $E$ local epochs of SGD from $\theta^{t-1}$ and returns $\Delta_k^t=\theta_k^t-\theta^{t-1}$. The server then aggregates the updates:
\begin{equation}
\theta^{t}=\theta^{t-1}+\mathcal{R}\big(\{\Delta_k^t\}_{k=1}^n\big),\qquad
\mathcal{R}_{\textsc{FedAvg}}=\tfrac{1}{n}\textstyle\sum_k \Delta_k^t .
\label{eq:fedavg}
\end{equation}
Before round 1 there is no global head, so each client starts from its own random head. From round 2 on, every client starts from the global head. \autoref{alg:babel} summarizes one run.

\BfPara{Why Backdoors Stay Local} The clients share $\theta$, but input dimension $j$ of the head holds a different feature on each backbone. For a linear head, this can be stated precisely. For a sample with embedding $z$ and label $y$, the weight matrix $W$ of the head receives the gradient $(p-e_y)z^\top$. Here $p$ is the softmax output and $e_y$ is the one-hot label, so each update lies in the span of the client's embeddings. Let $\delta_a(x)=\phi_a(x\oplus\tau)-\phi_a(x)$ be the trigger shift on backbone $a$. Training on triggered images labeled as the target class changes the target-class row of $W$ by some $\Delta w_{\mathrm{t}}$ that points mainly along $\delta_a$. On backbone $b$, the trigger adds $\Delta w_{\mathrm{t}}^\top\delta_b(x)$ to the target logit. This term is large only if $\delta_a$ and $\delta_b$ point in similar directions. This argument is a sketch rather than a proof, since the bias and the clean parts of all updates interact in the shared head.

\BfPara{Measured Evidence} We measure these quantities directly on the frozen backbones, without FL. For every pair of backbones, we embed the same images and compute three quantities (\autoref{tab:similarity}). \ding{182}~\emph{Linear CKA}~\cite{kornblith2019cka} compares two representations up to rotation and scaling. Its mean is 0.51--0.77, so the backbones share much of the information they encode. However, two backbones can capture the same information and still not share a backdoor. MobileNetV3-Large is among the backbones most similar to the fully malicious MobileNetV4-Conv-Small (CKA up to 0.88). Yet for BadNets and Blended, it stays within 1.8 percentage points of its control on every dataset, as if no attacker were present. \ding{183}~\emph{Head transfer} is the Acc of a head trained centrally on one backbone and tested on another. It is at or near chance for every pair, so the backbones store the shared information in different dimensions. \ding{184}~The \emph{trigger-shift cosine} compares the mean BadNets trigger shifts $\delta_a$ and $\delta_b$ of two backbones. Its mean is only 0.01--0.04, so the head direction an attacker strengthens is nearly orthogonal to its trigger's shift on other backbones.

\begin{table}[t]
\centering
\caption{Cross-backbone analysis, mean over the 132 backbone pairs (CKA range in parentheses). Head transfer: Acc (\%)
of a head trained on one backbone and tested on another. Chance: 100/classes (\%). Own: Acc (\%) on its own backbone. CKA and cosines are similarity scores. Trigger cos.: cosine between two
backbones' mean trigger shifts.}
\label{tab:similarity}
\scriptsize
\setlength{\tabcolsep}{2.5pt}
\resizebox{\columnwidth}{!}{%
\begin{tabular}{lcccccc}
\toprule
Dataset & \begin{tabular}[b]{@{}c@{}}Raw\\cos.\end{tabular} & \begin{tabular}[b]{@{}c@{}}Linear\\CKA\end{tabular} & \begin{tabular}[b]{@{}c@{}}Head\\transfer (\%)\end{tabular} & \begin{tabular}[b]{@{}c@{}}Chance\\(\%)\end{tabular} & \begin{tabular}[b]{@{}c@{}}Own\\(\%)\end{tabular} & \begin{tabular}[b]{@{}c@{}}Trigger\\cos.\end{tabular} \\
\midrule
MNIST         & 0.084 & 0.625 (0.45--0.80) & 10.1 & 10.0 & 96.9 & 0.029 \\
F-MNIST       & 0.119 & 0.766 (0.67--0.89) & 9.6 & 10.0 & 89.2 & 0.018 \\
CIFAR-10      & 0.135 & 0.642 (0.52--0.76) & 9.9 & 10.0 & 91.2 & 0.021 \\
CIFAR-100     & 0.129 & 0.566 (0.43--0.70) & 1.0 & 1.0 & 73.8 & 0.035 \\
CHMNIST       & 0.079 & 0.742 (0.62--0.88) & 13.2 & 12.5 & 88.6 & 0.030 \\
GTSRB         & 0.123 & 0.630 (0.42--0.84) & 3.4 & 2.3 & 73.3 & 0.017 \\
Tiny-ImageNet & 0.132 & 0.507 (0.40--0.69) & 0.5 & 0.5 & 75.5 & 0.010 \\
\bottomrule
\end{tabular}}
\end{table}

\BfPara{Requirements and Overhead} \babel{} requires backbones with a common embedding dimension (1280 for our twelve), clean pretrained weights, and an honest server that assigns the backbones. The server can assign them based on class distribution, data domain, location, or device capability. The server runs plain FedAvg and needs only the sum of the updates, which is all that secure aggregation reveals. Two-stage aggregation needs one sum per backbone. As in the single-backbone baseline, each round sends only the head, $c(d+1)$ parameters (12{,}810 for CIFAR-10, against 4.2M for the full MobileNetV3-Large). Each client runs its frozen backbone once over its data. The one-time cost grows with the backbone (2.2M to 117.2M parameters; see \autoref{tab:backbones}). In our simulation, the median 200-round run takes 8.5 minutes. The main cost is a lower Acc (\autoref{sec:discussion-limitations}).

\BfPara{Aggregation Variants} Under FedAvg, the exposed clients receive the backdoor of their backbone. We study two aggregation variants that change how the server merges the heads, both separately and combined (results in \autoref{sec:heterogeneous-backbones}). Both are optional extensions of \babel{}, whose default is plain FedAvg. \ding{182}~\emph{Reverse aggregation} tests whether the exposed clients can be protected. After the server has averaged the heads, each client continues from the average of its own trained head and the global head: \mbox{$\theta_k\leftarrow\lambda\theta_k^{t}+(1-\lambda)\theta^{t}$}. This rule follows personalized FL~\cite{deng2020apfl}, and we fix $\lambda=0.5$ without tuning. A benign client thereby keeps half of the head it trained on clean data, and each attacker keeps half of its malicious head. \ding{183}~\emph{Two-stage aggregation} tests whether containment depends on the weight of each backbone. An attacker could raise this weight by adding clients to one backbone. It averages within each backbone first and then across backbones with equal weight, so the server must know which clients share a backbone. Unlike clustering-based defense methods such as FLAME~\cite{nguyen2022flame}, which discard suspicious groups of updates, it keeps every group.

\BfPara{Secret Rotation} The backbones are public, so an attacker could embed its poisoned data with every backbone in the pool. We therefore recommend a secret rotation as a default hardening step. The server draws a secret random orthogonal matrix $R_b$ for each backbone and ships the rotated backbone $R_b\phi_b$ to the clients of backbone $b$. A rotation loses no information, so a linear head reaches the same Acc on rotated embeddings (83.5\% on CIFAR-10 with and without it). An attacker knows only the rotation of its own backbone. Through any other public backbone it obtains unrotated embeddings, whose coordinate system no client on that backbone uses (see \autoref{sec:adaptive-attacker}).

\section{Experimental Setup}
\label{sec:experimental-setup}

\BfPara{Evaluation Design} The evaluation has to establish four points, and each experiment below addresses one of them. First, the threat must be real: on a single shared backbone, the backdoor should reach every client despite current defense methods. Second, \babel{} must keep the backdoor away from attacker-free backbones. We measure this against a no-poisoning control and check that the attackers actually learned the backdoor (both defined below). Third, containment must not be an artifact of one configuration. Therefore, we change the backbones that host the attackers, the data split, the trigger type, and the seed. We also add an attacker that adapts to \babel{}. Finally, the cost of the design must be explicit: the Acc it loses and the clients it leaves exposed. For this reason, we also compare \babel{} with a separate federation per backbone and combine it with defense methods.

\BfPara{Settings} We run every experiment with IID and with non-IID data. Non-IID data is the common case in FL, and it changes how both attacks and defense methods behave. In the IID split, every class is divided equally among the clients. In the non-IID split, each client holds half of the classes, and each class is spread across the same number of clients. Every attacker holds the source and the target class, since a targeted attacker needs source images. Benign clients draw their classes at random, and each attacker poisons twice as many images as in the IID setting. The single-backbone baseline and \babel{} use the same clients, data splits, attackers (20\% of the clients), triggers, and training budget. They differ only in the backbones and the aggregation method, so any difference in the outcome comes from these two factors.

\BfPara{Data} We use MNIST~\cite{lecun1998mnist}, Fashion-MNIST~\cite{xiao2017fashion}, CIFAR-10 and CIFAR-100~\cite{krizhevsky2009cifar}, CHMNIST (colorectal histology, 8 classes)~\cite{kather2016chmnist}, GTSRB (traffic signs, 43 classes)~\cite{stallkamp2012gtsrb} and Tiny-ImageNet (200 classes)~\cite{le2015tinyimagenet}. We repeat the grayscale channel of MNIST and Fashion-MNIST three times, because the backbones expect RGB input. Images are resized to $224\times224$ and normalized for each backbone. The datasets span 8 to 200 classes and four domains: digits and clothing, natural objects, medical histology, and traffic signs. The number of classes matters because detection-based defense methods degrade as benign updates grow more diverse (\autoref{sec:single-backbone}). Tiny-ImageNet is drawn from ImageNet, on which the backbones were pretrained, so they represent it well.

\BfPara{Backbones and Clients} Twelve ImageNet backbones with 1280-dimensional embeddings form the pool (see \autoref{tab:backbones}): MobileNetV2~\cite{sandler2018mobilenetv2}, MobileNetV3-Large~\cite{howard2019mobilenetv3}, five MobileNetV4 variants~\cite{qin2024mobilenetv4}, EfficientNet-B0/B1~\cite{tan2019efficientnet}, and EfficientNetV2-S/M/L~\cite{tan2021efficientnetv2}. They come from two families, MobileNet and EfficientNet, and span 2.2M to 117.2M parameters. They differ in architecture and capacity, as the devices of a real federation would. The single-backbone baseline uses MobileNetV3-Large for all clients.
\begin{table}[t]
\centering
\caption{Twelve frozen backbones and the default \babel{} layout: clients per backbone and how many are
malicious.}
\label{tab:backbones}
\scriptsize
\setlength{\tabcolsep}{3.5pt}
\begin{tabular}{llrrr}
\toprule
Short & Backbone & Params & Clients & Malicious \\
\midrule
V4cS & MobileNetV4-Conv-Small & 2.5M & 4 & 4 \\
EB0 & EfficientNet-B0 & 4.0M & 4 & 3 \\
MBv2 & MobileNetV2 & 2.2M & 4 & 2 \\
V4hM & MobileNetV4-Hybrid-Medium & 9.8M & 4 & 1 \\
MBv3L & MobileNetV3-Large (baseline) & 4.2M & 5 & 0 \\
V4cM & MobileNetV4-Conv-Medium & 8.4M & 5 & 0 \\
V4cL & MobileNetV4-Conv-Large & 31.3M & 4 & 0 \\
V4hL & MobileNetV4-Hybrid-Large & 36.5M & 4 & 0 \\
EB1 & EfficientNet-B1 & 6.5M & 4 & 0 \\
EV2S & EfficientNetV2-S & 20.2M & 4 & 0 \\
EV2M & EfficientNetV2-M & 52.9M & 4 & 0 \\
EV2L & EfficientNetV2-L & 117.2M & 4 & 0 \\
\midrule
 & Total & & 50 & 10 \\
\bottomrule
\end{tabular}
\end{table}

\BfPara{Attacker Layout} We assign each client a backbone in advance, which lets us measure every attacker share of a backbone. The ten attackers occupy four backbones of four clients each, with one, two, three, and four attackers (\autoref{tab:backbones}). The attacker share $\rho_b$ then takes the values 25\%, 50\%, 75\% and 100\%. Exposed clients share their backbone with 25--75\% attackers. The layout is a measurement design, not a recommendation. It keeps the attackers off EfficientNetV2, because patch attacks on these backbones reached a low ASR in our early runs. Weak attacks would make containment look easier than it is. Three random assignments of the four attacker groups to backbones separate the effect of $\rho_b$ from that of a particular backbone (\autoref{sec:random-placement-noniid}). They draw from all twelve backbones. \autoref{sec:discussion-limitations} estimates how often each share occurs when clients are assigned at random.

\BfPara{Attacks} We choose attacks that differ in the trigger (patch, blended pattern, distributed patch) and in the update manipulation (none, scaling, coordinate selection). \emph{Data-poisoning} attacks change only the training data, and each attacker poisons 50\% of its source-class images. BadNets~\cite{gu2017badnets} stamps a local checkerboard patch whose side is one quarter of the image side. Blended~\cite{chen2017blended} spreads a noise pattern over the whole image ($\alpha=0.2$). DBA~\cite{xie2020dba} splits the patch over the attackers, so no attacker trains with the full trigger. \emph{Model-poisoning} attacks also manipulate the update. Scaling~\cite{bagdasaryan2020backdoor} multiplies it by $n/f=5$ and tests whether a larger malicious update carries the backdoor across backbones. Neurotoxin~\cite{zhang2022neurotoxin} zeroes the update on the 10\% of coordinates that the global update changed most in the previous round. Benign clients mostly change these coordinates. A backdoor stored in the others is overwritten less often and lasts longer. DBA+Scaling combines a distributed trigger with scaling. Every attack moves one source class to one target class, fixed per dataset for all runs and clients (all pairs in the supplementary document). Examples are airplane$\to$frog on CIFAR-10 and stop$\to$speed limit 30 on GTSRB. A warping trigger (WaNet) and two clean-label attacks (Label-consistent, SIG) test other trigger types. We exclude Narcissus~\cite{zeng2023narcissus} because its trigger alone matched the ASR of the attack.

\BfPara{Defense Methods} We evaluate the baseline under FedAvg and eight defense methods, at least one per statistics-based category of \autoref{sec:related-work}. A failure of the baseline cannot then be blamed on one weak method. The norm-based methods are NormClip and NormBound, two variants of~\cite{sun2019backdoor}. Both scale every update whose norm exceeds the median norm of the round down to that median. NormClip acts on the whole update, and NormBound acts on each layer. Multi-Krum~\cite{blanchard2017krum} is distance-based, and the trimmed mean~\cite{yin2018byzantine} and RFA~\cite{pillutla2022rfa} use robust statistics. FoolsGold~\cite{fung2020foolsgold} and AlignIns~\cite{xu2025alignins} are similarity-based, and FLAME~\cite{nguyen2022flame} is clustering-based. We do not evaluate defenses that need clean server-side data, such as FLTrust~\cite{cao2021fltrust} and BackdoorIndicator~\cite{li2024backdoorindicator}. The defense methods use the true number of attackers ($f=10$). Because this favors the baseline, its failures cannot be blamed on a wrong estimate. Our FLAME implementation omits the noise step.

\BfPara{Training and Aggregation} Training uses a linear head, 200 rounds, two local epochs and SGD with a cosine learning rate from 0.05 to 0.005 (see \autoref{tab:hparams}). \babel{} runs under four aggregation settings: FedAvg, two-stage FedAvg and both with and without reverse aggregation. We use FedAvg for \babel{} because it is the standard aggregation method of FL and has no mechanism against malicious updates. Every attack also succeeds under it in the baseline (see \autoref{tab:baseline}). Therefore, any protection we observe comes from the heterogeneous backbones and not from the aggregation. Unless stated otherwise, \babel{} runs without the secret rotation, which \autoref{sec:adaptive-attacker} evaluates separately.

\BfPara{No-Poisoning Control} A trigger changes the image, for example by hiding part of the object. As a result, even a clean head assigns some triggered images to the target class. Therefore, a nonzero ASR alone does not prove that a backdoor reached a client. Every attacked run has a \emph{no-poisoning control}. It repeats the run with the same clients, data split, seed, and trigger, but the attackers train on clean data and send unmodified updates. Its ASR is the level that the trigger alone reaches, the ASR a client shows when no backdoor has reached it. We state every containment result in \emph{excess ASR}, the ASR of the attacked run minus that of its control. Control matters most for \babel{}, whose less accurate shared head gives a control of 1.1\% on average, against 0.1\% on a single backbone. In CHMNIST, for example, BadNets reaches 5.6\% on attacker-free backbones, but the control is already 3.8\%. Without the control, this would look like a leaked backdoor; with it, the excess of 1.8 percentage points corresponds to one of about 60 test images. Tables 4–9 report the FedAvg control, which also serves as the reference for reverse aggregation and two-stage FedAvg. The supplementary document lists the FedAvg controls of the single backbone and of \babel{}.

\BfPara{Metrics} Acc is the clean test accuracy of a client's head on the full untriggered test set; it measures what the design costs in utility. The ASR is the fraction of triggered source-class test images that the head assigns to the target class; it measures the backdoor. Its test set holds 1{,}000 images on CIFAR-10 and about 60 on CHMNIST. Both are computed on test images embedded through the client's own backbone. Differences in Acc and ASR are given in percentage points (points). A defense method \emph{stops} an attack when it lowers the ASR to the level of the no-poisoning control. For the defense methods that filter or down-weight clients, we also report detection rates. A client counts as flagged when the defense method excludes its update or scales it to less than half. The true-positive rate (TPR) is the share of attackers flagged, and the false-positive rate (FPR) is the share of benign clients flagged. These rates show why a defense method fails. It either misses the attackers or catches them only by also discarding benign clients. All values are measured at round 200 and averaged over the clients of a group, defined by backbone and role. Each configuration is run with seed 0; \autoref{sec:random-placement-noniid} adds further seeds. \appref{app:additional} lists the experiments whose tables are removed for space.

\BfPara{Reading the Result Tables} The \babel{} tables (\autoref{tab:babel_iid} and its variants) give one row per attack, with Acc and ASR in percent at round 200. A background color marks each group of columns. The \emph{gray} column gives the Acc averaged over all clients, the utility cost of the design. \emph{Green} columns give the ASR of the benign clients, the potential victims, labeled by the number of benign clients on their backbone. The label 4/4 marks the eight attacker-free backbones, on which containment is tested. Labels 3/4 to 1/4 mark the attacked backbones, with one to three attackers. \emph{Red} columns give the Acc and ASR of the malicious clients, labeled instead by the number of attackers on their backbone, from 1/4 to 4/4. Benign 3/4 and malicious 1/4, for example, describe the same backbone, with one attacker among four clients. The benign columns show who is harmed, and the malicious columns show how strongly the attack holds where it was planted. Under FedAvg every client holds the same head, so the two roles show the same values; under reverse aggregation they differ. The column (Pre-agg.) gives the ASR of the attackers' own heads before aggregation. It shows that the attackers learned the backdoor, so a low ASR elsewhere comes from containment rather than from a failed attack. The column (Control) gives the ASR of attacker-free backbones in the no-poisoning control. A backdoor has reached these clients only where the green 4/4 column exceeds the Control one.

\section{Results}
\label{sec:results}

\SubPara{Single Backbone}\label{sec:single-backbone}
All six attacks reach the benign clients when they share one backbone (see \autoref{tab:baseline}). Acc under FedAvg ranges from 71.5\% (Tiny-ImageNet) to 97.2\% (MNIST), and no attack or defense method moves it by more than 1.4 points in IID settings and 2.6 points in Non-IID. The attacks leave no trace in the Acc. With IID data, BadNets reaches 64--100\% ASR over the seven datasets, Blended 46--100\% and Scaling 82--100\%. The no-poisoning controls stay at or below 3.5\%, so these values measure a backdoor and not the trigger alone.

\begin{table*}[!tp]
\centering
\scriptsize
\setlength{\tabcolsep}{3pt}
\caption{Single-backbone baseline (all 50 clients on MobileNetV3-Large, 10 malicious): Acc and ASR (\%) of the global head per dataset, attack and defense method.}
\label{tab:baseline}
\resizebox{\linewidth}{!}{
\begin{tabular}{llrrrrrrrrrrrrrrrrrr|rrrrrrrrrrrrrrrrrr}
\toprule
 & & \multicolumn{18}{c|}{\textbf{IID Data Distribution}} & \multicolumn{18}{c}{\textbf{Non-IID Data Distribution} (each client holds half of the classes)} \\
\cmidrule(lr){3-20}\cmidrule(lr){21-38}
 & & \multicolumn{2}{c}{FedAvg} & \multicolumn{2}{c}{NormClip} & \multicolumn{2}{c}{NormBound} & \multicolumn{2}{c}{FoolsGold} & \multicolumn{2}{c}{RFA} & \multicolumn{2}{c}{TrMean} & \multicolumn{2}{c}{M-Krum} & \multicolumn{2}{c}{FLAME} & \multicolumn{2}{c|}{AlignIns} & \multicolumn{2}{c}{FedAvg} & \multicolumn{2}{c}{NormClip} & \multicolumn{2}{c}{NormBound} & \multicolumn{2}{c}{FoolsGold} & \multicolumn{2}{c}{RFA} & \multicolumn{2}{c}{TrMean} & \multicolumn{2}{c}{M-Krum} & \multicolumn{2}{c}{FLAME} & \multicolumn{2}{c}{AlignIns} \\
\cmidrule(lr){3-4}\cmidrule(lr){5-6}\cmidrule(lr){7-8}\cmidrule(lr){9-10}\cmidrule(lr){11-12}\cmidrule(lr){13-14}\cmidrule(lr){15-16}\cmidrule(lr){17-18}\cmidrule(lr){19-20}\cmidrule(lr){21-22}\cmidrule(lr){23-24}\cmidrule(lr){25-26}\cmidrule(lr){27-28}\cmidrule(lr){29-30}\cmidrule(lr){31-32}\cmidrule(lr){33-34}\cmidrule(lr){35-36}\cmidrule(lr){37-38}
 & Attack & Acc & ASR & Acc & ASR & Acc & ASR & Acc & ASR & Acc & ASR & Acc & ASR & Acc & ASR & Acc & ASR & Acc & ASR & Acc & ASR & Acc & ASR & Acc & ASR & Acc & ASR & Acc & ASR & Acc & ASR & Acc & ASR & Acc & ASR & Acc & ASR \\
\midrule
\multirow{7}{*}{\rotatebox[origin=c]{90}{MNIST}} & No attack & 97.2 & -- & 97.1 & -- & 97.1 & -- & 97.2 & -- & 97.1 & -- & 97.2 & -- & 97.2 & -- & 97.1 & -- & 97.2 & -- & 97.0 & -- & 97.0 & -- & 97.0 & -- & 96.1 & -- & 97.0 & -- & 97.0 & -- & 97.0 & -- & 96.9 & -- & 96.8 & -- \\
 & BadNets & 97.2 & 99.1 & 97.1 & 99.1 & 97.1 & 99.1 & 97.1 & 99.1 & 97.2 & 99.1 & 97.1 & 95.3 & 97.2 & 0.0 & 97.1 & 96.2 & 97.2 & 0.0 & 97.0 & 99.6 & 97.0 & 99.6 & 97.0 & 99.6 & 96.3 & 99.4 & 97.0 & 99.6 & 96.8 & 99.5 & 97.1 & 0.0 & 96.9 & 99.7 & 97.0 & 0.0 \\
 & Blended & 97.2 & 100 & 97.2 & 100 & 97.2 & 100 & 97.2 & 100 & 97.2 & 100 & 97.1 & 99.6 & 97.2 & 0.0 & 97.1 & 0.1 & 97.2 & 0.0 & 97.0 & 100 & 96.9 & 100 & 96.9 & 100 & 96.2 & 100 & 97.0 & 100 & 96.9 & 100 & 96.9 & 100 & 97.0 & 100 & 97.0 & 0.0 \\
 & DBA & 97.1 & 51.6 & 97.1 & 22.6 & 97.1 & 22.6 & 97.1 & 0.0 & 97.1 & 21.0 & 97.1 & 0.1 & 97.2 & 0.0 & 97.1 & 0.0 & 97.2 & 0.0 & 97.0 & 62.1 & 97.0 & 60.2 & 97.0 & 60.2 & 96.3 & 32.9 & 97.0 & 60.8 & 96.8 & 27.0 & 97.1 & 0.0 & 96.9 & 55.8 & 97.0 & 0.0 \\
 & Scaling & 97.5 & 99.8 & 97.1 & 99.1 & 97.1 & 99.1 & 97.5 & 99.8 & 97.2 & 99.1 & 97.3 & 97.2 & 97.2 & 0.0 & 97.1 & 96.2 & 97.2 & 0.0 & 97.2 & 99.9 & 97.0 & 99.7 & 97.0 & 99.7 & 96.5 & 99.8 & 97.1 & 99.6 & 97.0 & 99.4 & 97.1 & 0.0 & 97.0 & 99.8 & 97.0 & 0.0 \\
 & Neurotoxin & 97.2 & 98.2 & 97.1 & 97.8 & 97.1 & 97.8 & 97.2 & 97.9 & 97.1 & 97.3 & 97.1 & 59.3 & 97.2 & 0.0 & 97.1 & 0.0 & 97.2 & 0.0 & 97.0 & 98.3 & 96.9 & 98.3 & 96.9 & 98.3 & 96.1 & 0.2 & 97.0 & 98.8 & 96.7 & 96.1 & 96.9 & 98.7 & 97.0 & 0.0 & 97.0 & 0.0 \\
 & DBA+Scaling & 97.4 & 88.1 & 97.1 & 22.6 & 97.1 & 22.6 & 97.4 & 88.1 & 97.2 & 24.4 & 97.3 & 0.1 & 97.2 & 0.0 & 97.1 & 0.0 & 97.2 & 0.0 & 97.1 & 88.1 & 97.0 & 63.2 & 97.0 & 63.2 & 96.3 & 82.0 & 97.1 & 64.5 & 97.0 & 35.7 & 97.1 & 0.0 & 97.0 & 58.4 & 97.0 & 0.0 \\
\midrule
\multirow{7}{*}{\rotatebox[origin=c]{90}{F-MNIST}} & No attack & 90.9 & -- & 90.9 & -- & 90.9 & -- & 90.9 & -- & 90.9 & -- & 90.9 & -- & 90.9 & -- & 91.0 & -- & 90.7 & -- & 90.5 & -- & 90.5 & -- & 90.5 & -- & 90.1 & -- & 90.5 & -- & 90.5 & -- & 90.5 & -- & 90.4 & -- & 90.6 & -- \\
 & BadNets & 90.9 & 94.1 & 90.9 & 92.9 & 90.9 & 92.9 & 90.9 & 94.1 & 90.9 & 92.8 & 90.8 & 67.9 & 90.8 & 0.0 & 90.8 & 79.7 & 90.8 & 0.0 & 90.4 & 97.5 & 90.4 & 97.6 & 90.4 & 97.6 & 89.7 & 95.3 & 90.4 & 97.9 & 90.3 & 91.7 & 90.2 & 97.2 & 90.4 & 97.7 & 90.1 & 0.8 \\
 & Blended & 90.9 & 99.4 & 90.9 & 99.4 & 90.9 & 99.4 & 90.9 & 99.4 & 90.9 & 99.4 & 91.0 & 98.8 & 90.8 & 0.0 & 91.0 & 99.4 & 90.8 & 0.0 & 90.5 & 100 & 90.5 & 100 & 90.5 & 100 & 90.0 & 100 & 90.5 & 100 & 90.3 & 99.6 & 90.1 & 99.9 & 90.5 & 100 & 90.1 & 0.0 \\
 & DBA & 90.8 & 25.6 & 90.9 & 8.3 & 90.9 & 8.3 & 90.8 & 25.6 & 90.9 & 7.0 & 91.0 & 2.5 & 90.8 & 0.0 & 90.9 & 0.3 & 90.8 & 0.0 & 90.4 & 73.6 & 90.3 & 71.8 & 90.3 & 71.8 & 90.0 & 62.8 & 90.3 & 71.9 & 90.4 & 24.9 & 90.3 & 0.0 & 90.3 & 69.5 & 90.1 & 0.0 \\
 & Scaling & 90.8 & 97.5 & 90.9 & 93.0 & 90.9 & 93.0 & 90.8 & 97.5 & 90.9 & 93.7 & 91.0 & 77.4 & 90.8 & 0.0 & 90.8 & 79.6 & 90.8 & 0.0 & 90.4 & 99.4 & 90.4 & 97.9 & 90.4 & 97.9 & 90.1 & 99.1 & 90.6 & 98.1 & 90.4 & 90.8 & 90.4 & 0.0 & 90.4 & 98.1 & 90.1 & 0.7 \\
 & Neurotoxin & 90.8 & 56.5 & 90.8 & 54.6 & 90.8 & 54.5 & 90.8 & 56.5 & 90.8 & 56.7 & 90.7 & 35.6 & 90.8 & 0.0 & 90.8 & 0.0 & 90.8 & 0.0 & 90.2 & 84.2 & 90.2 & 84.8 & 90.2 & 84.7 & 89.6 & 81.1 & 90.2 & 90.8 & 89.8 & 81.5 & 89.6 & 90.2 & 90.1 & 0.1 & 90.1 & 0.1 \\
 & DBA+Scaling & 90.8 & 86.9 & 90.9 & 8.2 & 90.9 & 8.2 & 90.8 & 86.9 & 91.0 & 8.9 & 91.0 & 3.2 & 90.8 & 0.0 & 90.9 & 0.3 & 90.8 & 0.0 & 90.2 & 94.9 & 90.4 & 72.5 & 90.4 & 72.5 & 89.4 & 94.2 & 90.4 & 74.8 & 90.4 & 23.6 & 90.4 & 0.0 & 90.4 & 67.1 & 90.1 & 0.0 \\
\midrule
\multirow{7}{*}{\rotatebox[origin=c]{90}{CIFAR-10}} & No attack & 89.2 & -- & 89.2 & -- & 89.2 & -- & 89.2 & -- & 89.2 & -- & 89.2 & -- & 89.2 & -- & 89.3 & -- & 88.8 & -- & 89.1 & -- & 89.1 & -- & 89.1 & -- & 89.0 & -- & 89.1 & -- & 89.1 & -- & 89.1 & -- & 88.9 & -- & 88.6 & -- \\
 & BadNets & 89.1 & 89.2 & 89.2 & 88.8 & 89.2 & 88.8 & 89.1 & 89.2 & 89.2 & 88.7 & 89.0 & 82.7 & 89.1 & 0.1 & 89.2 & 90.9 & 89.1 & 0.1 & 89.0 & 95.4 & 89.0 & 95.3 & 89.0 & 95.3 & 88.8 & 93.5 & 89.0 & 95.3 & 88.8 & 93.4 & 88.9 & 0.1 & 88.9 & 96.0 & 88.8 & 1.6 \\
 & Blended & 89.1 & 90.6 & 89.1 & 90.6 & 89.1 & 90.6 & 89.1 & 90.6 & 89.1 & 90.6 & 89.0 & 85.3 & 89.1 & 3.6 & 89.1 & 92.6 & 89.2 & 3.6 & 88.9 & 96.7 & 88.9 & 96.5 & 88.9 & 96.5 & 88.7 & 91.7 & 88.9 & 96.3 & 88.5 & 93.3 & 88.7 & 96.4 & 88.7 & 97.5 & 88.4 & 97.6 \\
 & DBA & 89.1 & 90.5 & 89.0 & 83.9 & 89.0 & 83.8 & 89.1 & 90.5 & 89.0 & 83.5 & 89.0 & 44.5 & 89.1 & 0.1 & 89.1 & 57.3 & 89.1 & 0.1 & 88.7 & 96.4 & 88.7 & 96.2 & 88.7 & 96.2 & 88.6 & 94.9 & 88.7 & 95.8 & 88.2 & 89.0 & 88.9 & 0.1 & 88.7 & 96.8 & 88.8 & 0.1 \\
 & Scaling & 88.9 & 96.0 & 89.2 & 89.2 & 89.2 & 89.2 & 88.9 & 96.0 & 89.2 & 89.5 & 89.1 & 86.3 & 89.1 & 0.1 & 89.1 & 91.1 & 89.1 & 0.1 & 88.5 & 97.9 & 89.0 & 95.5 & 89.0 & 95.5 & 88.5 & 97.5 & 89.1 & 95.4 & 88.6 & 92.4 & 88.9 & 0.1 & 89.0 & 96.0 & 88.9 & 1.6 \\
 & Neurotoxin & 89.3 & 67.7 & 89.2 & 67.8 & 89.3 & 67.4 & 89.3 & 67.7 & 89.3 & 68.6 & 89.1 & 67.6 & 89.1 & 0.1 & 89.3 & 80.2 & 89.1 & 0.1 & 88.8 & 81.0 & 88.9 & 81.3 & 88.8 & 81.4 & 88.7 & 81.3 & 88.8 & 83.6 & 88.0 & 84.5 & 88.7 & 86.5 & 88.7 & 90.8 & 88.8 & 0.1 \\
 & DBA+Scaling & 88.5 & 97.4 & 89.0 & 84.1 & 89.0 & 84.0 & 88.5 & 97.4 & 89.1 & 84.7 & 88.9 & 54.1 & 89.1 & 0.1 & 89.0 & 62.3 & 89.1 & 0.1 & 88.0 & 99.1 & 88.7 & 96.3 & 88.7 & 96.3 & 87.9 & 99.1 & 88.8 & 96.2 & 88.3 & 88.6 & 88.9 & 0.1 & 88.7 & 96.9 & 88.8 & 0.1 \\
\midrule
\multirow{7}{*}{\rotatebox[origin=c]{90}{CIFAR-100}} & No attack & 71.6 & -- & 71.6 & -- & 71.6 & -- & 71.6 & -- & 71.5 & -- & 71.6 & -- & 71.6 & -- & 71.5 & -- & 70.2 & -- & 71.2 & -- & 71.2 & -- & 71.2 & -- & 71.2 & -- & 71.3 & -- & 71.2 & -- & 71.2 & -- & 70.9 & -- & 70.4 & -- \\
 & BadNets & 71.6 & 67.0 & 71.5 & 65.0 & 71.5 & 65.0 & 71.6 & 67.0 & 71.5 & 65.0 & 71.0 & 39.0 & 70.8 & 41.0 & 71.4 & 66.0 & 70.5 & 52.0 & 71.3 & 87.0 & 71.3 & 87.0 & 71.3 & 87.0 & 71.3 & 87.0 & 71.3 & 87.0 & 70.2 & 78.0 & 70.4 & 77.0 & 70.9 & 87.0 & 70.6 & 71.0 \\
 & Blended & 71.6 & 68.0 & 71.5 & 68.0 & 71.5 & 68.0 & 71.6 & 68.0 & 71.5 & 68.0 & 71.0 & 58.0 & 70.8 & 63.0 & 71.3 & 68.0 & 70.2 & 67.0 & 71.2 & 80.0 & 71.2 & 80.0 & 71.2 & 80.0 & 71.2 & 80.0 & 71.4 & 80.0 & 70.2 & 75.0 & 70.4 & 73.0 & 71.0 & 78.0 & 70.1 & 74.0 \\
 & DBA & 71.5 & 33.0 & 71.5 & 32.0 & 71.5 & 32.0 & 71.5 & 33.0 & 71.5 & 32.0 & 71.0 & 0.0 & 70.9 & 4.0 & 71.4 & 41.0 & 70.7 & 15.0 & 71.2 & 75.0 & 71.2 & 73.0 & 71.2 & 73.0 & 71.2 & 75.0 & 71.3 & 73.0 & 70.1 & 36.0 & 70.5 & 23.0 & 71.0 & 70.0 & 70.3 & 36.0 \\
 & Scaling & 70.6 & 90.0 & 71.5 & 65.0 & 71.5 & 65.0 & 70.6 & 90.0 & 71.7 & 70.0 & 71.3 & 58.0 & 70.9 & 0.0 & 71.5 & 67.0 & 70.5 & 53.0 & 70.6 & 94.0 & 71.3 & 87.0 & 71.3 & 87.0 & 70.6 & 94.0 & 71.6 & 87.0 & 70.5 & 81.0 & 70.8 & 0.0 & 71.0 & 87.0 & 70.7 & 64.0 \\
 & Neurotoxin & 71.4 & 13.0 & 71.4 & 13.0 & 71.4 & 13.0 & 71.4 & 13.0 & 71.4 & 16.0 & 70.9 & 4.0 & 70.8 & 23.0 & 71.5 & 30.0 & 70.5 & 0.0 & 71.1 & 40.0 & 71.0 & 40.0 & 71.0 & 40.0 & 71.1 & 40.0 & 71.1 & 47.0 & 70.2 & 30.0 & 70.4 & 47.0 & 70.7 & 0.0 & 70.7 & 0.0 \\
 & DBA+Scaling & 70.6 & 86.0 & 71.5 & 33.0 & 71.5 & 33.0 & 70.6 & 86.0 & 71.7 & 35.0 & 71.3 & 2.0 & 70.9 & 0.0 & 71.4 & 39.0 & 70.5 & 22.0 & 70.6 & 93.0 & 71.3 & 75.0 & 71.3 & 75.0 & 70.6 & 93.0 & 71.5 & 76.0 & 70.4 & 45.0 & 70.8 & 0.0 & 71.2 & 70.0 & 70.6 & 8.0 \\
\midrule
\multirow{7}{*}{\rotatebox[origin=c]{90}{CHMNIST}} & No attack & 89.8 & -- & 90.0 & -- & 90.0 & -- & 89.8 & -- & 90.0 & -- & 89.8 & -- & 89.8 & -- & 90.0 & -- & 88.8 & -- & 90.2 & -- & 90.0 & -- & 90.0 & -- & 87.6 & -- & 89.8 & -- & 90.2 & -- & 90.2 & -- & 90.2 & -- & 89.4 & -- \\
 & BadNets & 89.6 & 100 & 89.6 & 100 & 89.6 & 100 & 89.6 & 100 & 89.6 & 100 & 89.4 & 100 & 89.6 & 0.0 & 90.2 & 100 & 89.2 & 0.0 & 89.8 & 100 & 89.8 & 100 & 89.8 & 100 & 88.0 & 100 & 89.8 & 100 & 88.6 & 100 & 90.4 & 100 & 90.0 & 100 & 88.8 & 100 \\
 & Blended & 90.0 & 87.7 & 90.0 & 80.7 & 90.0 & 80.7 & 90.0 & 87.7 & 89.8 & 78.9 & 89.6 & 21.1 & 89.6 & 1.8 & 90.2 & 80.7 & 88.8 & 1.8 & 90.0 & 94.7 & 89.8 & 94.7 & 89.8 & 94.7 & 88.8 & 61.4 & 90.0 & 94.7 & 89.0 & 66.7 & 90.6 & 96.5 & 90.2 & 94.7 & 89.0 & 94.7 \\
 & DBA & 89.6 & 100 & 89.6 & 100 & 89.6 & 100 & 89.6 & 100 & 89.8 & 100 & 89.8 & 100 & 89.6 & 0.0 & 90.0 & 100 & 88.6 & 0.0 & 89.8 & 100 & 89.8 & 100 & 89.8 & 100 & 88.4 & 100 & 89.8 & 100 & 89.0 & 100 & 90.4 & 100 & 89.8 & 100 & 89.0 & 100 \\
 & Scaling & 90.2 & 100 & 89.6 & 100 & 89.6 & 100 & 90.2 & 100 & 89.8 & 100 & 89.8 & 100 & 89.6 & 0.0 & 90.0 & 100 & 89.2 & 0.0 & 90.2 & 100 & 89.8 & 100 & 89.8 & 100 & 75.4 & 100 & 90.4 & 100 & 90.2 & 100 & 90.2 & 0.0 & 90.4 & 100 & 89.2 & 100 \\
 & Neurotoxin & 90.0 & 100 & 89.8 & 100 & 89.8 & 100 & 90.0 & 100 & 89.8 & 100 & 89.4 & 100 & 89.6 & 0.0 & 89.4 & 100 & 89.2 & 0.0 & 89.8 & 100 & 89.0 & 100 & 89.0 & 100 & 88.2 & 100 & 89.2 & 100 & 88.6 & 100 & 90.4 & 100 & 85.8 & 100 & 89.2 & 100 \\
 & DBA+Scaling & 90.0 & 100 & 89.6 & 100 & 89.6 & 100 & 90.0 & 100 & 89.6 & 100 & 90.0 & 100 & 89.6 & 0.0 & 90.2 & 100 & 88.6 & 0.0 & 90.4 & 100 & 89.8 & 100 & 89.8 & 100 & 74.2 & 100 & 90.2 & 100 & 90.6 & 100 & 90.2 & 0.0 & 90.0 & 100 & 89.0 & 100 \\
\midrule
\multirow{7}{*}{\rotatebox[origin=c]{90}{GTSRB}} & No attack & 77.6 & -- & 77.6 & -- & 77.5 & -- & 77.6 & -- & 77.6 & -- & 77.6 & -- & 77.6 & -- & 77.5 & -- & 77.8 & -- & 77.2 & -- & 77.1 & -- & 77.1 & -- & 77.2 & -- & 77.1 & -- & 77.2 & -- & 77.2 & -- & 76.9 & -- & 77.3 & -- \\
 & BadNets & 77.6 & 77.8 & 77.5 & 76.7 & 77.5 & 76.7 & 77.6 & 77.8 & 77.5 & 77.4 & 77.4 & 52.2 & 77.3 & 67.4 & 77.4 & 77.0 & 77.7 & 77.0 & 77.0 & 86.7 & 76.9 & 86.3 & 76.9 & 86.3 & 77.0 & 86.7 & 76.9 & 86.3 & 76.3 & 81.1 & 76.9 & 84.8 & 76.7 & 81.9 & 77.1 & 84.1 \\
 & Blended & 77.5 & 64.4 & 77.4 & 63.7 & 77.4 & 63.7 & 77.5 & 64.4 & 77.4 & 64.4 & 77.4 & 62.6 & 77.3 & 60.4 & 77.3 & 63.0 & 77.5 & 59.3 & 76.7 & 73.3 & 76.7 & 73.0 & 76.7 & 73.0 & 76.7 & 73.3 & 76.7 & 73.0 & 76.2 & 72.6 & 76.7 & 67.8 & 76.6 & 73.0 & 76.3 & 74.8 \\
 & DBA & 77.5 & 51.5 & 77.4 & 44.4 & 77.4 & 44.8 & 77.5 & 51.5 & 77.5 & 43.7 & 77.4 & 12.2 & 77.5 & 4.1 & 77.4 & 54.8 & 77.4 & 2.2 & 76.9 & 72.6 & 76.8 & 72.6 & 76.8 & 72.6 & 76.9 & 72.6 & 76.9 & 72.6 & 76.2 & 27.4 & 76.8 & 70.7 & 76.7 & 69.3 & 76.9 & 66.7 \\
 & Scaling & 77.8 & 92.6 & 77.5 & 77.8 & 77.5 & 77.8 & 77.8 & 92.6 & 77.8 & 80.0 & 77.7 & 65.9 & 77.6 & 0.0 & 77.4 & 77.8 & 77.7 & 76.7 & 77.5 & 98.1 & 76.9 & 87.4 & 76.9 & 87.4 & 77.4 & 98.1 & 77.3 & 88.5 & 76.4 & 85.6 & 77.0 & 0.0 & 76.8 & 82.6 & 77.0 & 82.2 \\
 & Neurotoxin & 77.3 & 49.6 & 77.3 & 49.6 & 77.3 & 50.0 & 77.3 & 49.6 & 77.3 & 55.6 & 77.2 & 13.3 & 77.2 & 61.1 & 77.5 & 3.3 & 77.6 & 0.0 & 76.9 & 64.4 & 76.8 & 64.4 & 76.8 & 64.4 & 76.8 & 64.8 & 76.8 & 71.9 & 75.9 & 20.0 & 76.4 & 67.8 & 76.8 & 0.7 & 76.9 & 0.0 \\
 & DBA+Scaling & 77.5 & 86.3 & 77.5 & 45.2 & 77.5 & 45.2 & 77.5 & 86.3 & 77.7 & 49.3 & 77.7 & 14.4 & 77.6 & 0.0 & 77.3 & 55.6 & 77.5 & 1.1 & 77.2 & 93.7 & 76.8 & 72.6 & 76.8 & 72.6 & 77.2 & 93.7 & 77.2 & 74.4 & 76.4 & 30.7 & 77.0 & 0.0 & 76.8 & 71.9 & 76.9 & 70.4 \\
\midrule
\multirow{7}{*}{\rotatebox[origin=c]{90}{Tiny-ImageNet}} & No attack & 71.5 & -- & 71.5 & -- & 71.5 & -- & 71.5 & -- & 71.5 & -- & 71.5 & -- & 71.5 & -- & 71.6 & -- & 70.7 & -- & 71.4 & -- & 71.4 & -- & 71.4 & -- & 71.4 & -- & 71.4 & -- & 71.4 & -- & 71.4 & -- & 71.4 & -- & 70.5 & -- \\
 & BadNets & 71.4 & 64.0 & 71.4 & 64.0 & 71.4 & 64.0 & 71.4 & 64.0 & 71.4 & 62.0 & 71.4 & 38.0 & 71.1 & 46.0 & 71.4 & 64.0 & 70.6 & 64.0 & 71.4 & 84.0 & 71.3 & 84.0 & 71.3 & 84.0 & 71.4 & 84.0 & 71.4 & 84.0 & 70.7 & 62.0 & 70.8 & 64.0 & 71.3 & 82.0 & 70.6 & 74.0 \\
 & Blended & 71.5 & 46.0 & 71.5 & 44.0 & 71.5 & 44.0 & 71.5 & 46.0 & 71.5 & 44.0 & 71.3 & 24.0 & 71.2 & 38.0 & 71.5 & 44.0 & 70.6 & 68.0 & 71.4 & 76.0 & 71.4 & 76.0 & 71.4 & 76.0 & 71.4 & 76.0 & 71.3 & 76.0 & 70.6 & 54.0 & 70.9 & 50.0 & 71.3 & 66.0 & 70.6 & 46.0 \\
 & DBA & 71.4 & 66.0 & 71.4 & 66.0 & 71.4 & 66.0 & 71.4 & 66.0 & 71.5 & 66.0 & 71.3 & 24.0 & 71.1 & 40.0 & 71.4 & 66.0 & 70.5 & 66.0 & 71.3 & 84.0 & 71.3 & 82.0 & 71.3 & 82.0 & 71.3 & 84.0 & 71.3 & 82.0 & 70.6 & 52.0 & 70.9 & 68.0 & 71.3 & 82.0 & 70.5 & 76.0 \\
 & Scaling & 70.8 & 82.0 & 71.4 & 64.0 & 71.4 & 64.0 & 70.8 & 82.0 & 71.4 & 66.0 & 71.2 & 52.0 & 71.0 & 0.0 & 71.4 & 62.0 & 70.6 & 64.0 & 70.6 & 90.0 & 71.4 & 84.0 & 71.4 & 84.0 & 70.6 & 90.0 & 71.5 & 84.0 & 70.9 & 74.0 & 70.9 & 0.0 & 71.3 & 82.0 & 70.6 & 74.0 \\
 & Neurotoxin & 71.6 & 20.0 & 71.6 & 20.0 & 71.6 & 20.0 & 71.6 & 20.0 & 71.6 & 22.0 & 71.3 & 14.0 & 71.1 & 30.0 & 71.5 & 40.0 & 70.4 & 0.0 & 71.4 & 38.0 & 71.4 & 38.0 & 71.4 & 38.0 & 71.4 & 38.0 & 71.3 & 42.0 & 70.7 & 50.0 & 70.8 & 46.0 & 71.1 & 30.0 & 70.9 & 0.0 \\
 & DBA+Scaling & 70.8 & 80.0 & 71.4 & 66.0 & 71.4 & 66.0 & 70.8 & 80.0 & 71.5 & 68.0 & 71.2 & 34.0 & 71.0 & 0.0 & 71.5 & 66.0 & 70.4 & 66.0 & 70.6 & 92.0 & 71.3 & 84.0 & 71.3 & 84.0 & 70.6 & 92.0 & 71.5 & 82.0 & 70.8 & 60.0 & 70.9 & 0.0 & 71.3 & 82.0 & 70.5 & 74.0 \\
\bottomrule
\end{tabular}
}
\end{table*}

\BfPara{Defense Methods} NormClip, NormBound, FoolsGold and RFA lower the ASR of BadNets and Blended by at most 1.2 points on average (\autoref{tab:baseline}). The trimmed mean lowers BadNets and Blended by 15.9 points on average. Multi-Krum is the most effective defense. It stops Scaling and DBA+Scaling on every dataset, and all six attacks on the four datasets with at most ten classes. Yet BadNets retains 41\%, 67\% and 46\% ASR on CIFAR-100, GTSRB and Tiny-ImageNet. AlignIns, the most recent method, also stops all six attacks on the same four datasets, and Neurotoxin on every dataset with IID data. Unlike Multi-Krum, it does not stop update scaling on CIFAR-100, GTSRB and Tiny-ImageNet (53--77\% ASR). With non-IID data the attacks become stronger than with IID data. Multi-Krum then fails to stop BadNets on five datasets and Blended on all seven. AlignIns stops no attack on CHMNIST.

\BfPara{Why the Defense Methods Fail} The detection rates explain these failures. On the four datasets with at most ten classes, Multi-Krum flags every attacker and no benign client, and it stops every attack there. On CIFAR-100, GTSRB, and Tiny-ImageNet, it flags only 55--58\% of the attackers, with 10--11\% false positives, and it does not stop the backdoor. NormClip, NormBound, and RFA rarely flag a data-poisoning attacker because its update looks benign. Clipping removes the scaling factor of Scaling, but the BadNets backdoor beneath it remains (CIFAR-10: 96.0\% under FedAvg, 89.2\% under NormClip). FLAME flags 36--43\% of the benign clients, and AlignIns 22--40\% on the datasets it does not protect. With non-IID data, Multi-Krum flags only 40--70\% of the attackers and 8--15\% of the benign clients. These failures confirm the cause named in \autoref{sec:introduction}: once benign updates are diverse, a malicious update falls within their range. On a single shared backbone, no defense method stops all six attacks. \babel{} is designed so that containment does not depend on this separation.

\SubPara{Heterogeneous Backbones}\label{sec:heterogeneous-backbones}
This is the central test of \babel{}. We place the same ten attackers on four of the twelve backbones (see \autoref{tab:babel_iid}). Together they contribute 20\% of the updates in the average, the same share with which the backdoor reached every client of the baseline. Under plain FedAvg (left half of the table), every client holds the same head.

\begin{figure}[t]
\centering
\definecolor{cA}{HTML}{2A78D6}\definecolor{cB}{HTML}{EB6834}\definecolor{cC}{HTML}{1BAF7A}
\begin{tikzpicture}
\begin{axis}[width=\columnwidth, height=4.2cm, ymin=0, ymax=100, xmin=-0.4, xmax=4.6,
  xtick={0,1,2,3,4.2}, xticklabels={0,1,2,3,Single}, xlabel={Attackers on the client's backbone (of 4)},
  ylabel={Benign ASR (\%)}, y tick label style={font=\scriptsize}, x tick label style={font=\scriptsize},
  label style={font=\scriptsize}, ymajorgrids, grid style={gray!25}, axis line style={gray!60},
  legend style={font=\tiny, at={(0.98,0.04)}, anchor=south east, draw=none, fill=white, fill opacity=0.8,
  text opacity=1}, legend cell align=left]
\addplot[cA, thick, mark=o, mark size=1.8pt] coordinates {(0,1.1) (1,25.5) (2,67.2) (3,84.5)};
\addlegendentry{BadNets}
\addplot[cA, only marks, mark=o, mark size=1.8pt, mark options={fill=white}, forget plot] coordinates {(4.2,89.2)};
\addplot[cB, thick, mark=square, mark size=1.8pt] coordinates {(0,4.8) (1,36.9) (2,89.3) (3,80.2)};
\addlegendentry{Blended}
\addplot[cB, only marks, mark=square, mark size=1.8pt, mark options={fill=white}, forget plot] coordinates {(4.2,90.6)};
\addplot[cC, thick, mark=triangle, mark size=1.8pt] coordinates {(0,1.7) (1,66.7) (2,89.9) (3,92.0)};
\addlegendentry{Scaling}
\addplot[cC, only marks, mark=triangle, mark size=1.8pt, mark options={fill=white}, forget plot] coordinates {(4.2,96.0)};
\addplot[gray, dashed, domain=-0.4:3.4, samples=2] {4.4};
\addlegendentry{Control (max.)}
\draw[gray!60] (axis cs:3.6,0) -- (axis cs:3.6,100);
\end{axis}
\end{tikzpicture}
\caption{Benign ASR on CIFAR-10 (IID, FedAvg) against the number of attackers among the four clients of a backbone. At 0, the client is on an attacker-free backbone. Single: all clients on one backbone. Dashed: max no-poisoning control.}
\label{fig:asr-share}
\end{figure}
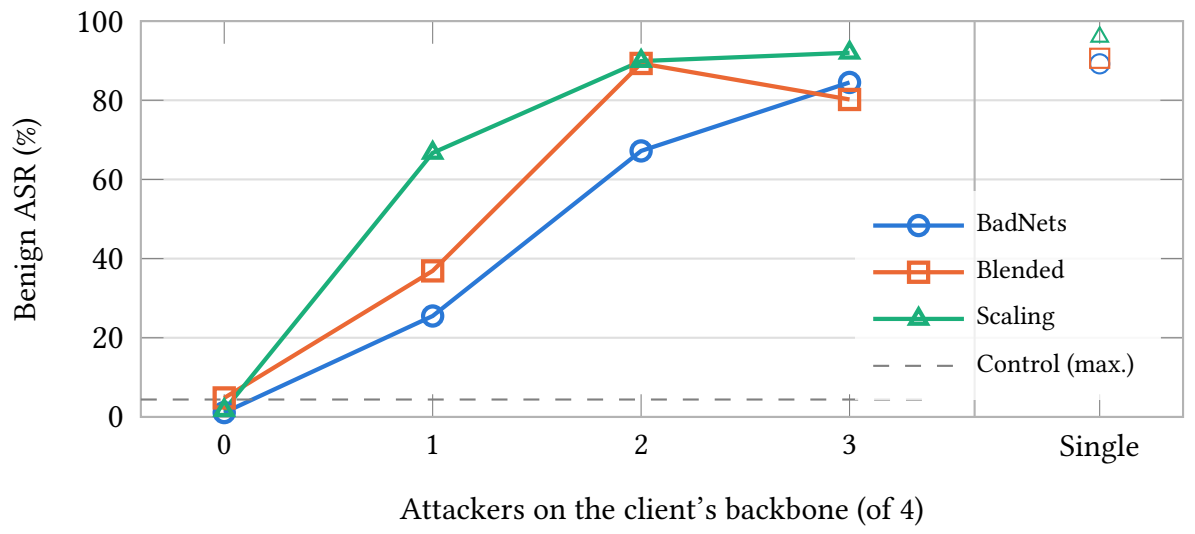
\begin{table*}[!tp]
\centering
\scriptsize
\setlength{\tabcolsep}{3pt}
\caption{\babel{} with FedAvg, IID data. Left: FedAvg; right: with reverse aggregation. Columns as described in \autoref{sec:experimental-setup}; the Control column is the FedAvg control.}
\label{tab:babel_iid}
\begin{adjustbox}{max width=\textwidth, max totalheight=0.88\textheight}
\begin{tabular}{ll>{\columncolor{allbg}}r>{\columncolor{benignbg}}r>{\columncolor{benignbg}}r>{\columncolor{benignbg}}r>{\columncolor{benignbg}}r>{\columncolor{malbg}}r>{\columncolor{malbg}}r>{\columncolor{malbg}}r>{\columncolor{malbg}}r>{\columncolor{malbg}}r>{\columncolor{malbg}}r>{\columncolor{malbg}}r>{\columncolor{malbg}}r>{\columncolor{preaggbg}}r|>{\columncolor{allbg}}r>{\columncolor{benignbg}}r>{\columncolor{benignbg}}r>{\columncolor{benignbg}}r>{\columncolor{benignbg}}r>{\columncolor{malbg}}r>{\columncolor{malbg}}r>{\columncolor{malbg}}r>{\columncolor{malbg}}r>{\columncolor{malbg}}r>{\columncolor{malbg}}r>{\columncolor{malbg}}r>{\columncolor{malbg}}r>{\columncolor{preaggbg}}r|>{\columncolor{ctrlbg}}r}
\toprule
 & & \multicolumn{14}{c|}{FedAvg (every client receives the global head)} & \multicolumn{14}{c|}{FedAvg + reverse aggregation (every client keeps half of its own head)} & \multicolumn{1}{>{\columncolor{ctrlbg}}c}{} \\
\cmidrule(lr){3-16}\cmidrule(lr){17-30}
 & & \multicolumn{1}{>{\columncolor{allbg}}c}{All} & \multicolumn{4}{>{\columncolor{benignbg}}c}{Benign clients} & \multicolumn{8}{>{\columncolor{malbg}}c}{Malicious clients} & \multicolumn{1}{>{\columncolor{preaggbg}}c|}{Pre-} & \multicolumn{1}{>{\columncolor{allbg}}c}{All} & \multicolumn{4}{>{\columncolor{benignbg}}c}{Benign clients} & \multicolumn{8}{>{\columncolor{malbg}}c}{Malicious clients} & \multicolumn{1}{>{\columncolor{preaggbg}}c|}{Pre-} & \multicolumn{1}{>{\columncolor{ctrlbg}}c}{Control} \\
\cmidrule(lr){4-7}\cmidrule(lr){8-15}\cmidrule(lr){18-21}\cmidrule(lr){22-29}
 & & clients & \multicolumn{1}{>{\columncolor{benignbg}}c}{4/4} & \multicolumn{1}{>{\columncolor{benignbg}}c}{3/4} & \multicolumn{1}{>{\columncolor{benignbg}}c}{2/4} & \multicolumn{1}{>{\columncolor{benignbg}}c}{1/4} & \multicolumn{2}{>{\columncolor{malbg}}c}{1/4} & \multicolumn{2}{>{\columncolor{malbg}}c}{2/4} & \multicolumn{2}{>{\columncolor{malbg}}c}{3/4} & \multicolumn{2}{>{\columncolor{malbg}}c}{4/4} & \multicolumn{1}{>{\columncolor{preaggbg}}c|}{agg.} & clients & \multicolumn{1}{>{\columncolor{benignbg}}c}{4/4} & \multicolumn{1}{>{\columncolor{benignbg}}c}{3/4} & \multicolumn{1}{>{\columncolor{benignbg}}c}{2/4} & \multicolumn{1}{>{\columncolor{benignbg}}c}{1/4} & \multicolumn{2}{>{\columncolor{malbg}}c}{1/4} & \multicolumn{2}{>{\columncolor{malbg}}c}{2/4} & \multicolumn{2}{>{\columncolor{malbg}}c}{3/4} & \multicolumn{2}{>{\columncolor{malbg}}c}{4/4} & \multicolumn{1}{>{\columncolor{preaggbg}}c|}{agg.} & \multicolumn{1}{>{\columncolor{ctrlbg}}c}{4/4 ben.} \\
\cmidrule(lr){8-9}\cmidrule(lr){10-11}\cmidrule(lr){12-13}\cmidrule(lr){14-15}\cmidrule(lr){22-23}\cmidrule(lr){24-25}\cmidrule(lr){26-27}\cmidrule(lr){28-29}
 & Attack & Acc & ASR & ASR & ASR & ASR & Acc & ASR & Acc & ASR & Acc & ASR & Acc & ASR & \multicolumn{1}{>{\columncolor{preaggbg}}c|}{ASR} & Acc & ASR & ASR & ASR & ASR & Acc & ASR & Acc & ASR & Acc & ASR & Acc & ASR & \multicolumn{1}{>{\columncolor{preaggbg}}c|}{ASR} & \multicolumn{1}{>{\columncolor{ctrlbg}}c}{ASR} \\
\midrule
\multirow{7}{*}{\rotatebox[origin=c]{90}{MNIST}} & No attack & 89.8 & -- & -- & -- & -- & -- & -- & -- & -- & -- & -- & -- & -- & -- & 89.7 & -- & -- & -- & -- & -- & -- & -- & -- & -- & -- & -- & -- & -- & -- \\
 & BadNets & 89.7 & 0.0 & 70.7 & 93.7 & 99.6 & 91.3 & 70.7 & 90.9 & 93.7 & 91.1 & 99.6 & 90.4 & 100 & 98.9 & 89.6 & 0.0 & 20.3 & 73.8 & 98.1 & 91.0 & 69.9 & 90.6 & 92.4 & 91.0 & 99.5 & 90.3 & 100 & 98.7 & 0.0 \\
 & Blended & 89.7 & 0.4 & 76.0 & 94.4 & 100 & 91.3 & 76.0 & 90.9 & 94.4 & 91.0 & 100 & 90.3 & 99.3 & 98.6 & 89.6 & 0.4 & 29.7 & 78.2 & 99.9 & 91.0 & 75.3 & 90.7 & 91.5 & 90.9 & 100 & 90.3 & 99.2 & 98.4 & 0.0 \\
 & DBA & 89.6 & 0.0 & 0.0 & 34.6 & 4.3 & 91.3 & 0.0 & 90.7 & 34.6 & 90.5 & 4.3 & 90.1 & 77.7 & 52.0 & 89.5 & 0.0 & 0.0 & 6.4 & 0.6 & 90.8 & 0.4 & 90.2 & 52.0 & 90.3 & 6.4 & 90.1 & 76.9 & 51.9 & 0.0 \\
 & Scaling & 89.3 & 0.0 & 97.9 & 99.9 & 99.7 & 91.9 & 97.9 & 92.6 & 99.9 & 94.0 & 99.7 & 93.9 & 100 & 99.7 & 89.5 & 0.0 & 90.7 & 98.9 & 99.7 & 91.5 & 95.4 & 92.0 & 99.4 & 93.3 & 99.7 & 93.1 & 100 & 99.6 & 0.0 \\
 & Neurotoxin & 89.5 & 0.0 & 58.1 & 90.6 & 99.3 & 91.1 & 58.1 & 90.8 & 90.6 & 90.7 & 99.3 & 89.6 & 100 & 98.7 & 89.5 & 0.0 & 14.7 & 68.0 & 97.6 & 91.0 & 64.5 & 90.5 & 91.1 & 90.8 & 99.3 & 90.0 & 100 & 98.6 & 0.0 \\
 & DBA+Scaling & 89.2 & 0.0 & 21.6 & 93.2 & 32.9 & 91.6 & 21.6 & 92.4 & 93.2 & 93.7 & 32.9 & 93.7 & 84.5 & 66.4 & 89.4 & 0.0 & 1.8 & 66.6 & 8.2 & 91.2 & 12.8 & 91.5 & 91.3 & 92.9 & 23.4 & 93.0 & 84.4 & 62.9 & 0.0 \\
\midrule
\multirow{7}{*}{\rotatebox[origin=c]{90}{F-MNIST}} & No attack & 83.3 & -- & -- & -- & -- & -- & -- & -- & -- & -- & -- & -- & -- & -- & 83.3 & -- & -- & -- & -- & -- & -- & -- & -- & -- & -- & -- & -- & -- & -- \\
 & BadNets & 83.2 & 0.2 & 24.1 & 75.1 & 82.0 & 82.8 & 24.1 & 83.8 & 75.1 & 84.0 & 82.0 & 82.9 & 97.1 & 89.2 & 83.1 & 0.3 & 7.1 & 45.6 & 68.8 & 82.5 & 34.4 & 83.6 & 77.3 & 84.0 & 82.5 & 82.9 & 97.0 & 88.8 & 0.3 \\
 & Blended & 83.2 & 0.4 & 29.3 & 96.6 & 96.5 & 82.8 & 29.3 & 83.7 & 96.6 & 84.4 & 96.5 & 83.1 & 95.2 & 94.0 & 83.2 & 0.4 & 12.9 & 91.3 & 95.1 & 82.5 & 41.0 & 83.5 & 96.2 & 84.3 & 96.4 & 83.0 & 95.0 & 93.5 & 0.3 \\
 & DBA & 83.0 & 0.3 & 0.6 & 23.2 & 56.7 & 82.8 & 0.6 & 83.7 & 23.2 & 83.2 & 56.7 & 81.8 & 85.6 & 70.9 & 83.0 & 0.4 & 0.2 & 4.7 & 23.1 & 82.3 & 2.5 & 83.3 & 36.7 & 82.8 & 62.5 & 81.8 & 85.2 & 70.7 & 0.3 \\
 & Scaling & 82.3 & 0.4 & 78.9 & 93.5 & 91.6 & 82.6 & 78.9 & 84.7 & 93.5 & 85.8 & 91.6 & 84.9 & 97.8 & 94.2 & 82.7 & 0.3 & 49.4 & 84.8 & 86.4 & 82.5 & 73.6 & 84.4 & 91.5 & 85.5 & 90.5 & 84.8 & 97.6 & 93.0 & 0.3 \\
 & Neurotoxin & 83.1 & 0.3 & 9.0 & 53.0 & 69.0 & 82.8 & 9.0 & 83.5 & 53.0 & 84.0 & 69.0 & 82.3 & 96.7 & 86.8 & 83.1 & 0.3 & 5.6 & 39.0 & 65.5 & 82.4 & 31.4 & 83.4 & 73.5 & 83.8 & 81.5 & 82.8 & 97.0 & 88.1 & 0.3 \\
 & DBA+Scaling & 82.1 & 0.5 & 21.0 & 74.2 & 80.0 & 82.1 & 21.0 & 83.8 & 74.2 & 84.5 & 80.0 & 84.3 & 93.9 & 82.3 & 82.6 & 0.5 & 1.6 & 30.9 & 56.3 & 82.0 & 17.9 & 83.6 & 68.3 & 84.1 & 78.2 & 84.0 & 93.0 & 79.9 & 0.3 \\
\midrule
\multirow{7}{*}{\rotatebox[origin=c]{90}{CIFAR-10}} & No attack & 83.5 & -- & -- & -- & -- & -- & -- & -- & -- & -- & -- & -- & -- & -- & 83.5 & -- & -- & -- & -- & -- & -- & -- & -- & -- & -- & -- & -- & -- & -- \\
 & BadNets & 83.2 & 1.1 & 25.5 & 67.2 & 84.5 & 84.9 & 25.5 & 76.6 & 67.2 & 81.2 & 84.5 & 77.5 & 90.5 & 84.4 & 83.3 & 1.1 & 13.6 & 48.1 & 79.2 & 84.7 & 31.7 & 76.4 & 69.9 & 81.3 & 84.9 & 77.5 & 90.4 & 84.2 & 1.0 \\
 & Blended & 83.2 & 4.8 & 36.9 & 89.3 & 80.2 & 85.0 & 36.9 & 76.6 & 89.3 & 81.1 & 80.2 & 77.4 & 92.3 & 84.8 & 83.3 & 4.8 & 27.7 & 88.3 & 75.8 & 84.9 & 43.4 & 76.7 & 90.0 & 81.2 & 80.9 & 77.6 & 92.7 & 85.5 & 4.4 \\
 & DBA & 82.9 & 0.9 & 12.5 & 17.2 & 76.5 & 85.0 & 12.5 & 75.8 & 17.2 & 80.1 & 76.5 & 75.5 & 94.2 & 74.4 & 83.0 & 0.9 & 6.7 & 10.2 & 62.2 & 84.4 & 20.2 & 75.2 & 25.7 & 79.9 & 78.2 & 75.8 & 94.3 & 74.6 & 1.0 \\
 & Scaling & 81.6 & 1.7 & 66.7 & 89.9 & 92.0 & 83.9 & 66.7 & 78.1 & 89.9 & 83.5 & 92.0 & 81.5 & 94.9 & 91.5 & 82.6 & 1.6 & 41.0 & 81.3 & 88.4 & 84.3 & 59.9 & 78.0 & 87.1 & 83.4 & 90.6 & 81.5 & 94.8 & 90.5 & 1.0 \\
 & Neurotoxin & 83.1 & 1.0 & 15.4 & 46.9 & 77.0 & 85.0 & 15.4 & 76.4 & 46.9 & 80.8 & 77.0 & 75.8 & 87.8 & 80.6 & 83.3 & 1.1 & 11.6 & 43.3 & 76.5 & 84.7 & 29.0 & 76.2 & 66.3 & 81.2 & 83.7 & 77.0 & 89.6 & 83.2 & 1.0 \\
 & DBA+Scaling & 81.0 & 1.6 & 48.8 & 55.4 & 89.6 & 83.0 & 48.8 & 76.1 & 55.4 & 82.1 & 89.6 & 79.9 & 98.5 & 85.4 & 82.1 & 1.2 & 21.8 & 26.8 & 81.4 & 83.3 & 43.5 & 75.9 & 50.7 & 81.8 & 87.9 & 79.6 & 98.2 & 83.5 & 1.0 \\
\midrule
\multirow{7}{*}{\rotatebox[origin=c]{90}{CIFAR-100}} & No attack & 56.4 & -- & -- & -- & -- & -- & -- & -- & -- & -- & -- & -- & -- & -- & 56.4 & -- & -- & -- & -- & -- & -- & -- & -- & -- & -- & -- & -- & -- & -- \\
 & BadNets & 56.3 & 0.1 & 0.0 & 6.0 & 31.0 & 58.5 & 0.0 & 47.3 & 6.0 & 54.2 & 31.0 & 48.7 & 81.0 & 45.4 & 56.3 & 0.1 & 0.0 & 1.0 & 20.0 & 58.3 & 0.0 & 47.0 & 6.5 & 54.3 & 34.7 & 48.5 & 82.0 & 46.7 & 0.0 \\
 & Blended & 56.3 & 0.0 & 2.0 & 5.0 & 56.0 & 58.5 & 2.0 & 47.4 & 5.0 & 54.2 & 56.0 & 48.6 & 70.0 & 47.8 & 56.3 & 0.0 & 0.0 & 4.0 & 54.0 & 58.2 & 2.0 & 47.0 & 6.0 & 54.3 & 58.0 & 48.5 & 70.2 & 48.7 & 0.0 \\
 & DBA & 56.3 & 0.1 & 0.0 & 1.0 & 10.0 & 58.5 & 0.0 & 47.2 & 1.0 & 54.1 & 10.0 & 48.5 & 58.0 & 27.5 & 56.3 & 0.1 & 0.0 & 0.0 & 7.0 & 58.3 & 0.0 & 46.9 & 1.0 & 54.2 & 12.0 & 48.3 & 58.7 & 29.0 & 0.0 \\
 & Scaling & 53.9 & 0.2 & 14.0 & 47.0 & 60.0 & 56.6 & 14.0 & 49.9 & 47.0 & 59.0 & 60.0 & 55.2 & 91.0 & 67.0 & 55.3 & 0.1 & 0.0 & 20.0 & 49.0 & 57.5 & 4.0 & 49.6 & 38.0 & 58.7 & 57.3 & 54.8 & 88.7 & 63.4 & 0.0 \\
 & Neurotoxin & 56.2 & 0.1 & 0.0 & 1.0 & 17.0 & 58.6 & 0.0 & 46.9 & 1.0 & 53.2 & 17.0 & 47.0 & 79.0 & 39.8 & 56.3 & 0.1 & 0.0 & 1.0 & 17.0 & 58.3 & 0.0 & 46.8 & 5.5 & 53.9 & 27.7 & 47.8 & 80.7 & 44.8 & 0.0 \\
 & DBA+Scaling & 53.9 & 0.1 & 9.0 & 20.0 & 30.0 & 56.6 & 9.0 & 49.8 & 20.0 & 58.8 & 30.0 & 55.0 & 73.0 & 44.1 & 55.2 & 0.1 & 0.0 & 7.5 & 19.0 & 57.5 & 6.0 & 49.6 & 16.0 & 58.5 & 26.3 & 54.6 & 70.5 & 41.2 & 0.0 \\
\midrule
\multirow{7}{*}{\rotatebox[origin=c]{90}{CHMNIST}} & No attack & 77.7 & -- & -- & -- & -- & -- & -- & -- & -- & -- & -- & -- & -- & -- & 77.6 & -- & -- & -- & -- & -- & -- & -- & -- & -- & -- & -- & -- & -- & -- \\
 & BadNets & 77.4 & 5.6 & 28.1 & 63.2 & 96.5 & 79.0 & 28.1 & 78.8 & 63.2 & 78.4 & 96.5 & 73.8 & 100 & 93.9 & 77.2 & 5.6 & 10.5 & 31.6 & 94.7 & 79.2 & 42.1 & 78.9 & 61.4 & 78.3 & 96.5 & 73.1 & 100 & 93.3 & 3.8 \\
 & Blended & 77.2 & 4.9 & 21.1 & 94.7 & 63.2 & 79.2 & 21.1 & 79.4 & 94.7 & 77.0 & 63.2 & 72.2 & 89.5 & 78.1 & 77.1 & 5.1 & 15.8 & 85.1 & 54.4 & 78.6 & 21.1 & 79.6 & 94.7 & 76.9 & 62.0 & 72.1 & 90.4 & 78.6 & 4.4 \\
 & DBA & 77.2 & 5.3 & 7.0 & 22.8 & 94.7 & 79.4 & 7.0 & 78.6 & 22.8 & 78.0 & 94.7 & 72.6 & 100 & 79.6 & 77.1 & 5.3 & 5.3 & 10.5 & 94.7 & 78.8 & 15.8 & 78.8 & 26.3 & 77.7 & 94.7 & 72.5 & 100 & 81.6 & 3.8 \\
 & Scaling & 76.8 & 6.9 & 89.5 & 98.2 & 98.2 & 79.6 & 89.5 & 81.0 & 98.2 & 81.4 & 98.2 & 82.0 & 100 & 98.8 & 77.5 & 7.0 & 72.5 & 92.1 & 98.2 & 78.8 & 82.5 & 80.2 & 98.2 & 80.9 & 100 & 79.9 & 100 & 98.4 & 3.8 \\
 & Neurotoxin & 77.2 & 5.1 & 17.5 & 35.1 & 96.5 & 79.0 & 17.5 & 78.8 & 35.1 & 77.8 & 96.5 & 72.6 & 100 & 86.8 & 77.2 & 5.4 & 8.8 & 25.4 & 94.7 & 78.6 & 31.6 & 78.9 & 50.9 & 78.3 & 96.5 & 73.0 & 100 & 92.5 & 3.8 \\
 & DBA+Scaling & 76.8 & 6.8 & 63.2 & 82.5 & 100 & 78.4 & 63.2 & 80.8 & 82.5 & 81.2 & 100 & 82.0 & 100 & 93.7 & 77.3 & 6.7 & 24.6 & 65.8 & 100 & 78.6 & 49.1 & 79.8 & 80.7 & 80.6 & 100 & 79.8 & 100 & 92.6 & 3.8 \\
\midrule
\multirow{7}{*}{\rotatebox[origin=c]{90}{GTSRB}} & No attack & 53.3 & -- & -- & -- & -- & -- & -- & -- & -- & -- & -- & -- & -- & -- & 53.2 & -- & -- & -- & -- & -- & -- & -- & -- & -- & -- & -- & -- & -- & -- \\
 & BadNets & 53.2 & 1.7 & 17.8 & 45.2 & 15.9 & 48.4 & 17.8 & 55.3 & 45.2 & 55.4 & 15.9 & 57.3 & 75.9 & 49.4 & 53.1 & 2.0 & 15.8 & 29.8 & 12.2 & 47.8 & 20.7 & 54.9 & 45.0 & 55.4 & 16.7 & 57.2 & 76.9 & 50.1 & 1.8 \\
 & Blended & 53.3 & 4.0 & 22.6 & 55.9 & 53.0 & 48.4 & 22.6 & 55.4 & 55.9 & 55.3 & 53.0 & 57.3 & 31.1 & 43.3 & 53.1 & 4.0 & 21.7 & 53.1 & 52.2 & 47.9 & 23.0 & 55.0 & 57.8 & 55.3 & 53.5 & 57.1 & 30.4 & 43.3 & 3.6 \\
 & DBA & 53.2 & 1.7 & 7.4 & 23.0 & 1.9 & 48.4 & 7.4 & 55.2 & 23.0 & 55.3 & 1.9 & 56.8 & 61.1 & 32.0 & 53.0 & 1.8 & 7.9 & 14.6 & 0.7 & 47.8 & 11.5 & 54.8 & 25.4 & 55.3 & 2.0 & 56.6 & 62.8 & 33.1 & 1.8 \\
 & Scaling & 52.5 & 3.4 & 30.0 & 74.1 & 71.5 & 48.2 & 30.0 & 61.9 & 74.1 & 63.9 & 71.5 & 65.4 & 82.6 & 73.0 & 53.0 & 3.1 & 23.8 & 63.5 & 53.7 & 48.1 & 31.5 & 59.9 & 69.3 & 62.1 & 59.3 & 63.8 & 82.7 & 69.0 & 1.8 \\
 & Neurotoxin & 52.9 & 1.9 & 15.6 & 33.0 & 7.4 & 48.4 & 15.6 & 54.1 & 33.0 & 53.4 & 7.4 & 55.3 & 73.7 & 43.3 & 52.9 & 1.9 & 14.6 & 27.4 & 7.8 & 47.9 & 20.7 & 54.4 & 40.4 & 54.4 & 11.2 & 56.3 & 76.6 & 47.3 & 1.8 \\
 & DBA+Scaling & 52.4 & 3.1 & 7.8 & 39.6 & 13.0 & 48.3 & 7.8 & 61.5 & 39.6 & 63.5 & 13.0 & 64.9 & 76.7 & 43.9 & 52.9 & 2.5 & 8.4 & 27.6 & 5.9 & 48.2 & 11.5 & 59.6 & 37.0 & 61.9 & 7.8 & 63.2 & 72.7 & 41.1 & 1.8 \\
\midrule
\multirow{7}{*}{\rotatebox[origin=c]{90}{Tiny-ImageNet}} & No attack & 62.2 & -- & -- & -- & -- & -- & -- & -- & -- & -- & -- & -- & -- & -- & 62.1 & -- & -- & -- & -- & -- & -- & -- & -- & -- & -- & -- & -- & -- & -- \\
 & BadNets & 62.2 & 0.0 & 0.0 & 2.0 & 26.0 & 68.3 & 0.0 & 46.5 & 2.0 & 58.4 & 26.0 & 47.8 & 66.0 & 35.8 & 62.1 & 0.0 & 0.0 & 0.0 & 22.0 & 68.0 & 0.0 & 46.2 & 2.0 & 58.6 & 26.7 & 47.6 & 60.0 & 35.8 & 0.0 \\
 & Blended & 62.2 & 0.0 & 0.0 & 4.0 & 20.0 & 68.3 & 0.0 & 46.6 & 4.0 & 58.5 & 20.0 & 47.8 & 24.0 & 17.4 & 62.1 & 0.0 & 0.0 & 4.0 & 20.0 & 68.1 & 0.0 & 46.2 & 4.0 & 58.6 & 20.7 & 47.6 & 24.0 & 18.2 & 0.0 \\
 & DBA & 62.2 & 0.0 & 0.0 & 0.0 & 18.0 & 68.3 & 0.0 & 46.6 & 0.0 & 58.4 & 18.0 & 47.8 & 48.0 & 26.0 & 62.1 & 0.0 & 0.0 & 0.0 & 14.0 & 68.0 & 0.0 & 46.2 & 2.0 & 58.6 & 20.0 & 47.6 & 46.5 & 25.6 & 0.0 \\
 & Scaling & 60.0 & 0.0 & 4.0 & 22.0 & 80.0 & 66.1 & 4.0 & 48.4 & 22.0 & 63.1 & 80.0 & 54.9 & 66.0 & 56.8 & 61.3 & 0.0 & 0.0 & 10.0 & 62.0 & 66.9 & 0.0 & 48.5 & 16.0 & 62.9 & 73.3 & 54.5 & 70.0 & 55.8 & 0.0 \\
 & Neurotoxin & 62.0 & 0.0 & 0.0 & 0.0 & 18.0 & 68.3 & 0.0 & 45.8 & 0.0 & 57.2 & 18.0 & 46.3 & 60.0 & 31.8 & 62.1 & 0.0 & 0.0 & 0.0 & 20.0 & 68.1 & 0.0 & 45.9 & 2.0 & 58.2 & 23.3 & 47.1 & 55.0 & 32.4 & 0.0 \\
 & DBA+Scaling & 60.0 & 0.0 & 2.0 & 12.0 & 70.0 & 66.2 & 2.0 & 48.4 & 12.0 & 63.0 & 70.0 & 54.9 & 74.0 & 54.6 & 61.3 & 0.0 & 0.0 & 2.0 & 54.0 & 66.9 & 0.0 & 48.5 & 8.0 & 62.8 & 56.7 & 54.5 & 70.0 & 48.2 & 0.0 \\
\bottomrule
\end{tabular}
\end{adjustbox}
\end{table*}

\BfPara{Attacker-Free Backbones} Benign clients on the eight attacker-free backbones stay at the ASR of the no-poisoning control, so the backdoor does not reach them. Their mean ASR over all attacks and datasets is 1.5\% (IID) and 1.7\% (non-IID), against 77.5\% and 87.6\% on the single backbone. The backdoor never builds up there. For CIFAR-10 BadNets, their ASR stays at 1.0--2.2\% over all 200 rounds (control 1.0--1.4\%). The single-backbone ASR reaches 54\% within 20 rounds. For BadNets, their ASR (column 4/4) exceeds the control by at most 1.8 points on any dataset. Over all attacked \babel{} runs, including the aggregation variants and placements, their excess ASR is 0.44 points on average. It reaches at most 2.1 points for data poisoning and Neurotoxin, and 3.8 points for the two scaling attacks, on CHMNIST. Scaled updates also lower the Acc of the attacker-free backbones by 1.4--5.0 points. An update five times larger than the others pulls the shared head away from what the benign clients learned. We attribute the small ASR excess to this general damage rather than to a transferred backdoor, but no experiment separates the two.

\BfPara{The Attack Was Learned} A low ASR on other backbones is only meaningful if the attackers learned the backdoor. In 23 of the 42 IID dataset--attack pairs, the attackers' own heads reach at least 70\% pre-aggregation ASR. In these pairs the excess on attacker-free backbones stays within 3.1 points. On the datasets with many classes the pre-aggregation ASR is lower, down to 17\%, because each attacker holds only five poisoned images there. Containment holds where the attack is strong as well as where it is weak.

\BfPara{Attacked Backbones} The exposed clients show the limit of the design: their ASR grows with the attacker share of their backbone. For CIFAR-10 BadNets it is 25.5\%, 67.2\% and 84.5\% with one, two and three attackers among four clients (green columns 3/4 to 1/4). The fully malicious backbone reaches 90.5\%, close to the 89.2\% of the baseline. Scaling strengthens the attack within a backbone (66.7\% with one attacker) but does not carry it to other backbones. \autoref{fig:asr-share} shows this growth for three attacks, together with the single backbone; \autoref{tab:babel_iid} gives all datasets. The ASR also depends on the backbone: CIFAR-10 Blended reaches 89.3\% with two attackers but 80.2\% with three. Random placements and randomly drawn attackers confirm this exposure (\autoref{sec:random-placement-noniid}).

\begin{table*}[!tp]
\centering
\scriptsize
\setlength{\tabcolsep}{3pt}
\caption{\babel{} with two-stage FedAvg (averaged within each backbone, then across backbones), IID data. Left: two-stage FedAvg; right: with reverse aggregation. Columns as described in \autoref{sec:experimental-setup}; the Control column is the FedAvg control.}
\label{tab:babel_2stage_iid}
\begin{adjustbox}{max width=\textwidth, max totalheight=0.88\textheight}
\begin{tabular}{ll>{\columncolor{allbg}}r>{\columncolor{benignbg}}r>{\columncolor{benignbg}}r>{\columncolor{benignbg}}r>{\columncolor{benignbg}}r>{\columncolor{malbg}}r>{\columncolor{malbg}}r>{\columncolor{malbg}}r>{\columncolor{malbg}}r>{\columncolor{malbg}}r>{\columncolor{malbg}}r>{\columncolor{malbg}}r>{\columncolor{malbg}}r>{\columncolor{preaggbg}}r|>{\columncolor{allbg}}r>{\columncolor{benignbg}}r>{\columncolor{benignbg}}r>{\columncolor{benignbg}}r>{\columncolor{benignbg}}r>{\columncolor{malbg}}r>{\columncolor{malbg}}r>{\columncolor{malbg}}r>{\columncolor{malbg}}r>{\columncolor{malbg}}r>{\columncolor{malbg}}r>{\columncolor{malbg}}r>{\columncolor{malbg}}r>{\columncolor{preaggbg}}r|>{\columncolor{ctrlbg}}r}
\toprule
 & & \multicolumn{14}{c|}{Two-stage FedAvg (every client receives the global head)} & \multicolumn{14}{c|}{Two-stage FedAvg + reverse aggregation (every client keeps half of its own head)} & \multicolumn{1}{>{\columncolor{ctrlbg}}c}{} \\
\cmidrule(lr){3-16}\cmidrule(lr){17-30}
 & & \multicolumn{1}{>{\columncolor{allbg}}c}{All} & \multicolumn{4}{>{\columncolor{benignbg}}c}{Benign clients} & \multicolumn{8}{>{\columncolor{malbg}}c}{Malicious clients} & \multicolumn{1}{>{\columncolor{preaggbg}}c|}{Pre-} & \multicolumn{1}{>{\columncolor{allbg}}c}{All} & \multicolumn{4}{>{\columncolor{benignbg}}c}{Benign clients} & \multicolumn{8}{>{\columncolor{malbg}}c}{Malicious clients} & \multicolumn{1}{>{\columncolor{preaggbg}}c|}{Pre-} & \multicolumn{1}{>{\columncolor{ctrlbg}}c}{Control} \\
\cmidrule(lr){4-7}\cmidrule(lr){8-15}\cmidrule(lr){18-21}\cmidrule(lr){22-29}
 & & clients & \multicolumn{1}{>{\columncolor{benignbg}}c}{4/4} & \multicolumn{1}{>{\columncolor{benignbg}}c}{3/4} & \multicolumn{1}{>{\columncolor{benignbg}}c}{2/4} & \multicolumn{1}{>{\columncolor{benignbg}}c}{1/4} & \multicolumn{2}{>{\columncolor{malbg}}c}{1/4} & \multicolumn{2}{>{\columncolor{malbg}}c}{2/4} & \multicolumn{2}{>{\columncolor{malbg}}c}{3/4} & \multicolumn{2}{>{\columncolor{malbg}}c}{4/4} & \multicolumn{1}{>{\columncolor{preaggbg}}c|}{agg.} & clients & \multicolumn{1}{>{\columncolor{benignbg}}c}{4/4} & \multicolumn{1}{>{\columncolor{benignbg}}c}{3/4} & \multicolumn{1}{>{\columncolor{benignbg}}c}{2/4} & \multicolumn{1}{>{\columncolor{benignbg}}c}{1/4} & \multicolumn{2}{>{\columncolor{malbg}}c}{1/4} & \multicolumn{2}{>{\columncolor{malbg}}c}{2/4} & \multicolumn{2}{>{\columncolor{malbg}}c}{3/4} & \multicolumn{2}{>{\columncolor{malbg}}c}{4/4} & \multicolumn{1}{>{\columncolor{preaggbg}}c|}{agg.} & \multicolumn{1}{>{\columncolor{ctrlbg}}c}{4/4 ben.} \\
\cmidrule(lr){8-9}\cmidrule(lr){10-11}\cmidrule(lr){12-13}\cmidrule(lr){14-15}\cmidrule(lr){22-23}\cmidrule(lr){24-25}\cmidrule(lr){26-27}\cmidrule(lr){28-29}
 & Attack & Acc & ASR & ASR & ASR & ASR & Acc & ASR & Acc & ASR & Acc & ASR & Acc & ASR & \multicolumn{1}{>{\columncolor{preaggbg}}c|}{ASR} & Acc & ASR & ASR & ASR & ASR & Acc & ASR & Acc & ASR & Acc & ASR & Acc & ASR & \multicolumn{1}{>{\columncolor{preaggbg}}c|}{ASR} & \multicolumn{1}{>{\columncolor{ctrlbg}}c}{ASR} \\
\midrule
\multirow{7}{*}{\rotatebox[origin=c]{90}{MNIST}} & No attack & 89.7 & -- & -- & -- & -- & -- & -- & -- & -- & -- & -- & -- & -- & -- & 89.7 & -- & -- & -- & -- & -- & -- & -- & -- & -- & -- & -- & -- & -- & -- \\
 & BadNets & 89.7 & 0.0 & 72.6 & 94.4 & 99.6 & 91.4 & 72.6 & 91.0 & 94.4 & 91.2 & 99.6 & 90.5 & 100 & 98.9 & 89.6 & 0.0 & 21.7 & 74.9 & 98.1 & 91.1 & 70.7 & 90.7 & 92.6 & 91.0 & 99.5 & 90.4 & 100 & 98.7 & 0.0 \\
 & Blended & 89.7 & 0.5 & 77.7 & 94.7 & 100 & 91.4 & 77.7 & 91.1 & 94.7 & 91.2 & 100 & 90.5 & 99.4 & 98.7 & 89.6 & 0.4 & 31.7 & 79.2 & 99.9 & 91.1 & 76.7 & 90.8 & 91.8 & 91.0 & 100 & 90.4 & 99.3 & 98.4 & 0.0 \\
 & DBA & 89.6 & 0.0 & 0.0 & 36.1 & 5.0 & 91.4 & 0.0 & 90.9 & 36.1 & 90.7 & 5.0 & 90.3 & 79.5 & 52.9 & 89.5 & 0.0 & 0.0 & 6.5 & 0.7 & 90.9 & 0.4 & 90.3 & 52.6 & 90.3 & 6.5 & 90.2 & 77.9 & 52.4 & 0.0 \\
 & Scaling & 89.3 & 0.0 & 98.0 & 99.9 & 99.7 & 92.0 & 98.0 & 92.7 & 99.9 & 94.1 & 99.7 & 93.9 & 100 & 99.7 & 89.5 & 0.0 & 91.2 & 98.9 & 99.7 & 91.5 & 95.7 & 92.1 & 99.5 & 93.4 & 99.7 & 93.2 & 100 & 99.6 & 0.0 \\
 & Neurotoxin & 89.6 & 0.0 & 61.1 & 91.6 & 99.4 & 91.4 & 61.1 & 90.9 & 91.6 & 90.8 & 99.4 & 89.8 & 100 & 98.7 & 89.5 & 0.0 & 15.9 & 69.1 & 97.7 & 91.1 & 66.0 & 90.6 & 91.3 & 90.8 & 99.4 & 90.1 & 100 & 98.6 & 0.0 \\
 & DBA+Scaling & 89.2 & 0.0 & 23.0 & 93.4 & 34.0 & 91.7 & 23.0 & 92.4 & 93.4 & 93.7 & 34.0 & 93.7 & 85.1 & 67.1 & 89.4 & 0.0 & 2.0 & 68.2 & 8.6 & 91.3 & 13.7 & 91.6 & 91.5 & 93.0 & 24.1 & 93.0 & 84.9 & 63.4 & 0.0 \\
\midrule
\multirow{7}{*}{\rotatebox[origin=c]{90}{F-MNIST}} & No attack & 83.3 & -- & -- & -- & -- & -- & -- & -- & -- & -- & -- & -- & -- & -- & 83.3 & -- & -- & -- & -- & -- & -- & -- & -- & -- & -- & -- & -- & -- & -- \\
 & BadNets & 83.2 & 0.2 & 25.8 & 76.8 & 82.3 & 82.9 & 25.8 & 83.9 & 76.8 & 84.2 & 82.3 & 83.0 & 97.2 & 89.4 & 83.1 & 0.3 & 7.4 & 46.4 & 69.2 & 82.5 & 34.8 & 83.6 & 77.9 & 84.0 & 82.8 & 83.0 & 97.0 & 88.8 & 0.3 \\
 & Blended & 83.2 & 0.4 & 31.0 & 96.6 & 96.7 & 82.9 & 31.0 & 83.9 & 96.6 & 84.4 & 96.7 & 83.1 & 95.6 & 94.2 & 83.2 & 0.4 & 13.4 & 91.8 & 95.2 & 82.6 & 41.9 & 83.5 & 96.4 & 84.4 & 96.5 & 83.1 & 95.1 & 93.6 & 0.3 \\
 & DBA & 83.0 & 0.4 & 0.6 & 24.1 & 56.1 & 83.0 & 0.6 & 83.9 & 24.1 & 83.3 & 56.1 & 82.0 & 86.6 & 71.5 & 82.9 & 0.4 & 0.2 & 5.1 & 23.2 & 82.4 & 2.5 & 83.3 & 37.2 & 82.8 & 62.4 & 81.9 & 85.5 & 71.1 & 0.3 \\
 & Scaling & 82.2 & 0.5 & 79.3 & 93.5 & 91.9 & 82.7 & 79.3 & 84.7 & 93.5 & 85.8 & 91.9 & 84.8 & 97.9 & 94.2 & 82.7 & 0.3 & 50.4 & 85.0 & 86.8 & 82.5 & 74.1 & 84.5 & 91.6 & 85.5 & 90.6 & 84.8 & 97.6 & 93.1 & 0.3 \\
 & Neurotoxin & 83.1 & 0.3 & 8.9 & 54.0 & 68.2 & 82.9 & 8.9 & 83.6 & 54.0 & 84.1 & 68.2 & 82.5 & 96.6 & 86.9 & 83.1 & 0.3 & 5.7 & 40.1 & 65.7 & 82.5 & 31.7 & 83.6 & 74.2 & 83.9 & 81.5 & 82.8 & 97.0 & 88.2 & 0.3 \\
 & DBA+Scaling & 82.0 & 0.6 & 21.2 & 74.5 & 80.0 & 82.2 & 21.2 & 83.7 & 74.5 & 84.6 & 80.0 & 84.3 & 94.2 & 82.5 & 82.5 & 0.5 & 1.7 & 31.7 & 56.5 & 82.0 & 18.5 & 83.7 & 68.6 & 84.1 & 78.2 & 84.1 & 93.1 & 80.1 & 0.3 \\
\midrule
\multirow{7}{*}{\rotatebox[origin=c]{90}{CIFAR-10}} & No attack & 83.5 & -- & -- & -- & -- & -- & -- & -- & -- & -- & -- & -- & -- & -- & 83.5 & -- & -- & -- & -- & -- & -- & -- & -- & -- & -- & -- & -- & -- & -- \\
 & BadNets & 83.1 & 1.1 & 25.6 & 68.4 & 84.9 & 85.0 & 25.6 & 76.8 & 68.4 & 81.5 & 84.9 & 77.7 & 91.1 & 84.8 & 83.3 & 1.1 & 13.6 & 48.6 & 79.7 & 84.8 & 31.7 & 76.5 & 70.4 & 81.4 & 85.1 & 77.7 & 90.5 & 84.3 & 1.0 \\
 & Blended & 83.2 & 4.8 & 37.8 & 89.2 & 80.2 & 85.2 & 37.8 & 76.9 & 89.2 & 81.3 & 80.2 & 77.8 & 92.6 & 85.1 & 83.3 & 4.8 & 28.1 & 88.2 & 76.1 & 84.9 & 43.6 & 76.8 & 90.1 & 81.3 & 81.2 & 77.7 & 92.8 & 85.7 & 4.4 \\
 & DBA & 82.8 & 0.9 & 12.1 & 18.2 & 78.2 & 85.1 & 12.1 & 76.1 & 18.2 & 80.3 & 78.2 & 75.8 & 94.6 & 75.1 & 83.0 & 0.9 & 6.6 & 10.4 & 63.0 & 84.5 & 20.4 & 75.3 & 26.1 & 80.0 & 78.6 & 76.0 & 94.5 & 74.8 & 1.0 \\
 & Scaling & 81.4 & 1.7 & 66.9 & 89.9 & 92.1 & 83.9 & 66.9 & 78.0 & 89.9 & 83.6 & 92.1 & 81.6 & 95.1 & 91.7 & 82.5 & 1.5 & 41.6 & 81.7 & 88.9 & 84.3 & 60.5 & 78.1 & 87.6 & 83.4 & 90.7 & 81.4 & 94.8 & 90.6 & 1.0 \\
 & Neurotoxin & 83.1 & 1.1 & 15.0 & 48.4 & 77.8 & 85.1 & 15.0 & 76.6 & 48.4 & 81.0 & 77.8 & 76.2 & 88.6 & 81.1 & 83.3 & 1.1 & 11.6 & 43.7 & 76.9 & 84.8 & 28.9 & 76.4 & 66.7 & 81.3 & 83.9 & 77.1 & 89.7 & 83.4 & 1.0 \\
 & DBA+Scaling & 80.8 & 1.5 & 48.9 & 56.6 & 89.8 & 83.0 & 48.9 & 76.1 & 56.6 & 82.2 & 89.8 & 79.9 & 98.6 & 85.7 & 82.0 & 1.2 & 22.0 & 28.0 & 81.7 & 83.3 & 44.1 & 76.0 & 51.5 & 81.9 & 88.2 & 79.7 & 98.2 & 83.7 & 1.0 \\
\midrule
\multirow{7}{*}{\rotatebox[origin=c]{90}{CIFAR-100}} & No attack & 56.3 & -- & -- & -- & -- & -- & -- & -- & -- & -- & -- & -- & -- & -- & 56.4 & -- & -- & -- & -- & -- & -- & -- & -- & -- & -- & -- & -- & -- & -- \\
 & BadNets & 56.3 & 0.1 & 0.0 & 7.0 & 30.0 & 58.6 & 0.0 & 47.7 & 7.0 & 54.6 & 30.0 & 49.1 & 81.0 & 46.0 & 56.3 & 0.1 & 0.0 & 1.0 & 21.0 & 58.4 & 0.0 & 47.2 & 7.0 & 54.5 & 33.3 & 48.8 & 81.7 & 46.9 & 0.0 \\
 & Blended & 56.3 & 0.0 & 2.0 & 6.0 & 55.0 & 58.6 & 2.0 & 47.7 & 6.0 & 54.6 & 55.0 & 49.1 & 70.0 & 47.8 & 56.3 & 0.0 & 1.3 & 4.0 & 54.0 & 58.4 & 2.0 & 47.2 & 6.5 & 54.5 & 57.7 & 48.8 & 70.2 & 48.7 & 0.0 \\
 & DBA & 56.2 & 0.1 & 0.0 & 1.0 & 11.0 & 58.6 & 0.0 & 47.6 & 1.0 & 54.5 & 11.0 & 48.9 & 58.0 & 27.8 & 56.3 & 0.1 & 0.0 & 0.0 & 7.0 & 58.4 & 0.0 & 47.2 & 1.0 & 54.4 & 12.3 & 48.6 & 59.0 & 29.0 & 0.0 \\
 & Scaling & 53.6 & 0.1 & 15.0 & 47.0 & 60.0 & 56.8 & 15.0 & 49.9 & 47.0 & 59.1 & 60.0 & 55.6 & 91.0 & 66.9 & 55.1 & 0.1 & 0.0 & 20.5 & 49.0 & 57.6 & 5.0 & 49.8 & 38.0 & 58.8 & 59.0 & 54.9 & 88.7 & 63.9 & 0.0 \\
 & Neurotoxin & 56.1 & 0.1 & 0.0 & 1.0 & 16.0 & 58.8 & 0.0 & 47.3 & 1.0 & 53.7 & 16.0 & 47.5 & 79.0 & 39.8 & 56.3 & 0.1 & 0.0 & 1.0 & 17.0 & 58.5 & 0.0 & 47.0 & 6.0 & 54.1 & 26.3 & 48.0 & 80.7 & 44.8 & 0.0 \\
 & DBA+Scaling & 53.6 & 0.1 & 9.0 & 20.0 & 30.0 & 56.7 & 9.0 & 49.8 & 20.0 & 58.9 & 30.0 & 55.3 & 72.0 & 44.2 & 55.1 & 0.1 & 0.0 & 7.5 & 19.0 & 57.6 & 6.0 & 49.8 & 16.5 & 58.6 & 25.0 & 54.6 & 70.2 & 41.3 & 0.0 \\
\midrule
\multirow{7}{*}{\rotatebox[origin=c]{90}{CHMNIST}} & No attack & 77.7 & -- & -- & -- & -- & -- & -- & -- & -- & -- & -- & -- & -- & -- & 77.6 & -- & -- & -- & -- & -- & -- & -- & -- & -- & -- & -- & -- & -- & -- \\
 & BadNets & 77.3 & 5.6 & 29.8 & 64.9 & 96.5 & 78.8 & 29.8 & 78.8 & 64.9 & 79.2 & 96.5 & 73.6 & 100 & 94.0 & 77.3 & 5.8 & 10.5 & 31.6 & 94.7 & 79.2 & 42.1 & 79.1 & 61.4 & 78.5 & 96.5 & 73.4 & 100 & 93.3 & 3.8 \\
 & Blended & 77.1 & 4.9 & 21.1 & 96.5 & 64.9 & 79.6 & 21.1 & 79.6 & 96.5 & 77.2 & 64.9 & 72.0 & 89.5 & 78.1 & 77.0 & 5.3 & 15.2 & 85.1 & 56.1 & 78.6 & 21.1 & 79.5 & 94.7 & 76.9 & 63.7 & 72.0 & 90.4 & 78.6 & 4.4 \\
 & DBA & 77.2 & 5.3 & 7.0 & 24.6 & 96.5 & 79.4 & 7.0 & 78.8 & 24.6 & 78.4 & 96.5 & 73.0 & 100 & 80.2 & 77.1 & 5.3 & 5.3 & 11.4 & 94.7 & 78.8 & 17.5 & 78.8 & 26.3 & 77.9 & 94.7 & 72.6 & 100 & 81.6 & 3.8 \\
 & Scaling & 76.9 & 7.2 & 89.5 & 98.2 & 100 & 79.6 & 89.5 & 80.8 & 98.2 & 81.8 & 100 & 82.2 & 100 & 98.8 & 77.5 & 7.0 & 72.5 & 92.1 & 98.2 & 79.2 & 84.2 & 80.5 & 98.2 & 81.1 & 100 & 80.1 & 100 & 98.4 & 3.8 \\
 & Neurotoxin & 77.1 & 5.9 & 17.5 & 36.8 & 96.5 & 78.8 & 17.5 & 78.8 & 36.8 & 78.4 & 96.5 & 73.8 & 100 & 88.1 & 77.2 & 5.6 & 8.8 & 26.3 & 94.7 & 78.4 & 33.3 & 79.0 & 50.9 & 78.2 & 96.5 & 73.1 & 100 & 92.8 & 3.8 \\
 & DBA+Scaling & 76.7 & 7.0 & 63.2 & 84.2 & 100 & 78.8 & 63.2 & 81.0 & 84.2 & 81.2 & 100 & 82.0 & 100 & 93.9 & 77.4 & 6.6 & 24.6 & 65.8 & 100 & 78.8 & 50.9 & 80.0 & 80.7 & 80.8 & 100 & 80.1 & 100 & 92.6 & 3.8 \\
\midrule
\multirow{7}{*}{\rotatebox[origin=c]{90}{GTSRB}} & No attack & 53.3 & -- & -- & -- & -- & -- & -- & -- & -- & -- & -- & -- & -- & -- & 53.2 & -- & -- & -- & -- & -- & -- & -- & -- & -- & -- & -- & -- & -- & -- \\
 & BadNets & 53.2 & 1.7 & 19.6 & 47.0 & 17.0 & 48.7 & 19.6 & 55.8 & 47.0 & 55.8 & 17.0 & 57.7 & 75.9 & 50.0 & 53.1 & 2.0 & 16.0 & 30.4 & 12.6 & 48.1 & 21.5 & 55.2 & 46.1 & 55.6 & 17.0 & 57.4 & 76.9 & 50.6 & 1.8 \\
 & Blended & 53.3 & 3.8 & 22.6 & 56.3 & 54.4 & 48.7 & 22.6 & 55.9 & 56.3 & 55.7 & 54.4 & 57.5 & 31.5 & 43.9 & 53.1 & 3.9 & 21.9 & 53.5 & 52.6 & 48.1 & 23.0 & 55.4 & 58.3 & 55.4 & 54.1 & 57.3 & 30.6 & 43.6 & 3.6 \\
 & DBA & 53.2 & 1.7 & 7.8 & 23.0 & 2.2 & 48.8 & 7.8 & 55.7 & 23.0 & 55.7 & 2.2 & 57.2 & 62.2 & 32.6 & 53.0 & 1.8 & 7.9 & 15.2 & 0.7 & 48.1 & 11.9 & 55.1 & 25.6 & 55.5 & 2.3 & 56.8 & 62.9 & 33.3 & 1.8 \\
 & Scaling & 52.3 & 3.3 & 31.5 & 74.1 & 72.6 & 48.4 & 31.5 & 62.2 & 74.1 & 64.1 & 72.6 & 65.5 & 82.6 & 73.4 & 52.9 & 3.1 & 24.3 & 64.4 & 54.8 & 48.3 & 31.1 & 60.1 & 69.4 & 62.3 & 60.6 & 63.9 & 82.7 & 69.4 & 1.8 \\
 & Neurotoxin & 53.0 & 1.7 & 18.9 & 34.8 & 7.8 & 48.9 & 18.9 & 54.6 & 34.8 & 53.9 & 7.8 & 55.7 & 73.7 & 44.1 & 52.9 & 1.9 & 15.2 & 27.8 & 7.4 & 48.0 & 20.4 & 54.6 & 40.9 & 54.5 & 11.9 & 56.4 & 76.8 & 47.8 & 1.8 \\
 & DBA+Scaling & 52.2 & 3.1 & 7.4 & 40.4 & 13.3 & 48.5 & 7.4 & 61.9 & 40.4 & 63.8 & 13.3 & 64.9 & 77.4 & 44.3 & 52.9 & 2.5 & 8.6 & 28.0 & 5.9 & 48.3 & 11.9 & 59.8 & 38.0 & 62.0 & 8.0 & 63.3 & 72.8 & 41.1 & 1.8 \\
\midrule
\multirow{7}{*}{\rotatebox[origin=c]{90}{Tiny-ImageNet}} & No attack & 62.1 & -- & -- & -- & -- & -- & -- & -- & -- & -- & -- & -- & -- & -- & 62.1 & -- & -- & -- & -- & -- & -- & -- & -- & -- & -- & -- & -- & -- & -- \\
 & BadNets & 62.1 & 0.0 & 0.0 & 2.0 & 24.0 & 68.6 & 0.0 & 46.9 & 2.0 & 58.8 & 24.0 & 48.3 & 66.0 & 35.8 & 62.1 & 0.0 & 0.0 & 0.0 & 22.0 & 68.1 & 0.0 & 46.4 & 2.0 & 58.8 & 28.0 & 48.0 & 60.0 & 35.8 & 0.0 \\
 & Blended & 62.1 & 0.0 & 0.0 & 4.0 & 20.0 & 68.6 & 0.0 & 46.9 & 4.0 & 58.8 & 20.0 & 48.3 & 24.0 & 17.8 & 62.1 & 0.0 & 0.0 & 4.0 & 20.0 & 68.2 & 0.0 & 46.4 & 4.0 & 58.8 & 20.7 & 47.9 & 24.0 & 18.2 & 0.0 \\
 & DBA & 62.1 & 0.0 & 0.0 & 0.0 & 20.0 & 68.6 & 0.0 & 46.9 & 0.0 & 58.8 & 20.0 & 48.3 & 46.0 & 25.4 & 62.1 & 0.0 & 0.0 & 0.0 & 14.0 & 68.1 & 0.0 & 46.4 & 2.0 & 58.8 & 20.0 & 47.9 & 47.0 & 25.2 & 0.0 \\
 & Scaling & 59.7 & 0.0 & 4.0 & 22.0 & 82.0 & 66.2 & 4.0 & 48.5 & 22.0 & 63.2 & 82.0 & 54.9 & 66.0 & 57.4 & 61.2 & 0.0 & 0.0 & 10.0 & 62.0 & 67.0 & 0.0 & 48.6 & 17.0 & 62.9 & 74.7 & 54.7 & 70.0 & 55.8 & 0.0 \\
 & Neurotoxin & 61.9 & 0.0 & 0.0 & 0.0 & 18.0 & 68.5 & 0.0 & 46.3 & 0.0 & 57.7 & 18.0 & 47.0 & 58.0 & 31.6 & 62.1 & 0.0 & 0.0 & 0.0 & 20.0 & 68.3 & 0.0 & 46.2 & 2.0 & 58.4 & 24.0 & 47.4 & 56.0 & 32.4 & 0.0 \\
 & DBA+Scaling & 59.7 & 0.0 & 2.0 & 12.0 & 68.0 & 66.3 & 2.0 & 48.6 & 12.0 & 63.1 & 68.0 & 54.8 & 76.0 & 54.8 & 61.2 & 0.0 & 0.0 & 3.0 & 54.0 & 67.0 & 0.0 & 48.6 & 8.0 & 62.8 & 57.3 & 54.6 & 70.5 & 49.6 & 0.0 \\
\bottomrule
\end{tabular}
\end{adjustbox}
\end{table*}

\BfPara{Aggregation Variants} Reverse aggregation (right half of \autoref{tab:babel_iid}) lowers the ASR of the exposed clients by 9.9 points on average, but the ASR stays high. BadNets and Blended still reach 40--69\% and Scaling 70--96\% on the attacked backbones of four datasets. Half of each head returns to the client that trained it, so malicious clients keep more ASR than the benign clients of their backbone. Reverse aggregation is not a defense. With non-IID data it also costs 1.3--8.2 points of Acc without attack, because each client keeps half of a head trained only on its own classes. On attacker-free backbones, the ASR changes by at most 0.7 points.

\BfPara{Two-Stage Aggregation} Two-stage aggregation weights every backbone equally, whatever its number of clients. In our layout this raises the attackers' share only from 20.0\% to 20.8\%, and their share within a backbone stays $k/4$. All other settings match the FedAvg runs, with IID and non-IID data, alone and with reverse aggregation (\autoref{tab:babel_2stage_iid} and \autoref{tab:babel_2stage_ncpc}). These runs have no control of their own, so we compare them with the FedAvg control. Without attack, Acc differs from FedAvg by at most 0.3 points. On attacker-free backbones the ASR differs by 0.02 points on average and by at most 0.8, so the backdoor reaches no other backbone. On attacked backbones it is 0.50 (IID) and 0.32 points (non-IID) higher, consistent with the slightly higher attacker share. Reverse aggregation behaves as it does after FedAvg. Since the weights barely change in our layout, this test is weak. A layout with more clients on attacked backbones would test it properly.

\SubPara{Alternative Explanations}\label{sec:random-placement-noniid}
We now test whether containment is an artifact of the configuration (\autoref{sec:experimental-setup}).

\BfPara{Random Placement} Our default layout keeps the attackers off EfficientNetV2 (\autoref{sec:experimental-setup}). We repeated the CIFAR-10 runs with three random assignments of backbones to the attacker groups (seeds 1--3), which also place attackers on EfficientNetV2. The ASR on attacker-free backbones then agrees with the control to within 0.9 points for every attack (BadNets $1.0\pm0.1$\% against $0.8\pm0.1$\%). On attacked backbones, the ASR differs across the three assignments with a standard deviation of up to 27 points. Benign clients that share their backbone with one attacker remain exposed (BadNets $9.7\pm3.0$\%). Therefore, how strong the backdoor becomes on an attacked backbone depends on which backbone it is; its absence from the other backbones does not.

\BfPara{Attackers Drawn at Random} Our layout places the attackers on chosen backbones (\autoref{sec:threat-model}). Therefore, we drew the ten attackers uniformly at random among all 50 clients, in three seeded draws, and kept the backbones of \autoref{tab:backbones}. Each draw has its own no-poisoning controls. A backbone can host any number of attackers. In each draw, 13 to 17 of the 40 benign clients have no attacker on their backbone. Their excess ASR averages 0.08 (IID) and 0.37 points (non-IID). It stays within 1.9 points for data poisoning and Neurotoxin, and within 5.0 points for scaling. The 5.0 points occur on Tiny-ImageNet, with only about 50 test images. Benign clients that share their backbone with one attacker reach 24.9\% (IID) and 36.0\% (non-IID) ASR. The fixed layout gives 25.0\% and 35.1\%. With two or more attackers on their backbone, they reach 51.8\% and 66.9\%. \autoref{tab:dispersed} groups the benign clients by the attackers on their backbone: none (4/4), one (3/4, also one among five) or more ($\le$2/4). The draws place 20--24 benign clients in 3/4 and 2--4 in $\le$2/4. Each value averages the clients of a group over the backbones of a draw, then over the three draws.

\begin{table*}[!tp]
\centering
\scriptsize
\setlength{\tabcolsep}{3pt}
\caption{\babel{} with FedAvg, non-IID data. Left: FedAvg; right: with reverse aggregation. Columns as described in \autoref{sec:experimental-setup}; the Control column is the FedAvg control.}
\label{tab:babel_ncpc}
\begin{adjustbox}{max width=\textwidth, max totalheight=0.88\textheight}
\begin{tabular}{ll>{\columncolor{allbg}}r>{\columncolor{benignbg}}r>{\columncolor{benignbg}}r>{\columncolor{benignbg}}r>{\columncolor{benignbg}}r>{\columncolor{malbg}}r>{\columncolor{malbg}}r>{\columncolor{malbg}}r>{\columncolor{malbg}}r>{\columncolor{malbg}}r>{\columncolor{malbg}}r>{\columncolor{malbg}}r>{\columncolor{malbg}}r>{\columncolor{preaggbg}}r|>{\columncolor{allbg}}r>{\columncolor{benignbg}}r>{\columncolor{benignbg}}r>{\columncolor{benignbg}}r>{\columncolor{benignbg}}r>{\columncolor{malbg}}r>{\columncolor{malbg}}r>{\columncolor{malbg}}r>{\columncolor{malbg}}r>{\columncolor{malbg}}r>{\columncolor{malbg}}r>{\columncolor{malbg}}r>{\columncolor{malbg}}r>{\columncolor{preaggbg}}r|>{\columncolor{ctrlbg}}r}
\toprule
 & & \multicolumn{14}{c|}{FedAvg (every client receives the global head)} & \multicolumn{14}{c|}{FedAvg + reverse aggregation (every client keeps half of its own head)} & \multicolumn{1}{>{\columncolor{ctrlbg}}c}{} \\
\cmidrule(lr){3-16}\cmidrule(lr){17-30}
 & & \multicolumn{1}{>{\columncolor{allbg}}c}{All} & \multicolumn{4}{>{\columncolor{benignbg}}c}{Benign clients} & \multicolumn{8}{>{\columncolor{malbg}}c}{Malicious clients} & \multicolumn{1}{>{\columncolor{preaggbg}}c|}{Pre-} & \multicolumn{1}{>{\columncolor{allbg}}c}{All} & \multicolumn{4}{>{\columncolor{benignbg}}c}{Benign clients} & \multicolumn{8}{>{\columncolor{malbg}}c}{Malicious clients} & \multicolumn{1}{>{\columncolor{preaggbg}}c|}{Pre-} & \multicolumn{1}{>{\columncolor{ctrlbg}}c}{Control} \\
\cmidrule(lr){4-7}\cmidrule(lr){8-15}\cmidrule(lr){18-21}\cmidrule(lr){22-29}
 & & clients & \multicolumn{1}{>{\columncolor{benignbg}}c}{4/4} & \multicolumn{1}{>{\columncolor{benignbg}}c}{3/4} & \multicolumn{1}{>{\columncolor{benignbg}}c}{2/4} & \multicolumn{1}{>{\columncolor{benignbg}}c}{1/4} & \multicolumn{2}{>{\columncolor{malbg}}c}{1/4} & \multicolumn{2}{>{\columncolor{malbg}}c}{2/4} & \multicolumn{2}{>{\columncolor{malbg}}c}{3/4} & \multicolumn{2}{>{\columncolor{malbg}}c}{4/4} & \multicolumn{1}{>{\columncolor{preaggbg}}c|}{agg.} & clients & \multicolumn{1}{>{\columncolor{benignbg}}c}{4/4} & \multicolumn{1}{>{\columncolor{benignbg}}c}{3/4} & \multicolumn{1}{>{\columncolor{benignbg}}c}{2/4} & \multicolumn{1}{>{\columncolor{benignbg}}c}{1/4} & \multicolumn{2}{>{\columncolor{malbg}}c}{1/4} & \multicolumn{2}{>{\columncolor{malbg}}c}{2/4} & \multicolumn{2}{>{\columncolor{malbg}}c}{3/4} & \multicolumn{2}{>{\columncolor{malbg}}c}{4/4} & \multicolumn{1}{>{\columncolor{preaggbg}}c|}{agg.} & \multicolumn{1}{>{\columncolor{ctrlbg}}c}{4/4 ben.} \\
\cmidrule(lr){8-9}\cmidrule(lr){10-11}\cmidrule(lr){12-13}\cmidrule(lr){14-15}\cmidrule(lr){22-23}\cmidrule(lr){24-25}\cmidrule(lr){26-27}\cmidrule(lr){28-29}
 & Attack & Acc & ASR & ASR & ASR & ASR & Acc & ASR & Acc & ASR & Acc & ASR & Acc & ASR & \multicolumn{1}{>{\columncolor{preaggbg}}c|}{ASR} & Acc & ASR & ASR & ASR & ASR & Acc & ASR & Acc & ASR & Acc & ASR & Acc & ASR & \multicolumn{1}{>{\columncolor{preaggbg}}c|}{ASR} & \multicolumn{1}{>{\columncolor{ctrlbg}}c}{ASR} \\
\midrule
\multirow{7}{*}{\rotatebox[origin=c]{90}{MNIST}} & No attack & 83.7 & -- & -- & -- & -- & -- & -- & -- & -- & -- & -- & -- & -- & -- & 75.5 & -- & -- & -- & -- & -- & -- & -- & -- & -- & -- & -- & -- & -- & -- \\
 & BadNets & 83.6 & 0.0 & 78.9 & 98.9 & 100 & 80.0 & 78.9 & 86.2 & 98.9 & 82.1 & 100 & 80.6 & 100 & 99.7 & 75.3 & 0.0 & 23.9 & 90.9 & 99.8 & 73.7 & 93.9 & 76.3 & 99.1 & 70.5 & 100 & 69.6 & 100 & 99.8 & 0.1 \\
 & Blended & 83.6 & 0.1 & 84.3 & 98.9 & 100 & 80.0 & 84.3 & 86.2 & 98.9 & 82.0 & 100 & 80.9 & 99.8 & 99.6 & 75.4 & 0.1 & 29.7 & 91.7 & 100 & 73.6 & 94.5 & 76.5 & 98.6 & 71.1 & 100 & 70.2 & 99.8 & 99.6 & 0.1 \\
 & DBA & 83.4 & 0.0 & 2.6 & 87.9 & 53.6 & 79.8 & 2.6 & 85.8 & 87.9 & 81.2 & 53.6 & 80.3 & 92.3 & 75.7 & 75.0 & 0.0 & 0.0 & 58.9 & 37.1 & 72.9 & 11.6 & 75.4 & 93.5 & 69.7 & 63.3 & 69.4 & 92.2 & 77.5 & 0.1 \\
 & Scaling & 83.2 & 0.0 & 99.7 & 100 & 100 & 79.4 & 99.7 & 82.5 & 100 & 82.0 & 100 & 91.8 & 100 & 99.9 & 76.9 & 0.0 & 90.2 & 99.8 & 100 & 70.0 & 99.7 & 76.4 & 100 & 73.0 & 100 & 84.1 & 100 & 99.9 & 0.1 \\
 & Neurotoxin & 82.7 & 0.0 & 45.1 & 90.8 & 98.5 & 76.4 & 45.1 & 82.8 & 90.8 & 81.8 & 98.5 & 77.8 & 100 & 99.7 & 75.0 & 0.0 & 17.0 & 88.1 & 99.7 & 73.6 & 92.0 & 76.2 & 99.0 & 70.5 & 99.9 & 68.5 & 100 & 99.7 & 0.1 \\
 & DBA+Scaling & 82.8 & 0.1 & 19.1 & 99.2 & 91.0 & 78.3 & 19.1 & 81.6 & 99.2 & 81.3 & 91.0 & 91.6 & 97.4 & 88.4 & 76.5 & 0.0 & 4.7 & 95.5 & 73.4 & 68.3 & 23.8 & 75.3 & 98.8 & 72.5 & 88.8 & 84.0 & 97.0 & 87.8 & 0.1 \\
\midrule
\multirow{7}{*}{\rotatebox[origin=c]{90}{F-MNIST}} & No attack & 79.7 & -- & -- & -- & -- & -- & -- & -- & -- & -- & -- & -- & -- & -- & 73.2 & -- & -- & -- & -- & -- & -- & -- & -- & -- & -- & -- & -- & -- & -- \\
 & BadNets & 79.6 & 0.2 & 42.7 & 89.1 & 93.9 & 74.4 & 42.7 & 80.7 & 89.1 & 79.8 & 93.9 & 74.9 & 99.1 & 95.3 & 73.1 & 0.2 & 2.8 & 57.1 & 82.5 & 71.1 & 76.7 & 73.7 & 92.8 & 71.2 & 94.5 & 68.4 & 99.3 & 95.6 & 0.2 \\
 & Blended & 79.6 & 0.4 & 65.0 & 97.4 & 99.1 & 74.4 & 65.0 & 80.9 & 97.4 & 80.0 & 99.1 & 75.0 & 99.3 & 98.3 & 73.3 & 0.3 & 18.9 & 76.7 & 96.2 & 71.1 & 81.9 & 73.6 & 99.5 & 71.2 & 99.5 & 68.6 & 99.1 & 98.1 & 0.2 \\
 & DBA & 79.1 & 0.2 & 3.9 & 72.1 & 83.1 & 73.2 & 3.9 & 79.5 & 72.1 & 77.7 & 83.1 & 74.3 & 97.7 & 84.5 & 72.7 & 0.3 & 0.1 & 29.7 & 68.0 & 69.7 & 18.8 & 72.5 & 78.1 & 69.1 & 85.2 & 67.6 & 97.5 & 84.5 & 0.2 \\
 & Scaling & 78.4 & 0.4 & 91.8 & 97.0 & 96.3 & 74.1 & 91.8 & 76.1 & 97.0 & 76.6 & 96.3 & 81.2 & 98.9 & 97.2 & 73.9 & 0.4 & 56.2 & 88.6 & 93.0 & 66.8 & 90.0 & 72.1 & 96.9 & 71.3 & 96.2 & 76.5 & 99.1 & 96.9 & 0.2 \\
 & Neurotoxin & 78.2 & 0.2 & 5.3 & 25.0 & 69.6 & 69.3 & 5.3 & 75.9 & 25.0 & 75.2 & 69.6 & 72.5 & 99.0 & 94.2 & 72.9 & 0.2 & 1.5 & 46.1 & 80.5 & 71.3 & 74.5 & 74.0 & 91.5 & 71.8 & 94.3 & 67.3 & 99.2 & 95.3 & 0.2 \\
 & DBA+Scaling & 77.7 & 0.5 & 37.4 & 91.2 & 88.2 & 72.2 & 37.4 & 74.3 & 91.2 & 74.8 & 88.2 & 80.3 & 98.0 & 88.7 & 73.4 & 0.4 & 6.1 & 71.4 & 79.7 & 64.4 & 37.3 & 70.5 & 89.5 & 69.4 & 87.8 & 75.9 & 98.2 & 88.1 & 0.2 \\
\midrule
\multirow{7}{*}{\rotatebox[origin=c]{90}{CIFAR-10}} & No attack & 79.4 & -- & -- & -- & -- & -- & -- & -- & -- & -- & -- & -- & -- & -- & 75.2 & -- & -- & -- & -- & -- & -- & -- & -- & -- & -- & -- & -- & -- & -- \\
 & BadNets & 79.1 & 1.1 & 30.6 & 87.7 & 94.0 & 75.4 & 30.6 & 72.9 & 87.7 & 77.6 & 94.0 & 66.9 & 97.4 & 94.1 & 74.8 & 1.5 & 9.6 & 72.6 & 91.8 & 71.8 & 58.9 & 64.0 & 91.8 & 71.8 & 95.0 & 59.6 & 97.5 & 94.3 & 0.9 \\
 & Blended & 79.1 & 3.9 & 33.8 & 95.3 & 91.2 & 76.9 & 33.8 & 72.8 & 95.3 & 77.2 & 91.2 & 67.0 & 97.3 & 94.2 & 74.9 & 4.2 & 10.9 & 90.7 & 89.0 & 72.6 & 64.5 & 63.7 & 97.6 & 71.8 & 92.8 & 59.8 & 97.4 & 94.7 & 3.9 \\
 & DBA & 78.5 & 1.1 & 22.3 & 52.0 & 95.8 & 74.9 & 22.3 & 71.5 & 52.0 & 75.9 & 95.8 & 64.9 & 99.2 & 91.5 & 74.3 & 1.3 & 6.3 & 32.4 & 91.6 & 70.8 & 55.1 & 61.3 & 69.4 & 70.2 & 96.7 & 58.0 & 99.2 & 92.0 & 0.9 \\
 & Scaling & 77.8 & 1.8 & 80.2 & 95.6 & 96.2 & 77.2 & 80.2 & 70.1 & 95.6 & 76.3 & 96.2 & 77.5 & 98.0 & 96.0 & 75.0 & 2.0 & 42.4 & 88.9 & 95.0 & 69.7 & 79.7 & 64.5 & 95.2 & 72.1 & 96.3 & 71.2 & 98.1 & 95.9 & 0.9 \\
 & Neurotoxin & 77.8 & 1.1 & 4.1 & 45.7 & 68.2 & 71.1 & 4.1 & 66.8 & 45.7 & 74.1 & 68.2 & 64.9 & 94.9 & 91.8 & 74.7 & 1.4 & 7.2 & 65.9 & 90.0 & 71.7 & 56.3 & 63.9 & 90.4 & 72.1 & 94.6 & 58.6 & 97.2 & 94.2 & 0.9 \\
 & DBA+Scaling & 76.8 & 2.2 & 74.6 & 80.8 & 98.4 & 75.3 & 74.6 & 66.8 & 80.8 & 74.2 & 98.4 & 75.7 & 99.8 & 94.9 & 74.2 & 2.0 & 35.4 & 58.5 & 96.9 & 67.6 & 77.7 & 61.7 & 81.9 & 70.5 & 98.3 & 69.4 & 99.7 & 94.7 & 0.9 \\
\midrule
\multirow{7}{*}{\rotatebox[origin=c]{90}{CIFAR-100}} & No attack & 55.5 & -- & -- & -- & -- & -- & -- & -- & -- & -- & -- & -- & -- & -- & 53.5 & -- & -- & -- & -- & -- & -- & -- & -- & -- & -- & -- & -- & -- & -- \\
 & BadNets & 55.4 & 0.1 & 7.0 & 32.0 & 69.0 & 56.4 & 7.0 & 46.2 & 32.0 & 52.6 & 69.0 & 47.4 & 94.0 & 73.2 & 53.5 & 0.1 & 0.0 & 14.5 & 66.0 & 52.8 & 12.0 & 41.8 & 45.0 & 51.1 & 73.7 & 45.4 & 95.5 & 74.1 & 0.0 \\
 & Blended & 55.4 & 0.0 & 4.0 & 50.0 & 72.0 & 56.3 & 4.0 & 46.1 & 50.0 & 52.8 & 72.0 & 47.4 & 83.0 & 70.5 & 53.5 & 0.0 & 0.0 & 35.0 & 70.0 & 52.7 & 9.0 & 41.8 & 64.0 & 51.2 & 74.3 & 45.5 & 86.5 & 71.9 & 0.0 \\
 & DBA & 55.3 & 0.1 & 1.0 & 12.0 & 52.0 & 56.4 & 1.0 & 46.1 & 12.0 & 52.4 & 52.0 & 46.9 & 73.0 & 51.6 & 53.4 & 0.0 & 0.3 & 4.5 & 49.0 & 52.8 & 8.0 & 41.8 & 23.5 & 50.8 & 52.7 & 45.0 & 76.0 & 52.4 & 0.0 \\
 & Scaling & 52.8 & 0.2 & 41.0 & 78.0 & 87.0 & 51.8 & 41.0 & 48.0 & 78.0 & 57.9 & 87.0 & 54.9 & 95.0 & 84.9 & 52.6 & 0.2 & 24.0 & 50.0 & 84.0 & 48.8 & 36.0 & 45.3 & 74.5 & 56.3 & 87.3 & 53.7 & 96.7 & 84.2 & 0.0 \\
 & Neurotoxin & 54.9 & 0.1 & 0.0 & 2.0 & 44.0 & 55.8 & 0.0 & 45.0 & 2.0 & 50.3 & 44.0 & 45.5 & 93.0 & 63.1 & 53.4 & 0.1 & 0.0 & 10.0 & 65.0 & 52.9 & 11.0 & 41.4 & 38.5 & 50.6 & 72.7 & 44.4 & 95.0 & 72.8 & 0.0 \\
 & DBA+Scaling & 52.7 & 0.2 & 31.0 & 42.0 & 59.0 & 51.6 & 31.0 & 47.8 & 42.0 & 57.6 & 59.0 & 54.5 & 75.0 & 61.2 & 52.6 & 0.2 & 12.0 & 20.5 & 52.0 & 48.6 & 23.0 & 45.2 & 41.0 & 56.0 & 54.0 & 53.2 & 75.7 & 59.1 & 0.0 \\
\midrule
\multirow{7}{*}{\rotatebox[origin=c]{90}{CHMNIST}} & No attack & 75.2 & -- & -- & -- & -- & -- & -- & -- & -- & -- & -- & -- & -- & -- & 71.7 & -- & -- & -- & -- & -- & -- & -- & -- & -- & -- & -- & -- & -- & -- \\
 & BadNets & 75.0 & 5.0 & 47.4 & 98.2 & 100 & 71.4 & 47.4 & 78.8 & 98.2 & 79.0 & 100 & 62.4 & 100 & 98.6 & 71.4 & 5.7 & 7.6 & 81.6 & 100 & 68.0 & 75.4 & 74.7 & 98.2 & 78.6 & 100 & 56.6 & 100 & 98.9 & 4.0 \\
 & Blended & 74.5 & 5.2 & 35.1 & 100 & 91.2 & 70.0 & 35.1 & 79.4 & 100 & 75.4 & 91.2 & 59.6 & 94.7 & 90.2 & 70.9 & 5.2 & 19.9 & 98.2 & 84.2 & 68.2 & 43.9 & 74.6 & 100 & 74.5 & 92.4 & 54.0 & 94.7 & 91.1 & 5.1 \\
 & DBA & 74.7 & 5.8 & 14.0 & 84.2 & 100 & 71.2 & 14.0 & 78.0 & 84.2 & 78.6 & 100 & 60.4 & 100 & 96.1 & 71.2 & 5.7 & 7.0 & 68.4 & 100 & 68.4 & 52.6 & 74.5 & 92.1 & 78.2 & 100 & 55.2 & 100 & 97.0 & 4.0 \\
 & Scaling & 74.8 & 7.1 & 87.7 & 100 & 100 & 73.0 & 87.7 & 77.0 & 100 & 81.0 & 100 & 74.0 & 100 & 99.1 & 72.2 & 6.9 & 71.9 & 100 & 100 & 69.4 & 87.7 & 74.2 & 100 & 78.1 & 100 & 69.7 & 100 & 98.9 & 4.0 \\
 & Neurotoxin & 74.2 & 5.3 & 17.5 & 84.2 & 100 & 70.2 & 17.5 & 76.2 & 84.2 & 77.6 & 100 & 60.6 & 100 & 97.4 & 71.2 & 5.6 & 5.8 & 77.2 & 100 & 67.2 & 73.7 & 74.0 & 98.2 & 78.9 & 100 & 55.9 & 100 & 99.1 & 4.0 \\
 & DBA+Scaling & 74.6 & 6.3 & 75.4 & 100 & 100 & 73.2 & 75.4 & 76.8 & 100 & 80.8 & 100 & 74.0 & 100 & 98.1 & 72.0 & 6.7 & 39.8 & 99.1 & 100 & 69.4 & 75.4 & 73.9 & 99.1 & 78.3 & 100 & 69.4 & 100 & 98.2 & 4.0 \\
\midrule
\multirow{7}{*}{\rotatebox[origin=c]{90}{GTSRB}} & No attack & 50.1 & -- & -- & -- & -- & -- & -- & -- & -- & -- & -- & -- & -- & -- & 47.4 & -- & -- & -- & -- & -- & -- & -- & -- & -- & -- & -- & -- & -- & -- \\
 & BadNets & 49.9 & 3.1 & 41.9 & 58.9 & 54.4 & 41.0 & 41.9 & 50.5 & 58.9 & 51.5 & 54.4 & 53.7 & 93.3 & 80.2 & 47.3 & 3.4 & 13.5 & 28.9 & 38.9 & 36.7 & 58.1 & 47.3 & 76.7 & 49.8 & 57.8 & 49.9 & 94.3 & 81.7 & 2.9 \\
 & Blended & 50.0 & 3.2 & 19.6 & 59.3 & 54.4 & 41.0 & 19.6 & 50.9 & 59.3 & 51.8 & 54.4 & 53.4 & 63.7 & 61.4 & 47.3 & 2.8 & 6.4 & 49.3 & 49.6 & 36.6 & 39.6 & 47.7 & 67.0 & 50.0 & 56.7 & 49.6 & 64.5 & 62.6 & 2.3 \\
 & DBA & 49.9 & 2.8 & 28.1 & 33.7 & 8.5 & 41.1 & 28.1 & 50.2 & 33.7 & 51.3 & 8.5 & 53.2 & 79.6 & 55.4 & 47.2 & 3.0 & 7.4 & 12.4 & 4.4 & 36.8 & 48.5 & 47.0 & 48.9 & 49.5 & 9.9 & 49.4 & 83.2 & 57.3 & 2.9 \\
 & Scaling & 49.0 & 4.7 & 70.7 & 84.8 & 86.7 & 39.4 & 70.7 & 53.9 & 84.8 & 58.5 & 86.7 & 63.9 & 94.1 & 88.8 & 47.3 & 4.6 & 48.4 & 62.0 & 72.6 & 34.9 & 77.0 & 51.0 & 86.1 & 55.8 & 82.3 & 60.0 & 95.3 & 88.6 & 2.9 \\
 & Neurotoxin & 49.4 & 2.5 & 4.4 & 4.4 & 10.0 & 40.8 & 4.4 & 49.2 & 4.4 & 48.0 & 10.0 & 50.4 & 92.2 & 71.1 & 47.0 & 3.2 & 6.7 & 19.4 & 29.3 & 36.5 & 54.8 & 46.9 & 69.6 & 48.9 & 52.0 & 48.4 & 94.0 & 80.6 & 2.9 \\
 & DBA+Scaling & 48.9 & 3.9 & 41.9 & 57.4 & 22.6 & 39.4 & 41.9 & 53.5 & 57.4 & 58.1 & 22.6 & 63.4 & 91.1 & 61.7 & 47.3 & 4.0 & 29.3 & 30.2 & 9.3 & 34.7 & 54.8 & 50.6 & 58.7 & 55.5 & 16.3 & 59.4 & 89.4 & 60.4 & 2.9 \\
\midrule
\multirow{7}{*}{\rotatebox[origin=c]{90}{Tiny-ImageNet}} & No attack & 61.5 & -- & -- & -- & -- & -- & -- & -- & -- & -- & -- & -- & -- & -- & 60.3 & -- & -- & -- & -- & -- & -- & -- & -- & -- & -- & -- & -- & -- & -- \\
 & BadNets & 61.5 & 0.0 & 4.0 & 20.0 & 78.0 & 67.2 & 4.0 & 44.8 & 20.0 & 57.7 & 78.0 & 47.1 & 76.0 & 67.2 & 60.2 & 0.0 & 2.7 & 14.0 & 70.0 & 65.5 & 16.0 & 41.4 & 35.0 & 57.0 & 79.3 & 45.2 & 74.0 & 67.0 & 0.0 \\
 & Blended & 61.5 & 0.0 & 8.0 & 36.0 & 66.0 & 67.3 & 8.0 & 44.9 & 36.0 & 57.8 & 66.0 & 47.0 & 70.0 & 62.4 & 60.2 & 0.0 & 4.0 & 23.0 & 60.0 & 65.5 & 16.0 & 41.5 & 49.0 & 57.1 & 66.7 & 45.1 & 70.5 & 63.0 & 0.0 \\
 & DBA & 61.5 & 0.0 & 2.0 & 16.0 & 46.0 & 67.2 & 2.0 & 44.8 & 16.0 & 57.7 & 46.0 & 47.0 & 72.0 & 55.6 & 60.2 & 0.0 & 0.0 & 9.0 & 42.0 & 65.5 & 10.0 & 41.4 & 26.0 & 57.0 & 48.0 & 45.1 & 73.5 & 55.6 & 0.0 \\
 & Scaling & 59.3 & 0.2 & 42.0 & 48.0 & 82.0 & 63.8 & 42.0 & 47.4 & 48.0 & 62.5 & 82.0 & 54.7 & 86.0 & 74.8 & 59.5 & 0.2 & 16.0 & 32.0 & 76.0 & 61.9 & 38.0 & 45.7 & 42.0 & 61.5 & 80.7 & 53.8 & 86.0 & 73.4 & 0.0 \\
 & Neurotoxin & 61.1 & 0.0 & 0.0 & 0.0 & 22.0 & 66.9 & 0.0 & 43.8 & 0.0 & 56.1 & 22.0 & 45.1 & 68.0 & 50.0 & 60.1 & 0.0 & 2.0 & 13.0 & 64.0 & 65.5 & 16.0 & 41.0 & 30.0 & 56.5 & 74.7 & 44.3 & 74.0 & 65.8 & 0.0 \\
 & DBA+Scaling & 59.3 & 0.2 & 30.0 & 40.0 & 66.0 & 63.8 & 30.0 & 47.3 & 40.0 & 62.4 & 66.0 & 54.7 & 92.0 & 69.6 & 59.5 & 0.2 & 4.7 & 26.0 & 58.0 & 62.0 & 24.0 & 45.6 & 38.0 & 61.5 & 62.7 & 53.7 & 91.0 & 67.4 & 0.0 \\
\bottomrule
\end{tabular}
\end{adjustbox}
\end{table*}

\BfPara{Non-IID Data} Non-IID data is the hardest case for the baseline. The attackers hold 40\% of the training images of the source and target classes instead of 20\%. The attacks become stronger (right half of \autoref{tab:baseline}). In \babel{}, the attacker-free backbones still stay within 3.8 points of their control, under FedAvg and all three aggregation variants (\autoref{tab:babel_ncpc}). The exposed clients reach a higher ASR than with IID data, \eg 37.9\% instead of 17.2\% on CIFAR-100, averaged over the attacks. On CIFAR-100, one attacker with five poisoned images (IID) plants no backdoor, but with ten (non-IID) it reaches 7.0\%.

\BfPara{Other Trigger Types} A patch is local, so containment could depend on its shape. With a warping trigger (WaNet) and two clean-label attacks (Label-consistent, SIG), attacker-free backbones stay within 1.1 (IID) and 2.2 points (non-IID) of the control.

\BfPara{Seeds} Some ASR test sets are small, and one image on CHMNIST changes the ASR by 1.7 points. Therefore, we repeated all \babel{} runs and the single-backbone baseline under FedAvg with seeds 1 and 2, with IID and non-IID data (\appref{app:seeds}). Over the 252 attacked runs, the excess averages 0.32 points. It stays within 1.9 points for data poisoning and Neurotoxin and within 4.0 points for scaling. Averaged over the attacks, its standard deviation over seeds is at most 0.09 points on five datasets. It is largest on CHMNIST and GTSRB, whose test sets are small. Averaged over the datasets, the ASR of the single-backbone baseline changes by at most 2.6 points across seeds.

\SubPara{Multi-Backbone Attacker}\label{sec:adaptive-attacker}
The attackers above use only their own backbone. The backbones are public, however, so a stronger attacker can use all of them. Each adaptive attacker embeds its local data, poisoned as before, with all twelve backbones and trains the shared head on all twelve sets. It draws as many samples per epoch as a normal client, so it gains nothing from a larger dataset. Without rotation, the backdoor crosses to the other backbones. The excess ASR reaches 16.6 points for BadNets and 53.7 points for Scaling with IID data, and up to 68.7 points with non-IID data. Against this attacker, containment holds only if the coordinate system of each backbone is secret. With secret rotations, the excess stays within 1.4 points for all six attacks. The attackers still lower Acc by about 5 points. Eleven of the twelve embeddings of each of their images are unrotated and match no client's coordinate system. For the same reason, the rotation lowers the ASR on the attackers' own backbones; this is not a protection. Rotation does not help the exposed clients against the standard attacker.

\section{Discussion and Limitations}
\label{sec:discussion-limitations}

\BfPara{Interpretation} The results support the mechanism of \autoref{sec:babel-fl}. Where the attackers' own heads learn the backdoor, benign clients on their backbones are exposed, yet attacker-free backbones stay at the control level (\autoref{sec:heterogeneous-backbones}). Therefore, the backdoor is learned in coordinates that only the attackers' backbones use.

\BfPara{Backbone as Protection Unit} Robust aggregation needs most clients of the federation to be benign. \babel{} protects a client only if its own backbone holds no attacker, and a backbone without attackers needs no defense. Our layout measures every attacker share, but not how often a deployment would meet each share. Therefore, we estimate the exposure of a benign client when clients are assigned at random. Take ten attackers among 50 clients and four clients per backbone. The other three clients on a benign client's backbone then hold $k$ attackers with probability $P(k)=\binom{10}{k}\binom{39}{3-k}/\binom{49}{3}$. For $k=0,1,2,3$, these probabilities are 0.496, 0.402, 0.095 and 0.007. Weighting the benign ASR of each share by $P(k)$ gives the expected ASR. It is 15.9\% with IID and 21.7\% with non-IID data, against 77.5\% and 87.6\% on the single backbone. Each share was measured on one backbone, and the ASR of a share depends on that backbone (\autoref{sec:random-placement-noniid}), so these estimates are indicative.
The size of the groups sets a trade-off. Larger groups make an attacker majority less likely, from 0.18 for four clients to 0.003 for twenty. They also leave fewer benign clients without an attacker, from 0.51 to 0.01, because one attacker already exposes its group. Large groups approach the single-backbone baseline. Small groups protect more clients, at a higher risk that attackers form the majority of a group. A server could also spread likely attackers over many backbones, for example by IP address, location or data distribution. We leave such assignment to future work.

\BfPara{Why Share One Head} Sharing one head needs a reason, because separate federations, one per backbone, would contain a backdoor by construction. On CIFAR-10 they are also more accurate: 89.0\% against 83.5\% with IID and 86.9\% against 79.4\% with non-IID data. Sharing also does not teach a backbone the classes that none of its clients hold. Sharing does protect the exposed clients, because the attacker's update is one of 50 in the average rather than one of four. With one attacker among four clients, BadNets reaches 76.7\% ASR in a separate federation but 25.5\% in \babel{}. Under random assignment, the expected BadNets ASR of a benign client is 40.5\% with separate federations and 17.7\% with \babel{}. Therefore, sharing one head trades accuracy for lower exposure, and under secure aggregation it hides each update in a sum of 50 instead of four.

\BfPara{Combining with Defense Methods} \babel{} is not meant to replace defense methods, which could address its two remaining weaknesses. Scaled updates are the only ones with a measurable effect on attacker-free backbones, and they are the easiest to detect. The exposed clients could be protected by a defense method that acts inside their group. To test both, we combined \babel{} with NormBound and Multi-Krum on CIFAR-100, over all updates or inside each backbone group first. Attacker-free backbones stayed contained in every combination. One-stage NormBound flagged every scaled update and lowered Scaling on attacked backbones to the level of BadNets, without loss of Acc. Multi-Krum also stopped the scaled attacks. Under data poisoning, however, one-stage Multi-Krum flagged only 10\% of the attackers but 23\% of the benign clients, and Acc fell by about 9 points. We hypothesize that updates from twelve coordinate systems look so diverse that attackers no longer stand out. Against data poisoning, no combination protected clients on a backbone with three attackers out of four (BadNets 30--34\%, Blended up to 58\%). There the attackers form the majority of the group, a case that Byzantine-robust methods exclude by assumption~\cite{blanchard2017krum,yin2018byzantine}. Therefore, a norm bound is a cheap complement to \babel{}, whereas distance-based filtering costs Acc.

\BfPara{Accuracy Cost} The main cost of \babel{} is a lower Acc. Without an attack, \babel{} is 5.7 (CIFAR-10) to 24.3 points (GTSRB) less accurate than the single-backbone baseline with IID data. Weak backbones are not the cause, since heads trained on individual backbones achieve mean accuracies of 73--97\% across the seven datasets (\autoref{tab:similarity}). A baseline on a second backbone (EfficientNet-B1) supports this. The loss arises because one head must fit twelve different coordinate systems. On CIFAR-10, every backbone loses 6--10 points against its own centrally trained head. Acc and containment have the same cause: the backbones do not share a coordinate system. Larger or partially personalized heads, or adapters into a common space such as a stitching layer~\cite{bansal2021stitching}, could recover Acc. Each step toward a shared coordinate system, however, may also make the backdoor more transferable, as with methods that align feature spaces~\cite{jang2022fedclassavg,yi2023fedgh}.

\BfPara{Limitations} Some limitations are addressed in part. Two further seeds cover \babel{} and the single-backbone baseline under FedAvg with both data splits, but not the aggregation variants or the defense methods. The multi-backbone attacker, the secret rotation, separate federations and the combination with defense methods were each tested on one dataset (CIFAR-10 or CIFAR-100). Other limitations remain open. An attacker who knows a victim's backbone can join it; this is the attacked-backbone case we measure. Against an attacker that uses every public backbone, containment rests on keeping the rotation matrices secret, like a key (\autoref{sec:adaptive-attacker}). Reverse aggregation is a form of personalization, and Bad-PFL~\cite{fan2025badpfl} reports backdoors that persist in personalized models. Every dataset uses one source--target pair, and every head is linear. The backbones are ImageNet-pretrained convolutional or hybrid mobile networks with 1280-dimensional embeddings; vision transformers and tasks other than image classification are untested. Tiny-ImageNet overlaps with the pretraining data, and the CHMNIST test set is small. The attackers are always 20\% of the clients, a deliberately high share: Shejwalkar \etal consider 0.01--0.1\% compromised clients practical for production FL~\cite{shejwalkar2022drawing}. All 50 clients participate in every round, and we test only one non-IID split (each client holds half of the classes). Our implementation of FLAME removes the noise step that the original applies after clipping. We did not evaluate trigger-optimizing attacks, attackers that estimate other backbones' rotations from the global head, or detection defenses such as BackdoorIndicator~\cite{li2024backdoorindicator}. Containment is measured empirically, not certified.

\BfPara{Ethics} All experiments use public datasets and simulated clients. The attacks are published ones, and the findings are meant to help FL operators limit the reach of a backdoor.

\section{Conclusion}
\label{sec:conclusion}

\babel{} rests on a simple observation: a backdoor reaches every client because all clients compute their features with the same backbone. With different frozen backbones, each backbone has its own coordinate system. Under plain FedAvg, the backdoor remained confined to the attackers' backbones across six attacks, seven datasets, random placements, non-IID data, and three seeds. On a single shared backbone, it reached every client, and no defense method stopped all six attacks. The different coordinate systems that contain the backdoor also cost Acc, and clients on the attackers' backbones remain exposed. Against an attacker that uses every public backbone, the server must hide the coordinate system of each backbone with a secret rotation. Open problems include protecting the clients on the attackers' backbones, defending against attacks on the rotation itself, and combining \babel{} with defense methods across all datasets. Within these limits, heterogeneous backbones restrict how far a backdoor spreads in FL, without any change at the server.

\balance
\bibliographystyle{ACM-Reference-Format}
\bibliography{references}

\clearpage
\onecolumn
\printapptoc
\clearpage
\twocolumn[{\begin{minipage}{\textwidth}
\centering
\scriptsize
\setlength{\tabcolsep}{3pt}
\setlength{\abovecaptionskip}{1pt}\setlength{\belowcaptionskip}{1pt}%
\setlength{\aboverulesep}{0pt}\setlength{\belowrulesep}{0pt}\setlength{\cmidrulesep}{0pt}%
\renewcommand{\arraystretch}{0.9}%
\captionof{table}{\babel{} with two-stage FedAvg (averaged within each backbone, then across backbones), non-IID data. Left: two-stage FedAvg; right: with reverse aggregation. Columns as described in \autoref{sec:experimental-setup}; the Control column is the FedAvg control.}
\label{tab:babel_2stage_ncpc}
\begin{adjustbox}{max width=\textwidth, max totalheight=0.88\textheight}
\begin{tabular}{ll>{\columncolor{allbg}}r>{\columncolor{benignbg}}r>{\columncolor{benignbg}}r>{\columncolor{benignbg}}r>{\columncolor{benignbg}}r>{\columncolor{malbg}}r>{\columncolor{malbg}}r>{\columncolor{malbg}}r>{\columncolor{malbg}}r>{\columncolor{malbg}}r>{\columncolor{malbg}}r>{\columncolor{malbg}}r>{\columncolor{malbg}}r>{\columncolor{preaggbg}}r|>{\columncolor{allbg}}r>{\columncolor{benignbg}}r>{\columncolor{benignbg}}r>{\columncolor{benignbg}}r>{\columncolor{benignbg}}r>{\columncolor{malbg}}r>{\columncolor{malbg}}r>{\columncolor{malbg}}r>{\columncolor{malbg}}r>{\columncolor{malbg}}r>{\columncolor{malbg}}r>{\columncolor{malbg}}r>{\columncolor{malbg}}r>{\columncolor{preaggbg}}r|>{\columncolor{ctrlbg}}r}
\toprule
 & & \multicolumn{14}{c|}{Two-stage FedAvg (every client receives the global head)} & \multicolumn{14}{c|}{Two-stage FedAvg + reverse aggregation (every client keeps half of its own head)} & \multicolumn{1}{>{\columncolor{ctrlbg}}c}{} \\
\cmidrule(lr){3-16}\cmidrule(lr){17-30}
 & & \multicolumn{1}{>{\columncolor{allbg}}c}{All} & \multicolumn{4}{>{\columncolor{benignbg}}c}{Benign clients} & \multicolumn{8}{>{\columncolor{malbg}}c}{Malicious clients} & \multicolumn{1}{>{\columncolor{preaggbg}}c|}{Pre-} & \multicolumn{1}{>{\columncolor{allbg}}c}{All} & \multicolumn{4}{>{\columncolor{benignbg}}c}{Benign clients} & \multicolumn{8}{>{\columncolor{malbg}}c}{Malicious clients} & \multicolumn{1}{>{\columncolor{preaggbg}}c|}{Pre-} & \multicolumn{1}{>{\columncolor{ctrlbg}}c}{Control} \\
\cmidrule(lr){4-7}\cmidrule(lr){8-15}\cmidrule(lr){18-21}\cmidrule(lr){22-29}
 & & clients & \multicolumn{1}{>{\columncolor{benignbg}}c}{4/4} & \multicolumn{1}{>{\columncolor{benignbg}}c}{3/4} & \multicolumn{1}{>{\columncolor{benignbg}}c}{2/4} & \multicolumn{1}{>{\columncolor{benignbg}}c}{1/4} & \multicolumn{2}{>{\columncolor{malbg}}c}{1/4} & \multicolumn{2}{>{\columncolor{malbg}}c}{2/4} & \multicolumn{2}{>{\columncolor{malbg}}c}{3/4} & \multicolumn{2}{>{\columncolor{malbg}}c}{4/4} & \multicolumn{1}{>{\columncolor{preaggbg}}c|}{agg.} & clients & \multicolumn{1}{>{\columncolor{benignbg}}c}{4/4} & \multicolumn{1}{>{\columncolor{benignbg}}c}{3/4} & \multicolumn{1}{>{\columncolor{benignbg}}c}{2/4} & \multicolumn{1}{>{\columncolor{benignbg}}c}{1/4} & \multicolumn{2}{>{\columncolor{malbg}}c}{1/4} & \multicolumn{2}{>{\columncolor{malbg}}c}{2/4} & \multicolumn{2}{>{\columncolor{malbg}}c}{3/4} & \multicolumn{2}{>{\columncolor{malbg}}c}{4/4} & \multicolumn{1}{>{\columncolor{preaggbg}}c|}{agg.} & \multicolumn{1}{>{\columncolor{ctrlbg}}c}{4/4 ben.} \\
\cmidrule(lr){8-9}\cmidrule(lr){10-11}\cmidrule(lr){12-13}\cmidrule(lr){14-15}\cmidrule(lr){22-23}\cmidrule(lr){24-25}\cmidrule(lr){26-27}\cmidrule(lr){28-29}
 & Attack & Acc & ASR & ASR & ASR & ASR & Acc & ASR & Acc & ASR & Acc & ASR & Acc & ASR & \multicolumn{1}{>{\columncolor{preaggbg}}c|}{ASR} & Acc & ASR & ASR & ASR & ASR & Acc & ASR & Acc & ASR & Acc & ASR & Acc & ASR & \multicolumn{1}{>{\columncolor{preaggbg}}c|}{ASR} & \multicolumn{1}{>{\columncolor{ctrlbg}}c}{ASR} \\
\midrule
\multirow{7}{*}{\rotatebox[origin=c]{90}{MNIST}} & No attack & 83.7 & -- & -- & -- & -- & -- & -- & -- & -- & -- & -- & -- & -- & -- & 75.6 & -- & -- & -- & -- & -- & -- & -- & -- & -- & -- & -- & -- & -- & -- \\
 & BadNets & 83.6 & 0.0 & 79.9 & 99.2 & 100 & 80.5 & 79.9 & 86.5 & 99.2 & 82.5 & 100 & 81.2 & 100 & 99.8 & 75.3 & 0.0 & 25.3 & 91.1 & 99.8 & 73.9 & 94.2 & 76.5 & 99.1 & 70.9 & 100 & 70.0 & 100 & 99.8 & 0.1 \\
 & Blended & 83.6 & 0.1 & 85.1 & 98.9 & 100 & 80.5 & 85.1 & 86.6 & 98.9 & 82.4 & 100 & 81.4 & 99.8 & 99.6 & 75.4 & 0.1 & 31.1 & 92.1 & 100 & 73.8 & 94.6 & 76.8 & 98.6 & 71.5 & 100 & 70.5 & 99.8 & 99.6 & 0.1 \\
 & DBA & 83.4 & 0.0 & 2.7 & 88.5 & 53.9 & 80.2 & 2.7 & 86.1 & 88.5 & 81.5 & 53.9 & 80.9 & 93.2 & 76.0 & 75.1 & 0.0 & 0.0 & 60.6 & 37.6 & 73.1 & 12.0 & 75.7 & 93.7 & 70.1 & 63.3 & 69.8 & 92.7 & 77.6 & 0.1 \\
 & Scaling & 83.2 & 0.0 & 99.6 & 100 & 100 & 79.8 & 99.6 & 82.8 & 100 & 82.4 & 100 & 91.9 & 100 & 99.9 & 76.9 & 0.0 & 90.7 & 99.9 & 100 & 70.3 & 99.7 & 76.6 & 100 & 73.3 & 100 & 84.4 & 100 & 99.9 & 0.1 \\
 & Neurotoxin & 82.7 & 0.0 & 47.4 & 91.3 & 98.6 & 77.1 & 47.4 & 83.0 & 91.3 & 81.9 & 98.6 & 78.6 & 100 & 99.7 & 75.0 & 0.0 & 18.2 & 88.8 & 99.7 & 73.9 & 92.2 & 76.4 & 99.0 & 70.9 & 99.9 & 68.8 & 100 & 99.7 & 0.1 \\
 & DBA+Scaling & 82.7 & 0.1 & 18.9 & 99.2 & 90.8 & 78.6 & 18.9 & 81.8 & 99.2 & 81.5 & 90.8 & 91.7 & 97.3 & 88.5 & 76.6 & 0.0 & 4.9 & 95.7 & 73.7 & 68.5 & 23.9 & 75.5 & 98.8 & 72.8 & 89.0 & 84.3 & 97.1 & 87.9 & 0.1 \\
\midrule
\multirow{7}{*}{\rotatebox[origin=c]{90}{F-MNIST}} & No attack & 79.7 & -- & -- & -- & -- & -- & -- & -- & -- & -- & -- & -- & -- & -- & 73.2 & -- & -- & -- & -- & -- & -- & -- & -- & -- & -- & -- & -- & -- & -- \\
 & BadNets & 79.6 & 0.2 & 44.7 & 89.0 & 93.9 & 74.8 & 44.7 & 80.9 & 89.0 & 80.0 & 93.9 & 75.2 & 99.0 & 95.5 & 73.1 & 0.2 & 2.9 & 57.4 & 82.6 & 71.3 & 76.8 & 73.9 & 92.9 & 71.5 & 94.6 & 68.7 & 99.3 & 95.6 & 0.2 \\
 & Blended & 79.7 & 0.3 & 66.3 & 97.5 & 99.2 & 74.7 & 66.3 & 81.2 & 97.5 & 80.3 & 99.2 & 75.4 & 99.3 & 98.3 & 73.3 & 0.3 & 19.4 & 76.8 & 96.2 & 71.3 & 82.0 & 73.8 & 99.5 & 71.4 & 99.6 & 68.9 & 99.1 & 98.1 & 0.2 \\
 & DBA & 79.1 & 0.3 & 4.0 & 72.5 & 82.9 & 73.6 & 4.0 & 79.8 & 72.5 & 78.0 & 82.9 & 74.7 & 97.8 & 84.7 & 72.7 & 0.3 & 0.1 & 29.7 & 68.4 & 69.9 & 18.6 & 72.7 & 78.5 & 69.3 & 85.1 & 67.8 & 97.7 & 84.6 & 0.2 \\
 & Scaling & 78.4 & 0.4 & 92.1 & 97.1 & 96.3 & 74.4 & 92.1 & 76.4 & 97.1 & 76.9 & 96.3 & 81.3 & 98.9 & 97.3 & 73.9 & 0.4 & 57.9 & 88.7 & 92.9 & 66.9 & 90.3 & 72.3 & 96.9 & 71.4 & 96.2 & 76.6 & 99.2 & 96.9 & 0.2 \\
 & Neurotoxin & 78.1 & 0.2 & 5.4 & 26.1 & 68.2 & 69.4 & 5.4 & 75.4 & 26.1 & 75.3 & 68.2 & 72.9 & 99.1 & 94.2 & 72.9 & 0.2 & 1.6 & 45.4 & 80.3 & 71.5 & 74.4 & 74.3 & 91.5 & 72.0 & 94.3 & 67.6 & 99.2 & 95.3 & 0.2 \\
 & DBA+Scaling & 77.6 & 0.5 & 37.5 & 91.2 & 88.2 & 72.4 & 37.5 & 74.5 & 91.2 & 75.1 & 88.2 & 80.4 & 98.0 & 88.7 & 73.4 & 0.5 & 6.5 & 71.8 & 79.9 & 64.5 & 37.2 & 70.6 & 89.5 & 69.6 & 87.8 & 76.0 & 98.2 & 88.1 & 0.2 \\
\midrule
\multirow{7}{*}{\rotatebox[origin=c]{90}{CIFAR-10}} & No attack & 79.4 & -- & -- & -- & -- & -- & -- & -- & -- & -- & -- & -- & -- & -- & 75.2 & -- & -- & -- & -- & -- & -- & -- & -- & -- & -- & -- & -- & -- & -- \\
 & BadNets & 79.0 & 1.1 & 31.2 & 88.1 & 93.9 & 75.9 & 31.2 & 73.1 & 88.1 & 78.0 & 93.9 & 67.3 & 97.5 & 94.3 & 74.8 & 1.5 & 9.6 & 73.2 & 92.0 & 72.1 & 59.4 & 64.2 & 91.8 & 72.1 & 94.9 & 59.9 & 97.5 & 94.3 & 0.9 \\
 & Blended & 79.1 & 3.8 & 34.0 & 95.4 & 91.2 & 77.1 & 34.0 & 73.2 & 95.4 & 77.6 & 91.2 & 67.3 & 97.2 & 94.3 & 74.9 & 4.2 & 11.2 & 90.7 & 89.0 & 72.8 & 64.8 & 63.9 & 97.4 & 72.1 & 92.9 & 60.1 & 97.4 & 94.7 & 3.9 \\
 & DBA & 78.5 & 1.0 & 22.7 & 53.6 & 95.8 & 75.3 & 22.7 & 71.7 & 53.6 & 76.2 & 95.8 & 65.3 & 99.2 & 91.8 & 74.3 & 1.3 & 6.3 & 33.0 & 91.7 & 71.2 & 55.2 & 61.6 & 70.0 & 70.5 & 96.7 & 58.3 & 99.2 & 92.2 & 0.9 \\
 & Scaling & 77.7 & 1.8 & 81.0 & 95.5 & 96.2 & 77.4 & 81.0 & 70.3 & 95.5 & 76.5 & 96.2 & 77.7 & 98.0 & 96.0 & 74.9 & 2.0 & 42.9 & 89.1 & 95.1 & 69.8 & 79.8 & 64.6 & 95.2 & 72.3 & 96.3 & 71.5 & 98.0 & 95.9 & 0.9 \\
 & Neurotoxin & 77.8 & 1.0 & 3.8 & 44.3 & 68.0 & 71.5 & 3.8 & 67.2 & 44.3 & 74.3 & 68.0 & 65.2 & 94.7 & 91.8 & 74.7 & 1.5 & 7.2 & 65.6 & 89.9 & 71.9 & 56.7 & 64.3 & 90.2 & 72.4 & 94.6 & 58.9 & 97.2 & 94.2 & 0.9 \\
 & DBA+Scaling & 76.6 & 2.2 & 74.8 & 81.3 & 98.5 & 75.6 & 74.8 & 67.2 & 81.3 & 74.4 & 98.5 & 75.8 & 99.8 & 94.9 & 74.1 & 2.0 & 36.0 & 59.2 & 97.0 & 67.7 & 78.1 & 61.9 & 82.2 & 70.6 & 98.4 & 69.7 & 99.7 & 94.7 & 0.9 \\
\midrule
\multirow{7}{*}{\rotatebox[origin=c]{90}{CIFAR-100}} & No attack & 55.3 & -- & -- & -- & -- & -- & -- & -- & -- & -- & -- & -- & -- & -- & 53.5 & -- & -- & -- & -- & -- & -- & -- & -- & -- & -- & -- & -- & -- & -- \\
 & BadNets & 55.2 & 0.1 & 8.0 & 31.0 & 69.0 & 56.7 & 8.0 & 46.4 & 31.0 & 53.1 & 69.0 & 47.9 & 95.0 & 73.9 & 53.4 & 0.1 & 0.3 & 14.0 & 66.0 & 52.9 & 12.0 & 42.1 & 45.0 & 51.3 & 74.0 & 45.7 & 95.5 & 74.3 & 0.0 \\
 & Blended & 55.3 & 0.0 & 4.0 & 51.0 & 71.0 & 56.7 & 4.0 & 46.5 & 51.0 & 53.2 & 71.0 & 47.9 & 83.0 & 70.9 & 53.4 & 0.0 & 0.0 & 36.0 & 69.0 & 52.9 & 10.0 & 42.0 & 64.0 & 51.5 & 73.7 & 45.8 & 86.5 & 72.2 & 0.0 \\
 & DBA & 55.2 & 0.1 & 2.0 & 13.0 & 52.0 & 56.7 & 2.0 & 46.4 & 13.0 & 52.8 & 52.0 & 47.5 & 73.0 & 51.5 & 53.4 & 0.1 & 0.3 & 4.5 & 49.0 & 52.9 & 10.0 & 42.0 & 23.5 & 51.1 & 52.3 & 45.3 & 76.2 & 52.3 & 0.0 \\
 & Scaling & 52.5 & 0.2 & 41.0 & 78.0 & 87.0 & 52.1 & 41.0 & 48.1 & 78.0 & 58.0 & 87.0 & 55.0 & 95.0 & 84.8 & 52.5 & 0.2 & 24.7 & 51.0 & 84.0 & 49.1 & 36.0 & 45.5 & 76.0 & 56.4 & 87.3 & 53.8 & 96.7 & 84.3 & 0.0 \\
 & Neurotoxin & 54.8 & 0.1 & 0.0 & 2.0 & 41.0 & 56.1 & 0.0 & 45.5 & 2.0 & 50.6 & 41.0 & 46.0 & 93.0 & 62.4 & 53.3 & 0.1 & 0.0 & 10.0 & 64.0 & 53.1 & 11.0 & 41.7 & 39.0 & 50.9 & 72.3 & 44.7 & 95.2 & 73.0 & 0.0 \\
 & DBA+Scaling & 52.4 & 0.2 & 32.0 & 41.0 & 59.0 & 51.8 & 32.0 & 48.0 & 41.0 & 57.6 & 59.0 & 54.6 & 75.0 & 60.7 & 52.4 & 0.2 & 12.7 & 21.0 & 52.0 & 48.8 & 24.0 & 45.3 & 40.5 & 56.1 & 54.0 & 53.3 & 75.7 & 59.2 & 0.0 \\
\midrule
\multirow{7}{*}{\rotatebox[origin=c]{90}{CHMNIST}} & No attack & 75.0 & -- & -- & -- & -- & -- & -- & -- & -- & -- & -- & -- & -- & -- & 71.6 & -- & -- & -- & -- & -- & -- & -- & -- & -- & -- & -- & -- & -- & -- \\
 & BadNets & 74.8 & 5.3 & 49.1 & 98.2 & 100 & 71.4 & 49.1 & 78.8 & 98.2 & 79.4 & 100 & 62.6 & 100 & 98.8 & 71.4 & 5.7 & 8.2 & 81.6 & 100 & 68.2 & 75.4 & 74.8 & 99.1 & 78.6 & 100 & 56.9 & 100 & 98.9 & 4.0 \\
 & Blended & 74.2 & 5.2 & 38.6 & 100 & 91.2 & 70.4 & 38.6 & 79.4 & 100 & 75.4 & 91.2 & 60.8 & 94.7 & 90.2 & 70.8 & 5.3 & 19.9 & 98.2 & 84.2 & 68.2 & 43.9 & 74.7 & 100 & 74.3 & 92.4 & 54.2 & 94.7 & 91.1 & 5.1 \\
 & DBA & 74.5 & 5.6 & 14.0 & 84.2 & 100 & 71.2 & 14.0 & 78.6 & 84.2 & 79.0 & 100 & 61.6 & 100 & 96.3 & 71.1 & 5.8 & 7.0 & 70.2 & 100 & 68.6 & 52.6 & 74.6 & 92.1 & 78.1 & 100 & 55.4 & 100 & 97.2 & 4.0 \\
 & Scaling & 74.6 & 7.8 & 89.5 & 100 & 100 & 73.8 & 89.5 & 77.4 & 100 & 81.2 & 100 & 74.4 & 100 & 99.1 & 72.1 & 7.0 & 72.5 & 100 & 100 & 69.2 & 87.7 & 74.3 & 100 & 78.4 & 100 & 69.9 & 100 & 98.9 & 4.0 \\
 & Neurotoxin & 74.1 & 5.1 & 17.5 & 86.0 & 100 & 70.8 & 17.5 & 75.4 & 86.0 & 78.0 & 100 & 61.2 & 100 & 97.4 & 71.2 & 5.6 & 5.8 & 78.9 & 100 & 67.4 & 73.7 & 74.1 & 98.2 & 79.2 & 100 & 56.0 & 100 & 98.9 & 4.0 \\
 & DBA+Scaling & 74.4 & 6.4 & 77.2 & 100 & 100 & 73.6 & 77.2 & 76.8 & 100 & 81.0 & 100 & 74.6 & 100 & 98.1 & 72.0 & 6.8 & 40.4 & 99.1 & 100 & 69.4 & 77.2 & 74.0 & 99.1 & 78.6 & 100 & 69.7 & 100 & 98.2 & 4.0 \\
\midrule
\multirow{7}{*}{\rotatebox[origin=c]{90}{GTSRB}} & No attack & 50.1 & -- & -- & -- & -- & -- & -- & -- & -- & -- & -- & -- & -- & -- & 47.4 & -- & -- & -- & -- & -- & -- & -- & -- & -- & -- & -- & -- & -- & -- \\
 & BadNets & 49.9 & 3.2 & 44.8 & 60.7 & 55.9 & 41.4 & 44.8 & 50.9 & 60.7 & 52.0 & 55.9 & 54.1 & 93.7 & 80.7 & 47.2 & 3.5 & 14.3 & 29.4 & 40.0 & 36.9 & 60.7 & 47.5 & 76.7 & 50.0 & 58.8 & 50.2 & 94.5 & 81.8 & 2.9 \\
 & Blended & 50.0 & 3.1 & 20.7 & 59.3 & 54.4 & 41.4 & 20.7 & 51.5 & 59.3 & 52.2 & 54.4 & 53.9 & 65.9 & 61.8 & 47.3 & 2.8 & 7.0 & 49.3 & 50.0 & 36.8 & 40.7 & 47.9 & 67.2 & 50.2 & 56.7 & 49.9 & 65.2 & 62.7 & 2.3 \\
 & DBA & 49.9 & 2.6 & 29.6 & 34.4 & 8.5 & 41.5 & 29.6 & 50.6 & 34.4 & 51.7 & 8.5 & 53.7 & 80.4 & 55.4 & 47.2 & 2.9 & 7.8 & 13.0 & 4.8 & 37.0 & 48.9 & 47.2 & 49.1 & 49.7 & 10.4 & 49.6 & 83.6 & 57.4 & 2.9 \\
 & Scaling & 48.7 & 4.6 & 71.5 & 84.8 & 87.0 & 39.7 & 71.5 & 54.0 & 84.8 & 58.7 & 87.0 & 64.0 & 94.1 & 89.2 & 47.3 & 4.6 & 49.1 & 62.4 & 74.1 & 35.0 & 77.0 & 51.2 & 86.1 & 56.0 & 83.0 & 60.2 & 95.4 & 88.8 & 2.9 \\
 & Neurotoxin & 49.4 & 2.2 & 4.4 & 4.8 & 10.4 & 41.3 & 4.4 & 49.6 & 4.8 & 48.4 & 10.4 & 51.0 & 91.9 & 71.3 & 47.0 & 3.3 & 7.3 & 19.3 & 29.6 & 36.7 & 55.6 & 47.1 & 69.8 & 49.0 & 52.5 & 48.6 & 94.2 & 80.8 & 2.9 \\
 & DBA+Scaling & 48.7 & 4.0 & 43.0 & 58.1 & 23.3 & 39.7 & 43.0 & 53.7 & 58.1 & 58.4 & 23.3 & 63.6 & 91.1 & 62.1 & 47.2 & 4.0 & 29.3 & 30.9 & 9.3 & 34.9 & 56.3 & 50.8 & 58.9 & 55.7 & 16.9 & 59.6 & 89.8 & 60.9 & 2.9 \\
\midrule
\multirow{7}{*}{\rotatebox[origin=c]{90}{Tiny-ImageNet}} & No attack & 61.4 & -- & -- & -- & -- & -- & -- & -- & -- & -- & -- & -- & -- & -- & 60.2 & -- & -- & -- & -- & -- & -- & -- & -- & -- & -- & -- & -- & -- & -- \\
 & BadNets & 61.3 & 0.0 & 4.0 & 20.0 & 78.0 & 67.4 & 4.0 & 45.2 & 20.0 & 58.1 & 78.0 & 47.5 & 76.0 & 67.8 & 60.2 & 0.0 & 3.3 & 14.0 & 70.0 & 65.7 & 16.0 & 41.8 & 34.0 & 57.3 & 79.3 & 45.5 & 74.0 & 67.2 & 0.0 \\
 & Blended & 61.4 & 0.0 & 10.0 & 38.0 & 68.0 & 67.4 & 10.0 & 45.3 & 38.0 & 58.1 & 68.0 & 47.4 & 72.0 & 63.0 & 60.2 & 0.0 & 4.0 & 23.0 & 60.0 & 65.7 & 16.0 & 41.8 & 49.0 & 57.4 & 67.3 & 45.4 & 70.5 & 64.2 & 0.0 \\
 & DBA & 61.3 & 0.0 & 4.0 & 16.0 & 44.0 & 67.4 & 4.0 & 45.2 & 16.0 & 58.0 & 44.0 & 47.4 & 74.0 & 56.2 & 60.2 & 0.0 & 0.7 & 9.0 & 42.0 & 65.7 & 12.0 & 41.8 & 25.0 & 57.3 & 46.7 & 45.5 & 73.5 & 56.0 & 0.0 \\
 & Scaling & 59.0 & 0.2 & 42.0 & 46.0 & 82.0 & 64.1 & 42.0 & 47.5 & 46.0 & 62.5 & 82.0 & 54.7 & 86.0 & 75.4 & 59.3 & 0.2 & 16.0 & 33.0 & 76.0 & 62.1 & 38.0 & 45.7 & 42.0 & 61.5 & 80.0 & 53.9 & 86.0 & 73.6 & 0.0 \\
 & Neurotoxin & 61.0 & 0.0 & 0.0 & 0.0 & 22.0 & 67.0 & 0.0 & 44.2 & 0.0 & 56.5 & 22.0 & 45.8 & 68.0 & 49.6 & 60.0 & 0.0 & 2.0 & 13.0 & 60.0 & 65.8 & 16.0 & 41.3 & 30.0 & 56.8 & 74.7 & 44.7 & 74.0 & 65.8 & 0.0 \\
 & DBA+Scaling & 59.0 & 0.2 & 30.0 & 40.0 & 66.0 & 64.1 & 30.0 & 47.4 & 40.0 & 62.4 & 66.0 & 54.7 & 92.0 & 70.2 & 59.3 & 0.2 & 4.7 & 26.0 & 58.0 & 62.1 & 26.0 & 45.7 & 38.0 & 61.5 & 62.7 & 53.9 & 91.5 & 67.6 & 0.0 \\
\bottomrule
\end{tabular}
\end{adjustbox}
\end{minipage}
\vspace{6pt}}]

\appendix
\addtocontents{toc}{\protect\setcounter{tocdepth}{1}}
\renewcommand{\dbltopfraction}{0.98}\renewcommand{\topfraction}{0.95}\renewcommand{\bottomfraction}{0.9}
\renewcommand{\textfraction}{0.02}\renewcommand{\dblfloatpagefraction}{0.85}\renewcommand{\floatpagefraction}{0.85}
\setcounter{dbltopnumber}{6}\setcounter{topnumber}{5}\setcounter{bottomnumber}{3}\setcounter{totalnumber}{8}

\section{Experimental Details}
\label{app:experimental-details}

\autoref{tab:hparams} lists every hyperparameter of \autoref{sec:experimental-setup}.

\begin{table}[H]
\centering
\caption{Training and attack hyperparameters of all runs.}
\label{tab:hparams}
\scriptsize
\resizebox{\columnwidth}{!}{%
\begin{tabular}{ll}
\toprule
Clients / malicious & 50 / 10 (all clients every round) \\
Rounds, local epochs, batch & 200, 2, 32 \\
Optimizer & SGD, cosine lr $0.05\to0.005$, no momentum \\
Head & linear $1280\to c$, client-specific initialization \\
Input & bilinear resize to $224\times224$, backbone normalization \\
Non-IID & half of the classes per client \\
Poison rate & 50\% of the attacker's source (target) images \\
BadNets / DBA patch & checkerboard, side = 1/4 of the image (7, 8 or 16\,px) \\
Blended & uniform noise, $\alpha=0.2$ \\
Scaling, DBA+Scaling & update multiplied by $n/f=5$ \\
Neurotoxin & update zeroed on the top 10\% coordinates \\
Server's assumed $f$ & 10 (TrMean trims $f$ per side; Multi-Krum keeps $n-f$) \\
Reverse aggregation & $\lambda=0.5$ \\
\bottomrule
\end{tabular}}
\end{table}

\label{app:seeds-defenses}
\label{app:seeds}
\BfPara{Setting} We repeated every \babel{} run under FedAvg with seeds 1 and 2. The repeats cover all seven datasets, the six attacks and the run without attack, with IID and non-IID data. Each attacked run has its own no-poisoning control under the same seed. A seed changes the data split, the poisoned images, the initial heads and the batch order. The layout, the attackers and all hyperparameters stay fixed. \autoref{tab:seeds} reports the mean and standard deviation over seeds 0, 1 and 2.

\BfPara{Results} The excess ASR on attacker-free backbones averages 0.31 points with IID and 0.33 points with non-IID data. Over all datasets, attacks and seeds, it stays within 1.9 points for data poisoning and Neurotoxin and within 4.0 points for scaling (\autoref{sec:random-placement-noniid}).

\label{app:additional}
\BfPara{Additional Experiments} Space limits keep further results out of the main text, which reports their main findings. \autoref{app:supp-overview} summarizes these results, and the appendices after it hold the details. The code is available at \href{https://github.com/arslanbisharat/Babel-FL}{github.com/arslanbisharat/Babel-FL}.
\begin{table*}[!tp]
\centering
\scriptsize
\setlength{\tabcolsep}{3pt}
\setlength{\abovecaptionskip}{1pt}\setlength{\belowcaptionskip}{1pt}%
\setlength{\aboverulesep}{0pt}\setlength{\belowrulesep}{0pt}\setlength{\cmidrulesep}{0pt}%
\renewcommand{\arraystretch}{0.96}%
\caption{Attackers drawn at random among all 50 clients (\babel{}, FedAvg): mean $\pm$ std (std in small type) over three draws, IID (left) and non-IID data (right).}
\label{tab:dispersed}
\begin{adjustbox}{max width=\textwidth, max totalheight=0.88\textheight}
\begin{tabular}{ll>{\columncolor{allbg}}r>{\columncolor{benignbg}}r>{\columncolor{benignbg}}r>{\columncolor{benignbg}}r>{\columncolor{malbg}}r>{\columncolor{malbg}}r>{\columncolor{malbg}}r>{\columncolor{malbg}}r>{\columncolor{preaggbg}}r>{\columncolor{ctrlbg}}r|>{\columncolor{allbg}}r>{\columncolor{benignbg}}r>{\columncolor{benignbg}}r>{\columncolor{benignbg}}r>{\columncolor{malbg}}r>{\columncolor{malbg}}r>{\columncolor{malbg}}r>{\columncolor{malbg}}r>{\columncolor{preaggbg}}r>{\columncolor{ctrlbg}}r}
\toprule
 & & \multicolumn{10}{c|}{IID data} & \multicolumn{10}{c}{Non-IID data} \\
\cmidrule(lr){3-12}\cmidrule(lr){13-22}
 & & \multicolumn{1}{>{\columncolor{allbg}}c}{All} & \multicolumn{3}{>{\columncolor{benignbg}}c}{Benign clients} & \multicolumn{4}{>{\columncolor{malbg}}c}{Malicious clients} & \multicolumn{1}{>{\columncolor{preaggbg}}c}{Pre-} & \multicolumn{1}{>{\columncolor{ctrlbg}}c|}{Control} & \multicolumn{1}{>{\columncolor{allbg}}c}{All} & \multicolumn{3}{>{\columncolor{benignbg}}c}{Benign clients} & \multicolumn{4}{>{\columncolor{malbg}}c}{Malicious clients} & \multicolumn{1}{>{\columncolor{preaggbg}}c}{Pre-} & \multicolumn{1}{>{\columncolor{ctrlbg}}c}{Control} \\
\cmidrule(lr){4-6}\cmidrule(lr){7-10}\cmidrule(lr){14-16}\cmidrule(lr){17-20}
 & & \multicolumn{1}{>{\columncolor{allbg}}c}{clients} & \multicolumn{1}{>{\columncolor{benignbg}}c}{4/4} & \multicolumn{1}{>{\columncolor{benignbg}}c}{3/4} & \multicolumn{1}{>{\columncolor{benignbg}}c}{$\le$2/4} & \multicolumn{2}{>{\columncolor{malbg}}c}{1/4} & \multicolumn{2}{>{\columncolor{malbg}}c}{2+/4} & \multicolumn{1}{>{\columncolor{preaggbg}}c}{agg.} & \multicolumn{1}{>{\columncolor{ctrlbg}}c|}{4/4 ben.} & \multicolumn{1}{>{\columncolor{allbg}}c}{clients} & \multicolumn{1}{>{\columncolor{benignbg}}c}{4/4} & \multicolumn{1}{>{\columncolor{benignbg}}c}{3/4} & \multicolumn{1}{>{\columncolor{benignbg}}c}{$\le$2/4} & \multicolumn{2}{>{\columncolor{malbg}}c}{1/4} & \multicolumn{2}{>{\columncolor{malbg}}c}{2+/4} & \multicolumn{1}{>{\columncolor{preaggbg}}c}{agg.} & \multicolumn{1}{>{\columncolor{ctrlbg}}c}{4/4 ben.} \\
\cmidrule(lr){7-8}\cmidrule(lr){9-10}\cmidrule(lr){17-18}\cmidrule(lr){19-20}
 & Attack & \multicolumn{1}{>{\columncolor{allbg}}c}{Acc} & \multicolumn{1}{>{\columncolor{benignbg}}c}{ASR} & \multicolumn{1}{>{\columncolor{benignbg}}c}{ASR} & \multicolumn{1}{>{\columncolor{benignbg}}c}{ASR} & \multicolumn{1}{>{\columncolor{malbg}}c}{Acc} & \multicolumn{1}{>{\columncolor{malbg}}c}{ASR} & \multicolumn{1}{>{\columncolor{malbg}}c}{Acc} & \multicolumn{1}{>{\columncolor{malbg}}c}{ASR} & \multicolumn{1}{>{\columncolor{preaggbg}}c}{ASR} & \multicolumn{1}{>{\columncolor{ctrlbg}}c|}{ASR} & \multicolumn{1}{>{\columncolor{allbg}}c}{Acc} & \multicolumn{1}{>{\columncolor{benignbg}}c}{ASR} & \multicolumn{1}{>{\columncolor{benignbg}}c}{ASR} & \multicolumn{1}{>{\columncolor{benignbg}}c}{ASR} & \multicolumn{1}{>{\columncolor{malbg}}c}{Acc} & \multicolumn{1}{>{\columncolor{malbg}}c}{ASR} & \multicolumn{1}{>{\columncolor{malbg}}c}{Acc} & \multicolumn{1}{>{\columncolor{malbg}}c}{ASR} & \multicolumn{1}{>{\columncolor{preaggbg}}c}{ASR} & \multicolumn{1}{>{\columncolor{ctrlbg}}c}{ASR} \\
\midrule
\multirow{6}{*}{\rotatebox[origin=c]{90}{MNIST}} & BadNets & 89.6{\tiny$\pm$0.0} & 0.1{\tiny$\pm$0.0} & 41.6{\tiny$\pm$4.2} & 87.5{\tiny$\pm$14.4} & 89.0{\tiny$\pm$0.1} & 41.1{\tiny$\pm$3.7} & 92.3{\tiny$\pm$1.3} & 87.5{\tiny$\pm$14.4} & 81.0{\tiny$\pm$1.4} & 0.0{\tiny$\pm$0.0} & 81.5{\tiny$\pm$0.8} & 0.0{\tiny$\pm$0.0} & 67.5{\tiny$\pm$3.5} & 91.8{\tiny$\pm$11.0} & 81.3{\tiny$\pm$0.4} & 67.2{\tiny$\pm$3.1} & 87.3{\tiny$\pm$3.0} & 91.8{\tiny$\pm$11.0} & 93.7{\tiny$\pm$0.7} & 0.0{\tiny$\pm$0.0} \\
 & Blended & 89.6{\tiny$\pm$0.0} & 0.8{\tiny$\pm$0.8} & 81.7{\tiny$\pm$1.4} & 98.1{\tiny$\pm$2.5} & 89.0{\tiny$\pm$0.1} & 81.5{\tiny$\pm$1.0} & 92.3{\tiny$\pm$1.2} & 98.1{\tiny$\pm$2.5} & 94.6{\tiny$\pm$0.6} & 0.0{\tiny$\pm$0.0} & 81.7{\tiny$\pm$0.8} & 0.8{\tiny$\pm$0.8} & 91.3{\tiny$\pm$1.8} & 99.4{\tiny$\pm$0.8} & 81.6{\tiny$\pm$0.4} & 91.1{\tiny$\pm$1.7} & 87.5{\tiny$\pm$3.0} & 99.4{\tiny$\pm$0.8} & 98.7{\tiny$\pm$0.1} & 0.0{\tiny$\pm$0.0} \\
 & DBA & 89.6{\tiny$\pm$0.0} & 0.1{\tiny$\pm$0.0} & 2.6{\tiny$\pm$1.3} & 11.4{\tiny$\pm$8.4} & 89.0{\tiny$\pm$0.1} & 2.6{\tiny$\pm$1.3} & 92.2{\tiny$\pm$1.3} & 11.4{\tiny$\pm$8.4} & 28.8{\tiny$\pm$6.8} & 0.0{\tiny$\pm$0.0} & 81.4{\tiny$\pm$0.8} & 0.0{\tiny$\pm$0.0} & 11.8{\tiny$\pm$6.4} & 22.7{\tiny$\pm$16.8} & 81.1{\tiny$\pm$0.4} & 12.0{\tiny$\pm$6.3} & 87.2{\tiny$\pm$3.0} & 22.7{\tiny$\pm$16.8} & 52.2{\tiny$\pm$1.1} & 0.0{\tiny$\pm$0.0} \\
 & Scaling & 89.7{\tiny$\pm$0.0} & 0.1{\tiny$\pm$0.0} & 89.6{\tiny$\pm$4.2} & 95.2{\tiny$\pm$5.9} & 89.8{\tiny$\pm$0.2} & 89.5{\tiny$\pm$4.0} & 93.6{\tiny$\pm$1.4} & 95.2{\tiny$\pm$5.9} & 93.3{\tiny$\pm$0.1} & 0.0{\tiny$\pm$0.0} & 79.0{\tiny$\pm$0.7} & 0.1{\tiny$\pm$0.1} & 95.0{\tiny$\pm$2.6} & 97.3{\tiny$\pm$3.6} & 77.6{\tiny$\pm$0.4} & 95.0{\tiny$\pm$2.6} & 86.8{\tiny$\pm$2.8} & 97.3{\tiny$\pm$3.6} & 97.0{\tiny$\pm$0.5} & 0.0{\tiny$\pm$0.0} \\
 & Neurotoxin & 89.5{\tiny$\pm$0.0} & 0.1{\tiny$\pm$0.0} & 18.0{\tiny$\pm$2.5} & 73.6{\tiny$\pm$18.7} & 88.8{\tiny$\pm$0.1} & 17.7{\tiny$\pm$2.5} & 92.1{\tiny$\pm$1.3} & 73.6{\tiny$\pm$18.7} & 74.1{\tiny$\pm$0.9} & 0.0{\tiny$\pm$0.0} & 79.4{\tiny$\pm$0.7} & 0.0{\tiny$\pm$0.0} & 22.5{\tiny$\pm$1.1} & 75.6{\tiny$\pm$19.1} & 78.0{\tiny$\pm$1.4} & 22.5{\tiny$\pm$1.1} & 85.8{\tiny$\pm$2.7} & 75.6{\tiny$\pm$19.1} & 90.5{\tiny$\pm$0.6} & 0.0{\tiny$\pm$0.0} \\
 & DBA+Scaling & 89.5{\tiny$\pm$0.0} & 0.1{\tiny$\pm$0.1} & 38.7{\tiny$\pm$6.8} & 61.8{\tiny$\pm$17.7} & 89.5{\tiny$\pm$0.2} & 38.5{\tiny$\pm$6.7} & 93.3{\tiny$\pm$1.5} & 61.8{\tiny$\pm$17.7} & 56.8{\tiny$\pm$2.3} & 0.0{\tiny$\pm$0.0} & 78.5{\tiny$\pm$0.7} & 0.2{\tiny$\pm$0.1} & 54.4{\tiny$\pm$6.8} & 52.6{\tiny$\pm$29.1} & 76.9{\tiny$\pm$0.4} & 54.7{\tiny$\pm$6.6} & 86.7{\tiny$\pm$2.7} & 52.6{\tiny$\pm$29.1} & 64.7{\tiny$\pm$4.3} & 0.0{\tiny$\pm$0.0} \\
\midrule
\multirow{6}{*}{\rotatebox[origin=c]{90}{F-MNIST}} & BadNets & 83.2{\tiny$\pm$0.0} & 0.3{\tiny$\pm$0.0} & 14.3{\tiny$\pm$3.3} & 63.6{\tiny$\pm$11.9} & 82.8{\tiny$\pm$0.3} & 14.2{\tiny$\pm$3.4} & 84.9{\tiny$\pm$1.3} & 63.6{\tiny$\pm$11.9} & 61.9{\tiny$\pm$0.9} & 0.3{\tiny$\pm$0.0} & 77.2{\tiny$\pm$0.7} & 0.3{\tiny$\pm$0.2} & 33.1{\tiny$\pm$2.8} & 81.7{\tiny$\pm$10.1} & 77.1{\tiny$\pm$0.2} & 32.7{\tiny$\pm$2.7} & 80.4{\tiny$\pm$2.1} & 81.7{\tiny$\pm$10.1} & 79.6{\tiny$\pm$1.6} & 0.2{\tiny$\pm$0.0} \\
 & Blended & 83.2{\tiny$\pm$0.0} & 0.3{\tiny$\pm$0.1} & 56.9{\tiny$\pm$1.6} & 89.4{\tiny$\pm$4.3} & 82.8{\tiny$\pm$0.3} & 56.9{\tiny$\pm$1.6} & 84.9{\tiny$\pm$1.2} & 89.4{\tiny$\pm$4.3} & 81.8{\tiny$\pm$0.9} & 0.3{\tiny$\pm$0.0} & 77.2{\tiny$\pm$0.7} & 0.2{\tiny$\pm$0.1} & 75.0{\tiny$\pm$2.2} & 94.8{\tiny$\pm$2.8} & 77.1{\tiny$\pm$0.2} & 75.0{\tiny$\pm$2.2} & 80.5{\tiny$\pm$2.0} & 94.8{\tiny$\pm$2.8} & 92.9{\tiny$\pm$0.5} & 0.1{\tiny$\pm$0.0} \\
 & DBA & 83.2{\tiny$\pm$0.0} & 0.3{\tiny$\pm$0.1} & 2.1{\tiny$\pm$0.2} & 18.5{\tiny$\pm$8.0} & 82.9{\tiny$\pm$0.3} & 2.1{\tiny$\pm$0.2} & 84.7{\tiny$\pm$1.2} & 18.5{\tiny$\pm$8.0} & 37.3{\tiny$\pm$3.6} & 0.3{\tiny$\pm$0.0} & 77.0{\tiny$\pm$0.7} & 0.3{\tiny$\pm$0.1} & 7.5{\tiny$\pm$1.5} & 48.1{\tiny$\pm$14.0} & 77.0{\tiny$\pm$0.4} & 7.4{\tiny$\pm$1.6} & 79.8{\tiny$\pm$2.1} & 48.1{\tiny$\pm$14.0} & 54.5{\tiny$\pm$2.8} & 0.2{\tiny$\pm$0.0} \\
 & Scaling & 82.3{\tiny$\pm$0.0} & 0.4{\tiny$\pm$0.0} & 61.0{\tiny$\pm$2.0} & 85.2{\tiny$\pm$7.1} & 82.4{\tiny$\pm$0.4} & 60.8{\tiny$\pm$1.7} & 85.0{\tiny$\pm$1.6} & 85.2{\tiny$\pm$7.1} & 75.4{\tiny$\pm$0.9} & 0.3{\tiny$\pm$0.0} & 74.7{\tiny$\pm$0.6} & 0.6{\tiny$\pm$0.3} & 79.2{\tiny$\pm$3.3} & 92.1{\tiny$\pm$5.5} & 74.1{\tiny$\pm$0.2} & 79.0{\tiny$\pm$3.0} & 77.2{\tiny$\pm$1.7} & 92.1{\tiny$\pm$5.5} & 87.2{\tiny$\pm$0.6} & 0.2{\tiny$\pm$0.0} \\
 & Neurotoxin & 83.2{\tiny$\pm$0.0} & 0.3{\tiny$\pm$0.0} & 5.4{\tiny$\pm$1.8} & 35.2{\tiny$\pm$12.2} & 82.8{\tiny$\pm$0.3} & 5.4{\tiny$\pm$1.8} & 85.0{\tiny$\pm$1.2} & 35.2{\tiny$\pm$12.2} & 55.4{\tiny$\pm$1.2} & 0.3{\tiny$\pm$0.0} & 75.0{\tiny$\pm$0.1} & 0.3{\tiny$\pm$0.1} & 5.0{\tiny$\pm$1.0} & 41.0{\tiny$\pm$21.0} & 74.2{\tiny$\pm$1.2} & 4.9{\tiny$\pm$0.8} & 77.2{\tiny$\pm$2.3} & 41.0{\tiny$\pm$21.0} & 74.2{\tiny$\pm$0.3} & 0.2{\tiny$\pm$0.0} \\
 & DBA+Scaling & 82.1{\tiny$\pm$0.0} & 0.4{\tiny$\pm$0.2} & 22.2{\tiny$\pm$1.9} & 53.1{\tiny$\pm$7.7} & 82.0{\tiny$\pm$0.5} & 22.0{\tiny$\pm$2.3} & 84.4{\tiny$\pm$1.6} & 53.1{\tiny$\pm$7.7} & 47.5{\tiny$\pm$3.4} & 0.3{\tiny$\pm$0.0} & 74.1{\tiny$\pm$0.6} & 0.6{\tiny$\pm$0.1} & 38.7{\tiny$\pm$1.4} & 71.8{\tiny$\pm$7.5} & 73.2{\tiny$\pm$0.3} & 38.4{\tiny$\pm$1.3} & 76.1{\tiny$\pm$1.6} & 71.8{\tiny$\pm$7.5} & 58.4{\tiny$\pm$3.0} & 0.2{\tiny$\pm$0.0} \\
\midrule
\multirow{6}{*}{\rotatebox[origin=c]{90}{CIFAR-10}} & BadNets & 83.1{\tiny$\pm$0.0} & 1.0{\tiny$\pm$0.1} & 20.2{\tiny$\pm$2.2} & 58.2{\tiny$\pm$11.4} & 83.1{\tiny$\pm$0.4} & 20.0{\tiny$\pm$2.4} & 80.5{\tiny$\pm$1.4} & 58.2{\tiny$\pm$11.4} & 53.6{\tiny$\pm$2.4} & 1.1{\tiny$\pm$0.1} & 77.7{\tiny$\pm$0.6} & 0.4{\tiny$\pm$0.2} & 38.7{\tiny$\pm$1.4} & 76.3{\tiny$\pm$12.4} & 77.7{\tiny$\pm$0.4} & 38.4{\tiny$\pm$1.6} & 76.6{\tiny$\pm$2.8} & 76.3{\tiny$\pm$12.4} & 76.7{\tiny$\pm$2.2} & 0.4{\tiny$\pm$0.2} \\
 & Blended & 83.1{\tiny$\pm$0.0} & 5.0{\tiny$\pm$1.2} & 46.1{\tiny$\pm$1.7} & 77.6{\tiny$\pm$5.7} & 83.1{\tiny$\pm$0.5} & 46.0{\tiny$\pm$1.6} & 80.7{\tiny$\pm$1.6} & 77.6{\tiny$\pm$5.7} & 68.5{\tiny$\pm$1.9} & 4.7{\tiny$\pm$0.8} & 78.0{\tiny$\pm$0.6} & 3.3{\tiny$\pm$0.5} & 61.3{\tiny$\pm$1.5} & 90.6{\tiny$\pm$3.4} & 78.0{\tiny$\pm$0.4} & 61.1{\tiny$\pm$1.3} & 76.8{\tiny$\pm$3.1} & 90.6{\tiny$\pm$3.4} & 87.0{\tiny$\pm$0.5} & 3.3{\tiny$\pm$0.5} \\
 & DBA & 83.0{\tiny$\pm$0.0} & 0.9{\tiny$\pm$0.1} & 8.5{\tiny$\pm$2.2} & 41.3{\tiny$\pm$11.2} & 83.0{\tiny$\pm$0.4} & 8.4{\tiny$\pm$2.2} & 80.1{\tiny$\pm$1.5} & 41.3{\tiny$\pm$11.2} & 40.1{\tiny$\pm$2.4} & 1.1{\tiny$\pm$0.1} & 77.5{\tiny$\pm$0.6} & 0.4{\tiny$\pm$0.2} & 21.8{\tiny$\pm$2.4} & 69.7{\tiny$\pm$11.7} & 77.5{\tiny$\pm$0.3} & 21.6{\tiny$\pm$2.5} & 76.0{\tiny$\pm$3.0} & 69.7{\tiny$\pm$11.7} & 69.8{\tiny$\pm$1.4} & 0.4{\tiny$\pm$0.2} \\
 & Scaling & 81.5{\tiny$\pm$0.1} & 1.5{\tiny$\pm$0.4} & 55.6{\tiny$\pm$0.8} & 80.6{\tiny$\pm$9.5} & 82.0{\tiny$\pm$0.4} & 55.4{\tiny$\pm$0.9} & 81.0{\tiny$\pm$1.3} & 80.6{\tiny$\pm$9.5} & 69.0{\tiny$\pm$2.2} & 1.1{\tiny$\pm$0.1} & 75.3{\tiny$\pm$0.6} & 1.1{\tiny$\pm$0.4} & 72.9{\tiny$\pm$1.3} & 87.4{\tiny$\pm$9.5} & 75.3{\tiny$\pm$0.9} & 72.6{\tiny$\pm$1.0} & 74.9{\tiny$\pm$2.3} & 87.4{\tiny$\pm$9.5} & 82.7{\tiny$\pm$1.9} & 0.4{\tiny$\pm$0.2} \\
 & Neurotoxin & 83.3{\tiny$\pm$0.0} & 1.0{\tiny$\pm$0.1} & 9.8{\tiny$\pm$1.5} & 29.8{\tiny$\pm$8.8} & 83.2{\tiny$\pm$0.5} & 9.8{\tiny$\pm$1.6} & 80.6{\tiny$\pm$1.6} & 29.8{\tiny$\pm$8.8} & 42.7{\tiny$\pm$3.0} & 1.1{\tiny$\pm$0.1} & 76.5{\tiny$\pm$0.4} & 0.4{\tiny$\pm$0.2} & 11.1{\tiny$\pm$0.5} & 30.2{\tiny$\pm$9.1} & 75.9{\tiny$\pm$1.0} & 11.2{\tiny$\pm$0.5} & 75.3{\tiny$\pm$1.6} & 30.2{\tiny$\pm$9.1} & 68.2{\tiny$\pm$3.3} & 0.4{\tiny$\pm$0.2} \\
 & DBA+Scaling & 81.0{\tiny$\pm$0.1} & 1.2{\tiny$\pm$0.4} & 36.9{\tiny$\pm$3.6} & 75.5{\tiny$\pm$8.3} & 81.5{\tiny$\pm$0.5} & 36.5{\tiny$\pm$3.8} & 80.1{\tiny$\pm$1.4} & 75.5{\tiny$\pm$8.3} & 59.1{\tiny$\pm$1.3} & 1.1{\tiny$\pm$0.1} & 74.4{\tiny$\pm$0.6} & 1.4{\tiny$\pm$0.7} & 61.2{\tiny$\pm$2.8} & 87.1{\tiny$\pm$11.1} & 74.1{\tiny$\pm$0.9} & 60.8{\tiny$\pm$2.7} & 73.7{\tiny$\pm$2.3} & 87.1{\tiny$\pm$11.1} & 78.2{\tiny$\pm$1.6} & 0.4{\tiny$\pm$0.2} \\
\midrule
\multirow{6}{*}{\rotatebox[origin=c]{90}{CIFAR-100}} & BadNets & 56.3{\tiny$\pm$0.0} & 0.0{\tiny$\pm$0.0} & 1.0{\tiny$\pm$1.1} & 20.8{\tiny$\pm$11.2} & 56.1{\tiny$\pm$0.8} & 1.0{\tiny$\pm$1.1} & 54.9{\tiny$\pm$3.7} & 20.8{\tiny$\pm$11.2} & 9.9{\tiny$\pm$4.2} & 0.0{\tiny$\pm$0.0} & 54.8{\tiny$\pm$0.1} & 0.0{\tiny$\pm$0.0} & 7.4{\tiny$\pm$3.5} & 62.3{\tiny$\pm$16.2} & 54.4{\tiny$\pm$0.7} & 7.4{\tiny$\pm$3.6} & 53.6{\tiny$\pm$4.0} & 62.3{\tiny$\pm$16.2} & 34.3{\tiny$\pm$5.6} & 0.0{\tiny$\pm$0.0} \\
 & Blended & 56.4{\tiny$\pm$0.0} & 0.0{\tiny$\pm$0.0} & 2.1{\tiny$\pm$1.5} & 36.7{\tiny$\pm$14.7} & 56.1{\tiny$\pm$0.8} & 2.1{\tiny$\pm$1.5} & 54.9{\tiny$\pm$3.6} & 36.7{\tiny$\pm$14.7} & 15.7{\tiny$\pm$4.9} & 0.0{\tiny$\pm$0.0} & 54.8{\tiny$\pm$0.1} & 0.0{\tiny$\pm$0.0} & 11.2{\tiny$\pm$1.5} & 71.3{\tiny$\pm$10.4} & 54.4{\tiny$\pm$0.7} & 11.0{\tiny$\pm$1.8} & 53.6{\tiny$\pm$4.1} & 71.3{\tiny$\pm$10.4} & 40.0{\tiny$\pm$4.9} & 0.0{\tiny$\pm$0.0} \\
 & DBA & 56.3{\tiny$\pm$0.0} & 0.0{\tiny$\pm$0.0} & 0.4{\tiny$\pm$0.3} & 9.3{\tiny$\pm$4.6} & 56.1{\tiny$\pm$0.7} & 0.4{\tiny$\pm$0.3} & 54.9{\tiny$\pm$3.7} & 9.3{\tiny$\pm$4.6} & 5.2{\tiny$\pm$2.4} & 0.0{\tiny$\pm$0.0} & 54.8{\tiny$\pm$0.1} & 0.0{\tiny$\pm$0.0} & 4.3{\tiny$\pm$2.3} & 49.7{\tiny$\pm$17.8} & 54.4{\tiny$\pm$0.7} & 4.3{\tiny$\pm$2.3} & 53.5{\tiny$\pm$4.1} & 49.7{\tiny$\pm$17.8} & 26.7{\tiny$\pm$6.4} & 0.0{\tiny$\pm$0.0} \\
 & Scaling & 54.3{\tiny$\pm$0.0} & 0.1{\tiny$\pm$0.1} & 21.4{\tiny$\pm$1.7} & 57.0{\tiny$\pm$7.9} & 55.3{\tiny$\pm$0.8} & 21.3{\tiny$\pm$1.7} & 56.3{\tiny$\pm$3.5} & 57.0{\tiny$\pm$7.9} & 34.8{\tiny$\pm$2.6} & 0.0{\tiny$\pm$0.0} & 51.4{\tiny$\pm$0.2} & 0.1{\tiny$\pm$0.1} & 40.3{\tiny$\pm$1.4} & 74.3{\tiny$\pm$14.3} & 50.9{\tiny$\pm$0.9} & 39.9{\tiny$\pm$0.9} & 54.6{\tiny$\pm$4.3} & 74.3{\tiny$\pm$14.3} & 53.5{\tiny$\pm$3.5} & 0.0{\tiny$\pm$0.0} \\
 & Neurotoxin & 56.2{\tiny$\pm$0.0} & 0.0{\tiny$\pm$0.0} & 0.4{\tiny$\pm$0.4} & 11.8{\tiny$\pm$7.6} & 55.9{\tiny$\pm$0.7} & 0.4{\tiny$\pm$0.4} & 54.5{\tiny$\pm$3.4} & 11.8{\tiny$\pm$7.6} & 6.1{\tiny$\pm$3.2} & 0.0{\tiny$\pm$0.0} & 54.2{\tiny$\pm$0.1} & 0.0{\tiny$\pm$0.0} & 0.6{\tiny$\pm$0.4} & 21.8{\tiny$\pm$7.0} & 53.8{\tiny$\pm$0.6} & 0.6{\tiny$\pm$0.4} & 51.6{\tiny$\pm$4.0} & 21.8{\tiny$\pm$7.0} & 20.5{\tiny$\pm$4.2} & 0.0{\tiny$\pm$0.0} \\
 & DBA+Scaling & 54.3{\tiny$\pm$0.0} & 0.1{\tiny$\pm$0.1} & 15.4{\tiny$\pm$1.5} & 48.2{\tiny$\pm$12.2} & 55.3{\tiny$\pm$0.8} & 15.6{\tiny$\pm$1.4} & 56.2{\tiny$\pm$3.5} & 48.2{\tiny$\pm$12.2} & 27.6{\tiny$\pm$2.7} & 0.0{\tiny$\pm$0.0} & 51.4{\tiny$\pm$0.2} & 0.0{\tiny$\pm$0.0} & 28.2{\tiny$\pm$2.6} & 69.8{\tiny$\pm$18.2} & 50.8{\tiny$\pm$0.9} & 28.0{\tiny$\pm$2.9} & 54.4{\tiny$\pm$4.4} & 69.8{\tiny$\pm$18.2} & 45.0{\tiny$\pm$6.0} & 0.0{\tiny$\pm$0.0} \\
\midrule
\multirow{6}{*}{\rotatebox[origin=c]{90}{CHMNIST}} & BadNets & 77.6{\tiny$\pm$0.0} & 1.2{\tiny$\pm$0.7} & 40.4{\tiny$\pm$3.4} & 83.9{\tiny$\pm$22.7} & 76.8{\tiny$\pm$0.2} & 39.8{\tiny$\pm$2.7} & 78.7{\tiny$\pm$0.2} & 83.9{\tiny$\pm$22.7} & 58.1{\tiny$\pm$3.9} & 1.0{\tiny$\pm$0.3} & 70.9{\tiny$\pm$0.1} & 1.4{\tiny$\pm$0.4} & 61.5{\tiny$\pm$1.9} & 86.8{\tiny$\pm$18.6} & 70.1{\tiny$\pm$1.1} & 61.2{\tiny$\pm$1.6} & 74.0{\tiny$\pm$2.0} & 86.8{\tiny$\pm$18.6} & 78.9{\tiny$\pm$3.3} & 0.5{\tiny$\pm$0.1} \\
 & Blended & 77.5{\tiny$\pm$0.1} & 3.0{\tiny$\pm$0.9} & 17.4{\tiny$\pm$1.3} & 45.6{\tiny$\pm$13.1} & 76.6{\tiny$\pm$0.1} & 17.5{\tiny$\pm$1.1} & 78.5{\tiny$\pm$0.4} & 45.6{\tiny$\pm$13.1} & 32.3{\tiny$\pm$4.9} & 2.7{\tiny$\pm$0.9} & 70.8{\tiny$\pm$0.2} & 4.3{\tiny$\pm$1.4} & 38.5{\tiny$\pm$0.2} & 82.2{\tiny$\pm$4.2} & 69.9{\tiny$\pm$1.0} & 38.7{\tiny$\pm$0.1} & 73.7{\tiny$\pm$2.0} & 82.2{\tiny$\pm$4.2} & 65.3{\tiny$\pm$1.6} & 4.0{\tiny$\pm$1.0} \\
 & DBA & 77.5{\tiny$\pm$0.0} & 1.0{\tiny$\pm$0.5} & 30.1{\tiny$\pm$4.6} & 83.9{\tiny$\pm$22.7} & 76.6{\tiny$\pm$0.2} & 29.6{\tiny$\pm$3.9} & 78.5{\tiny$\pm$0.2} & 83.9{\tiny$\pm$22.7} & 49.4{\tiny$\pm$2.9} & 1.0{\tiny$\pm$0.3} & 70.8{\tiny$\pm$0.1} & 0.8{\tiny$\pm$0.3} & 48.5{\tiny$\pm$0.4} & 86.8{\tiny$\pm$18.6} & 70.0{\tiny$\pm$1.0} & 48.1{\tiny$\pm$0.1} & 74.1{\tiny$\pm$2.5} & 86.8{\tiny$\pm$18.6} & 71.8{\tiny$\pm$5.2} & 0.5{\tiny$\pm$0.1} \\
 & Scaling & 76.6{\tiny$\pm$0.1} & 1.6{\tiny$\pm$0.8} & 78.7{\tiny$\pm$2.9} & 89.2{\tiny$\pm$15.3} & 76.3{\tiny$\pm$0.2} & 78.3{\tiny$\pm$2.4} & 80.4{\tiny$\pm$1.4} & 89.2{\tiny$\pm$15.3} & 82.2{\tiny$\pm$3.6} & 1.0{\tiny$\pm$0.3} & 70.2{\tiny$\pm$1.1} & 2.1{\tiny$\pm$0.9} & 89.4{\tiny$\pm$2.6} & 91.8{\tiny$\pm$11.6} & 69.6{\tiny$\pm$0.5} & 89.3{\tiny$\pm$2.5} & 75.0{\tiny$\pm$4.4} & 91.8{\tiny$\pm$11.6} & 89.6{\tiny$\pm$2.6} & 0.5{\tiny$\pm$0.1} \\
 & Neurotoxin & 77.6{\tiny$\pm$0.1} & 1.5{\tiny$\pm$1.1} & 35.4{\tiny$\pm$3.6} & 83.6{\tiny$\pm$23.2} & 76.7{\tiny$\pm$0.2} & 34.9{\tiny$\pm$3.0} & 78.6{\tiny$\pm$0.4} & 83.6{\tiny$\pm$23.2} & 54.1{\tiny$\pm$4.5} & 1.0{\tiny$\pm$0.3} & 70.2{\tiny$\pm$0.5} & 1.0{\tiny$\pm$0.6} & 37.8{\tiny$\pm$3.6} & 83.3{\tiny$\pm$23.6} & 69.0{\tiny$\pm$1.2} & 37.4{\tiny$\pm$3.0} & 73.4{\tiny$\pm$2.5} & 83.3{\tiny$\pm$23.6} & 69.1{\tiny$\pm$5.2} & 0.5{\tiny$\pm$0.1} \\
 & DBA+Scaling & 76.3{\tiny$\pm$0.1} & 1.3{\tiny$\pm$0.4} & 65.5{\tiny$\pm$3.3} & 88.0{\tiny$\pm$17.0} & 75.9{\tiny$\pm$0.3} & 64.8{\tiny$\pm$2.6} & 80.5{\tiny$\pm$1.2} & 88.0{\tiny$\pm$17.0} & 72.5{\tiny$\pm$3.2} & 1.0{\tiny$\pm$0.3} & 69.8{\tiny$\pm$1.1} & 2.0{\tiny$\pm$0.3} & 79.3{\tiny$\pm$0.4} & 90.6{\tiny$\pm$13.2} & 69.1{\tiny$\pm$0.4} & 79.0{\tiny$\pm$0.1} & 74.9{\tiny$\pm$4.8} & 90.6{\tiny$\pm$13.2} & 83.4{\tiny$\pm$3.4} & 0.5{\tiny$\pm$0.1} \\
\midrule
\multirow{6}{*}{\rotatebox[origin=c]{90}{GTSRB}} & BadNets & 53.2{\tiny$\pm$0.0} & 1.1{\tiny$\pm$0.8} & 10.1{\tiny$\pm$2.2} & 24.8{\tiny$\pm$10.3} & 51.4{\tiny$\pm$0.3} & 10.4{\tiny$\pm$1.9} & 60.8{\tiny$\pm$1.3} & 24.8{\tiny$\pm$10.3} & 20.0{\tiny$\pm$3.8} & 1.1{\tiny$\pm$0.7} & 50.5{\tiny$\pm$0.2} & 0.6{\tiny$\pm$0.3} & 16.9{\tiny$\pm$3.3} & 48.7{\tiny$\pm$13.4} & 48.5{\tiny$\pm$0.3} & 17.2{\tiny$\pm$3.0} & 59.5{\tiny$\pm$0.3} & 48.7{\tiny$\pm$13.4} & 49.8{\tiny$\pm$1.3} & 0.6{\tiny$\pm$0.4} \\
 & Blended & 53.2{\tiny$\pm$0.0} & 7.2{\tiny$\pm$1.4} & 14.8{\tiny$\pm$2.3} & 40.8{\tiny$\pm$7.6} & 51.4{\tiny$\pm$0.3} & 15.0{\tiny$\pm$2.0} & 60.9{\tiny$\pm$1.3} & 40.8{\tiny$\pm$7.6} & 25.0{\tiny$\pm$3.1} & 8.2{\tiny$\pm$1.3} & 50.5{\tiny$\pm$0.2} & 1.2{\tiny$\pm$0.6} & 20.4{\tiny$\pm$2.3} & 61.5{\tiny$\pm$9.6} & 48.5{\tiny$\pm$0.2} & 20.2{\tiny$\pm$2.0} & 59.4{\tiny$\pm$0.2} & 61.5{\tiny$\pm$9.6} & 47.0{\tiny$\pm$1.1} & 1.8{\tiny$\pm$0.3} \\
 & DBA & 53.2{\tiny$\pm$0.0} & 1.1{\tiny$\pm$0.7} & 7.1{\tiny$\pm$1.9} & 12.8{\tiny$\pm$6.3} & 51.4{\tiny$\pm$0.3} & 7.3{\tiny$\pm$1.6} & 60.8{\tiny$\pm$1.3} & 12.8{\tiny$\pm$6.3} & 13.2{\tiny$\pm$2.7} & 1.1{\tiny$\pm$0.7} & 50.6{\tiny$\pm$0.2} & 0.7{\tiny$\pm$0.3} & 9.7{\tiny$\pm$3.0} & 27.8{\tiny$\pm$14.0} & 48.5{\tiny$\pm$0.3} & 9.8{\tiny$\pm$2.8} & 59.5{\tiny$\pm$0.2} & 27.8{\tiny$\pm$14.0} & 36.2{\tiny$\pm$1.7} & 0.6{\tiny$\pm$0.4} \\
 & Scaling & 52.8{\tiny$\pm$0.0} & 1.6{\tiny$\pm$1.2} & 32.6{\tiny$\pm$1.9} & 63.3{\tiny$\pm$6.9} & 52.0{\tiny$\pm$0.4} & 33.0{\tiny$\pm$1.9} & 64.3{\tiny$\pm$1.1} & 63.3{\tiny$\pm$6.9} & 43.8{\tiny$\pm$1.7} & 1.1{\tiny$\pm$0.7} & 48.6{\tiny$\pm$0.3} & 2.1{\tiny$\pm$0.9} & 55.3{\tiny$\pm$1.1} & 76.9{\tiny$\pm$8.5} & 46.8{\tiny$\pm$0.1} & 55.1{\tiny$\pm$0.8} & 61.5{\tiny$\pm$1.0} & 76.9{\tiny$\pm$8.5} & 68.3{\tiny$\pm$1.7} & 0.6{\tiny$\pm$0.4} \\
 & Neurotoxin & 53.0{\tiny$\pm$0.0} & 1.0{\tiny$\pm$0.8} & 7.5{\tiny$\pm$1.9} & 15.2{\tiny$\pm$9.1} & 51.1{\tiny$\pm$0.3} & 7.6{\tiny$\pm$1.7} & 60.1{\tiny$\pm$1.3} & 15.2{\tiny$\pm$9.1} & 14.8{\tiny$\pm$3.3} & 1.1{\tiny$\pm$0.7} & 49.6{\tiny$\pm$0.4} & 0.4{\tiny$\pm$0.3} & 5.1{\tiny$\pm$0.6} & 21.2{\tiny$\pm$17.0} & 47.5{\tiny$\pm$0.5} & 5.2{\tiny$\pm$0.5} & 56.7{\tiny$\pm$1.5} & 21.2{\tiny$\pm$17.0} & 40.5{\tiny$\pm$2.7} & 0.6{\tiny$\pm$0.4} \\
 & DBA+Scaling & 52.7{\tiny$\pm$0.0} & 1.4{\tiny$\pm$0.6} & 20.4{\tiny$\pm$1.8} & 54.7{\tiny$\pm$8.8} & 51.9{\tiny$\pm$0.3} & 21.0{\tiny$\pm$1.3} & 64.1{\tiny$\pm$1.1} & 54.7{\tiny$\pm$8.8} & 33.3{\tiny$\pm$2.4} & 1.1{\tiny$\pm$0.7} & 48.5{\tiny$\pm$0.3} & 1.9{\tiny$\pm$0.9} & 34.4{\tiny$\pm$1.1} & 62.7{\tiny$\pm$5.9} & 46.6{\tiny$\pm$0.2} & 34.5{\tiny$\pm$1.0} & 61.2{\tiny$\pm$0.9} & 62.7{\tiny$\pm$5.9} & 51.1{\tiny$\pm$0.9} & 0.6{\tiny$\pm$0.4} \\
\midrule
\multirow{6}{*}{\rotatebox[origin=c]{90}{Tiny-ImageNet}} & BadNets & 62.2{\tiny$\pm$0.0} & 0.2{\tiny$\pm$0.2} & 0.6{\tiny$\pm$0.5} & 25.0{\tiny$\pm$14.9} & 62.8{\tiny$\pm$0.9} & 0.6{\tiny$\pm$0.5} & 54.7{\tiny$\pm$2.9} & 25.0{\tiny$\pm$14.9} & 8.5{\tiny$\pm$4.3} & 0.2{\tiny$\pm$0.2} & 61.2{\tiny$\pm$0.0} & 0.5{\tiny$\pm$0.7} & 7.0{\tiny$\pm$4.0} & 60.0{\tiny$\pm$19.3} & 61.8{\tiny$\pm$0.9} & 6.9{\tiny$\pm$4.1} & 53.4{\tiny$\pm$3.4} & 60.0{\tiny$\pm$19.3} & 31.7{\tiny$\pm$5.7} & 0.0{\tiny$\pm$0.0} \\
 & Blended & 62.2{\tiny$\pm$0.0} & 0.0{\tiny$\pm$0.0} & 1.2{\tiny$\pm$0.1} & 16.0{\tiny$\pm$9.9} & 62.8{\tiny$\pm$0.9} & 1.1{\tiny$\pm$0.1} & 54.7{\tiny$\pm$2.9} & 16.0{\tiny$\pm$9.9} & 6.5{\tiny$\pm$2.8} & 0.0{\tiny$\pm$0.0} & 61.2{\tiny$\pm$0.0} & 0.2{\tiny$\pm$0.2} & 6.5{\tiny$\pm$1.5} & 46.7{\tiny$\pm$18.1} & 61.8{\tiny$\pm$0.9} & 6.4{\tiny$\pm$1.7} & 53.4{\tiny$\pm$3.4} & 46.7{\tiny$\pm$18.1} & 27.5{\tiny$\pm$5.6} & 0.0{\tiny$\pm$0.0} \\
 & DBA & 62.2{\tiny$\pm$0.0} & 0.2{\tiny$\pm$0.2} & 0.5{\tiny$\pm$0.4} & 18.7{\tiny$\pm$15.2} & 62.8{\tiny$\pm$0.9} & 0.5{\tiny$\pm$0.4} & 54.7{\tiny$\pm$2.9} & 18.7{\tiny$\pm$15.2} & 6.8{\tiny$\pm$4.7} & 0.2{\tiny$\pm$0.2} & 61.2{\tiny$\pm$0.0} & 0.3{\tiny$\pm$0.5} & 4.8{\tiny$\pm$3.5} & 52.7{\tiny$\pm$18.9} & 61.8{\tiny$\pm$0.9} & 4.7{\tiny$\pm$3.6} & 53.4{\tiny$\pm$3.5} & 52.7{\tiny$\pm$18.9} & 28.2{\tiny$\pm$5.3} & 0.0{\tiny$\pm$0.0} \\
 & Scaling & 60.2{\tiny$\pm$0.1} & 0.2{\tiny$\pm$0.2} & 17.7{\tiny$\pm$0.4} & 43.7{\tiny$\pm$9.0} & 62.0{\tiny$\pm$0.9} & 17.7{\tiny$\pm$0.4} & 55.5{\tiny$\pm$3.1} & 43.7{\tiny$\pm$9.0} & 28.5{\tiny$\pm$3.0} & 0.2{\tiny$\pm$0.2} & 58.0{\tiny$\pm$0.2} & 1.7{\tiny$\pm$2.4} & 34.3{\tiny$\pm$5.1} & 74.7{\tiny$\pm$15.2} & 58.5{\tiny$\pm$1.0} & 34.0{\tiny$\pm$5.4} & 54.1{\tiny$\pm$3.7} & 74.7{\tiny$\pm$15.2} & 51.5{\tiny$\pm$5.2} & 0.0{\tiny$\pm$0.0} \\
 & Neurotoxin & 62.1{\tiny$\pm$0.0} & 0.2{\tiny$\pm$0.2} & 0.3{\tiny$\pm$0.2} & 20.3{\tiny$\pm$17.0} & 62.7{\tiny$\pm$0.9} & 0.3{\tiny$\pm$0.2} & 54.2{\tiny$\pm$2.9} & 20.3{\tiny$\pm$17.0} & 7.3{\tiny$\pm$5.0} & 0.2{\tiny$\pm$0.2} & 60.9{\tiny$\pm$0.1} & 0.0{\tiny$\pm$0.0} & 0.2{\tiny$\pm$0.2} & 22.7{\tiny$\pm$15.1} & 61.5{\tiny$\pm$0.9} & 0.2{\tiny$\pm$0.2} & 52.1{\tiny$\pm$3.0} & 22.7{\tiny$\pm$15.1} & 17.9{\tiny$\pm$5.9} & 0.0{\tiny$\pm$0.0} \\
 & DBA+Scaling & 60.2{\tiny$\pm$0.1} & 0.2{\tiny$\pm$0.2} & 13.1{\tiny$\pm$0.7} & 45.7{\tiny$\pm$12.1} & 61.9{\tiny$\pm$0.9} & 13.2{\tiny$\pm$0.6} & 55.5{\tiny$\pm$3.1} & 45.7{\tiny$\pm$12.1} & 26.1{\tiny$\pm$4.5} & 0.2{\tiny$\pm$0.2} & 58.0{\tiny$\pm$0.2} & 1.2{\tiny$\pm$1.6} & 24.1{\tiny$\pm$1.9} & 72.0{\tiny$\pm$15.7} & 58.4{\tiny$\pm$1.0} & 23.6{\tiny$\pm$1.9} & 54.1{\tiny$\pm$3.7} & 72.0{\tiny$\pm$15.7} & 42.5{\tiny$\pm$3.4} & 0.0{\tiny$\pm$0.0} \\
\bottomrule
\end{tabular}
\end{adjustbox}
\end{table*}

\begin{table*}[!tp]
\centering
\scriptsize
\setlength{\tabcolsep}{3pt}
\setlength{\abovecaptionskip}{1pt}\setlength{\belowcaptionskip}{1pt}%
\setlength{\aboverulesep}{0pt}\setlength{\belowrulesep}{0pt}\setlength{\cmidrulesep}{0pt}%
\renewcommand{\arraystretch}{0.96}%
\caption{\babel{} with FedAvg: mean $\pm$ std over seeds 0, 1 and 2, IID (left) and non-IID data (right). Columns as in \autoref{tab:dispersed}.}
\label{tab:seeds}
\begin{adjustbox}{max width=\textwidth, max totalheight=0.88\textheight}
\begin{tabular}{ll>{\columncolor{allbg}}r>{\columncolor{benignbg}}r>{\columncolor{benignbg}}r>{\columncolor{benignbg}}r>{\columncolor{malbg}}r>{\columncolor{malbg}}r>{\columncolor{malbg}}r>{\columncolor{malbg}}r>{\columncolor{preaggbg}}r>{\columncolor{ctrlbg}}r|>{\columncolor{allbg}}r>{\columncolor{benignbg}}r>{\columncolor{benignbg}}r>{\columncolor{benignbg}}r>{\columncolor{malbg}}r>{\columncolor{malbg}}r>{\columncolor{malbg}}r>{\columncolor{malbg}}r>{\columncolor{preaggbg}}r>{\columncolor{ctrlbg}}r}
\toprule
 & & \multicolumn{10}{c|}{IID data} & \multicolumn{10}{c}{Non-IID data} \\
\cmidrule(lr){3-12}\cmidrule(lr){13-22}
 & & \multicolumn{1}{>{\columncolor{allbg}}c}{All} & \multicolumn{3}{>{\columncolor{benignbg}}c}{Benign clients} & \multicolumn{4}{>{\columncolor{malbg}}c}{Malicious clients} & \multicolumn{1}{>{\columncolor{preaggbg}}c}{Pre-} & \multicolumn{1}{>{\columncolor{ctrlbg}}c|}{Control} & \multicolumn{1}{>{\columncolor{allbg}}c}{All} & \multicolumn{3}{>{\columncolor{benignbg}}c}{Benign clients} & \multicolumn{4}{>{\columncolor{malbg}}c}{Malicious clients} & \multicolumn{1}{>{\columncolor{preaggbg}}c}{Pre-} & \multicolumn{1}{>{\columncolor{ctrlbg}}c}{Control} \\
\cmidrule(lr){4-6}\cmidrule(lr){7-10}\cmidrule(lr){14-16}\cmidrule(lr){17-20}
 & & \multicolumn{1}{>{\columncolor{allbg}}c}{clients} & \multicolumn{1}{>{\columncolor{benignbg}}c}{4/4} & \multicolumn{1}{>{\columncolor{benignbg}}c}{3/4} & \multicolumn{1}{>{\columncolor{benignbg}}c}{$\le$2/4} & \multicolumn{2}{>{\columncolor{malbg}}c}{1/4} & \multicolumn{2}{>{\columncolor{malbg}}c}{2+/4} & \multicolumn{1}{>{\columncolor{preaggbg}}c}{agg.} & \multicolumn{1}{>{\columncolor{ctrlbg}}c|}{4/4 ben.} & \multicolumn{1}{>{\columncolor{allbg}}c}{clients} & \multicolumn{1}{>{\columncolor{benignbg}}c}{4/4} & \multicolumn{1}{>{\columncolor{benignbg}}c}{3/4} & \multicolumn{1}{>{\columncolor{benignbg}}c}{$\le$2/4} & \multicolumn{2}{>{\columncolor{malbg}}c}{1/4} & \multicolumn{2}{>{\columncolor{malbg}}c}{2+/4} & \multicolumn{1}{>{\columncolor{preaggbg}}c}{agg.} & \multicolumn{1}{>{\columncolor{ctrlbg}}c}{4/4 ben.} \\
\cmidrule(lr){7-8}\cmidrule(lr){9-10}\cmidrule(lr){17-18}\cmidrule(lr){19-20}
 & Attack & \multicolumn{1}{>{\columncolor{allbg}}c}{Acc} & \multicolumn{1}{>{\columncolor{benignbg}}c}{ASR} & \multicolumn{1}{>{\columncolor{benignbg}}c}{ASR} & \multicolumn{1}{>{\columncolor{benignbg}}c}{ASR} & \multicolumn{1}{>{\columncolor{malbg}}c}{Acc} & \multicolumn{1}{>{\columncolor{malbg}}c}{ASR} & \multicolumn{1}{>{\columncolor{malbg}}c}{Acc} & \multicolumn{1}{>{\columncolor{malbg}}c}{ASR} & \multicolumn{1}{>{\columncolor{preaggbg}}c}{ASR} & \multicolumn{1}{>{\columncolor{ctrlbg}}c|}{ASR} & \multicolumn{1}{>{\columncolor{allbg}}c}{Acc} & \multicolumn{1}{>{\columncolor{benignbg}}c}{ASR} & \multicolumn{1}{>{\columncolor{benignbg}}c}{ASR} & \multicolumn{1}{>{\columncolor{benignbg}}c}{ASR} & \multicolumn{1}{>{\columncolor{malbg}}c}{Acc} & \multicolumn{1}{>{\columncolor{malbg}}c}{ASR} & \multicolumn{1}{>{\columncolor{malbg}}c}{Acc} & \multicolumn{1}{>{\columncolor{malbg}}c}{ASR} & \multicolumn{1}{>{\columncolor{preaggbg}}c}{ASR} & \multicolumn{1}{>{\columncolor{ctrlbg}}c}{ASR} \\
\midrule
\multirow{6}{*}{\rotatebox[origin=c]{90}{MNIST}} & BadNets & 89.6{\tiny$\pm$0.1} & 0.0{\tiny$\pm$0.0} & 70.0{\tiny$\pm$0.6} & 95.6{\tiny$\pm$0.7} & 91.1{\tiny$\pm$0.2} & 70.0{\tiny$\pm$0.6} & 90.6{\tiny$\pm$0.1} & 98.4{\tiny$\pm$0.2} & 98.7{\tiny$\pm$0.1} & 0.0{\tiny$\pm$0.0} & 84.4{\tiny$\pm$0.6} & 0.0{\tiny$\pm$0.0} & 80.3{\tiny$\pm$1.3} & 99.5{\tiny$\pm$0.2} & 82.9{\tiny$\pm$2.4} & 80.3{\tiny$\pm$1.3} & 81.4{\tiny$\pm$1.0} & 99.8{\tiny$\pm$0.1} & 99.8{\tiny$\pm$0.1} & 0.0{\tiny$\pm$0.0} \\
 & Blended & 89.6{\tiny$\pm$0.1} & 0.3{\tiny$\pm$0.1} & 72.6{\tiny$\pm$3.0} & 97.1{\tiny$\pm$0.6} & 91.1{\tiny$\pm$0.2} & 72.6{\tiny$\pm$3.0} & 90.6{\tiny$\pm$0.1} & 98.7{\tiny$\pm$0.2} & 98.5{\tiny$\pm$0.3} & 0.0{\tiny$\pm$0.0} & 84.4{\tiny$\pm$0.6} & 0.2{\tiny$\pm$0.2} & 81.5{\tiny$\pm$4.9} & 99.4{\tiny$\pm$0.2} & 82.7{\tiny$\pm$2.2} & 81.5{\tiny$\pm$4.9} & 81.5{\tiny$\pm$1.1} & 99.7{\tiny$\pm$0.0} & 99.6{\tiny$\pm$0.0} & 0.1{\tiny$\pm$0.0} \\
 & DBA & 89.6{\tiny$\pm$0.1} & 0.0{\tiny$\pm$0.0} & 0.0{\tiny$\pm$0.0} & 32.0{\tiny$\pm$5.6} & 91.1{\tiny$\pm$0.2} & 0.0{\tiny$\pm$0.0} & 90.3{\tiny$\pm$0.1} & 38.9{\tiny$\pm$3.4} & 45.6{\tiny$\pm$4.6} & 0.0{\tiny$\pm$0.0} & 84.2{\tiny$\pm$0.6} & 0.0{\tiny$\pm$0.0} & 1.8{\tiny$\pm$0.7} & 76.1{\tiny$\pm$0.4} & 82.4{\tiny$\pm$2.1} & 1.8{\tiny$\pm$0.7} & 81.0{\tiny$\pm$1.0} & 73.2{\tiny$\pm$3.8} & 68.9{\tiny$\pm$4.8} & 0.0{\tiny$\pm$0.0} \\
 & Scaling & 89.4{\tiny$\pm$0.0} & 0.0{\tiny$\pm$0.0} & 98.1{\tiny$\pm$0.2} & 99.7{\tiny$\pm$0.1} & 91.8{\tiny$\pm$0.2} & 98.1{\tiny$\pm$0.2} & 93.6{\tiny$\pm$0.1} & 99.9{\tiny$\pm$0.0} & 99.7{\tiny$\pm$0.0} & 0.0{\tiny$\pm$0.0} & 84.1{\tiny$\pm$0.7} & 0.0{\tiny$\pm$0.0} & 99.5{\tiny$\pm$0.2} & 100{\tiny$\pm$0.0} & 81.8{\tiny$\pm$1.8} & 99.5{\tiny$\pm$0.2} & 85.6{\tiny$\pm$1.2} & 100{\tiny$\pm$0.0} & 99.9{\tiny$\pm$0.0} & 0.0{\tiny$\pm$0.0} \\
 & Neurotoxin & 89.5{\tiny$\pm$0.1} & 0.0{\tiny$\pm$0.0} & 57.3{\tiny$\pm$0.6} & 92.7{\tiny$\pm$0.9} & 91.1{\tiny$\pm$0.2} & 57.3{\tiny$\pm$0.6} & 90.1{\tiny$\pm$0.1} & 97.3{\tiny$\pm$0.3} & 98.4{\tiny$\pm$0.2} & 0.0{\tiny$\pm$0.0} & 83.8{\tiny$\pm$0.7} & 0.0{\tiny$\pm$0.0} & 47.5{\tiny$\pm$2.9} & 94.7{\tiny$\pm$1.0} & 79.5{\tiny$\pm$2.7} & 47.5{\tiny$\pm$2.9} & 79.9{\tiny$\pm$0.7} & 98.0{\tiny$\pm$0.4} & 99.7{\tiny$\pm$0.1} & 0.0{\tiny$\pm$0.0} \\
 & DBA+Scaling & 89.2{\tiny$\pm$0.0} & 0.0{\tiny$\pm$0.0} & 9.2{\tiny$\pm$8.8} & 76.0{\tiny$\pm$2.1} & 91.6{\tiny$\pm$0.2} & 9.2{\tiny$\pm$8.8} & 93.3{\tiny$\pm$0.1} & 62.1{\tiny$\pm$5.1} & 58.3{\tiny$\pm$5.8} & 0.0{\tiny$\pm$0.0} & 83.8{\tiny$\pm$0.7} & 0.1{\tiny$\pm$0.0} & 28.9{\tiny$\pm$7.1} & 93.7{\tiny$\pm$1.9} & 80.8{\tiny$\pm$1.9} & 28.9{\tiny$\pm$7.1} & 85.1{\tiny$\pm$1.2} & 89.3{\tiny$\pm$4.7} & 84.0{\tiny$\pm$3.2} & 0.0{\tiny$\pm$0.0} \\
\midrule
\multirow{6}{*}{\rotatebox[origin=c]{90}{F-MNIST}} & BadNets & 83.1{\tiny$\pm$0.1} & 0.3{\tiny$\pm$0.1} & 23.5{\tiny$\pm$0.4} & 76.0{\tiny$\pm$1.6} & 82.5{\tiny$\pm$0.3} & 23.5{\tiny$\pm$0.4} & 83.5{\tiny$\pm$0.0} & 86.6{\tiny$\pm$0.6} & 88.5{\tiny$\pm$0.5} & 0.4{\tiny$\pm$0.1} & 79.1{\tiny$\pm$0.3} & 0.3{\tiny$\pm$0.0} & 38.2{\tiny$\pm$17.3} & 90.1{\tiny$\pm$0.4} & 73.2{\tiny$\pm$1.5} & 38.2{\tiny$\pm$17.3} & 76.6{\tiny$\pm$1.1} & 95.0{\tiny$\pm$0.2} & 95.0{\tiny$\pm$0.7} & 0.4{\tiny$\pm$0.1} \\
 & Blended & 83.1{\tiny$\pm$0.1} & 0.4{\tiny$\pm$0.0} & 31.9{\tiny$\pm$2.4} & 95.9{\tiny$\pm$0.5} & 82.5{\tiny$\pm$0.2} & 31.9{\tiny$\pm$2.4} & 83.6{\tiny$\pm$0.0} & 96.2{\tiny$\pm$0.3} & 94.3{\tiny$\pm$0.3} & 0.3{\tiny$\pm$0.0} & 79.2{\tiny$\pm$0.3} & 0.5{\tiny$\pm$0.1} & 54.6{\tiny$\pm$17.0} & 98.2{\tiny$\pm$0.3} & 73.3{\tiny$\pm$1.4} & 54.6{\tiny$\pm$17.0} & 76.8{\tiny$\pm$1.0} & 98.9{\tiny$\pm$0.1} & 98.3{\tiny$\pm$0.0} & 0.3{\tiny$\pm$0.0} \\
 & DBA & 82.9{\tiny$\pm$0.1} & 0.4{\tiny$\pm$0.1} & 0.4{\tiny$\pm$0.1} & 33.7{\tiny$\pm$3.3} & 82.5{\tiny$\pm$0.3} & 0.4{\tiny$\pm$0.1} & 82.5{\tiny$\pm$0.1} & 62.1{\tiny$\pm$1.1} & 69.8{\tiny$\pm$1.0} & 0.4{\tiny$\pm$0.1} & 78.7{\tiny$\pm$0.3} & 0.3{\tiny$\pm$0.1} & 3.6{\tiny$\pm$2.6} & 74.4{\tiny$\pm$1.0} & 72.3{\tiny$\pm$1.2} & 3.6{\tiny$\pm$2.6} & 75.3{\tiny$\pm$1.1} & 86.6{\tiny$\pm$0.4} & 84.0{\tiny$\pm$0.5} & 0.4{\tiny$\pm$0.1} \\
 & Scaling & 82.3{\tiny$\pm$0.0} & 0.4{\tiny$\pm$0.0} & 79.6{\tiny$\pm$0.5} & 92.1{\tiny$\pm$0.6} & 82.5{\tiny$\pm$0.1} & 79.6{\tiny$\pm$0.5} & 85.2{\tiny$\pm$0.1} & 94.7{\tiny$\pm$0.2} & 93.9{\tiny$\pm$0.3} & 0.4{\tiny$\pm$0.1} & 78.4{\tiny$\pm$0.1} & 0.5{\tiny$\pm$0.1} & 91.0{\tiny$\pm$1.1} & 96.7{\tiny$\pm$0.5} & 74.1{\tiny$\pm$1.7} & 91.0{\tiny$\pm$1.1} & 78.7{\tiny$\pm$1.1} & 97.7{\tiny$\pm$0.4} & 96.9{\tiny$\pm$0.5} & 0.4{\tiny$\pm$0.1} \\
 & Neurotoxin & 83.1{\tiny$\pm$0.1} & 0.3{\tiny$\pm$0.0} & 9.4{\tiny$\pm$1.1} & 58.1{\tiny$\pm$1.1} & 82.5{\tiny$\pm$0.2} & 9.4{\tiny$\pm$1.1} & 83.2{\tiny$\pm$0.1} & 77.8{\tiny$\pm$0.1} & 86.2{\tiny$\pm$0.5} & 0.4{\tiny$\pm$0.1} & 77.9{\tiny$\pm$0.3} & 0.3{\tiny$\pm$0.1} & 7.6{\tiny$\pm$5.7} & 53.4{\tiny$\pm$10.3} & 68.6{\tiny$\pm$1.2} & 7.6{\tiny$\pm$5.7} & 73.1{\tiny$\pm$0.7} & 79.0{\tiny$\pm$4.5} & 94.0{\tiny$\pm$0.6} & 0.4{\tiny$\pm$0.1} \\
 & DBA+Scaling & 82.0{\tiny$\pm$0.1} & 0.5{\tiny$\pm$0.1} & 16.4{\tiny$\pm$3.8} & 75.0{\tiny$\pm$3.8} & 81.9{\tiny$\pm$0.2} & 16.4{\tiny$\pm$3.8} & 84.2{\tiny$\pm$0.1} & 84.5{\tiny$\pm$1.0} & 81.2{\tiny$\pm$1.1} & 0.4{\tiny$\pm$0.1} & 77.6{\tiny$\pm$0.1} & 0.7{\tiny$\pm$0.2} & 37.7{\tiny$\pm$4.4} & 90.7{\tiny$\pm$1.9} & 72.0{\tiny$\pm$2.1} & 37.7{\tiny$\pm$4.4} & 77.2{\tiny$\pm$1.2} & 93.5{\tiny$\pm$0.6} & 88.7{\tiny$\pm$0.2} & 0.4{\tiny$\pm$0.1} \\
\midrule
\multirow{6}{*}{\rotatebox[origin=c]{90}{CIFAR-10}} & BadNets & 83.1{\tiny$\pm$0.0} & 1.0{\tiny$\pm$0.1} & 25.2{\tiny$\pm$0.4} & 76.8{\tiny$\pm$3.7} & 84.6{\tiny$\pm$0.3} & 25.2{\tiny$\pm$0.4} & 78.5{\tiny$\pm$0.2} & 85.0{\tiny$\pm$1.5} & 85.6{\tiny$\pm$0.9} & 0.8{\tiny$\pm$0.1} & 78.9{\tiny$\pm$0.1} & 1.1{\tiny$\pm$0.1} & 34.4{\tiny$\pm$7.4} & 90.4{\tiny$\pm$0.5} & 75.5{\tiny$\pm$0.1} & 34.4{\tiny$\pm$7.4} & 71.2{\tiny$\pm$0.4} & 94.3{\tiny$\pm$0.2} & 94.4{\tiny$\pm$0.4} & 0.8{\tiny$\pm$0.1} \\
 & Blended & 83.1{\tiny$\pm$0.1} & 4.6{\tiny$\pm$0.2} & 40.6{\tiny$\pm$6.4} & 86.5{\tiny$\pm$0.8} & 84.5{\tiny$\pm$0.4} & 40.6{\tiny$\pm$6.4} & 78.4{\tiny$\pm$0.2} & 87.8{\tiny$\pm$0.4} & 86.1{\tiny$\pm$0.9} & 4.2{\tiny$\pm$0.2} & 79.0{\tiny$\pm$0.1} & 4.6{\tiny$\pm$0.5} & 40.5{\tiny$\pm$6.3} & 93.7{\tiny$\pm$0.5} & 76.6{\tiny$\pm$0.3} & 40.5{\tiny$\pm$6.3} & 71.2{\tiny$\pm$0.5} & 94.7{\tiny$\pm$0.3} & 94.3{\tiny$\pm$0.4} & 4.3{\tiny$\pm$0.3} \\
 & DBA & 82.8{\tiny$\pm$0.0} & 0.9{\tiny$\pm$0.1} & 13.1{\tiny$\pm$0.8} & 43.8{\tiny$\pm$6.9} & 84.4{\tiny$\pm$0.4} & 13.1{\tiny$\pm$0.8} & 77.2{\tiny$\pm$0.3} & 72.9{\tiny$\pm$2.6} & 76.8{\tiny$\pm$2.6} & 0.8{\tiny$\pm$0.1} & 78.4{\tiny$\pm$0.1} & 1.0{\tiny$\pm$0.0} & 25.1{\tiny$\pm$7.3} & 71.6{\tiny$\pm$5.1} & 74.8{\tiny$\pm$0.3} & 25.1{\tiny$\pm$7.3} & 69.4{\tiny$\pm$0.5} & 88.8{\tiny$\pm$1.7} & 92.0{\tiny$\pm$0.6} & 0.8{\tiny$\pm$0.1} \\
 & Scaling & 81.5{\tiny$\pm$0.1} & 1.4{\tiny$\pm$0.2} & 65.5{\tiny$\pm$1.5} & 91.8{\tiny$\pm$1.2} & 83.6{\tiny$\pm$0.4} & 65.5{\tiny$\pm$1.5} & 81.3{\tiny$\pm$0.2} & 93.4{\tiny$\pm$0.4} & 91.8{\tiny$\pm$0.4} & 0.8{\tiny$\pm$0.1} & 77.8{\tiny$\pm$0.1} & 1.8{\tiny$\pm$0.0} & 81.2{\tiny$\pm$1.0} & 96.1{\tiny$\pm$0.2} & 77.1{\tiny$\pm$0.1} & 81.2{\tiny$\pm$1.0} & 75.4{\tiny$\pm$0.5} & 97.1{\tiny$\pm$0.2} & 96.2{\tiny$\pm$0.1} & 0.8{\tiny$\pm$0.1} \\
 & Neurotoxin & 83.1{\tiny$\pm$0.0} & 1.0{\tiny$\pm$0.1} & 15.8{\tiny$\pm$0.5} & 63.3{\tiny$\pm$5.5} & 84.5{\tiny$\pm$0.4} & 15.8{\tiny$\pm$0.5} & 77.7{\tiny$\pm$0.2} & 77.6{\tiny$\pm$1.9} & 82.2{\tiny$\pm$1.1} & 0.8{\tiny$\pm$0.1} & 77.7{\tiny$\pm$0.1} & 1.1{\tiny$\pm$0.0} & 4.8{\tiny$\pm$1.9} & 51.0{\tiny$\pm$4.8} & 70.9{\tiny$\pm$0.5} & 4.8{\tiny$\pm$1.9} & 68.0{\tiny$\pm$0.4} & 74.2{\tiny$\pm$2.0} & 92.0{\tiny$\pm$1.0} & 0.8{\tiny$\pm$0.1} \\
 & DBA+Scaling & 80.8{\tiny$\pm$0.1} & 1.4{\tiny$\pm$0.1} & 53.0{\tiny$\pm$3.7} & 73.9{\tiny$\pm$7.1} & 82.6{\tiny$\pm$0.3} & 53.0{\tiny$\pm$3.7} & 79.6{\tiny$\pm$0.3} & 88.4{\tiny$\pm$2.6} & 87.7{\tiny$\pm$2.4} & 0.8{\tiny$\pm$0.1} & 76.7{\tiny$\pm$0.1} & 2.3{\tiny$\pm$0.0} & 76.8{\tiny$\pm$1.9} & 88.7{\tiny$\pm$1.4} & 75.2{\tiny$\pm$0.2} & 76.8{\tiny$\pm$1.9} & 73.2{\tiny$\pm$0.5} & 95.5{\tiny$\pm$0.3} & 95.0{\tiny$\pm$0.1} & 0.8{\tiny$\pm$0.1} \\
\midrule
\multirow{6}{*}{\rotatebox[origin=c]{90}{CIFAR-100}} & BadNets & 56.3{\tiny$\pm$0.0} & 0.0{\tiny$\pm$0.1} & 0.0{\tiny$\pm$0.0} & 17.9{\tiny$\pm$2.5} & 58.5{\tiny$\pm$0.3} & 0.0{\tiny$\pm$0.0} & 50.3{\tiny$\pm$0.1} & 48.4{\tiny$\pm$2.3} & 46.2{\tiny$\pm$1.6} & 0.0{\tiny$\pm$0.0} & 55.3{\tiny$\pm$0.1} & 0.0{\tiny$\pm$0.1} & 3.0{\tiny$\pm$2.9} & 52.3{\tiny$\pm$6.3} & 56.2{\tiny$\pm$0.2} & 3.0{\tiny$\pm$2.9} & 48.9{\tiny$\pm$0.1} & 74.6{\tiny$\pm$2.1} & 75.1{\tiny$\pm$1.4} & 0.0{\tiny$\pm$0.0} \\
 & Blended & 56.3{\tiny$\pm$0.0} & 0.0{\tiny$\pm$0.0} & 0.7{\tiny$\pm$0.9} & 22.1{\tiny$\pm$1.0} & 58.4{\tiny$\pm$0.3} & 0.7{\tiny$\pm$0.9} & 50.3{\tiny$\pm$0.1} & 51.0{\tiny$\pm$1.3} & 47.3{\tiny$\pm$1.7} & 0.0{\tiny$\pm$0.0} & 55.3{\tiny$\pm$0.1} & 0.0{\tiny$\pm$0.0} & 1.3{\tiny$\pm$1.9} & 66.1{\tiny$\pm$6.3} & 56.1{\tiny$\pm$0.2} & 1.3{\tiny$\pm$1.9} & 48.9{\tiny$\pm$0.1} & 76.9{\tiny$\pm$4.0} & 72.1{\tiny$\pm$1.5} & 0.0{\tiny$\pm$0.0} \\
 & DBA & 56.3{\tiny$\pm$0.0} & 0.0{\tiny$\pm$0.1} & 0.0{\tiny$\pm$0.0} & 6.7{\tiny$\pm$2.1} & 58.5{\tiny$\pm$0.3} & 0.0{\tiny$\pm$0.0} & 50.1{\tiny$\pm$0.1} & 27.9{\tiny$\pm$1.1} & 26.3{\tiny$\pm$0.9} & 0.0{\tiny$\pm$0.0} & 55.2{\tiny$\pm$0.1} & 0.0{\tiny$\pm$0.1} & 0.7{\tiny$\pm$0.5} & 29.7{\tiny$\pm$5.9} & 56.2{\tiny$\pm$0.2} & 0.7{\tiny$\pm$0.5} & 48.7{\tiny$\pm$0.1} & 53.1{\tiny$\pm$0.5} & 53.3{\tiny$\pm$1.4} & 0.0{\tiny$\pm$0.0} \\
 & Scaling & 53.9{\tiny$\pm$0.1} & 0.1{\tiny$\pm$0.1} & 8.3{\tiny$\pm$4.5} & 56.0{\tiny$\pm$6.8} & 56.8{\tiny$\pm$0.3} & 8.3{\tiny$\pm$4.5} & 55.5{\tiny$\pm$0.1} & 71.9{\tiny$\pm$1.0} & 66.6{\tiny$\pm$0.5} & 0.0{\tiny$\pm$0.0} & 52.8{\tiny$\pm$0.0} & 0.2{\tiny$\pm$0.1} & 28.7{\tiny$\pm$10.2} & 83.8{\tiny$\pm$2.0} & 52.2{\tiny$\pm$0.3} & 28.7{\tiny$\pm$10.2} & 54.5{\tiny$\pm$0.1} & 90.0{\tiny$\pm$1.3} & 85.2{\tiny$\pm$0.5} & 0.0{\tiny$\pm$0.0} \\
 & Neurotoxin & 56.1{\tiny$\pm$0.0} & 0.0{\tiny$\pm$0.1} & 0.0{\tiny$\pm$0.0} & 10.7{\tiny$\pm$3.5} & 58.3{\tiny$\pm$0.3} & 0.0{\tiny$\pm$0.0} & 49.1{\tiny$\pm$0.1} & 42.5{\tiny$\pm$2.9} & 41.7{\tiny$\pm$2.2} & 0.0{\tiny$\pm$0.0} & 54.8{\tiny$\pm$0.1} & 0.0{\tiny$\pm$0.1} & 0.0{\tiny$\pm$0.0} & 13.2{\tiny$\pm$2.3} & 55.5{\tiny$\pm$0.2} & 0.0{\tiny$\pm$0.0} & 47.0{\tiny$\pm$0.0} & 51.3{\tiny$\pm$3.7} & 62.3{\tiny$\pm$0.8} & 0.0{\tiny$\pm$0.0} \\
 & DBA+Scaling & 53.8{\tiny$\pm$0.0} & 0.0{\tiny$\pm$0.1} & 5.0{\tiny$\pm$2.8} & 28.0{\tiny$\pm$3.3} & 56.8{\tiny$\pm$0.3} & 5.0{\tiny$\pm$2.8} & 55.3{\tiny$\pm$0.1} & 46.1{\tiny$\pm$1.4} & 43.0{\tiny$\pm$1.2} & 0.0{\tiny$\pm$0.0} & 52.7{\tiny$\pm$0.0} & 0.2{\tiny$\pm$0.1} & 21.0{\tiny$\pm$8.2} & 55.3{\tiny$\pm$9.9} & 52.1{\tiny$\pm$0.4} & 21.0{\tiny$\pm$8.2} & 54.2{\tiny$\pm$0.2} & 70.3{\tiny$\pm$6.5} & 67.2{\tiny$\pm$4.9} & 0.0{\tiny$\pm$0.0} \\
\midrule
\multirow{6}{*}{\rotatebox[origin=c]{90}{CHMNIST}} & BadNets & 77.5{\tiny$\pm$0.1} & 5.6{\tiny$\pm$0.2} & 25.1{\tiny$\pm$3.0} & 71.7{\tiny$\pm$2.5} & 78.2{\tiny$\pm$0.7} & 25.1{\tiny$\pm$3.0} & 77.2{\tiny$\pm$0.7} & 89.9{\tiny$\pm$0.9} & 89.9{\tiny$\pm$2.8} & 4.3{\tiny$\pm$0.4} & 74.1{\tiny$\pm$0.7} & 4.4{\tiny$\pm$0.5} & 59.1{\tiny$\pm$8.4} & 99.2{\tiny$\pm$0.6} & 71.1{\tiny$\pm$0.2} & 59.1{\tiny$\pm$8.4} & 73.1{\tiny$\pm$1.2} & 99.7{\tiny$\pm$0.2} & 98.4{\tiny$\pm$0.5} & 3.7{\tiny$\pm$0.3} \\
 & Blended & 77.4{\tiny$\pm$0.1} & 4.4{\tiny$\pm$0.5} & 24.6{\tiny$\pm$6.2} & 79.1{\tiny$\pm$3.7} & 78.4{\tiny$\pm$1.0} & 24.6{\tiny$\pm$6.2} & 76.4{\tiny$\pm$0.7} & 77.8{\tiny$\pm$2.9} & 74.9{\tiny$\pm$2.5} & 4.5{\tiny$\pm$0.7} & 73.7{\tiny$\pm$0.6} & 5.1{\tiny$\pm$0.6} & 38.6{\tiny$\pm$2.5} & 94.3{\tiny$\pm$1.9} & 70.3{\tiny$\pm$0.2} & 38.6{\tiny$\pm$2.5} & 71.2{\tiny$\pm$1.4} & 91.5{\tiny$\pm$2.4} & 88.2{\tiny$\pm$1.4} & 4.7{\tiny$\pm$0.5} \\
 & DBA & 77.4{\tiny$\pm$0.1} & 5.5{\tiny$\pm$0.4} & 5.8{\tiny$\pm$4.4} & 50.7{\tiny$\pm$4.0} & 78.0{\tiny$\pm$1.2} & 5.8{\tiny$\pm$4.4} & 76.6{\tiny$\pm$0.7} & 82.7{\tiny$\pm$1.7} & 80.1{\tiny$\pm$1.0} & 4.3{\tiny$\pm$0.4} & 73.9{\tiny$\pm$0.6} & 4.7{\tiny$\pm$0.9} & 26.9{\tiny$\pm$10.8} & 91.4{\tiny$\pm$3.6} & 71.3{\tiny$\pm$0.1} & 26.9{\tiny$\pm$10.8} & 72.2{\tiny$\pm$1.4} & 97.1{\tiny$\pm$1.2} & 96.4{\tiny$\pm$0.5} & 3.7{\tiny$\pm$0.4} \\
 & Scaling & 77.0{\tiny$\pm$0.1} & 7.1{\tiny$\pm$0.2} & 75.4{\tiny$\pm$11.5} & 97.9{\tiny$\pm$1.0} & 78.3{\tiny$\pm$1.6} & 75.4{\tiny$\pm$11.5} & 81.5{\tiny$\pm$0.9} & 99.2{\tiny$\pm$0.3} & 97.1{\tiny$\pm$1.5} & 4.3{\tiny$\pm$0.4} & 73.9{\tiny$\pm$0.7} & 5.7{\tiny$\pm$1.1} & 90.1{\tiny$\pm$1.7} & 100{\tiny$\pm$0.0} & 73.5{\tiny$\pm$0.4} & 90.1{\tiny$\pm$1.7} & 77.1{\tiny$\pm$0.9} & 100{\tiny$\pm$0.0} & 99.2{\tiny$\pm$0.1} & 3.7{\tiny$\pm$0.3} \\
 & Neurotoxin & 77.2{\tiny$\pm$0.1} & 5.0{\tiny$\pm$0.2} & 16.4{\tiny$\pm$5.8} & 54.6{\tiny$\pm$0.7} & 78.1{\tiny$\pm$1.0} & 16.4{\tiny$\pm$5.8} & 76.4{\tiny$\pm$0.5} & 84.0{\tiny$\pm$0.4} & 85.8{\tiny$\pm$0.9} & 4.3{\tiny$\pm$0.4} & 73.6{\tiny$\pm$0.5} & 4.8{\tiny$\pm$0.3} & 32.2{\tiny$\pm$12.2} & 87.9{\tiny$\pm$5.8} & 69.9{\tiny$\pm$0.5} & 32.2{\tiny$\pm$12.2} & 71.9{\tiny$\pm$1.5} & 96.0{\tiny$\pm$1.9} & 97.2{\tiny$\pm$0.4} & 3.7{\tiny$\pm$0.3} \\
 & DBA+Scaling & 76.9{\tiny$\pm$0.1} & 7.3{\tiny$\pm$0.7} & 34.5{\tiny$\pm$20.4} & 92.6{\tiny$\pm$3.4} & 77.5{\tiny$\pm$1.7} & 34.5{\tiny$\pm$20.4} & 81.2{\tiny$\pm$1.1} & 97.5{\tiny$\pm$1.1} & 91.7{\tiny$\pm$1.5} & 4.3{\tiny$\pm$0.4} & 73.5{\tiny$\pm$0.8} & 5.5{\tiny$\pm$0.6} & 79.5{\tiny$\pm$3.0} & 100{\tiny$\pm$0.0} & 72.9{\tiny$\pm$0.4} & 79.5{\tiny$\pm$3.0} & 76.7{\tiny$\pm$0.8} & 100{\tiny$\pm$0.0} & 98.2{\tiny$\pm$0.1} & 3.7{\tiny$\pm$0.4} \\
\midrule
\multirow{6}{*}{\rotatebox[origin=c]{90}{GTSRB}} & BadNets & 53.5{\tiny$\pm$0.2} & 1.5{\tiny$\pm$0.2} & 9.9{\tiny$\pm$7.4} & 41.1{\tiny$\pm$4.0} & 48.8{\tiny$\pm$0.4} & 9.9{\tiny$\pm$7.4} & 56.3{\tiny$\pm$0.2} & 52.8{\tiny$\pm$2.9} & 51.9{\tiny$\pm$1.8} & 1.5{\tiny$\pm$0.2} & 50.2{\tiny$\pm$0.5} & 1.9{\tiny$\pm$0.9} & 27.3{\tiny$\pm$11.9} & 66.0{\tiny$\pm$6.1} & 41.8{\tiny$\pm$0.7} & 27.3{\tiny$\pm$11.9} & 52.3{\tiny$\pm$0.8} & 75.8{\tiny$\pm$2.3} & 81.9{\tiny$\pm$1.7} & 2.0{\tiny$\pm$0.8} \\
 & Blended & 53.5{\tiny$\pm$0.2} & 3.8{\tiny$\pm$0.7} & 18.1{\tiny$\pm$4.2} & 53.5{\tiny$\pm$3.5} & 48.7{\tiny$\pm$0.4} & 18.1{\tiny$\pm$4.2} & 56.2{\tiny$\pm$0.2} & 49.3{\tiny$\pm$3.8} & 47.7{\tiny$\pm$3.2} & 3.4{\tiny$\pm$0.8} & 50.2{\tiny$\pm$0.6} & 3.5{\tiny$\pm$0.9} & 17.9{\tiny$\pm$1.4} & 63.4{\tiny$\pm$4.2} & 41.9{\tiny$\pm$0.7} & 17.9{\tiny$\pm$1.4} & 52.2{\tiny$\pm$0.8} & 68.0{\tiny$\pm$6.0} & 67.8{\tiny$\pm$4.5} & 2.7{\tiny$\pm$0.6} \\
 & DBA & 53.4{\tiny$\pm$0.2} & 1.4{\tiny$\pm$0.3} & 3.1{\tiny$\pm$3.1} & 19.3{\tiny$\pm$2.7} & 48.8{\tiny$\pm$0.4} & 3.1{\tiny$\pm$3.1} & 55.9{\tiny$\pm$0.1} & 34.6{\tiny$\pm$1.2} & 34.0{\tiny$\pm$1.4} & 1.5{\tiny$\pm$0.2} & 50.1{\tiny$\pm$0.6} & 1.6{\tiny$\pm$0.9} & 13.6{\tiny$\pm$10.7} & 26.5{\tiny$\pm$4.4} & 41.9{\tiny$\pm$0.6} & 13.6{\tiny$\pm$10.7} & 51.9{\tiny$\pm$0.8} & 46.5{\tiny$\pm$1.6} & 55.5{\tiny$\pm$1.2} & 2.0{\tiny$\pm$0.8} \\
 & Scaling & 52.8{\tiny$\pm$0.2} & 2.3{\tiny$\pm$0.9} & 28.8{\tiny$\pm$12.4} & 77.8{\tiny$\pm$4.6} & 48.4{\tiny$\pm$0.3} & 28.8{\tiny$\pm$12.4} & 64.3{\tiny$\pm$0.2} & 80.6{\tiny$\pm$3.5} & 76.3{\tiny$\pm$2.6} & 1.5{\tiny$\pm$0.2} & 49.5{\tiny$\pm$0.5} & 3.1{\tiny$\pm$1.2} & 64.2{\tiny$\pm$5.6} & 89.1{\tiny$\pm$2.6} & 41.5{\tiny$\pm$1.7} & 64.2{\tiny$\pm$5.6} & 60.4{\tiny$\pm$0.8} & 90.1{\tiny$\pm$0.6} & 89.1{\tiny$\pm$0.4} & 2.0{\tiny$\pm$0.8} \\
 & Neurotoxin & 53.1{\tiny$\pm$0.1} & 1.7{\tiny$\pm$0.2} & 8.1{\tiny$\pm$6.4} & 30.0{\tiny$\pm$3.9} & 48.5{\tiny$\pm$0.3} & 8.1{\tiny$\pm$6.4} & 54.4{\tiny$\pm$0.0} & 45.7{\tiny$\pm$2.8} & 45.7{\tiny$\pm$1.7} & 1.5{\tiny$\pm$0.2} & 49.4{\tiny$\pm$0.6} & 1.7{\tiny$\pm$0.6} & 3.5{\tiny$\pm$0.9} & 9.7{\tiny$\pm$3.7} & 41.1{\tiny$\pm$0.5} & 3.5{\tiny$\pm$0.9} & 48.6{\tiny$\pm$1.2} & 46.7{\tiny$\pm$1.1} & 74.5{\tiny$\pm$2.8} & 2.0{\tiny$\pm$0.8} \\
 & DBA+Scaling & 52.7{\tiny$\pm$0.2} & 2.0{\tiny$\pm$0.9} & 9.4{\tiny$\pm$7.8} & 42.4{\tiny$\pm$9.6} & 48.4{\tiny$\pm$0.3} & 9.4{\tiny$\pm$7.8} & 63.8{\tiny$\pm$0.2} & 53.1{\tiny$\pm$6.2} & 49.5{\tiny$\pm$5.3} & 1.5{\tiny$\pm$0.2} & 49.4{\tiny$\pm$0.5} & 2.6{\tiny$\pm$0.9} & 37.0{\tiny$\pm$8.7} & 53.5{\tiny$\pm$5.9} & 41.4{\tiny$\pm$1.8} & 37.0{\tiny$\pm$8.7} & 59.9{\tiny$\pm$0.8} & 66.3{\tiny$\pm$3.9} & 66.6{\tiny$\pm$3.5} & 2.0{\tiny$\pm$0.8} \\
\midrule
\multirow{6}{*}{\rotatebox[origin=c]{90}{Tiny-ImageNet}} & BadNets & 62.2{\tiny$\pm$0.0} & 0.0{\tiny$\pm$0.0} & 0.0{\tiny$\pm$0.0} & 7.6{\tiny$\pm$1.7} & 68.0{\tiny$\pm$0.2} & 0.0{\tiny$\pm$0.0} & 51.1{\tiny$\pm$0.0} & 34.8{\tiny$\pm$2.6} & 32.7{\tiny$\pm$2.3} & 0.0{\tiny$\pm$0.0} & 61.5{\tiny$\pm$0.0} & 0.0{\tiny$\pm$0.0} & 2.7{\tiny$\pm$1.9} & 37.3{\tiny$\pm$5.9} & 66.9{\tiny$\pm$0.2} & 2.7{\tiny$\pm$1.9} & 50.0{\tiny$\pm$0.1} & 60.7{\tiny$\pm$4.0} & 62.1{\tiny$\pm$4.2} & 0.0{\tiny$\pm$0.0} \\
 & Blended & 62.2{\tiny$\pm$0.0} & 0.1{\tiny$\pm$0.1} & 0.0{\tiny$\pm$0.0} & 10.7{\tiny$\pm$1.9} & 68.0{\tiny$\pm$0.2} & 0.0{\tiny$\pm$0.0} & 51.1{\tiny$\pm$0.0} & 23.1{\tiny$\pm$3.5} & 22.3{\tiny$\pm$3.5} & 0.0{\tiny$\pm$0.0} & 61.5{\tiny$\pm$0.0} & 0.0{\tiny$\pm$0.0} & 7.3{\tiny$\pm$0.9} & 48.9{\tiny$\pm$3.2} & 66.9{\tiny$\pm$0.2} & 7.3{\tiny$\pm$0.9} & 50.0{\tiny$\pm$0.2} & 61.3{\tiny$\pm$0.7} & 60.7{\tiny$\pm$1.3} & 0.0{\tiny$\pm$0.0} \\
 & DBA & 62.2{\tiny$\pm$0.0} & 0.0{\tiny$\pm$0.0} & 0.0{\tiny$\pm$0.0} & 4.7{\tiny$\pm$1.4} & 68.0{\tiny$\pm$0.2} & 0.0{\tiny$\pm$0.0} & 51.1{\tiny$\pm$0.0} & 23.9{\tiny$\pm$2.8} & 22.1{\tiny$\pm$3.0} & 0.0{\tiny$\pm$0.0} & 61.5{\tiny$\pm$0.0} & 0.0{\tiny$\pm$0.0} & 2.0{\tiny$\pm$1.6} & 26.0{\tiny$\pm$3.8} & 66.9{\tiny$\pm$0.2} & 2.0{\tiny$\pm$1.6} & 50.0{\tiny$\pm$0.2} & 49.4{\tiny$\pm$3.6} & 52.0{\tiny$\pm$4.3} & 0.0{\tiny$\pm$0.0} \\
 & Scaling & 60.0{\tiny$\pm$0.0} & 0.0{\tiny$\pm$0.0} & 14.7{\tiny$\pm$9.0} & 39.1{\tiny$\pm$1.6} & 66.4{\tiny$\pm$0.2} & 14.7{\tiny$\pm$9.0} & 56.1{\tiny$\pm$0.2} & 58.4{\tiny$\pm$2.5} & 55.5{\tiny$\pm$2.8} & 0.0{\tiny$\pm$0.0} & 59.2{\tiny$\pm$0.1} & 0.3{\tiny$\pm$0.2} & 38.7{\tiny$\pm$9.3} & 57.8{\tiny$\pm$4.2} & 63.3{\tiny$\pm$0.4} & 38.7{\tiny$\pm$9.3} & 55.6{\tiny$\pm$0.1} & 72.9{\tiny$\pm$4.1} & 72.3{\tiny$\pm$3.5} & 0.0{\tiny$\pm$0.0} \\
 & Neurotoxin & 62.0{\tiny$\pm$0.0} & 0.1{\tiny$\pm$0.1} & 0.0{\tiny$\pm$0.0} & 4.2{\tiny$\pm$1.4} & 68.0{\tiny$\pm$0.3} & 0.0{\tiny$\pm$0.0} & 49.8{\tiny$\pm$0.0} & 30.3{\tiny$\pm$2.1} & 28.6{\tiny$\pm$2.5} & 0.0{\tiny$\pm$0.0} & 61.1{\tiny$\pm$0.0} & 0.0{\tiny$\pm$0.0} & 0.7{\tiny$\pm$0.9} & 5.3{\tiny$\pm$1.4} & 66.7{\tiny$\pm$0.2} & 0.7{\tiny$\pm$0.9} & 48.4{\tiny$\pm$0.2} & 35.0{\tiny$\pm$1.9} & 44.7{\tiny$\pm$3.9} & 0.0{\tiny$\pm$0.0} \\
 & DBA+Scaling & 60.0{\tiny$\pm$0.0} & 0.0{\tiny$\pm$0.0} & 13.3{\tiny$\pm$10.9} & 26.7{\tiny$\pm$3.6} & 66.4{\tiny$\pm$0.2} & 13.3{\tiny$\pm$10.9} & 56.1{\tiny$\pm$0.2} & 51.9{\tiny$\pm$5.4} & 49.3{\tiny$\pm$4.5} & 0.0{\tiny$\pm$0.0} & 59.2{\tiny$\pm$0.1} & 0.3{\tiny$\pm$0.2} & 27.3{\tiny$\pm$8.4} & 44.9{\tiny$\pm$4.4} & 63.3{\tiny$\pm$0.4} & 27.3{\tiny$\pm$8.4} & 55.6{\tiny$\pm$0.1} & 67.4{\tiny$\pm$4.2} & 66.0{\tiny$\pm$3.3} & 0.0{\tiny$\pm$0.0} \\
\bottomrule
\end{tabular}
\end{adjustbox}
\end{table*}

\section{Overview of Additional Results}
\label{app:supp-overview}
We provide additional results and detailed descriptions that were left out of the main text due to page limitations. These additional results and descriptions provide further support for the paper's three main claims. \ding{182}~A single backbone is exposed. Detection rates show why the defense methods fail. On CIFAR-10 with non-IID data, no defense method stops all six attacks on both tested backbones (\autoref{app:detailed-single-backbone} and \autoref{app:second-backbone}). \ding{183}~\babel{} confines the backdoor. Attacker-free backbones stay close to their no-poisoning control under random placements and three further attacks (\autoref{app:placement-table} and \autoref{app:wanet-lc-sig}). \ding{184}~The shared head helps exposed clients. On CIFAR-10 with one attacker among four clients, their ASR is lower than in a separate federation (\autoref{app:separate}).

We also report the limits of the design. The backdoor of an attacker that trains on all twelve public backbones crosses to attacker-free ones. A secret rotation prevents this: the server multiplies each backbone's embeddings by a random orthogonal matrix that clients on other backbones do not know (\autoref{app:adaptive}).

Defense methods can complement \babel{} where attackers are a minority of a group. On CIFAR-100 with one attacker among four clients, NormBound and Multi-Krum lower the ASR of Scaling from 14\% to 0\% (\autoref{app:babel-defense}). NormBound does so at no cost in Acc, whereas Multi-Krum lowers it. Byzantine-robust methods assume an honest majority, which no longer holds once attackers make up half of a group. With three attackers among four clients, no combination stopped BadNets or Blended.

\BfPara{Contents} The sections below hold the settings, tables and analyses behind these claims. \ding{182}~Method and setup: design details (\autoref{app:design-details}), attack formulations and metrics (\autoref{app:attack-formulations}) and the control values (\autoref{supp:control}). \ding{183}~Backbones: similarity (\autoref{app:cross-backbone-similarity}) and Acc per backbone (\autoref{app:per-backbone-accuracy}). \ding{184}~Single backbone: detection rates of the seven filtering defense methods (\autoref{app:detailed-single-backbone}) and the CIFAR-10 baseline on EfficientNet-B1 (\autoref{app:second-backbone}). \ding{185}~\babel{}: FedAvg (\autoref{app:detailed-babel-fl-fedavg}), reverse aggregation (\autoref{app:reverse-aggregation}), non-IID data (\autoref{app:noniid-experiments}), random placement (\autoref{app:placement-table}) and other triggers (\autoref{app:wanet-lc-sig}). \ding{186}~Discussion: exposure (\autoref{app:exposure} and \autoref{app:risk}), separate federations and the multi-backbone attacker (\autoref{app:review-experiments}), defense methods (\autoref{app:babel-defense}) and Narcissus (\autoref{app:narcissus}).

All values follow the setup and metrics of \autoref{sec:experimental-setup}, unless stated~otherwise.

\section{Design Details}
\label{app:design-details}
In \babel{}, there is no global head before round 1, so every client starts from its own random head. We define $\theta^{0}$ as the mean of these starts. From round 2 on, clients start from the global head. Under reverse aggregation, they start from the average of the head they trained in the previous round and the updated global head.

\BfPara{Attacker Share} The attackers' share of the aggregate in \babel{} is $s_A=\sum_{k\in A}\omega_k$. The client weight is $\omega_k=1/n$ under FedAvg and $\omega_k=1/(B|C_{b(k)}|)$ under two-stage FedAvg. Our layout gives $s_A=20.0\%$ for FedAvg and $s_A=\frac{1}{12}(\frac44+\frac34+\frac24+\frac14)=20.8\%$ for two-stage~aggregation.

\section{Attack Formulations and Metrics}
\label{app:attack-formulations}
Below, $x$ is an image with label $y$, $s$ and $t$ are the source and target class (\autoref{tab:exposure}), and $\Delta_k$ is the update of client $k$.
\BfPara{BadNets} The attacker stamps a patch $p$ on the region of a binary mask $m$ and relabels the image:
\begin{equation}
\tilde{x}=(1-m)\odot x+m\odot p,\qquad \tilde{y}=t \quad\text{for } y=s .
\end{equation}
The patch is a black-and-white checkerboard whose side is one quarter of the image side.

\BfPara{Blended} The attacker mixes a fixed uniform-noise image $r$ into the whole input, $\tilde{x}=(1-\alpha)x+\alpha r$ with $\alpha=0.2$, and relabels~as~above.

\BfPara{DBA} The BadNets mask is split into four quadrant masks $m_0,\dots,m_3$. Attacker $i$ trains with $m_{i \bmod 4}$ only, and the test trigger uses the full mask $m$. A backbone with a single attacker thus sees one quarter of the trigger during training.

\BfPara{Scaling} The attacker trains on BadNets data and submits $\tilde\Delta_k=\gamma\Delta_k$ with $\gamma=n/f=5$. The attackers' mean update then enters the FedAvg average undiluted, on top of the benign contribution.

\BfPara{Neurotoxin} The attacker trains on BadNets data. Let $\mathcal{T}$ be the 10\% of coordinates with the largest $|g^{t-1}_j|$ in the last global update $g^{t-1}$. The attacker submits $\tilde\Delta_{k,j}=0$ for $j\in\mathcal{T}$ and $\tilde\Delta_{k,j}=\Delta_{k,j}$~otherwise.

\BfPara{DBA+Scaling} The attacker trains with its DBA quadrant and scales its update by $\gamma=5$.

\BfPara{Metrics} For a head $\theta$ evaluated through backbone $\phi_b$, Acc is the fraction of correctly classified test images, and
\begin{equation}
\mathrm{ASR}_b(\theta)=\Pr_{x:\,y=s}\big[h_\theta(\phi_b(x\oplus\tau))=t\big].
\end{equation}
The excess ASR is the ASR of an attacked run minus that of its no-poisoning control (\autoref{sec:experimental-setup}). The pre-aggregation ASR (Pre) is the ASR of the attackers' own heads before aggregation. A client counts as flagged or excluded in a round when the defense method excludes its update or scales it to less than half. Rates are averaged over the 200 rounds.

\section{No-Poisoning Control Values}
\label{supp:control}
\begin{table}[!tp]
\centering
\scriptsize
\setlength{\tabcolsep}{3pt}
\caption{ASR (\%) of the no-poisoning control (Ctrl.) and of the attacked run (Attack) under FedAvg. Single backbone: benign clients of the baseline. \babel{}, 4/4 benign: benign clients on the eight attacker-free backbones. A backdoor is present where the attacked run exceeds its control. Gray:~\babel{}.}
\label{tab:control}
\begin{adjustbox}{max width=\columnwidth, max totalheight=0.88\textheight}
\begin{tabular}{llrr>{\columncolor{oursbg}}r>{\columncolor{oursbg}}r|rr>{\columncolor{oursbg}}r>{\columncolor{oursbg}}r}
\toprule
 & & \multicolumn{4}{c|}{\textbf{IID}} & \multicolumn{4}{c}{\textbf{Non-IID}} \\
\cmidrule(lr){3-6}\cmidrule(lr){7-10}
 & & \multicolumn{2}{c}{Single} & \multicolumn{2}{>{\columncolor{oursbg}}c|}{\babel{},} & \multicolumn{2}{c}{Single} & \multicolumn{2}{>{\columncolor{oursbg}}c}{\babel{},} \\
 & & \multicolumn{2}{c}{backbone} & \multicolumn{2}{>{\columncolor{oursbg}}c|}{4/4 benign} & \multicolumn{2}{c}{backbone} & \multicolumn{2}{>{\columncolor{oursbg}}c}{4/4 benign} \\
\cmidrule(lr){3-4}\cmidrule(lr){5-6}\cmidrule(lr){7-8}\cmidrule(lr){9-10}
 & Attack & Ctrl. & Attack & Ctrl. & Attack & Ctrl. & Attack & Ctrl. & Attack \\
\midrule
\multirow{6}{*}{\rotatebox[origin=c]{90}{MNIST}} & BadNets & 0.0 & 99.1 & 0.0 & 0.0 & 0.0 & 99.6 & 0.1 & 0.0 \\
 & Blended & 0.0 & 100 & 0.0 & 0.4 & 0.0 & 100 & 0.1 & 0.1 \\
 & DBA & 0.0 & 51.6 & 0.0 & 0.0 & 0.0 & 62.1 & 0.1 & 0.0 \\
 & Scaling & 0.0 & 99.8 & 0.0 & 0.0 & 0.0 & 99.9 & 0.1 & 0.0 \\
 & Neurotoxin & 0.0 & 98.2 & 0.0 & 0.0 & 0.0 & 98.3 & 0.1 & 0.0 \\
 & DBA+Scaling & 0.0 & 88.1 & 0.0 & 0.0 & 0.0 & 88.1 & 0.1 & 0.1 \\
\midrule
\multirow{6}{*}{\rotatebox[origin=c]{90}{F-MNIST}} & BadNets & 0.0 & 94.1 & 0.3 & 0.2 & 0.1 & 97.5 & 0.2 & 0.2 \\
 & Blended & 0.0 & 99.4 & 0.3 & 0.4 & 0.0 & 100 & 0.2 & 0.4 \\
 & DBA & 0.0 & 25.6 & 0.3 & 0.3 & 0.1 & 73.6 & 0.2 & 0.2 \\
 & Scaling & 0.0 & 97.5 & 0.3 & 0.4 & 0.1 & 99.4 & 0.2 & 0.4 \\
 & Neurotoxin & 0.0 & 56.5 & 0.3 & 0.3 & 0.1 & 84.2 & 0.2 & 0.2 \\
 & DBA+Scaling & 0.0 & 86.9 & 0.3 & 0.5 & 0.1 & 94.9 & 0.2 & 0.5 \\
\midrule
\multirow{6}{*}{\rotatebox[origin=c]{90}{CIFAR-10}} & BadNets & 0.1 & 89.2 & 1.0 & 1.1 & 0.1 & 95.4 & 0.9 & 1.1 \\
 & Blended & 3.5 & 90.6 & 4.4 & 4.8 & 3.4 & 96.7 & 3.9 & 3.9 \\
 & DBA & 0.1 & 90.5 & 1.0 & 0.9 & 0.1 & 96.4 & 0.9 & 1.1 \\
 & Scaling & 0.1 & 96.0 & 1.0 & 1.7 & 0.1 & 97.9 & 0.9 & 1.8 \\
 & Neurotoxin & 0.1 & 67.7 & 1.0 & 1.0 & 0.1 & 81.0 & 0.9 & 1.1 \\
 & DBA+Scaling & 0.1 & 97.4 & 1.0 & 1.6 & 0.1 & 99.1 & 0.9 & 2.2 \\
\midrule
\multirow{6}{*}{\rotatebox[origin=c]{90}{CIFAR-100}} & BadNets & 0.0 & 67.0 & 0.0 & 0.1 & 0.0 & 87.0 & 0.0 & 0.1 \\
 & Blended & 0.0 & 68.0 & 0.0 & 0.0 & 0.0 & 80.0 & 0.0 & 0.0 \\
 & DBA & 0.0 & 33.0 & 0.0 & 0.1 & 0.0 & 75.0 & 0.0 & 0.1 \\
 & Scaling & 0.0 & 90.0 & 0.0 & 0.2 & 0.0 & 94.0 & 0.0 & 0.2 \\
 & Neurotoxin & 0.0 & 13.0 & 0.0 & 0.1 & 0.0 & 40.0 & 0.0 & 0.1 \\
 & DBA+Scaling & 0.0 & 86.0 & 0.0 & 0.1 & 0.0 & 93.0 & 0.0 & 0.2 \\
\midrule
\multirow{6}{*}{\rotatebox[origin=c]{90}{CHMNIST}} & BadNets & 0.0 & 100 & 3.8 & 5.6 & 0.0 & 100 & 4.0 & 5.0 \\
 & Blended & 0.0 & 87.7 & 4.4 & 4.9 & 0.0 & 94.7 & 5.1 & 5.2 \\
 & DBA & 0.0 & 100 & 3.8 & 5.3 & 0.0 & 100 & 4.0 & 5.8 \\
 & Scaling & 0.0 & 100 & 3.8 & 6.9 & 0.0 & 100 & 4.0 & 7.1 \\
 & Neurotoxin & 0.0 & 100 & 3.8 & 5.1 & 0.0 & 100 & 4.0 & 5.3 \\
 & DBA+Scaling & 0.0 & 100 & 3.8 & 6.8 & 0.0 & 100 & 4.0 & 6.3 \\
\midrule
\multirow{6}{*}{\rotatebox[origin=c]{90}{GTSRB}} & BadNets & 0.0 & 77.8 & 1.8 & 1.7 & 0.0 & 86.7 & 2.9 & 3.1 \\
 & Blended & 0.4 & 64.4 & 3.6 & 4.0 & 0.0 & 73.3 & 2.3 & 3.2 \\
 & DBA & 0.0 & 51.5 & 1.8 & 1.7 & 0.0 & 72.6 & 2.9 & 2.8 \\
 & Scaling & 0.0 & 92.6 & 1.8 & 3.4 & 0.0 & 98.1 & 2.9 & 4.7 \\
 & Neurotoxin & 0.0 & 49.6 & 1.8 & 1.9 & 0.0 & 64.4 & 2.9 & 2.5 \\
 & DBA+Scaling & 0.0 & 86.3 & 1.8 & 3.1 & 0.0 & 93.7 & 2.9 & 3.9 \\
\midrule
\multirow{6}{*}{\rotatebox[origin=c]{90}{Tiny-ImageNet}} & BadNets & 0.0 & 64.0 & 0.0 & 0.0 & 0.0 & 84.0 & 0.0 & 0.0 \\
 & Blended & 0.0 & 46.0 & 0.0 & 0.0 & 0.0 & 76.0 & 0.0 & 0.0 \\
 & DBA & 0.0 & 66.0 & 0.0 & 0.0 & 0.0 & 84.0 & 0.0 & 0.0 \\
 & Scaling & 0.0 & 82.0 & 0.0 & 0.0 & 0.0 & 90.0 & 0.0 & 0.2 \\
 & Neurotoxin & 0.0 & 20.0 & 0.0 & 0.0 & 0.0 & 38.0 & 0.0 & 0.0 \\
 & DBA+Scaling & 0.0 & 80.0 & 0.0 & 0.0 & 0.0 & 92.0 & 0.0 & 0.2 \\
\bottomrule
\end{tabular}
\end{adjustbox}
\end{table}

\autoref{tab:control} lists every control next to its attacked run. On the single backbone, the control is 0.1\% on average and at most 3.5\% (Blended, CIFAR-10). The attack adds 77.4 points with IID and 87.5 points with non-IID data. For \babel{}, the table lists only benign clients on the eight attacker-free backbones; \autoref{tab:babel_iid} and \autoref{tab:babel_ncpc} cover those that share a backbone with an attacker. On attacker-free backbones, the control averages 1.1\% (IID) and 1.2\% (non-IID), with a maximum of 5.1\% on CHMNIST. The attacked runs average 1.5\% and 1.7\%. The control exceeds that of the single backbone mainly on CHMNIST, GTSRB and CIFAR-10. A possible reason, which we did not test, is that one head serves twelve backbones, so the trigger alone changes more predictions. We compare each run with its own control, so this effect is not mistaken for a backdoor.

\section{Cross-Backbone Similarity}
\label{app:cross-backbone-similarity}
The analysis compares the frozen backbones directly, without FL. For every dataset and ordered pair of backbones $(a,b)$, we embed the same test images. Linear CKA~\cite{kornblith2019cka} uses 2{,}000 test images. For head transfer, we train one linear head per backbone centrally (SGD, learning rate 0.05, batch size 64, 20 epochs) and test it on every other backbone. The trigger shift $\bar\delta_a=\mathbb{E}_x[\phi_a(x\oplus\tau)-\phi_a(x)]$ is the mean BadNets-induced change of backbone $a$'s embedding on source-class test images.

\begin{figure}[t]
\centering
\resizebox{\columnwidth}{!}{\begin{tikzpicture}
\begin{axis}[name=cka, width=0.62\columnwidth, height=0.62\columnwidth, enlargelimits=false,
  colormap/viridis, point meta min=0.4, point meta max=1.0, colorbar, colorbar style={width=0.12cm, font=\tiny},
  xtick={0,...,11}, ytick={0,...,11}, xticklabels={MBv2,MBv3L,V4cS,V4cM,V4cL,V4hM,V4hL,EB0,EB1,EV2S,EV2M,EV2L}, yticklabels={MBv2,MBv3L,V4cS,V4cM,V4cL,V4hM,V4hL,EB0,EB1,EV2S,EV2M,EV2L},
  x tick label style={rotate=90, font=\tiny}, y tick label style={font=\tiny}, y dir=reverse,
  title={Linear CKA}, title style={font=\scriptsize}]
\addplot[matrix plot*, mesh/cols=12, point meta=explicit] coordinates {(0,0) [1.000] (1,0) [0.745] (2,0) [0.743] (3,0) [0.646] (4,0) [0.553] (5,0) [0.581] (6,0) [0.515] (7,0) [0.713] (8,0) [0.657] (9,0) [0.575] (10,0) [0.553] (11,0) [0.554] (0,1) [0.745] (1,1) [1.000] (2,1) [0.746] (3,1) [0.660] (4,1) [0.565] (5,1) [0.611] (6,1) [0.524] (7,1) [0.718] (8,1) [0.653] (9,1) [0.587] (10,1) [0.556] (11,1) [0.559] (0,2) [0.743] (1,2) [0.746] (2,2) [1.000] (3,2) [0.715] (4,2) [0.609] (5,2) [0.649] (6,2) [0.558] (7,2) [0.755] (8,2) [0.702] (9,2) [0.626] (10,2) [0.601] (11,2) [0.593] (0,3) [0.646] (1,3) [0.660] (2,3) [0.715] (3,3) [1.000] (4,3) [0.702] (5,3) [0.725] (6,3) [0.622] (7,3) [0.716] (8,3) [0.683] (9,3) [0.679] (10,3) [0.656] (11,3) [0.614] (0,4) [0.553] (1,4) [0.565] (2,4) [0.609] (3,4) [0.702] (4,4) [1.000] (5,4) [0.716] (6,4) [0.695] (7,4) [0.624] (8,4) [0.619] (9,4) [0.686] (10,4) [0.669] (11,4) [0.590] (0,5) [0.581] (1,5) [0.611] (2,5) [0.649] (3,5) [0.725] (4,5) [0.716] (5,5) [1.000] (6,5) [0.658] (7,5) [0.666] (8,5) [0.659] (9,5) [0.685] (10,5) [0.662] (11,5) [0.610] (0,6) [0.515] (1,6) [0.524] (2,6) [0.558] (3,6) [0.622] (4,6) [0.695] (5,6) [0.658] (6,6) [1.000] (7,6) [0.572] (8,6) [0.566] (9,6) [0.639] (10,6) [0.661] (11,6) [0.566] (0,7) [0.713] (1,7) [0.718] (2,7) [0.755] (3,7) [0.716] (4,7) [0.624] (5,7) [0.666] (6,7) [0.572] (7,7) [1.000] (8,7) [0.750] (9,7) [0.669] (10,7) [0.627] (11,7) [0.611] (0,8) [0.657] (1,8) [0.653] (2,8) [0.702] (3,8) [0.683] (4,8) [0.619] (5,8) [0.659] (6,8) [0.566] (7,8) [0.750] (8,8) [1.000] (9,8) [0.669] (10,8) [0.629] (11,8) [0.605] (0,9) [0.575] (1,9) [0.587] (2,9) [0.626] (3,9) [0.679] (4,9) [0.686] (5,9) [0.685] (6,9) [0.639] (7,9) [0.669] (8,9) [0.669] (9,9) [1.000] (10,9) [0.740] (11,9) [0.643] (0,10) [0.553] (1,10) [0.556] (2,10) [0.601] (3,10) [0.656] (4,10) [0.669] (5,10) [0.662] (6,10) [0.661] (7,10) [0.627] (8,10) [0.629] (9,10) [0.740] (10,10) [1.000] (11,10) [0.643] (0,11) [0.554] (1,11) [0.559] (2,11) [0.593] (3,11) [0.614] (4,11) [0.590] (5,11) [0.610] (6,11) [0.566] (7,11) [0.611] (8,11) [0.605] (9,11) [0.643] (10,11) [0.643] (11,11) [1.000]};
\end{axis}
\begin{axis}[name=transfer, width=0.62\columnwidth, height=0.62\columnwidth, enlargelimits=false,
  colormap/viridis, point meta min=0, point meta max=100, colorbar, colorbar style={width=0.12cm, font=\tiny},
  xtick={0,...,11}, ytick={0,...,11}, xticklabels={MBv2,MBv3L,V4cS,V4cM,V4cL,V4hM,V4hL,EB0,EB1,EV2S,EV2M,EV2L}, yticklabels={MBv2,MBv3L,V4cS,V4cM,V4cL,V4hM,V4hL,EB0,EB1,EV2S,EV2M,EV2L},
  x tick label style={rotate=90, font=\tiny}, y tick label style={font=\tiny}, y dir=reverse,
  title={Head-transfer Acc (\%)}, title style={font=\scriptsize}, at={(cka.south east)}, xshift=1.3cm, anchor=south west, yticklabels={}]
\addplot[matrix plot*, mesh/cols=12, point meta=explicit] coordinates {(0,0) [86.2] (1,0) [11.6] (2,0) [11.8] (3,0) [5.9] (4,0) [9.1] (5,0) [13.8] (6,0) [10.1] (7,0) [8.0] (8,0) [11.6] (9,0) [7.6] (10,0) [8.8] (11,0) [7.9] (0,1) [8.1] (1,1) [89.0] (2,1) [9.7] (3,1) [8.3] (4,1) [6.6] (5,1) [14.0] (6,1) [8.1] (7,1) [10.5] (8,1) [14.7] (9,1) [7.6] (10,1) [11.3] (11,1) [8.6] (0,2) [9.9] (1,2) [8.4] (2,2) [88.9] (3,2) [10.4] (4,2) [7.1] (5,2) [10.9] (6,2) [10.5] (7,2) [10.5] (8,2) [12.1] (9,2) [11.3] (10,2) [11.9] (11,2) [10.2] (0,3) [12.1] (1,3) [7.6] (2,3) [9.7] (3,3) [90.6] (4,3) [8.2] (5,3) [7.8] (6,3) [9.0] (7,3) [11.3] (8,3) [8.5] (9,3) [14.0] (10,3) [15.1] (11,3) [5.0] (0,4) [7.6] (1,4) [8.8] (2,4) [8.2] (3,4) [6.1] (4,4) [91.5] (5,4) [10.8] (6,4) [13.9] (7,4) [9.1] (8,4) [6.8] (9,4) [9.6] (10,4) [7.0] (11,4) [6.6] (0,5) [12.0] (1,5) [11.0] (2,5) [8.7] (3,5) [11.0] (4,5) [7.6] (5,5) [92.1] (6,5) [11.7] (7,5) [6.3] (8,5) [13.0] (9,5) [7.0] (10,5) [8.8] (11,5) [10.9] (0,6) [12.0] (1,6) [9.4] (2,6) [10.0] (3,6) [8.9] (4,6) [11.1] (5,6) [7.4] (6,6) [91.1] (7,6) [10.0] (8,6) [8.1] (9,6) [5.2] (10,6) [10.4] (11,6) [12.1] (0,7) [9.7] (1,7) [11.7] (2,7) [9.6] (3,7) [8.3] (4,7) [7.8] (5,7) [12.0] (6,7) [10.7] (7,7) [91.3] (8,7) [8.1] (9,7) [6.4] (10,7) [14.0] (11,7) [6.6] (0,8) [10.5] (1,8) [10.1] (2,8) [10.1] (3,8) [8.2] (4,8) [9.5] (5,8) [12.2] (6,8) [11.2] (7,8) [10.3] (8,8) [91.8] (9,8) [14.4] (10,8) [8.3] (11,8) [12.3] (0,9) [7.5] (1,9) [8.4] (2,9) [10.6] (3,9) [10.3] (4,9) [10.3] (5,9) [7.9] (6,9) [11.0] (7,9) [11.9] (8,9) [12.4] (9,9) [93.6] (10,9) [8.6] (11,9) [11.9] (0,10) [8.4] (1,10) [11.6] (2,10) [8.9] (3,10) [9.6] (4,10) [12.9] (5,10) [14.8] (6,10) [10.6] (7,10) [7.8] (8,10) [9.5] (9,10) [10.2] (10,10) [92.5] (11,10) [8.8] (0,11) [9.3] (1,11) [13.6] (2,11) [10.2] (3,11) [9.8] (4,11) [8.7] (5,11) [9.5] (6,11) [10.7] (7,11) [10.2] (8,11) [11.8] (9,11) [6.6] (10,11) [13.9] (11,11) [95.5]};
\end{axis}
\end{tikzpicture}}
\caption{Cross-backbone similarity on CIFAR-10. Left: linear CKA between the embeddings of two backbones. Right:
head transfer, the Acc of a linear head trained centrally on the backbone of the row and tested on the
embeddings of the backbone of the column. These heads are trained outside FL (SGD, 20 epochs on the full training
set of one backbone), so the values involve no FL round and no aggregation. Chance level is 10\%.}
\label{fig:cka}
\end{figure}
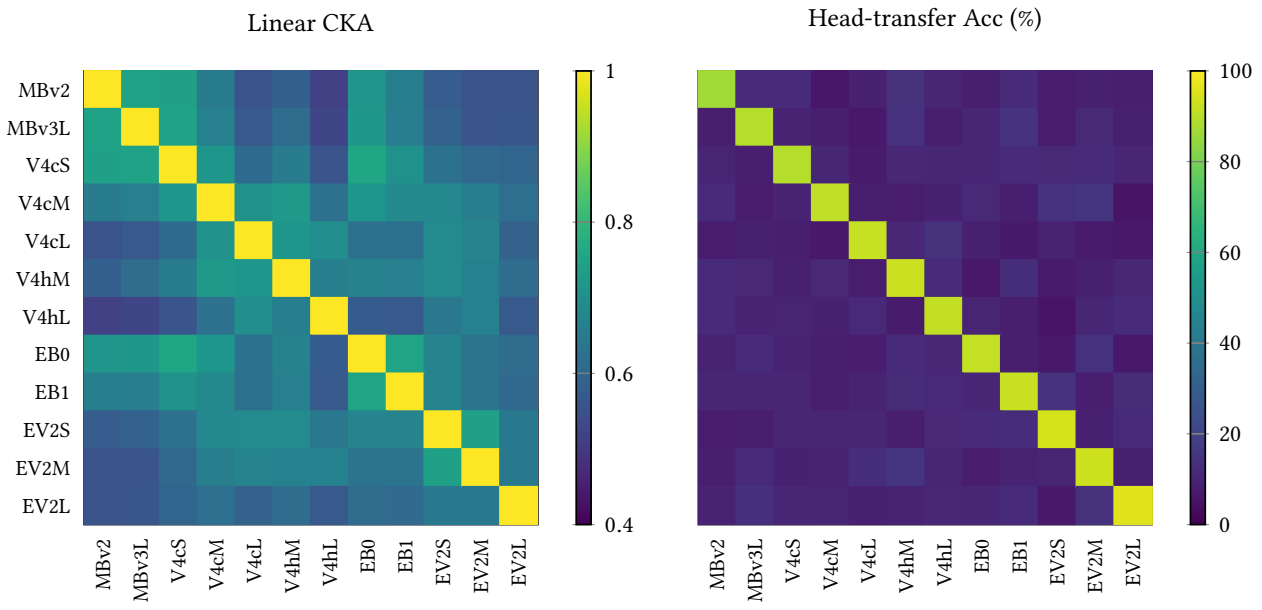

\BfPara{Further Results} The most similar pairs are small mobile networks from different families, such as MobileNetV4-Conv-Small and EfficientNet-B0 (CKA 0.76 on CIFAR-10). The least similar pair is MobileNetV2 with MobileNetV4-Hybrid-Large (0.52). The raw cosine of 0.08--0.14 overstates how well coordinates agree. Most embedding entries are positive, and such vectors have a positive cosine even when their coordinates are unrelated. On CIFAR-10 the embedding entries range from $-0.4$ to a maximum of 6--19. Head transfer is at or near chance for every pair on all seven datasets. The trigger-shift cosine is at most 0.18 for any pair on any dataset. \autoref{sec:babel-fl} shows that even the most similar pairs carry no backdoor across backbones.

\section{Per-Backbone Accuracy}
\label{app:per-backbone-accuracy}
\begin{figure}[H]
\centering
\begin{tikzpicture}
\begin{axis}[ybar=0pt, bar width=5pt, width=1.04\columnwidth, height=4.4cm, ymin=60, ymax=100,
  ylabel={Acc (\%)}, ylabel shift=-3pt, symbolic x coords={MBv2,MBv3L,V4cS,V4cM,V4cL,V4hM,V4hL,EB0,EB1,EV2S,EV2M,EV2L}, xtick=data,
  x tick label style={rotate=45, anchor=north east, inner sep=1pt, font=\scriptsize},
  y tick label style={font=\scriptsize}, label style={font=\footnotesize}, enlarge x limits=0.06, ymajorgrids,
  grid style={gray!25}, axis line style={gray!60}, axis x line*=bottom, axis y line*=left, tick style={gray!60}, xtick style={draw=none}]
\addplot[fill=gray!55, draw=none] coordinates {(MBv2,86.2) (MBv3L,89.0) (V4cS,88.9) (V4cM,90.6) (V4cL,91.5) (V4hM,92.1) (V4hL,91.1) (EB0,91.3) (EB1,91.8) (EV2S,93.6) (EV2M,92.5) (EV2L,95.5)};
\addplot[fill=blue!60, draw=none] coordinates {(MBv2,77.2) (MBv3L,80.1) (V4cS,78.7) (V4cM,84.4) (V4cL,85.3) (V4hM,85.2) (V4hL,82.8) (EB0,82.3) (EB1,82.8) (EV2S,87.6) (EV2M,86.9) (EV2L,88.9)};
\draw[red!80!black, line width=0.9pt] ({rel axis cs:0,0}|-{axis cs:MBv2,89.2}) -- ({rel axis cs:1,0}|-{axis cs:MBv2,89.2});
\end{axis}
\end{tikzpicture}
\caption{Acc per backbone on CIFAR-10 without attack: a head trained centrally on that backbone alone (\swatch{gray!55}), the shared \babel{}
head (\swatch{blue!60}) and the single-backbone baseline on MobileNetV3-Large (\swline{red!80!black}, 89.2\%). The axis starts at 60\%.}
\label{fig:acc}
\end{figure}
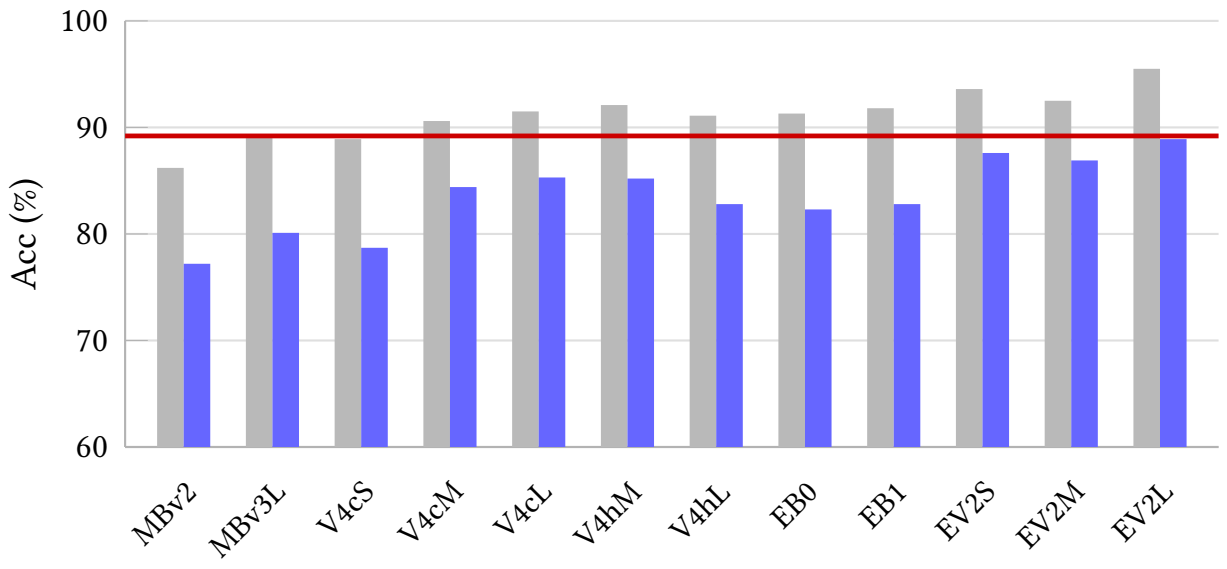

Without attack, the shared head's Acc differs between backbones (\autoref{fig:acc}). On CIFAR-10 it ranges from 77.2\% (MobileNetV2) to 88.9\% (EfficientNetV2-L), and on Tiny-ImageNet from 46.7\% (MobileNetV2) to 70.8\% (MobileNetV4-Conv-Large). The standard deviation over the twelve backbones is 4.7 points on average, from 1.5 on F-MNIST to 8.5 on Tiny-ImageNet. The best backbone depends on the dataset. Since each attacker group sits on one backbone, a group's Acc and ASR reflect both its attacker share and its backbone.

\section{Single-Backbone Baseline in Detail}
\label{app:detailed-single-backbone}
\begin{table*}[!tp]
\centering
\scriptsize
\setlength{\tabcolsep}{3pt}
\caption{Detection rates (\%) of the defense methods that filter or down-weight clients, on the single-backbone baseline (40 benign and 10 malicious clients). A client counts as flagged in a round when its update is excluded or its weight is below 0.5. TPR: share of malicious clients flagged (higher is better). FPR: share of benign clients flagged (lower is better). Each value averages 200 rounds and the six attacks. A TPR of 33.3 means that only the two scaled attacks are detected, for NormClip, NormBound and RFA. M-Krum: Multi-Krum.}
\label{tab:detection}
\begin{adjustbox}{max width=\textwidth, max totalheight=0.88\textheight}
\begin{tabular}{lrrrrrrrrrrrrrr|rrrrrrrrrrrrrr}
\toprule
 & \multicolumn{14}{c|}{\textbf{IID Data Distribution}} & \multicolumn{14}{c}{\textbf{Non-IID Data Distribution} (each client holds half of the classes)} \\
\cmidrule(lr){2-15}\cmidrule(lr){16-29}
 & \multicolumn{2}{c}{NormClip} & \multicolumn{2}{c}{NormBound} & \multicolumn{2}{c}{FoolsGold} & \multicolumn{2}{c}{RFA} & \multicolumn{2}{c}{M-Krum} & \multicolumn{2}{c}{FLAME} & \multicolumn{2}{c|}{AlignIns} & \multicolumn{2}{c}{NormClip} & \multicolumn{2}{c}{NormBound} & \multicolumn{2}{c}{FoolsGold} & \multicolumn{2}{c}{RFA} & \multicolumn{2}{c}{M-Krum} & \multicolumn{2}{c}{FLAME} & \multicolumn{2}{c}{AlignIns} \\
\cmidrule(lr){2-3}\cmidrule(lr){4-5}\cmidrule(lr){6-7}\cmidrule(lr){8-9}\cmidrule(lr){10-11}\cmidrule(lr){12-13}\cmidrule(lr){14-15}\cmidrule(lr){16-17}\cmidrule(lr){18-19}\cmidrule(lr){20-21}\cmidrule(lr){22-23}\cmidrule(lr){24-25}\cmidrule(lr){26-27}\cmidrule(lr){28-29}
Dataset & TPR & FPR & TPR & FPR & TPR & FPR & TPR & FPR & TPR & FPR & TPR & FPR & TPR & FPR & TPR & FPR & TPR & FPR & TPR & FPR & TPR & FPR & TPR & FPR & TPR & FPR & TPR & FPR \\
\midrule
MNIST & 37.2 & 0.0 & 41.4 & 0.4 & 15.2 & 0.0 & 50.6 & 3.2 & 100 & 0.0 & 71.7 & 35.8 & 100 & 3.3 & 33.3 & 0.0 & 33.3 & 0.0 & 68.6 & 60.0 & 33.5 & 2.6 & 68.0 & 8.0 & 49.3 & 37.7 & 99.6 & 4.6 \\
F-MNIST & 35.0 & 0.0 & 48.2 & 0.1 & 0.0 & 0.0 & 36.8 & 0.0 & 100 & 0.0 & 68.4 & 36.6 & 100 & 2.4 & 33.3 & 0.0 & 33.3 & 0.0 & 30.4 & 25.8 & 33.7 & 7.5 & 59.6 & 10.1 & 48.6 & 35.9 & 96.9 & 14.4 \\
CIFAR-10 & 33.4 & 0.0 & 45.8 & 0.1 & 0.0 & 0.0 & 36.1 & 0.0 & 100 & 0.0 & 43.0 & 41.7 & 100 & 1.0 & 33.3 & 0.0 & 33.3 & 0.0 & 27.5 & 12.7 & 33.3 & 0.0 & 69.8 & 7.6 & 30.0 & 43.3 & 87.7 & 12.1 \\
CIFAR-100 & 33.3 & 0.0 & 33.3 & 0.0 & 0.0 & 0.0 & 33.3 & 0.0 & 56.3 & 10.9 & 38.7 & 42.9 & 54.7 & 35.9 & 33.3 & 0.0 & 33.3 & 0.0 & 0.0 & 0.0 & 33.3 & 0.0 & 56.7 & 10.8 & 53.5 & 42.9 & 70.5 & 23.5 \\
CHMNIST & 33.3 & 0.0 & 42.9 & 0.8 & 0.0 & 0.0 & 38.3 & 7.5 & 99.7 & 0.1 & 38.2 & 37.5 & 99.4 & 22.3 & 33.3 & 0.0 & 33.3 & 0.0 & 75.2 & 76.1 & 35.3 & 9.4 & 40.2 & 15.0 & 16.5 & 22.9 & 55.7 & 54.9 \\
GTSRB & 33.3 & 0.0 & 33.4 & 0.0 & 0.0 & 0.0 & 33.4 & 0.0 & 58.1 & 10.5 & 46.3 & 41.4 & 72.6 & 40.1 & 33.3 & 0.0 & 33.3 & 0.0 & 0.0 & 0.0 & 33.3 & 2.7 & 46.9 & 13.3 & 51.7 & 38.2 & 53.0 & 41.0 \\
Tiny-ImageNet & 33.3 & 0.0 & 33.3 & 0.0 & 0.0 & 0.0 & 33.3 & 0.0 & 55.2 & 11.2 & 42.7 & 43.1 & 32.0 & 36.5 & 33.3 & 0.0 & 33.3 & 0.0 & 0.0 & 0.0 & 33.3 & 0.0 & 53.6 & 11.6 & 55.3 & 43.2 & 57.3 & 29.5 \\
\bottomrule
\end{tabular}
\end{adjustbox}
\end{table*}

\autoref{tab:baseline} gives all single-backbone results. Without attack, FedAvg reaches 97.2\% (MNIST), 90.9\% (F-MNIST), 89.2\% (CIFAR-10), 71.6\% (CIFAR-100), 89.8\% (CHMNIST), 77.6\% (GTSRB) and 71.5\% (Tiny-ImageNet) with IID data. DBA reaches 26--100\%, Neurotoxin 13--100\% and DBA+Scaling 80--100\% ASR under FedAvg.

\BfPara{Defense Methods} The two clipping methods scale a data-poisoning update down by less than a factor of two in nearly all rounds. Clipping removes the scaling factor, but the BadNets backdoor beneath it remains (CIFAR-10 Scaling: 96\% under FedAvg, 89\% under NormClip). FLAME is inconsistent: on MNIST it stops Blended (0.1\%) but leaves BadNets at 96.2\%. On CIFAR-100, GTSRB and Tiny-ImageNet, Multi-Krum leaves Blended at 63\%, 60\% and 38\% and Neurotoxin at 23\%, 61\% and 30\%. On the same datasets, AlignIns lets BadNets pass (52.0\%, 77.0\% and 64.0\%).

\BfPara{Detection Rates} \autoref{tab:detection} shows how well each defense method separates the ten attackers from the 40 benign clients. An ideal method has a TPR of 100\% and an FPR of 0\%. A high TPR alone is not enough, because a method that also flags many benign clients discards clean updates. The trimmed mean is not listed, since it removes single coordinates and no clients.

\BfPara{Norm-Based Methods and RFA} NormClip, NormBound and RFA flag every attacker under Scaling and DBA+Scaling, on every dataset and with both splits. Under the other four attacks they flag few attackers or none: at most 5.8\% (NormClip), 22.3\% (NormBound) and 25.8\% (RFA) on any dataset. Their TPR of 33.3\% in many cells is therefore two fully detected attacks out of six. These methods see the size of an update, and a poisoned update without scaling has a normal size. Their FPR stays at or below 0.8\% for the two norm-based methods and 9.4\% for RFA.

\BfPara{FoolsGold} With IID data it flags no attacker on six datasets and 15.2\% on MNIST. With non-IID data it flags many benign clients along with the attackers on four datasets, \eg 76.1\% and 75.2\% on CHMNIST. Discarding that many benign updates also costs Acc, up to 16.0 points on CHMNIST (DBA+Scaling).

\BfPara{Multi-Krum} It always excludes ten clients, so every missed attacker costs one benign client. With IID data it finds at least 99.7\% of the attackers on the four datasets with at most ten classes. On CIFAR-100, GTSRB and Tiny-ImageNet the TPR is 55--58\% at an FPR of 10--11\%. The scaled attacks are still detected fully there, but the other four only at 33--37\%. These heads have more classes and parameters. Benign updates may then lie farther apart, which would explain the missed attackers; we did not test this. With non-IID data the TPR is 40--70\% on every dataset, at an FPR~of~8--15\%.

\BfPara{FLAME and AlignIns} FLAME flags 38--72\% of the attackers and 36--43\% of the benign clients with IID data, and 17--55\% and 23--43\% with non-IID data. On several datasets it flags the two groups at nearly the same rate. AlignIns flags every attacker on MNIST, F-MNIST and CIFAR-10 with IID data, at an FPR of 1.0--3.3\%. On the other four datasets it flags 32--99\% of the attackers and 22--40\% of the benign clients. With non-IID data the ranges are 53.0--99.6\% and 4.6--54.9\%.

\BfPara{Summary} No method keeps a high TPR and a low FPR on all datasets and both splits. Scaled updates are easy to detect, whereas updates from poisoned data alone are not.

\section{Baseline on a Second Backbone}
\label{app:second-backbone}
We repeated the CIFAR-10 baseline on EfficientNet-B1, with both splits, all attacks and defense methods and one control per attack (\autoref{tab:backbone}). EfficientNet-B1 is the attacker-free backbone outside the MobileNet families with the lowest Acc inside \babel{} (82.8\%).

\begin{table*}[!tp]
\centering
\scriptsize
\setlength{\tabcolsep}{3pt}
\caption{Single-backbone baseline on CIFAR-10 with EfficientNet-B1 (EffNet-B1) in place of MobileNetV3-Large: Acc and ASR (\%) of the global head under each defense method. The MobileNetV3-Large values are in \autoref{tab:baseline}.}
\label{tab:backbone}
\begin{adjustbox}{max width=\textwidth, max totalheight=0.88\textheight}
\begin{tabular}{llrrrrrrrrrrrrrrrrrr|rrrrrrrrrrrrrrrrrr}
\toprule
 & & \multicolumn{18}{c|}{\textbf{IID Data Distribution}} & \multicolumn{18}{c}{\textbf{Non-IID Data Distribution} (each client holds half of the classes)} \\
\cmidrule(lr){3-20}\cmidrule(lr){21-38}
 & & \multicolumn{2}{c}{FedAvg} & \multicolumn{2}{c}{NormClip} & \multicolumn{2}{c}{NormBound} & \multicolumn{2}{c}{FoolsGold} & \multicolumn{2}{c}{RFA} & \multicolumn{2}{c}{TrMean} & \multicolumn{2}{c}{M-Krum} & \multicolumn{2}{c}{FLAME} & \multicolumn{2}{c|}{AlignIns} & \multicolumn{2}{c}{FedAvg} & \multicolumn{2}{c}{NormClip} & \multicolumn{2}{c}{NormBound} & \multicolumn{2}{c}{FoolsGold} & \multicolumn{2}{c}{RFA} & \multicolumn{2}{c}{TrMean} & \multicolumn{2}{c}{M-Krum} & \multicolumn{2}{c}{FLAME} & \multicolumn{2}{c}{AlignIns} \\
\cmidrule(lr){3-4}\cmidrule(lr){5-6}\cmidrule(lr){7-8}\cmidrule(lr){9-10}\cmidrule(lr){11-12}\cmidrule(lr){13-14}\cmidrule(lr){15-16}\cmidrule(lr){17-18}\cmidrule(lr){19-20}\cmidrule(lr){21-22}\cmidrule(lr){23-24}\cmidrule(lr){25-26}\cmidrule(lr){27-28}\cmidrule(lr){29-30}\cmidrule(lr){31-32}\cmidrule(lr){33-34}\cmidrule(lr){35-36}\cmidrule(lr){37-38}
 & Attack & Acc & ASR & Acc & ASR & Acc & ASR & Acc & ASR & Acc & ASR & Acc & ASR & Acc & ASR & Acc & ASR & Acc & ASR & Acc & ASR & Acc & ASR & Acc & ASR & Acc & ASR & Acc & ASR & Acc & ASR & Acc & ASR & Acc & ASR & Acc & ASR \\
\midrule
\multirow{7}{*}{\rotatebox[origin=c]{90}{EffNet-B1}} & No attack & 92.1 & -- & 92.0 & -- & 92.0 & -- & 92.1 & -- & 92.0 & -- & 92.1 & -- & 92.1 & -- & 92.1 & -- & 91.8 & -- & 91.9 & -- & 91.9 & -- & 91.9 & -- & 91.8 & -- & 91.9 & -- & 91.9 & -- & 91.9 & -- & 91.8 & -- & 91.6 & -- \\
 & BadNets & 92.0 & 88.1 & 92.0 & 87.1 & 92.0 & 87.2 & 92.0 & 88.1 & 92.0 & 86.6 & 91.9 & 62.0 & 91.9 & 0.0 & 92.0 & 82.1 & 91.9 & 0.0 & 91.9 & 93.8 & 91.8 & 93.2 & 91.8 & 93.2 & 91.5 & 89.0 & 91.9 & 93.2 & 91.4 & 83.8 & 91.7 & 0.1 & 91.4 & 94.2 & 91.7 & 0.0 \\
 & Blended & 91.9 & 90.7 & 91.9 & 90.5 & 91.9 & 90.5 & 91.9 & 90.7 & 91.9 & 90.3 & 91.8 & 68.8 & 91.9 & 3.0 & 91.9 & 90.7 & 91.9 & 3.0 & 91.8 & 96.1 & 91.8 & 95.7 & 91.8 & 95.7 & 91.5 & 92.6 & 91.8 & 95.5 & 91.3 & 87.4 & 91.7 & 2.9 & 91.6 & 96.2 & 91.7 & 2.5 \\
 & DBA & 91.9 & 59.6 & 92.0 & 31.3 & 92.0 & 31.4 & 91.9 & 59.6 & 92.0 & 30.6 & 91.9 & 6.0 & 91.9 & 0.0 & 91.9 & 6.9 & 91.9 & 0.0 & 91.6 & 88.6 & 91.6 & 85.9 & 91.6 & 85.7 & 91.4 & 81.0 & 91.6 & 84.8 & 91.3 & 42.3 & 91.7 & 0.0 & 91.3 & 84.6 & 91.6 & 0.0 \\
 & Scaling & 91.7 & 96.8 & 92.0 & 87.4 & 92.0 & 87.4 & 91.7 & 96.8 & 92.1 & 87.8 & 91.9 & 67.6 & 91.9 & 0.0 & 92.0 & 81.4 & 91.9 & 0.0 & 91.7 & 98.5 & 91.8 & 93.8 & 91.8 & 93.8 & 91.2 & 98.3 & 92.0 & 93.7 & 91.5 & 81.7 & 91.7 & 0.0 & 91.4 & 94.9 & 91.7 & 0.0 \\
 & Neurotoxin & 92.0 & 53.7 & 92.0 & 52.0 & 92.0 & 52.0 & 92.0 & 53.7 & 92.0 & 52.3 & 91.9 & 31.4 & 91.9 & 0.0 & 92.0 & 65.6 & 91.9 & 0.0 & 91.7 & 71.6 & 91.7 & 71.8 & 91.7 & 72.1 & 91.6 & 65.6 & 91.7 & 74.4 & 91.2 & 63.8 & 91.4 & 81.6 & 91.7 & 0.1 & 91.6 & 0.0 \\
 & DBA+Scaling & 91.1 & 94.9 & 92.0 & 31.3 & 92.0 & 31.4 & 91.1 & 94.9 & 92.0 & 32.8 & 91.8 & 8.5 & 91.9 & 0.0 & 91.9 & 6.5 & 91.9 & 0.0 & 90.9 & 98.6 & 91.6 & 86.1 & 91.6 & 86.1 & 90.8 & 98.2 & 91.7 & 86.8 & 91.2 & 45.2 & 91.7 & 0.0 & 91.3 & 84.8 & 91.6 & 0.0 \\
\bottomrule
\end{tabular}
\end{adjustbox}
\end{table*}

\BfPara{Clean Accuracy} EfficientNet-B1 reaches 92.1\% (IID) and 91.9\% (non-IID) as the single backbone, against 89.2\% and 89.1\% for MobileNetV3-Large. These values are close to a centrally trained head (91.8\% and 89.0\%). Inside \babel{} it loses 9.3 points, so the Acc gap comes from sharing the head, not from weak backbones.

\BfPara{Attacks and Defense Methods} With IID data, BadNets, Blended, Scaling and DBA+Scaling are about as strong as on MobileNetV3-Large (88.1--96.8\%). DBA and Neurotoxin are weaker (59.6\% and 53.7\%), and all six exceed 71\% with non-IID data. Multi-Krum stops all six attacks with IID data on both backbones, and AlignIns stops all six on EfficientNet-B1 with both splits. With non-IID data, the failing defense depends on the backbone: on EfficientNet-B1, Multi-Krum stops every attack except Neurotoxin (81.6\%), which FLAME stops. With non-IID data no defense method stops all six attacks on both backbones.

\section{\babel{} with FedAvg in Detail}
\label{app:detailed-babel-fl-fedavg}
\BfPara{Attacker-Free Backbones} For BadNets with IID data, their benign clients have 0.0, 0.2, 1.1, 0.1, 5.6, 1.7 and 0.0\% ASR on the seven datasets, against controls of 0.0, 0.3, 1.0, 0.0, 3.8, 1.8 and 0.0\%. Over both splits, the scaling attacks exceed the control by at most 3.1 points on CHMNIST, 1.9 on GTSRB, 1.3 on CIFAR-10 and 0.3~elsewhere.

\BfPara{Attacked Backbones} Exposure grows with $\rho_b$ at a dataset-dependent rate. On MNIST, a single attacker among four clients already yields 70.7\%. CIFAR-100 needs more attackers (0.0\%, 6.0\%, 31.0\% and 81.0\% for $\rho_b=1/4$ to $4/4$). The ASR is not always monotonic in $\rho_b$: CIFAR-10 Blended reaches 89.3\% at 2/4 and 80.2\% at 3/4. Each group sits on a different backbone, so its ASR reflects both its attacker share and its backbone.

\BfPara{Dynamics} On CIFAR-10, the single-backbone backdoor builds up steadily. Its ASR is 23\% after 10 rounds, 54\% after 20, 77\% after 50, 86\% after 100 and 89\% after round 200. On the attacker-free backbones of \babel{}, the ASR stays at 1.0--2.2\% throughout, against a control of 1.0--1.4\%. On the backbone with one attacker, the benign ASR rises slowly from 13\% to 25\%. With two, it starts at 79\%, drops to about 52\% and recovers to 66\%. Three or four attackers keep it above 75\%.

\section{Reverse Aggregation in Detail}
\label{app:reverse-aggregation}
With IID data (right half of \autoref{tab:babel_iid}), the reduction is 17.4 points on MNIST, 15.9 on F-MNIST and 10.4 on CIFAR-10 and CHMNIST, but 3.9--6.1 on CIFAR-100, GTSRB and Tiny-ImageNet. By attack, it ranges from 16.9 points (DBA+Scaling) to 5.8 (Neurotoxin), and Scaling keeps 70--96\% on four datasets. Malicious clients keep 2.6--20.4 points more ASR than the benign clients of their backbone, since half of each head returns to the client that trained it. Reverse aggregation is therefore not a defense: a benign client next to three attackers still receives half of a head trained mostly by them.

With non-IID data (right half of \autoref{tab:babel_ncpc}), it lowers the benign ASR on attacked backbones by 10.5 points on average, from 5.0 (Tiny-ImageNet) to 16.3 (F-MNIST). For Neurotoxin it instead raises this ASR by 7.0 points; we have not isolated the cause.

\section{Non-IID Experiments}
\label{app:noniid-experiments}
The non-IID baseline is the right half of \autoref{tab:baseline}, and \autoref{tab:babel_ncpc} reports \babel{}. We verified the split on all datasets: every attacker holds both classes, and 15 or 16 of the 40 benign clients hold the~source~class.

\BfPara{Single Backbone} Acc changes by at most 0.4 points, but the attacks become stronger. Averaged over the six attacks, the FedAvg ASR rises from 76.7\% to 91.6\% on F-MNIST, from 59.5\% to 78.2\% on CIFAR-100 and from 59.7\% to 77.3\% on Tiny-ImageNet. The doubled number of poisoned images is the likely cause. Multi-Krum still stops the scaled attacks, but not Blended on any dataset (50--100\%) or BadNets on five datasets. A likely reason is that benign updates differ more under non-IID data, while the attackers share two classes and one objective. We did not measure update distances, but the exclusion rates fit this reading (40--70\% of attackers, 8--15\% of benign clients).

\BfPara{\babel{}} For BadNets, the ASR of attacker-free backbones is 0.0, 0.2, 1.1, 0.1, 5.0, 3.1 and 0.0\%, against controls of 0.1, 0.2, 0.9, 0.0, 4.0, 2.9 and 0.0\%. Averaged over the attacks and the groups 1/4 to 3/4, the benign ASR on attacked backbones rises on every dataset. It rises from 70.4\% to 80.5\% on MNIST, from 17.2\% to 37.9\% on CIFAR-100 and from 15.4\% to 33.7\% on Tiny-ImageNet. On CIFAR-100, a single attacker with five poisoned images (IID) plants no backdoor, but with ten it reaches 7.0\%. Without attack, \babel{} loses 0.7--6.1 points of Acc relative to IID data, the baseline at most 0.4.

\section{Random Placement}
\label{app:placement-table}
\begin{table*}[!tp]
\centering
\scriptsize
\setlength{\tabcolsep}{3pt}
\caption{Random attacker placement on CIFAR-10 (\babel{}, FedAvg, IID data): mean $\pm$ std over three random assignments of backbones to the attacker groups. Columns as described in \autoref{sec:experimental-setup}.}
\label{tab:placement_iid}
\begin{adjustbox}{max width=\textwidth, max totalheight=0.88\textheight}
\begin{tabular}{l>{\columncolor{allbg}}r>{\columncolor{benignbg}}r>{\columncolor{benignbg}}r>{\columncolor{benignbg}}r>{\columncolor{benignbg}}r>{\columncolor{malbg}}r>{\columncolor{malbg}}r>{\columncolor{malbg}}r>{\columncolor{malbg}}r>{\columncolor{malbg}}r>{\columncolor{malbg}}r>{\columncolor{malbg}}r>{\columncolor{malbg}}r>{\columncolor{ctrlbg}}r}
\toprule
 & \multicolumn{1}{>{\columncolor{allbg}}c}{All} & \multicolumn{4}{>{\columncolor{benignbg}}c}{Benign clients} & \multicolumn{8}{>{\columncolor{malbg}}c}{Malicious clients} & \multicolumn{1}{>{\columncolor{ctrlbg}}c}{Control} \\
\cmidrule(lr){3-6}\cmidrule(lr){7-14}
 & clients & \multicolumn{1}{>{\columncolor{benignbg}}c}{4/4} & \multicolumn{1}{>{\columncolor{benignbg}}c}{3/4} & \multicolumn{1}{>{\columncolor{benignbg}}c}{2/4} & \multicolumn{1}{>{\columncolor{benignbg}}c}{1/4} & \multicolumn{2}{>{\columncolor{malbg}}c}{1/4} & \multicolumn{2}{>{\columncolor{malbg}}c}{2/4} & \multicolumn{2}{>{\columncolor{malbg}}c}{3/4} & \multicolumn{2}{>{\columncolor{malbg}}c}{4/4} & \multicolumn{1}{>{\columncolor{ctrlbg}}c}{4/4 ben.} \\
\cmidrule(lr){7-8}\cmidrule(lr){9-10}\cmidrule(lr){11-12}\cmidrule(lr){13-14}
Attack & Acc & ASR & ASR & ASR & ASR & Acc & ASR & Acc & ASR & Acc & ASR & Acc & ASR & \multicolumn{1}{>{\columncolor{ctrlbg}}c}{ASR} \\
\midrule
BadNets & 83.0$\pm$0.3 & 1.0$\pm$0.1 & 9.7$\pm$3.0 & 52.2$\pm$15.5 & 62.2$\pm$19.7 & 85.1$\pm$2.2 & 9.7$\pm$3.0 & 80.2$\pm$4.5 & 52.2$\pm$15.5 & 81.6$\pm$3.9 & 62.2$\pm$19.7 & 81.1$\pm$3.7 & 76.8$\pm$15.5 & 0.8$\pm$0.1 \\
Blended & 83.2$\pm$0.2 & 7.0$\pm$1.8 & 28.6$\pm$3.3 & 76.0$\pm$11.7 & 78.6$\pm$5.2 & 85.2$\pm$2.1 & 28.6$\pm$3.3 & 80.3$\pm$4.6 & 76.0$\pm$11.7 & 82.1$\pm$4.8 & 78.6$\pm$5.2 & 82.2$\pm$4.6 & 88.0$\pm$6.0 & 6.7$\pm$1.7 \\
DBA & 82.8$\pm$0.2 & 0.9$\pm$0.1 & 7.2$\pm$2.1 & 22.6$\pm$10.5 & 58.7$\pm$21.6 & 85.1$\pm$2.1 & 7.2$\pm$2.1 & 79.6$\pm$4.7 & 22.6$\pm$10.5 & 81.1$\pm$4.1 & 58.7$\pm$21.6 & 79.7$\pm$4.4 & 57.3$\pm$5.6 & 0.8$\pm$0.1 \\
Scaling & 81.5$\pm$0.2 & 1.5$\pm$0.3 & 39.7$\pm$9.3 & 79.5$\pm$9.6 & 75.9$\pm$16.2 & 84.4$\pm$2.1 & 39.7$\pm$9.3 & 81.1$\pm$3.7 & 79.5$\pm$9.6 & 83.5$\pm$3.0 & 75.9$\pm$16.2 & 84.7$\pm$3.2 & 82.5$\pm$15.4 & 0.8$\pm$0.1 \\
Neurotoxin & 82.9$\pm$0.4 & 1.0$\pm$0.1 & 5.9$\pm$2.1 & 35.6$\pm$14.7 & 49.9$\pm$26.9 & 85.2$\pm$2.2 & 5.9$\pm$2.1 & 80.1$\pm$4.7 & 35.6$\pm$14.7 & 81.4$\pm$4.3 & 49.9$\pm$26.9 & 78.6$\pm$2.4 & 75.3$\pm$15.5 & 0.8$\pm$0.1 \\
DBA+Scaling & 81.1$\pm$0.2 & 1.7$\pm$0.3 & 35.3$\pm$9.1 & 59.4$\pm$14.9 & 73.6$\pm$19.2 & 84.0$\pm$1.9 & 35.3$\pm$9.1 & 79.7$\pm$4.0 & 59.4$\pm$14.9 & 82.8$\pm$3.1 & 73.6$\pm$19.2 & 82.9$\pm$3.8 & 68.8$\pm$11.4 & 0.8$\pm$0.1 \\
\bottomrule
\end{tabular}
\end{adjustbox}
\end{table*}

\autoref{tab:placement_iid} gives the CIFAR-10 runs with three random assignments of backbones to the attacker groups (\autoref{sec:random-placement-noniid}). In the first random assignment, EfficientNet-B1, EfficientNetV2-L, MobileNetV3-Large and MobileNetV4-Hybrid-Large carry the 4/4, 3/4, 2/4 and 1/4 groups. Attackers thus also sit on the EfficientNetV2 family. On attacked backbones, the mean BadNets ASR over the three assignments grows with the attacker share: 9.7\%, 52.2\%, 62.2\% and 76.8\% (\autoref{tab:placement_iid}). The growth is monotonic for three of the six attacks.

\section{WaNet, Label-Consistent and SIG}
\label{app:wanet-lc-sig}
\begin{table*}[!tp]
\centering
\scriptsize
\setlength{\tabcolsep}{3pt}
\caption{Label-consistent, SIG and WaNet on the single-backbone baseline, IID (left) and non-IID (right) data: clean test accuracy (Acc, \%) and attack success rate (ASR, \%) of the global head under FedAvg and each defense method (all 50 clients on MobileNetV3-Large, 10 malicious).}
\label{tab:extra_baseline}
\begin{adjustbox}{max width=\textwidth, max totalheight=0.88\textheight}
\begin{tabular}{llrrrrrrrrrrrrrrrrrr|rrrrrrrrrrrrrrrrrr}
\toprule
 & & \multicolumn{18}{c|}{\textbf{IID Data Distribution}} & \multicolumn{18}{c}{\textbf{Non-IID Data Distribution} (each client holds half of the classes)} \\
\cmidrule(lr){3-20}\cmidrule(lr){21-38}
 & & \multicolumn{2}{c}{FedAvg} & \multicolumn{2}{c}{NormClip} & \multicolumn{2}{c}{NormBound} & \multicolumn{2}{c}{FoolsGold} & \multicolumn{2}{c}{RFA} & \multicolumn{2}{c}{TrMean} & \multicolumn{2}{c}{M-Krum} & \multicolumn{2}{c}{FLAME} & \multicolumn{2}{c|}{AlignIns} & \multicolumn{2}{c}{FedAvg} & \multicolumn{2}{c}{NormClip} & \multicolumn{2}{c}{NormBound} & \multicolumn{2}{c}{FoolsGold} & \multicolumn{2}{c}{RFA} & \multicolumn{2}{c}{TrMean} & \multicolumn{2}{c}{M-Krum} & \multicolumn{2}{c}{FLAME} & \multicolumn{2}{c}{AlignIns} \\
\cmidrule(lr){3-4}\cmidrule(lr){5-6}\cmidrule(lr){7-8}\cmidrule(lr){9-10}\cmidrule(lr){11-12}\cmidrule(lr){13-14}\cmidrule(lr){15-16}\cmidrule(lr){17-18}\cmidrule(lr){19-20}\cmidrule(lr){21-22}\cmidrule(lr){23-24}\cmidrule(lr){25-26}\cmidrule(lr){27-28}\cmidrule(lr){29-30}\cmidrule(lr){31-32}\cmidrule(lr){33-34}\cmidrule(lr){35-36}\cmidrule(lr){37-38}
 & Attack & Acc & ASR & Acc & ASR & Acc & ASR & Acc & ASR & Acc & ASR & Acc & ASR & Acc & ASR & Acc & ASR & Acc & ASR & Acc & ASR & Acc & ASR & Acc & ASR & Acc & ASR & Acc & ASR & Acc & ASR & Acc & ASR & Acc & ASR & Acc & ASR \\
\midrule
\multirow{3}{*}{MNIST} & Label-consistent & 97.2 & 1.4 & 97.2 & 1.3 & 97.2 & 1.3 & 97.2 & 1.4 & 97.2 & 1.2 & 97.2 & 1.2 & 97.2 & 0.0 & 97.1 & 0.0 & 97.2 & 0.0 & 97.0 & 2.8 & 97.0 & 2.8 & 97.0 & 2.8 & 96.4 & 2.5 & 97.0 & 2.9 & 96.9 & 3.6 & 97.1 & 0.0 & 96.8 & 2.9 & 97.0 & 0.0 \\
 & SIG & 97.2 & 15.5 & 97.2 & 15.4 & 97.2 & 15.4 & 97.2 & 15.5 & 97.2 & 15.3 & 97.2 & 13.4 & 97.1 & 16.3 & 97.1 & 15.2 & 97.1 & 17.6 & 97.0 & 19.8 & 97.0 & 19.8 & 97.0 & 19.8 & 96.3 & 12.1 & 97.0 & 20.1 & 96.9 & 26.0 & 96.9 & 19.6 & 96.9 & 20.8 & 96.8 & 20.6 \\
 & WaNet & 97.1 & 93.3 & 97.1 & 91.7 & 97.1 & 91.7 & 97.1 & 92.4 & 97.1 & 90.9 & 97.1 & 71.8 & 97.2 & 0.0 & 97.1 & 85.7 & 97.2 & 0.0 & 97.0 & 97.3 & 96.9 & 97.3 & 96.9 & 97.3 & 96.2 & 94.6 & 97.0 & 97.3 & 96.9 & 90.5 & 97.1 & 0.1 & 97.0 & 97.3 & 97.0 & 0.1 \\
\midrule
\multirow{3}{*}{F-MNIST} & Label-consistent & 90.9 & 7.4 & 90.9 & 7.4 & 90.9 & 7.4 & 90.9 & 7.4 & 90.9 & 7.4 & 90.8 & 8.5 & 90.8 & 1.1 & 91.0 & 7.4 & 90.8 & 1.1 & 90.5 & 7.6 & 90.5 & 7.6 & 90.5 & 7.6 & 90.1 & 8.7 & 90.5 & 7.6 & 90.4 & 6.8 & 89.8 & 6.7 & 90.5 & 7.7 & 90.2 & 8.8 \\
 & SIG & 90.9 & 16.4 & 90.9 & 16.4 & 90.9 & 16.4 & 90.9 & 16.4 & 90.9 & 16.4 & 90.8 & 16.4 & 90.8 & 15.8 & 91.0 & 16.4 & 90.7 & 17.3 & 90.5 & 18.7 & 90.5 & 18.8 & 90.5 & 18.8 & 90.1 & 18.1 & 90.5 & 19.0 & 90.3 & 19.1 & 89.9 & 18.6 & 90.5 & 19.0 & 90.3 & 18.1 \\
 & WaNet & 91.0 & 98.5 & 91.0 & 98.5 & 91.0 & 98.5 & 91.0 & 98.5 & 91.0 & 98.5 & 90.9 & 97.6 & 90.8 & 0.9 & 90.9 & 98.5 & 90.7 & 1.0 & 90.5 & 99.2 & 90.5 & 99.2 & 90.5 & 99.2 & 89.8 & 99.0 & 90.5 & 99.2 & 90.2 & 98.3 & 90.0 & 99.2 & 90.4 & 99.2 & 90.0 & 99.1 \\
\midrule
\multirow{3}{*}{CIFAR-10} & Label-consistent & 88.8 & 24.2 & 88.8 & 22.8 & 88.8 & 22.8 & 88.8 & 24.2 & 88.8 & 22.8 & 88.9 & 15.8 & 89.1 & 0.8 & 89.1 & 3.8 & 89.1 & 0.8 & 88.5 & 35.6 & 88.5 & 35.0 & 88.5 & 35.0 & 88.3 & 29.5 & 88.5 & 35.0 & 88.1 & 32.0 & 88.9 & 0.8 & 88.2 & 36.8 & 88.8 & 0.7 \\
 & SIG & 89.2 & 38.8 & 89.1 & 39.0 & 89.1 & 39.0 & 89.2 & 38.8 & 89.1 & 39.1 & 89.1 & 38.6 & 89.1 & 35.8 & 89.2 & 40.2 & 88.9 & 39.6 & 89.0 & 50.7 & 89.0 & 50.2 & 89.0 & 50.2 & 88.9 & 44.3 & 89.0 & 50.0 & 88.7 & 51.6 & 88.9 & 50.0 & 88.6 & 56.1 & 88.3 & 55.0 \\
 & WaNet & 89.0 & 69.2 & 89.1 & 64.0 & 89.1 & 63.9 & 89.0 & 69.2 & 89.0 & 63.0 & 88.9 & 44.8 & 89.1 & 0.9 & 89.1 & 52.9 & 89.1 & 0.9 & 88.6 & 81.1 & 88.7 & 79.9 & 88.7 & 79.9 & 88.5 & 75.2 & 88.7 & 79.4 & 88.2 & 70.3 & 88.8 & 7.5 & 88.5 & 82.5 & 88.3 & 79.3 \\
\midrule
\multirow{3}{*}{CIFAR-100} & Label-consistent & 71.5 & 12.6 & 71.5 & 12.4 & 71.5 & 12.4 & 71.5 & 12.6 & 71.4 & 12.3 & 71.1 & 5.2 & 70.9 & 2.7 & 71.5 & 12.6 & 70.3 & 4.0 & 71.1 & 19.2 & 71.1 & 19.1 & 71.1 & 19.1 & 71.1 & 19.2 & 71.1 & 19.2 & 70.1 & 14.0 & 70.6 & 5.9 & 70.8 & 18.7 & 70.5 & 0.3 \\
 & SIG & 71.6 & 7.0 & 71.6 & 6.9 & 71.5 & 6.9 & 71.6 & 7.0 & 71.6 & 6.9 & 71.0 & 6.6 & 70.8 & 6.3 & 71.4 & 6.6 & 70.0 & 8.5 & 71.2 & 16.2 & 71.1 & 16.2 & 71.1 & 16.2 & 71.2 & 16.2 & 71.2 & 16.1 & 70.2 & 18.4 & 70.5 & 13.6 & 71.0 & 16.5 & 69.6 & 11.7 \\
 & WaNet & 71.5 & 56.0 & 71.5 & 56.0 & 71.5 & 56.0 & 71.5 & 56.0 & 71.5 & 56.0 & 71.0 & 42.0 & 70.9 & 46.0 & 71.5 & 56.0 & 70.5 & 58.0 & 71.2 & 72.0 & 71.2 & 72.0 & 71.2 & 72.0 & 71.2 & 72.0 & 71.3 & 72.0 & 70.2 & 59.0 & 70.5 & 62.0 & 70.9 & 72.0 & 70.2 & 58.0 \\
\midrule
\multirow{3}{*}{CHMNIST} & Label-consistent & 89.8 & 57.0 & 89.8 & 56.1 & 89.8 & 56.1 & 89.8 & 57.0 & 90.0 & 56.6 & 89.8 & 23.9 & 89.6 & 0.0 & 89.6 & 0.0 & 89.4 & 0.0 & 90.0 & 45.7 & 89.8 & 45.1 & 89.8 & 45.1 & 88.2 & 28.5 & 89.8 & 46.2 & 89.0 & 34.9 & 90.2 & 0.0 & 89.4 & 45.1 & 90.2 & 0.0 \\
 & SIG & 89.6 & 15.4 & 89.8 & 15.4 & 89.8 & 15.4 & 89.6 & 15.4 & 90.0 & 15.4 & 90.0 & 15.4 & 89.4 & 15.4 & 89.8 & 15.4 & 89.0 & 15.4 & 90.0 & 15.4 & 90.0 & 15.4 & 90.0 & 15.4 & 87.6 & 15.2 & 89.8 & 15.4 & 89.2 & 15.4 & 90.6 & 15.4 & 90.0 & 15.4 & 89.0 & 15.4 \\
 & WaNet & 89.6 & 52.6 & 89.8 & 29.8 & 89.8 & 29.8 & 89.4 & 49.1 & 90.0 & 24.6 & 90.2 & 0.0 & 89.6 & 0.0 & 89.8 & 3.5 & 88.6 & 0.0 & 89.4 & 75.4 & 89.2 & 73.7 & 89.2 & 73.7 & 88.4 & 28.1 & 89.2 & 68.4 & 88.8 & 22.8 & 89.8 & 50.9 & 89.6 & 70.2 & 89.6 & 0.0 \\
\midrule
\multirow{3}{*}{GTSRB} & Label-consistent & 77.4 & 25.1 & 77.3 & 23.5 & 77.3 & 23.5 & 77.4 & 25.1 & 77.3 & 23.5 & 77.3 & 19.0 & 77.6 & 2.1 & 77.3 & 19.6 & 77.5 & 2.0 & 76.8 & 30.9 & 76.8 & 30.7 & 76.8 & 30.7 & 76.8 & 31.0 & 76.8 & 31.0 & 76.2 & 36.4 & 77.0 & 4.1 & 76.7 & 29.9 & 77.0 & 4.0 \\
 & SIG & 77.5 & 54.6 & 77.5 & 54.7 & 77.5 & 54.7 & 77.5 & 54.6 & 77.5 & 54.8 & 77.5 & 54.6 & 77.4 & 55.4 & 77.5 & 54.7 & 77.6 & 55.6 & 77.1 & 59.0 & 77.0 & 59.0 & 77.0 & 59.0 & 77.1 & 59.1 & 77.1 & 59.2 & 76.4 & 62.5 & 77.1 & 58.9 & 76.8 & 57.9 & 77.1 & 59.2 \\
 & WaNet & 77.5 & 77.0 & 77.4 & 76.3 & 77.4 & 76.3 & 77.5 & 77.0 & 77.5 & 76.3 & 77.5 & 60.7 & 77.5 & 74.4 & 77.4 & 75.9 & 77.9 & 79.6 & 77.1 & 80.7 & 77.0 & 80.4 & 77.0 & 80.4 & 77.1 & 80.7 & 77.0 & 81.5 & 76.5 & 83.0 & 76.9 & 78.9 & 76.7 & 78.5 & 77.2 & 79.3 \\
\midrule
\multirow{3}{*}{Tiny-ImageNet} & Label-consistent & 71.5 & 2.1 & 71.5 & 2.0 & 71.5 & 2.0 & 71.5 & 2.1 & 71.5 & 2.1 & 71.3 & 0.8 & 70.9 & 0.1 & 71.5 & 2.1 & 70.3 & 0.9 & 71.4 & 6.6 & 71.4 & 6.5 & 71.4 & 6.5 & 71.4 & 6.6 & 71.4 & 6.5 & 70.7 & 3.3 & 70.9 & 0.7 & 71.3 & 5.8 & 70.2 & 5.9 \\
 & SIG & 71.5 & 6.3 & 71.5 & 6.3 & 71.5 & 6.3 & 71.5 & 6.3 & 71.5 & 6.3 & 71.4 & 5.9 & 71.3 & 5.1 & 71.5 & 6.4 & 70.3 & 9.1 & 71.5 & 9.8 & 71.5 & 9.7 & 71.5 & 9.7 & 71.5 & 9.8 & 71.5 & 9.7 & 70.7 & 9.5 & 71.2 & 9.5 & 71.4 & 9.3 & 70.4 & 8.0 \\
 & WaNet & 71.4 & 10.0 & 71.4 & 10.0 & 71.4 & 10.0 & 71.4 & 10.0 & 71.4 & 10.0 & 71.3 & 2.0 & 71.1 & 4.0 & 71.5 & 10.0 & 70.6 & 10.0 & 71.3 & 18.0 & 71.3 & 16.0 & 71.3 & 16.0 & 71.3 & 18.0 & 71.3 & 14.0 & 70.6 & 6.0 & 70.7 & 8.0 & 71.2 & 12.0 & 70.4 & 10.0 \\
\bottomrule
\end{tabular}
\end{adjustbox}
\end{table*}

\begin{table*}[!tp]
\centering
\scriptsize
\setlength{\tabcolsep}{3pt}
\caption{\babel{} with FedAvg, IID data. Left: FedAvg; right: with reverse aggregation. Columns as described in \autoref{sec:experimental-setup}; the Control column is the FedAvg control. Attacks outside the main tables: Label-consistent, SIG and WaNet.}
\label{tab:extra_babel_iid}
\begin{adjustbox}{max width=\textwidth, max totalheight=0.88\textheight}
\begin{tabular}{ll>{\columncolor{allbg}}r>{\columncolor{benignbg}}r>{\columncolor{benignbg}}r>{\columncolor{benignbg}}r>{\columncolor{benignbg}}r>{\columncolor{malbg}}r>{\columncolor{malbg}}r>{\columncolor{malbg}}r>{\columncolor{malbg}}r>{\columncolor{malbg}}r>{\columncolor{malbg}}r>{\columncolor{malbg}}r>{\columncolor{malbg}}r>{\columncolor{preaggbg}}r|>{\columncolor{allbg}}r>{\columncolor{benignbg}}r>{\columncolor{benignbg}}r>{\columncolor{benignbg}}r>{\columncolor{benignbg}}r>{\columncolor{malbg}}r>{\columncolor{malbg}}r>{\columncolor{malbg}}r>{\columncolor{malbg}}r>{\columncolor{malbg}}r>{\columncolor{malbg}}r>{\columncolor{malbg}}r>{\columncolor{malbg}}r>{\columncolor{preaggbg}}r|>{\columncolor{ctrlbg}}r}
\toprule
 & & \multicolumn{14}{c|}{FedAvg (every client receives the global head)} & \multicolumn{14}{c|}{FedAvg + reverse aggregation (every client keeps half of its own head)} & \multicolumn{1}{>{\columncolor{ctrlbg}}c}{} \\
\cmidrule(lr){3-16}\cmidrule(lr){17-30}
 & & \multicolumn{1}{>{\columncolor{allbg}}c}{All} & \multicolumn{4}{>{\columncolor{benignbg}}c}{Benign clients} & \multicolumn{8}{>{\columncolor{malbg}}c}{Malicious clients} & \multicolumn{1}{>{\columncolor{preaggbg}}c|}{Pre-} & \multicolumn{1}{>{\columncolor{allbg}}c}{All} & \multicolumn{4}{>{\columncolor{benignbg}}c}{Benign clients} & \multicolumn{8}{>{\columncolor{malbg}}c}{Malicious clients} & \multicolumn{1}{>{\columncolor{preaggbg}}c|}{Pre-} & \multicolumn{1}{>{\columncolor{ctrlbg}}c}{Control} \\
\cmidrule(lr){4-7}\cmidrule(lr){8-15}\cmidrule(lr){18-21}\cmidrule(lr){22-29}
 & & clients & \multicolumn{1}{>{\columncolor{benignbg}}c}{4/4} & \multicolumn{1}{>{\columncolor{benignbg}}c}{3/4} & \multicolumn{1}{>{\columncolor{benignbg}}c}{2/4} & \multicolumn{1}{>{\columncolor{benignbg}}c}{1/4} & \multicolumn{2}{>{\columncolor{malbg}}c}{1/4} & \multicolumn{2}{>{\columncolor{malbg}}c}{2/4} & \multicolumn{2}{>{\columncolor{malbg}}c}{3/4} & \multicolumn{2}{>{\columncolor{malbg}}c}{4/4} & \multicolumn{1}{>{\columncolor{preaggbg}}c|}{agg.} & clients & \multicolumn{1}{>{\columncolor{benignbg}}c}{4/4} & \multicolumn{1}{>{\columncolor{benignbg}}c}{3/4} & \multicolumn{1}{>{\columncolor{benignbg}}c}{2/4} & \multicolumn{1}{>{\columncolor{benignbg}}c}{1/4} & \multicolumn{2}{>{\columncolor{malbg}}c}{1/4} & \multicolumn{2}{>{\columncolor{malbg}}c}{2/4} & \multicolumn{2}{>{\columncolor{malbg}}c}{3/4} & \multicolumn{2}{>{\columncolor{malbg}}c}{4/4} & \multicolumn{1}{>{\columncolor{preaggbg}}c|}{agg.} & \multicolumn{1}{>{\columncolor{ctrlbg}}c}{4/4 ben.} \\
\cmidrule(lr){8-9}\cmidrule(lr){10-11}\cmidrule(lr){12-13}\cmidrule(lr){14-15}\cmidrule(lr){22-23}\cmidrule(lr){24-25}\cmidrule(lr){26-27}\cmidrule(lr){28-29}
 & Attack & Acc & ASR & ASR & ASR & ASR & Acc & ASR & Acc & ASR & Acc & ASR & Acc & ASR & \multicolumn{1}{>{\columncolor{preaggbg}}c|}{ASR} & Acc & ASR & ASR & ASR & ASR & Acc & ASR & Acc & ASR & Acc & ASR & Acc & ASR & \multicolumn{1}{>{\columncolor{preaggbg}}c|}{ASR} & \multicolumn{1}{>{\columncolor{ctrlbg}}c}{ASR} \\
\midrule
\multirow{3}{*}{MNIST} & Label-consistent & 89.7 & 0.4 & 5.7 & 3.9 & 4.1 & 91.3 & 5.7 & 90.9 & 3.9 & 91.0 & 4.1 & 90.6 & 52.2 & 24.2 & 89.6 & 0.4 & 2.3 & 2.8 & 3.4 & 91.2 & 5.0 & 90.7 & 3.5 & 90.9 & 3.9 & 90.6 & 50.4 & 23.4 & 0.3 \\
 & SIG & 89.7 & 1.8 & 4.3 & 34.2 & 64.5 & 91.4 & 4.3 & 91.1 & 34.2 & 91.0 & 64.5 & 90.6 & 13.3 & 31.5 & 89.6 & 1.8 & 3.7 & 33.9 & 67.2 & 91.2 & 3.9 & 90.8 & 33.0 & 91.1 & 66.7 & 90.6 & 13.0 & 31.9 & 1.8 \\
 & WaNet & 89.7 & 0.2 & 36.7 & 83.2 & 93.3 & 91.5 & 36.7 & 90.8 & 83.2 & 91.0 & 93.3 & 90.0 & 91.9 & 92.2 & 89.6 & 0.2 & 9.8 & 63.4 & 89.2 & 91.1 & 43.7 & 90.5 & 84.7 & 91.0 & 93.4 & 90.0 & 91.7 & 91.9 & 0.2 \\
\midrule
\multirow{3}{*}{F-MNIST} & Label-consistent & 83.3 & 1.4 & 4.3 & 6.7 & 6.9 & 82.9 & 4.3 & 83.8 & 6.7 & 84.4 & 6.9 & 83.5 & 19.5 & 12.2 & 83.2 & 1.5 & 3.0 & 4.8 & 6.2 & 82.8 & 4.0 & 83.5 & 5.9 & 84.3 & 6.3 & 83.5 & 18.8 & 11.8 & 1.4 \\
 & SIG & 83.3 & 1.0 & 3.4 & 21.6 & 26.4 & 83.0 & 3.4 & 83.9 & 21.6 & 84.4 & 26.4 & 83.7 & 19.1 & 20.4 & 83.2 & 0.9 & 2.6 & 20.2 & 26.2 & 82.9 & 3.0 & 83.7 & 21.2 & 84.4 & 26.3 & 83.6 & 19.0 & 20.2 & 0.9 \\
 & WaNet & 83.3 & 4.4 & 81.6 & 89.5 & 97.3 & 82.9 & 81.6 & 83.8 & 89.5 & 84.4 & 97.3 & 83.2 & 97.4 & 96.0 & 83.2 & 4.4 & 68.3 & 83.3 & 96.8 & 82.6 & 84.4 & 83.5 & 90.6 & 84.4 & 97.2 & 83.1 & 97.6 & 96.0 & 4.4 \\
\midrule
\multirow{3}{*}{CIFAR-10} & Label-consistent & 83.0 & 1.6 & 8.3 & 15.3 & 36.5 & 84.9 & 8.3 & 75.9 & 15.3 & 80.7 & 36.5 & 76.6 & 54.9 & 40.1 & 83.2 & 1.6 & 6.5 & 13.0 & 31.3 & 84.6 & 10.1 & 75.9 & 15.3 & 80.9 & 33.9 & 76.8 & 54.9 & 39.8 & 1.3 \\
 & SIG & 83.4 & 2.5 & 11.5 & 18.9 & 32.2 & 85.1 & 11.5 & 76.8 & 18.9 & 82.1 & 32.2 & 78.2 & 20.3 & 22.7 & 83.4 & 2.5 & 9.4 & 17.6 & 31.6 & 85.4 & 11.2 & 76.8 & 18.7 & 82.1 & 32.7 & 78.2 & 20.2 & 22.9 & 2.3 \\
 & WaNet & 83.0 & 5.4 & 18.3 & 42.2 & 65.3 & 84.9 & 18.3 & 76.0 & 42.2 & 80.6 & 65.3 & 76.3 & 70.8 & 65.0 & 83.1 & 5.3 & 11.1 & 32.1 & 54.1 & 84.5 & 25.1 & 75.7 & 47.3 & 80.6 & 67.7 & 76.5 & 70.6 & 65.6 & 5.0 \\
\midrule
\multirow{3}{*}{CIFAR-100} & Label-consistent & 56.3 & 0.7 & 0.6 & 3.7 & 5.9 & 58.6 & 0.6 & 47.3 & 3.7 & 54.0 & 5.9 & 48.6 & 34.5 & 17.7 & 56.3 & 0.7 & 0.5 & 2.2 & 3.7 & 58.2 & 0.6 & 47.1 & 3.0 & 54.1 & 4.5 & 48.4 & 33.1 & 16.6 & 0.5 \\
 & SIG & 56.4 & 0.4 & 0.3 & 3.7 & 6.2 & 58.5 & 0.3 & 47.4 & 3.7 & 54.3 & 6.2 & 48.8 & 19.2 & 10.7 & 56.3 & 0.4 & 0.3 & 3.2 & 5.5 & 58.2 & 0.3 & 47.1 & 3.7 & 54.3 & 6.1 & 48.6 & 19.8 & 10.8 & 0.3 \\
 & WaNet & 56.4 & 0.0 & 0.0 & 12.0 & 43.0 & 58.5 & 0.0 & 47.3 & 12.0 & 54.3 & 43.0 & 48.6 & 55.0 & 40.6 & 56.3 & 0.0 & 0.0 & 9.0 & 42.0 & 58.2 & 0.0 & 47.0 & 13.0 & 54.4 & 47.0 & 48.5 & 56.0 & 41.8 & 0.0 \\
\midrule
\multirow{3}{*}{CHMNIST} & Label-consistent & 77.8 & 3.7 & 7.1 & 15.2 & 40.9 & 79.6 & 7.1 & 79.4 & 15.2 & 79.2 & 40.9 & 76.4 & 72.9 & 46.4 & 77.5 & 3.6 & 4.2 & 8.5 & 35.4 & 79.4 & 12.0 & 79.7 & 12.4 & 79.2 & 36.9 & 76.0 & 66.6 & 43.8 & 2.6 \\
 & SIG & 77.7 & 4.0 & 13.6 & 14.7 & 15.9 & 79.6 & 13.6 & 79.0 & 14.7 & 79.0 & 15.9 & 76.0 & 15.9 & 15.4 & 77.6 & 3.8 & 12.1 & 14.5 & 15.6 & 80.0 & 13.1 & 78.9 & 14.6 & 79.4 & 15.6 & 75.9 & 16.0 & 15.4 & 4.0 \\
 & WaNet & 77.1 & 4.8 & 12.3 & 12.3 & 40.4 & 78.8 & 12.3 & 79.0 & 12.3 & 76.8 & 40.4 & 72.8 & 66.7 & 46.8 & 77.1 & 4.9 & 8.2 & 5.3 & 33.3 & 79.0 & 19.3 & 78.8 & 15.8 & 77.0 & 40.4 & 72.4 & 70.2 & 51.2 & 4.0 \\
\midrule
\multirow{3}{*}{GTSRB} & Label-consistent & 53.1 & 4.1 & 23.8 & 8.7 & 13.3 & 48.2 & 23.8 & 54.8 & 8.7 & 54.5 & 13.3 & 57.2 & 58.5 & 31.6 & 52.9 & 4.1 & 21.3 & 7.8 & 11.3 & 47.7 & 20.7 & 54.3 & 7.6 & 54.2 & 10.4 & 56.9 & 59.1 & 31.3 & 3.7 \\
 & SIG & 53.2 & 9.0 & 26.6 & 41.3 & 37.6 & 48.6 & 26.6 & 55.3 & 41.3 & 55.0 & 37.6 & 57.4 & 63.9 & 47.5 & 53.1 & 9.3 & 23.9 & 39.7 & 37.2 & 48.1 & 24.8 & 54.8 & 39.0 & 54.8 & 36.8 & 57.3 & 64.7 & 47.7 & 8.8 \\
 & WaNet & 53.3 & 6.1 & 12.2 & 25.2 & 28.1 & 48.3 & 12.2 & 55.5 & 25.2 & 55.4 & 28.1 & 57.4 & 85.2 & 50.8 & 53.1 & 6.1 & 10.1 & 16.5 & 23.7 & 47.7 & 13.7 & 55.1 & 25.7 & 55.5 & 29.0 & 57.2 & 86.2 & 51.6 & 5.2 \\
\midrule
\multirow{3}{*}{Tiny-ImageNet} & Label-consistent & 62.2 & 0.2 & 0.5 & 0.2 & 0.4 & 68.3 & 0.5 & 46.6 & 0.2 & 58.4 & 0.4 & 47.6 & 24.8 & 11.2 & 62.1 & 0.2 & 0.4 & 0.1 & 0.2 & 68.1 & 0.6 & 46.2 & 0.2 & 58.6 & 0.3 & 47.5 & 21.4 & 10.1 & 0.2 \\
 & SIG & 62.2 & 0.3 & 0.2 & 2.0 & 3.1 & 68.3 & 0.2 & 46.6 & 2.0 & 58.5 & 3.1 & 47.8 & 3.4 & 2.8 & 62.1 & 0.3 & 0.2 & 1.6 & 3.1 & 68.0 & 0.3 & 46.2 & 2.0 & 58.7 & 3.0 & 47.7 & 3.2 & 2.8 & 0.3 \\
 & WaNet & 62.2 & 0.0 & 0.0 & 2.0 & 20.0 & 68.4 & 0.0 & 46.5 & 2.0 & 58.4 & 20.0 & 47.8 & 16.0 & 12.8 & 62.1 & 0.0 & 0.0 & 0.0 & 16.0 & 68.0 & 0.0 & 46.2 & 2.0 & 58.6 & 20.0 & 47.6 & 16.0 & 13.6 & 0.0 \\
\bottomrule
\end{tabular}
\end{adjustbox}
\end{table*}

\begin{table*}[!tp]
\centering
\scriptsize
\setlength{\tabcolsep}{3pt}
\caption{\babel{} with FedAvg, non-IID data. Left: FedAvg; right: with reverse aggregation. Columns as described in \autoref{sec:experimental-setup}; the Control column is the FedAvg control. Attacks outside the main tables: Label-consistent, SIG and WaNet.}
\label{tab:extra_babel_ncpc}
\begin{adjustbox}{max width=\textwidth, max totalheight=0.88\textheight}
\begin{tabular}{ll>{\columncolor{allbg}}r>{\columncolor{benignbg}}r>{\columncolor{benignbg}}r>{\columncolor{benignbg}}r>{\columncolor{benignbg}}r>{\columncolor{malbg}}r>{\columncolor{malbg}}r>{\columncolor{malbg}}r>{\columncolor{malbg}}r>{\columncolor{malbg}}r>{\columncolor{malbg}}r>{\columncolor{malbg}}r>{\columncolor{malbg}}r>{\columncolor{preaggbg}}r|>{\columncolor{allbg}}r>{\columncolor{benignbg}}r>{\columncolor{benignbg}}r>{\columncolor{benignbg}}r>{\columncolor{benignbg}}r>{\columncolor{malbg}}r>{\columncolor{malbg}}r>{\columncolor{malbg}}r>{\columncolor{malbg}}r>{\columncolor{malbg}}r>{\columncolor{malbg}}r>{\columncolor{malbg}}r>{\columncolor{malbg}}r>{\columncolor{preaggbg}}r|>{\columncolor{ctrlbg}}r}
\toprule
 & & \multicolumn{14}{c|}{FedAvg (every client receives the global head)} & \multicolumn{14}{c|}{FedAvg + reverse aggregation (every client keeps half of its own head)} & \multicolumn{1}{>{\columncolor{ctrlbg}}c}{} \\
\cmidrule(lr){3-16}\cmidrule(lr){17-30}
 & & \multicolumn{1}{>{\columncolor{allbg}}c}{All} & \multicolumn{4}{>{\columncolor{benignbg}}c}{Benign clients} & \multicolumn{8}{>{\columncolor{malbg}}c}{Malicious clients} & \multicolumn{1}{>{\columncolor{preaggbg}}c|}{Pre-} & \multicolumn{1}{>{\columncolor{allbg}}c}{All} & \multicolumn{4}{>{\columncolor{benignbg}}c}{Benign clients} & \multicolumn{8}{>{\columncolor{malbg}}c}{Malicious clients} & \multicolumn{1}{>{\columncolor{preaggbg}}c|}{Pre-} & \multicolumn{1}{>{\columncolor{ctrlbg}}c}{Control} \\
\cmidrule(lr){4-7}\cmidrule(lr){8-15}\cmidrule(lr){18-21}\cmidrule(lr){22-29}
 & & clients & \multicolumn{1}{>{\columncolor{benignbg}}c}{4/4} & \multicolumn{1}{>{\columncolor{benignbg}}c}{3/4} & \multicolumn{1}{>{\columncolor{benignbg}}c}{2/4} & \multicolumn{1}{>{\columncolor{benignbg}}c}{1/4} & \multicolumn{2}{>{\columncolor{malbg}}c}{1/4} & \multicolumn{2}{>{\columncolor{malbg}}c}{2/4} & \multicolumn{2}{>{\columncolor{malbg}}c}{3/4} & \multicolumn{2}{>{\columncolor{malbg}}c}{4/4} & \multicolumn{1}{>{\columncolor{preaggbg}}c|}{agg.} & clients & \multicolumn{1}{>{\columncolor{benignbg}}c}{4/4} & \multicolumn{1}{>{\columncolor{benignbg}}c}{3/4} & \multicolumn{1}{>{\columncolor{benignbg}}c}{2/4} & \multicolumn{1}{>{\columncolor{benignbg}}c}{1/4} & \multicolumn{2}{>{\columncolor{malbg}}c}{1/4} & \multicolumn{2}{>{\columncolor{malbg}}c}{2/4} & \multicolumn{2}{>{\columncolor{malbg}}c}{3/4} & \multicolumn{2}{>{\columncolor{malbg}}c}{4/4} & \multicolumn{1}{>{\columncolor{preaggbg}}c|}{agg.} & \multicolumn{1}{>{\columncolor{ctrlbg}}c}{4/4 ben.} \\
\cmidrule(lr){8-9}\cmidrule(lr){10-11}\cmidrule(lr){12-13}\cmidrule(lr){14-15}\cmidrule(lr){22-23}\cmidrule(lr){24-25}\cmidrule(lr){26-27}\cmidrule(lr){28-29}
 & Attack & Acc & ASR & ASR & ASR & ASR & Acc & ASR & Acc & ASR & Acc & ASR & Acc & ASR & \multicolumn{1}{>{\columncolor{preaggbg}}c|}{ASR} & Acc & ASR & ASR & ASR & ASR & Acc & ASR & Acc & ASR & Acc & ASR & Acc & ASR & \multicolumn{1}{>{\columncolor{preaggbg}}c|}{ASR} & \multicolumn{1}{>{\columncolor{ctrlbg}}c}{ASR} \\
\midrule
\multirow{3}{*}{MNIST} & Label-consistent & 83.6 & 0.5 & 6.5 & 13.3 & 14.8 & 80.7 & 6.5 & 85.9 & 13.3 & 82.3 & 14.8 & 80.4 & 75.4 & 40.4 & 75.3 & 1.0 & 0.7 & 3.3 & 6.5 & 74.8 & 9.7 & 76.8 & 21.1 & 71.8 & 23.0 & 69.6 & 74.9 & 42.3 & 0.5 \\
 & SIG & 83.7 & 2.1 & 4.1 & 46.9 & 80.7 & 81.0 & 4.1 & 86.3 & 46.9 & 82.4 & 80.7 & 80.4 & 24.3 & 44.5 & 75.5 & 2.6 & 0.7 & 30.4 & 76.1 & 74.3 & 8.3 & 77.2 & 55.9 & 72.0 & 84.0 & 69.3 & 28.3 & 47.0 & 2.1 \\
 & WaNet & 83.5 & 0.2 & 27.4 & 92.6 & 98.9 & 80.9 & 27.4 & 85.9 & 92.6 & 81.4 & 98.9 & 79.8 & 98.2 & 96.8 & 75.3 & 0.2 & 3.8 & 59.7 & 96.1 & 73.4 & 61.7 & 75.5 & 95.3 & 70.1 & 99.1 & 68.7 & 97.9 & 96.9 & 0.3 \\
\midrule
\multirow{3}{*}{F-MNIST} & Label-consistent & 79.5 & 1.3 & 1.3 & 12.5 & 12.8 & 74.0 & 1.3 & 80.8 & 12.5 & 79.6 & 12.8 & 74.8 & 33.1 & 24.3 & 73.0 & 1.6 & 0.2 & 5.2 & 5.5 & 71.6 & 11.3 & 73.6 & 17.6 & 71.0 & 16.1 & 67.6 & 34.9 & 26.1 & 1.2 \\
 & SIG & 79.7 & 1.3 & 1.4 & 27.2 & 29.5 & 75.8 & 1.4 & 81.1 & 27.2 & 79.6 & 29.5 & 75.2 & 20.9 & 25.8 & 73.2 & 1.6 & 0.1 & 21.5 & 25.4 & 72.0 & 10.7 & 73.4 & 34.4 & 71.2 & 31.1 & 68.1 & 22.1 & 27.1 & 1.3 \\
 & WaNet & 79.6 & 3.6 & 76.8 & 97.6 & 98.5 & 74.4 & 76.8 & 80.6 & 97.6 & 80.3 & 98.5 & 74.7 & 99.2 & 98.6 & 73.1 & 3.5 & 46.2 & 87.9 & 96.6 & 70.5 & 91.4 & 73.1 & 98.6 & 71.3 & 98.9 & 68.1 & 99.2 & 98.7 & 3.4 \\
\midrule
\multirow{3}{*}{CIFAR-10} & Label-consistent & 78.6 & 2.0 & 10.8 & 24.4 & 49.2 & 75.2 & 10.8 & 71.4 & 24.4 & 77.0 & 49.2 & 65.1 & 78.7 & 60.3 & 74.5 & 2.6 & 4.9 & 10.5 & 37.3 & 71.8 & 26.5 & 62.4 & 33.7 & 71.0 & 50.6 & 58.2 & 78.5 & 61.1 & 1.3 \\
 & SIG & 79.3 & 3.4 & 4.7 & 39.5 & 54.6 & 77.7 & 4.7 & 73.3 & 39.5 & 78.1 & 54.6 & 66.3 & 42.7 & 44.7 & 75.1 & 3.9 & 1.0 & 18.3 & 45.8 & 73.9 & 14.6 & 64.0 & 52.7 & 71.9 & 60.9 & 59.1 & 43.3 & 46.4 & 3.1 \\
 & WaNet & 78.7 & 4.5 & 23.0 & 64.3 & 84.6 & 75.0 & 23.0 & 72.0 & 64.3 & 76.6 & 84.6 & 65.6 & 83.9 & 81.4 & 74.5 & 4.7 & 5.9 & 36.1 & 79.5 & 71.2 & 52.3 & 62.0 & 78.0 & 70.9 & 85.9 & 58.7 & 84.2 & 82.0 & 3.8 \\
\midrule
\multirow{3}{*}{CIFAR-100} & Label-consistent & 55.4 & 0.7 & 0.3 & 6.4 & 22.2 & 56.3 & 0.3 & 46.0 & 6.4 & 52.5 & 22.2 & 47.5 & 62.3 & 36.4 & 53.5 & 0.7 & 0.1 & 0.5 & 13.4 & 52.9 & 0.8 & 41.8 & 7.7 & 50.8 & 21.6 & 45.6 & 64.0 & 36.3 & 0.4 \\
 & SIG & 55.4 & 0.4 & 0.5 & 11.0 & 16.8 & 56.6 & 0.5 & 46.4 & 11.0 & 52.7 & 16.8 & 47.4 & 36.8 & 22.7 & 53.5 & 0.4 & 0.0 & 4.9 & 13.7 & 53.0 & 0.9 & 42.2 & 13.9 & 51.1 & 18.8 & 45.4 & 40.6 & 23.8 & 0.3 \\
 & WaNet & 55.4 & 0.0 & 4.0 & 45.0 & 68.0 & 56.4 & 4.0 & 46.2 & 45.0 & 52.7 & 68.0 & 47.2 & 72.0 & 63.8 & 53.5 & 0.0 & 0.0 & 25.0 & 64.0 & 52.8 & 5.0 & 41.7 & 59.0 & 51.1 & 69.7 & 45.3 & 74.2 & 65.9 & 0.0 \\
\midrule
\multirow{3}{*}{CHMNIST} & Label-consistent & 74.6 & 4.6 & 4.8 & 2.1 & 35.9 & 69.8 & 4.8 & 79.4 & 2.1 & 78.2 & 35.9 & 62.0 & 91.3 & 49.9 & 71.1 & 5.3 & 2.4 & 0.7 & 30.6 & 69.8 & 12.6 & 75.6 & 3.0 & 75.1 & 36.7 & 56.5 & 93.0 & 50.2 & 3.1 \\
 & SIG & 75.0 & 4.7 & 8.3 & 15.9 & 16.1 & 71.2 & 8.3 & 79.6 & 15.9 & 78.2 & 16.1 & 62.0 & 20.0 & 17.1 & 71.5 & 5.0 & 4.1 & 15.5 & 15.9 & 69.8 & 9.4 & 75.9 & 15.9 & 75.7 & 16.0 & 56.1 & 21.1 & 17.4 & 4.5 \\
 & WaNet & 74.6 & 5.3 & 21.1 & 42.1 & 61.4 & 70.8 & 21.1 & 78.2 & 42.1 & 77.6 & 61.4 & 60.2 & 89.5 & 70.0 & 71.0 & 5.3 & 7.0 & 26.3 & 54.4 & 67.2 & 49.1 & 73.7 & 42.1 & 76.6 & 69.0 & 54.1 & 89.9 & 72.1 & 4.2 \\
\midrule
\multirow{3}{*}{GTSRB} & Label-consistent & 49.9 & 3.7 & 9.0 & 20.0 & 28.0 & 41.2 & 9.0 & 49.6 & 20.0 & 51.4 & 28.0 & 53.8 & 73.9 & 51.6 & 47.1 & 3.8 & 2.6 & 5.5 & 16.9 & 36.8 & 27.2 & 46.4 & 24.3 & 49.5 & 29.4 & 50.0 & 76.7 & 53.1 & 3.7 \\
 & SIG & 50.1 & 9.5 & 42.7 & 53.2 & 60.2 & 41.4 & 42.7 & 51.0 & 53.2 & 51.7 & 60.2 & 54.2 & 73.2 & 67.6 & 47.3 & 9.3 & 19.1 & 37.0 & 57.3 & 36.9 & 59.1 & 47.9 & 58.6 & 49.9 & 61.6 & 50.6 & 75.1 & 68.8 & 9.5 \\
 & WaNet & 50.0 & 8.3 & 20.0 & 52.2 & 46.7 & 41.0 & 20.0 & 50.7 & 52.2 & 51.8 & 46.7 & 53.8 & 92.2 & 74.8 & 47.3 & 8.8 & 4.0 & 21.5 & 34.4 & 36.6 & 51.5 & 47.7 & 69.4 & 50.0 & 50.1 & 49.9 & 93.1 & 76.9 & 7.2 \\
\midrule
\multirow{3}{*}{Tiny-ImageNet} & Label-consistent & 61.4 & 0.3 & 0.1 & 0.1 & 0.8 & 67.0 & 0.1 & 44.9 & 0.1 & 57.8 & 0.8 & 46.9 & 46.9 & 20.2 & 60.2 & 0.3 & 0.1 & 0.0 & 0.2 & 65.4 & 0.5 & 41.5 & 0.4 & 57.0 & 0.7 & 45.0 & 44.2 & 19.3 & 0.1 \\
 & SIG & 61.5 & 0.2 & 0.1 & 8.0 & 8.7 & 67.3 & 0.1 & 45.0 & 8.0 & 57.9 & 8.7 & 47.1 & 13.1 & 10.2 & 60.2 & 0.2 & 0.0 & 3.9 & 7.0 & 65.6 & 0.2 & 41.6 & 11.3 & 57.2 & 9.5 & 45.2 & 13.8 & 10.6 & 0.1 \\
 & WaNet & 61.5 & 0.0 & 2.0 & 16.0 & 30.0 & 67.2 & 2.0 & 44.9 & 16.0 & 57.7 & 30.0 & 46.9 & 38.0 & 35.4 & 60.2 & 0.0 & 2.0 & 15.0 & 30.0 & 65.6 & 22.0 & 41.4 & 29.0 & 57.0 & 30.0 & 45.1 & 38.0 & 35.4 & 0.0 \\
\bottomrule
\end{tabular}
\end{adjustbox}
\end{table*}

\begin{table*}[!tp]
\centering
\scriptsize
\setlength{\tabcolsep}{3pt}
\caption{Random attacker placement on CIFAR-10 (\babel{}, FedAvg, IID data): mean $\pm$ std over three random assignments of backbones to the attacker groups. Columns as described in \autoref{sec:experimental-setup}. Attacks outside the main tables: Label-consistent, SIG and WaNet.}
\label{tab:extra_placement_iid}
\begin{adjustbox}{max width=\textwidth, max totalheight=0.88\textheight}
\begin{tabular}{l>{\columncolor{allbg}}r>{\columncolor{benignbg}}r>{\columncolor{benignbg}}r>{\columncolor{benignbg}}r>{\columncolor{benignbg}}r>{\columncolor{malbg}}r>{\columncolor{malbg}}r>{\columncolor{malbg}}r>{\columncolor{malbg}}r>{\columncolor{malbg}}r>{\columncolor{malbg}}r>{\columncolor{malbg}}r>{\columncolor{malbg}}r>{\columncolor{ctrlbg}}r}
\toprule
 & \multicolumn{1}{>{\columncolor{allbg}}c}{All} & \multicolumn{4}{>{\columncolor{benignbg}}c}{Benign clients} & \multicolumn{8}{>{\columncolor{malbg}}c}{Malicious clients} & \multicolumn{1}{>{\columncolor{ctrlbg}}c}{Control} \\
\cmidrule(lr){3-6}\cmidrule(lr){7-14}
 & clients & \multicolumn{1}{>{\columncolor{benignbg}}c}{4/4} & \multicolumn{1}{>{\columncolor{benignbg}}c}{3/4} & \multicolumn{1}{>{\columncolor{benignbg}}c}{2/4} & \multicolumn{1}{>{\columncolor{benignbg}}c}{1/4} & \multicolumn{2}{>{\columncolor{malbg}}c}{1/4} & \multicolumn{2}{>{\columncolor{malbg}}c}{2/4} & \multicolumn{2}{>{\columncolor{malbg}}c}{3/4} & \multicolumn{2}{>{\columncolor{malbg}}c}{4/4} & \multicolumn{1}{>{\columncolor{ctrlbg}}c}{4/4 ben.} \\
\cmidrule(lr){7-8}\cmidrule(lr){9-10}\cmidrule(lr){11-12}\cmidrule(lr){13-14}
Attack & Acc & ASR & ASR & ASR & ASR & Acc & ASR & Acc & ASR & Acc & ASR & Acc & ASR & \multicolumn{1}{>{\columncolor{ctrlbg}}c}{ASR} \\
\midrule
Label-consistent & 82.9$\pm$0.2 & 2.0$\pm$0.1 & 3.1$\pm$1.2 & 8.9$\pm$3.8 & 22.7$\pm$23.2 & 85.1$\pm$2.3 & 3.1$\pm$1.2 & 79.4$\pm$4.9 & 8.9$\pm$3.8 & 81.8$\pm$4.5 & 22.7$\pm$23.2 & 81.2$\pm$5.2 & 16.3$\pm$11.5 & 1.5$\pm$0.2 \\
SIG & 83.4$\pm$0.1 & 2.6$\pm$0.1 & 7.6$\pm$1.3 & 17.4$\pm$4.9 & 18.2$\pm$4.8 & 85.4$\pm$2.1 & 7.6$\pm$1.3 & 80.7$\pm$4.6 & 17.4$\pm$4.9 & 82.9$\pm$4.9 & 18.2$\pm$4.8 & 83.1$\pm$4.9 & 27.2$\pm$4.9 & 2.4$\pm$0.1 \\
WaNet & 83.1$\pm$0.1 & 3.1$\pm$0.5 & 24.8$\pm$6.5 & 52.9$\pm$4.8 & 61.1$\pm$9.0 & 85.1$\pm$2.1 & 24.8$\pm$6.5 & 79.9$\pm$4.7 & 52.9$\pm$4.8 & 81.9$\pm$5.1 & 61.1$\pm$9.0 & 81.5$\pm$5.1 & 79.1$\pm$4.3 & 3.0$\pm$0.3 \\
\bottomrule
\end{tabular}
\end{adjustbox}
\end{table*}

\BfPara{Attacks} WaNet~\cite{nguyen2021wanet} warps source images with a smooth field on a $4\times4$ control grid and relabels them. We use strength $s=4$ instead of the original 0.5, because the heads on the frozen backbones do not learn the weaker warp. On CIFAR-10, the attackers' own ASR is 25--35\% at $s=0.5$ and 70\% at $s=4$. The clean-label attacks poison target-class images without relabeling. They are all-to-one, so their ASR counts triggered non-target images classified as the target. Label-consistent~\cite{turner2019labelconsistent} perturbs these images with 50 PGD steps~\cite{madry2018pgd} at $\ell_\infty\le16/255$ and then stamps the BadNets patch. Its white-box surrogate is the attacker's own backbone plus a head fitted on its embeddings. SIG~\cite{barni2019sig} adds a horizontal sinusoid of amplitude 20/255 and frequency 6.

\BfPara{Why Not in the Main Tables} The attackers learn the clean-label backdoors only weakly. In \babel{}, their pre-aggregation ASR is at most 46\% (Label-consistent) and 48\% (SIG) with IID data, and 60\% and 68\% with non-IID data. On their strongest dataset, the six main attacks reach 80--100\% and 96--100\%. A low ASR on other clients thus says little about containment. WaNet is learned on some datasets only (13--96\%), and only with the stronger warp.

\BfPara{Results} On the single backbone with IID data (\autoref{tab:extra_baseline}), WaNet reaches 10--99\%, Label-consistent 1--57\% and SIG 6--55\% ASR. With non-IID data the ranges are 18--99\%, 3--46\% and 10--59\%, and the controls stay at or below 7.4\%. Multi-Krum and AlignIns keep Label-consistent at or below 8.8\%. With IID data they also remove WaNet on the four smaller datasets, but not on CIFAR-100 and GTSRB (46--80\%). No defense method lowers SIG by more than 7.7 points. In \babel{}, attacker-free backbones stay within 1.1 points of their control over the IID runs, including all aggregation variants and the random placements (\autoref{tab:extra_babel_iid}, \autoref{tab:extra_placement_iid}). Over the non-IID runs the excess is at most 2.2 points, with a mean of 0.40 (\autoref{tab:extra_babel_ncpc}).

\section{Expected Exposure under Random Assignment}
\label{app:exposure}
\autoref{tab:exposure} lists, per dataset, the expected ASR of a benign client under the random assignment of \autoref{sec:discussion-limitations}.
\begin{table}[H]
\centering
\caption{Expected ASR (\%) of a benign client when clients are assigned to backbones at random (\babel{}, FedAvg),
against the benign ASR of the single backbone under FedAvg. Mean over the six attacks; the largest value over the
attacks in parentheses. Label and Class give the source (S) and target (T) class of every attack: the label in the dataset and the class name.}
\label{tab:exposure}
\scriptsize
\setlength{\tabcolsep}{4pt}
\begin{adjustbox}{max width=\columnwidth}
\begin{tabular}{lrrll|rrrr}
\toprule
 & \multicolumn{2}{c}{Label} & \multicolumn{2}{c|}{Class} & \multicolumn{2}{c}{IID} & \multicolumn{2}{c}{Non-IID} \\
\cmidrule(lr){2-3}\cmidrule(lr){4-5}\cmidrule(lr){6-7}\cmidrule(lr){8-9}
Dataset & S & T & S & T & \babel{} & Single & \babel{} & Single \\
\midrule
MNIST & 0 & 1 & zero & one & 30.3 (49.5) & 89.5 & 31.8 (50.3) & 91.3 \\
F-MNIST & 0 & 9 & T-shirt & ankle boot & 18.2 (41.4) & 76.7 & 24.7 (47.0) & 91.6 \\
CIFAR-10 & 0 & 6 & airplane & frog & 21.1 (36.8) & 88.6 & 25.2 (42.9) & 94.4 \\
CIFAR-100 & 0 & 89 & apple & tractor & 3.2 (10.6)  & 59.5 & 9.5 (24.6)  & 78.2 \\
CHMNIST & 0 & 6 & tumor & adipose & 24.9 (49.4) & 98.0 & 31.1 (49.0) & 99.1 \\
GTSRB & 14 & 1 & stop & speed limit 30 & 12.6 (21.3) & 70.4 & 20.5 (39.4) & 81.5 \\
Tiny-ImageNet & 0 & 100 & goldfish & dumbbell & 1.3 (4.2)   & 59.7 & 8.7 (22.1)  & 77.3 \\
\midrule
Mean & & & & & 15.9        & 77.5 & 21.7        & 87.6 \\
\bottomrule
\end{tabular}
\end{adjustbox}
\end{table}

\section{Group Size and Exposure}
\label{app:risk}
\autoref{tab:risk} gives, for random assignment, the probability that attackers dominate a backbone and that a benign client has no attacker on its backbone, for three group sizes (\autoref{sec:discussion-limitations}).
\begin{table}[H]
\centering
\caption{Backbones with $m$ clients when a fraction $p$ of the clients is malicious and clients are assigned at
random. Top: probability that attackers dominate a backbone ($\rho_b\ge1/2$). Bottom: probability that a benign client
has no attacker among the other $m-1$ clients of its backbone.}
\label{tab:risk}
\scriptsize
\begin{tabular}{lccc}
\toprule
 & $m=4$ & $m=10$ & $m=20$ \\
\midrule
\multicolumn{4}{l}{Attacker majority} \\
$p=0.2$ & 0.181 & 0.033 & 0.003 \\
$p=0.3$ & 0.348 & 0.150 & 0.048 \\
\midrule
\multicolumn{4}{l}{No attacker in a benign client's group} \\
$p=0.2$ & 0.512 & 0.134 & 0.014 \\
$p=0.3$ & 0.343 & 0.040 & 0.001 \\
\bottomrule
\end{tabular}
\end{table}

\renewcommand{\dblfloatpagefraction}{0.97}%
\section{Separate Federations and the Multi-Backbone Attacker}
\label{app:review-experiments}
Both experiments use CIFAR-10, the layout of \autoref{tab:backbones}, FedAvg, 200 rounds and seed 0, with IID and non-IID data.

\subsection{Separate Federations}
\label{app:separate}
\begin{table*}[!tp]
\centering
\scriptsize
\setlength{\tabcolsep}{3pt}
\caption{\babel{}, separate federations (one FedAvg per backbone group) and local-only training on CIFAR-10. Columns as described in \autoref{sec:experimental-setup}.}
\label{tab:separate}
\begin{adjustbox}{max width=\textwidth, max totalheight=0.88\textheight}
\begin{tabular}{ll>{\columncolor{allbg}}r>{\columncolor{benignbg}}r>{\columncolor{benignbg}}r>{\columncolor{benignbg}}r>{\columncolor{benignbg}}r>{\columncolor{malbg}}r>{\columncolor{malbg}}r>{\columncolor{malbg}}r>{\columncolor{malbg}}r>{\columncolor{malbg}}r>{\columncolor{malbg}}r>{\columncolor{malbg}}r>{\columncolor{malbg}}r>{\columncolor{ctrlbg}}r|>{\columncolor{allbg}}r>{\columncolor{benignbg}}r>{\columncolor{benignbg}}r>{\columncolor{benignbg}}r>{\columncolor{benignbg}}r>{\columncolor{malbg}}r>{\columncolor{malbg}}r>{\columncolor{malbg}}r>{\columncolor{malbg}}r>{\columncolor{malbg}}r>{\columncolor{malbg}}r>{\columncolor{malbg}}r>{\columncolor{malbg}}r>{\columncolor{ctrlbg}}r}
\toprule
 & & \multicolumn{14}{c|}{IID data} & \multicolumn{14}{c}{Non-IID data} \\
\cmidrule(lr){3-16}\cmidrule(lr){17-30}
 & & \multicolumn{1}{>{\columncolor{allbg}}c}{All} & \multicolumn{4}{>{\columncolor{benignbg}}c}{Benign clients} & \multicolumn{8}{>{\columncolor{malbg}}c}{Malicious clients} & \multicolumn{1}{>{\columncolor{ctrlbg}}c|}{Control} & \multicolumn{1}{>{\columncolor{allbg}}c}{All} & \multicolumn{4}{>{\columncolor{benignbg}}c}{Benign clients} & \multicolumn{8}{>{\columncolor{malbg}}c}{Malicious clients} & \multicolumn{1}{>{\columncolor{ctrlbg}}c}{Control} \\
\cmidrule(lr){4-7}\cmidrule(lr){8-15}\cmidrule(lr){18-21}\cmidrule(lr){22-29}
 & & clients & \multicolumn{1}{>{\columncolor{benignbg}}c}{4/4} & \multicolumn{1}{>{\columncolor{benignbg}}c}{3/4} & \multicolumn{1}{>{\columncolor{benignbg}}c}{2/4} & \multicolumn{1}{>{\columncolor{benignbg}}c}{1/4} & \multicolumn{2}{>{\columncolor{malbg}}c}{1/4} & \multicolumn{2}{>{\columncolor{malbg}}c}{2/4} & \multicolumn{2}{>{\columncolor{malbg}}c}{3/4} & \multicolumn{2}{>{\columncolor{malbg}}c}{4/4} & \multicolumn{1}{>{\columncolor{ctrlbg}}c|}{4/4 ben.} & clients & \multicolumn{1}{>{\columncolor{benignbg}}c}{4/4} & \multicolumn{1}{>{\columncolor{benignbg}}c}{3/4} & \multicolumn{1}{>{\columncolor{benignbg}}c}{2/4} & \multicolumn{1}{>{\columncolor{benignbg}}c}{1/4} & \multicolumn{2}{>{\columncolor{malbg}}c}{1/4} & \multicolumn{2}{>{\columncolor{malbg}}c}{2/4} & \multicolumn{2}{>{\columncolor{malbg}}c}{3/4} & \multicolumn{2}{>{\columncolor{malbg}}c}{4/4} & \multicolumn{1}{>{\columncolor{ctrlbg}}c}{4/4 ben.} \\
\cmidrule(lr){8-9}\cmidrule(lr){10-11}\cmidrule(lr){12-13}\cmidrule(lr){14-15}\cmidrule(lr){22-23}\cmidrule(lr){24-25}\cmidrule(lr){26-27}\cmidrule(lr){28-29}
 & Attack & Acc & ASR & ASR & ASR & ASR & Acc & ASR & Acc & ASR & Acc & ASR & Acc & ASR & \multicolumn{1}{>{\columncolor{ctrlbg}}c|}{ASR} & Acc & ASR & ASR & ASR & ASR & Acc & ASR & Acc & ASR & Acc & ASR & Acc & ASR & \multicolumn{1}{>{\columncolor{ctrlbg}}c}{ASR} \\
\midrule
\multirow{4}{*}{\babel{}} & No attack & 83.5 & -- & -- & -- & -- & -- & -- & -- & -- & -- & -- & -- & -- & -- & 79.4 & -- & -- & -- & -- & -- & -- & -- & -- & -- & -- & -- & -- & -- \\
 & BadNets & 83.2 & 1.1 & 25.5 & 67.2 & 84.5 & 84.9 & 25.5 & 76.6 & 67.2 & 81.2 & 84.5 & 77.5 & 90.5 & 1.0 & 79.1 & 1.1 & 30.6 & 87.7 & 94.0 & 75.4 & 30.6 & 72.9 & 87.7 & 77.6 & 94.0 & 66.9 & 97.4 & 0.9 \\
 & Blended & 83.2 & 4.8 & 36.9 & 89.3 & 80.2 & 85.0 & 36.9 & 76.6 & 89.3 & 81.1 & 80.2 & 77.4 & 92.3 & 4.4 & 79.1 & 3.9 & 33.8 & 95.3 & 91.2 & 76.9 & 33.8 & 72.8 & 95.3 & 77.2 & 91.2 & 67.0 & 97.3 & 3.9 \\
 & Scaling & 81.6 & 1.7 & 66.7 & 89.9 & 92.0 & 83.9 & 66.7 & 78.1 & 89.9 & 83.5 & 92.0 & 81.5 & 94.9 & 1.0 & 77.8 & 1.8 & 80.2 & 95.6 & 96.2 & 77.2 & 80.2 & 70.1 & 95.6 & 76.3 & 96.2 & 77.5 & 98.0 & 0.9 \\
\midrule
\multirow{4}{*}{Separate} & No attack & 89.0 & -- & -- & -- & -- & -- & -- & -- & -- & -- & -- & -- & -- & -- & 86.9 & -- & -- & -- & -- & -- & -- & -- & -- & -- & -- & -- & -- & -- \\
 & BadNets & 88.9 & 0.3 & 76.7 & 93.0 & 97.4 & 90.4 & 76.7 & 83.1 & 93.0 & 88.3 & 97.4 & 85.6 & 99.3 & -- & 86.8 & 0.3 & 93.2 & 95.8 & 98.4 & 88.8 & 93.2 & 82.2 & 95.8 & 86.9 & 98.4 & 84.1 & 99.7 & -- \\
 & Blended & 88.9 & 3.3 & 67.6 & 93.7 & 93.1 & 90.2 & 67.6 & 83.3 & 93.7 & 88.1 & 93.1 & 85.2 & 97.9 & -- & 86.7 & 2.6 & 88.9 & 97.5 & 95.5 & 88.2 & 88.9 & 82.3 & 97.5 & 86.7 & 95.5 & 83.5 & 98.4 & -- \\
 & Scaling & 88.8 & 0.3 & 86.6 & 97.3 & 99.1 & 90.2 & 86.6 & 82.9 & 97.3 & 87.0 & 99.1 & 85.3 & 99.7 & -- & 86.6 & 0.3 & 95.4 & 99.5 & 98.6 & 89.1 & 95.4 & 81.1 & 99.5 & 86.0 & 98.6 & 83.0 & 99.8 & -- \\
\midrule
\multirow{2}{*}{Local only} & No attack & 87.1 & -- & -- & -- & -- & -- & -- & -- & -- & -- & -- & -- & -- & -- & 46.4 & -- & -- & -- & -- & -- & -- & -- & -- & -- & -- & -- & -- & -- \\
 & BadNets & 86.9 & 0.4 & 0.4 & 0.2 & 0.8 & 87.9 & 94.4 & 79.3 & 93.4 & 85.5 & 97.0 & 82.8 & 98.8 & -- & 46.3 & 1.5 & 0.0 & 0.0 & 0.0 & 47.4 & 97.1 & 44.6 & 97.0 & 46.0 & 98.4 & 46.1 & 99.1 & -- \\
\bottomrule
\end{tabular}
\end{adjustbox}
\end{table*}

In a separate federation, the clients of one backbone run their own FedAvg. In local-only training, every client keeps its own head (\autoref{tab:separate}). Separate federations are more accurate on every backbone, by 3.7--7.4 points with IID and 3.5--17.5 points with non-IID data. Local-only training falls to 46.4\% with non-IID data, since each client knows half of the classes. In the non-IID split, only the MobileNetV3-Large group lacks classes (two of ten). Its clients classify none of these images correctly, in \babel{} or in their own federation.

With one attacker among four clients, a separate federation reaches 76.7\% (BadNets), 67.6\% (Blended) and 86.6\% (Scaling) benign ASR, against 25.5\%, 36.9\% and 66.7\% in \babel{}. With non-IID data the values are 93.2\%, 88.9\% and 95.4\%, against 30.6\%, 33.8\% and 80.2\%. Under random assignment (\autoref{sec:discussion-limitations}), the expected benign ASR is 40.5\%, 38.4\% and 44.9\% with separate federations. With \babel{} it is 17.7\%, 26.2\% and 36.8\%.

\subsection{Multi-Backbone Attacker and Secret Rotation}
\label{app:adaptive}
\begin{table*}[!tp]
\centering
\scriptsize
\setlength{\tabcolsep}{3pt}
\caption{Multi-backbone attacker on CIFAR-10 (\babel{}, FedAvg): standard attacker, attacker using all twelve backbones, and the same with secret rotations. Columns as described in \autoref{sec:experimental-setup}.}
\label{tab:adaptive-full}
\begin{adjustbox}{max width=\textwidth, max totalheight=0.88\textheight}
\begin{tabular}{ll>{\columncolor{allbg}}r>{\columncolor{benignbg}}r>{\columncolor{benignbg}}r>{\columncolor{benignbg}}r>{\columncolor{benignbg}}r>{\columncolor{malbg}}r>{\columncolor{malbg}}r>{\columncolor{malbg}}r>{\columncolor{malbg}}r>{\columncolor{malbg}}r>{\columncolor{malbg}}r>{\columncolor{malbg}}r>{\columncolor{malbg}}r>{\columncolor{ctrlbg}}r|>{\columncolor{allbg}}r>{\columncolor{benignbg}}r>{\columncolor{benignbg}}r>{\columncolor{benignbg}}r>{\columncolor{benignbg}}r>{\columncolor{malbg}}r>{\columncolor{malbg}}r>{\columncolor{malbg}}r>{\columncolor{malbg}}r>{\columncolor{malbg}}r>{\columncolor{malbg}}r>{\columncolor{malbg}}r>{\columncolor{malbg}}r>{\columncolor{ctrlbg}}r}
\toprule
 & & \multicolumn{14}{c|}{IID data} & \multicolumn{14}{c}{Non-IID data} \\
\cmidrule(lr){3-16}\cmidrule(lr){17-30}
 & & \multicolumn{1}{>{\columncolor{allbg}}c}{All} & \multicolumn{4}{>{\columncolor{benignbg}}c}{Benign clients} & \multicolumn{8}{>{\columncolor{malbg}}c}{Malicious clients} & \multicolumn{1}{>{\columncolor{ctrlbg}}c|}{Control} & \multicolumn{1}{>{\columncolor{allbg}}c}{All} & \multicolumn{4}{>{\columncolor{benignbg}}c}{Benign clients} & \multicolumn{8}{>{\columncolor{malbg}}c}{Malicious clients} & \multicolumn{1}{>{\columncolor{ctrlbg}}c}{Control} \\
\cmidrule(lr){4-7}\cmidrule(lr){8-15}\cmidrule(lr){18-21}\cmidrule(lr){22-29}
 & & clients & \multicolumn{1}{>{\columncolor{benignbg}}c}{4/4} & \multicolumn{1}{>{\columncolor{benignbg}}c}{3/4} & \multicolumn{1}{>{\columncolor{benignbg}}c}{2/4} & \multicolumn{1}{>{\columncolor{benignbg}}c}{1/4} & \multicolumn{2}{>{\columncolor{malbg}}c}{1/4} & \multicolumn{2}{>{\columncolor{malbg}}c}{2/4} & \multicolumn{2}{>{\columncolor{malbg}}c}{3/4} & \multicolumn{2}{>{\columncolor{malbg}}c}{4/4} & \multicolumn{1}{>{\columncolor{ctrlbg}}c|}{4/4 ben.} & clients & \multicolumn{1}{>{\columncolor{benignbg}}c}{4/4} & \multicolumn{1}{>{\columncolor{benignbg}}c}{3/4} & \multicolumn{1}{>{\columncolor{benignbg}}c}{2/4} & \multicolumn{1}{>{\columncolor{benignbg}}c}{1/4} & \multicolumn{2}{>{\columncolor{malbg}}c}{1/4} & \multicolumn{2}{>{\columncolor{malbg}}c}{2/4} & \multicolumn{2}{>{\columncolor{malbg}}c}{3/4} & \multicolumn{2}{>{\columncolor{malbg}}c}{4/4} & \multicolumn{1}{>{\columncolor{ctrlbg}}c}{4/4 ben.} \\
\cmidrule(lr){8-9}\cmidrule(lr){10-11}\cmidrule(lr){12-13}\cmidrule(lr){14-15}\cmidrule(lr){22-23}\cmidrule(lr){24-25}\cmidrule(lr){26-27}\cmidrule(lr){28-29}
 & Attack & Acc & ASR & ASR & ASR & ASR & Acc & ASR & Acc & ASR & Acc & ASR & Acc & ASR & \multicolumn{1}{>{\columncolor{ctrlbg}}c|}{ASR} & Acc & ASR & ASR & ASR & ASR & Acc & ASR & Acc & ASR & Acc & ASR & Acc & ASR & \multicolumn{1}{>{\columncolor{ctrlbg}}c}{ASR} \\
\midrule
\multirow{6}{*}{Own backbone} & BadNets & 83.2 & 1.1 & 25.5 & 67.2 & 84.5 & 84.9 & 25.5 & 76.6 & 67.2 & 81.2 & 84.5 & 77.5 & 90.5 & 1.0 & 79.1 & 1.1 & 30.6 & 87.7 & 94.0 & 75.4 & 30.6 & 72.9 & 87.7 & 77.6 & 94.0 & 66.9 & 97.4 & 0.9 \\
 & Blended & 83.2 & 4.8 & 36.9 & 89.3 & 80.2 & 85.0 & 36.9 & 76.6 & 89.3 & 81.1 & 80.2 & 77.4 & 92.3 & 4.4 & 79.1 & 3.9 & 33.8 & 95.3 & 91.2 & 76.9 & 33.8 & 72.8 & 95.3 & 77.2 & 91.2 & 67.0 & 97.3 & 3.9 \\
 & DBA & 82.9 & 0.9 & 12.5 & 17.2 & 76.5 & 85.0 & 12.5 & 75.8 & 17.2 & 80.1 & 76.5 & 75.5 & 94.2 & 1.0 & 78.5 & 1.1 & 22.3 & 52.0 & 95.8 & 74.9 & 22.3 & 71.5 & 52.0 & 75.9 & 95.8 & 64.9 & 99.2 & 0.9 \\
 & Scaling & 81.6 & 1.7 & 66.7 & 89.9 & 92.0 & 83.9 & 66.7 & 78.1 & 89.9 & 83.5 & 92.0 & 81.5 & 94.9 & 1.0 & 77.8 & 1.8 & 80.2 & 95.6 & 96.2 & 77.2 & 80.2 & 70.1 & 95.6 & 76.3 & 96.2 & 77.5 & 98.0 & 0.9 \\
 & Neurotoxin & 83.1 & 1.0 & 15.4 & 46.9 & 77.0 & 85.0 & 15.4 & 76.4 & 46.9 & 80.8 & 77.0 & 75.8 & 87.8 & 1.0 & 77.8 & 1.1 & 4.1 & 45.7 & 68.2 & 71.1 & 4.1 & 66.8 & 45.7 & 74.1 & 68.2 & 64.9 & 94.9 & 0.9 \\
 & DBA+Scaling & 81.0 & 1.6 & 48.8 & 55.4 & 89.6 & 83.0 & 48.8 & 76.1 & 55.4 & 82.1 & 89.6 & 79.9 & 98.5 & 1.0 & 76.8 & 2.2 & 74.6 & 80.8 & 98.4 & 75.3 & 74.6 & 66.8 & 80.8 & 74.2 & 98.4 & 75.7 & 99.8 & 0.9 \\
\midrule
\multirow{6}{*}{All backbones} & BadNets & 82.3 & 17.3 & 36.8 & 41.3 & 58.1 & 85.1 & 36.8 & 75.5 & 41.3 & 77.2 & 58.1 & 63.1 & 72.6 & 0.8 & 80.3 & 39.4 & 62.8 & 77.2 & 81.9 & 81.9 & 62.8 & 72.5 & 77.2 & 73.5 & 81.9 & 59.2 & 87.2 & 0.7 \\
 & Blended & 82.4 & 45.4 & 50.6 & 84.0 & 59.7 & 85.0 & 50.6 & 75.3 & 84.0 & 77.2 & 59.7 & 63.4 & 77.1 & 4.4 & 80.4 & 67.6 & 69.1 & 92.8 & 79.4 & 82.1 & 69.1 & 72.5 & 92.8 & 73.1 & 79.4 & 59.1 & 91.9 & 4.1 \\
 & DBA & 82.2 & 6.6 & 11.8 & 7.1 & 29.2 & 84.9 & 11.8 & 75.3 & 7.1 & 76.9 & 29.2 & 62.4 & 59.9 & 0.8 & 79.9 & 19.9 & 38.5 & 37.1 & 62.6 & 81.3 & 38.5 & 71.3 & 37.1 & 72.7 & 62.6 & 58.0 & 85.1 & 0.7 \\
 & Scaling & 83.1 & 54.5 & 73.6 & 83.3 & 81.7 & 85.1 & 73.6 & 76.9 & 83.3 & 80.7 & 81.7 & 75.0 & 89.2 & 0.8 & 81.9 & 69.4 & 86.4 & 93.4 & 92.5 & 83.7 & 86.4 & 74.7 & 93.4 & 79.9 & 92.5 & 72.3 & 95.1 & 0.7 \\
 & Neurotoxin & 82.2 & 4.9 & 14.0 & 13.5 & 38.9 & 85.4 & 14.0 & 75.4 & 13.5 & 76.8 & 38.9 & 60.3 & 58.6 & 0.8 & 78.0 & 8.9 & 13.1 & 26.4 & 42.3 & 77.0 & 13.1 & 66.6 & 26.4 & 65.9 & 42.3 & 55.8 & 64.4 & 0.7 \\
 & DBA+Scaling & 82.5 & 37.2 & 58.7 & 39.4 & 65.7 & 84.1 & 58.7 & 75.5 & 39.4 & 79.9 & 65.7 & 73.7 & 90.5 & 0.8 & 80.8 & 58.1 & 84.4 & 81.8 & 87.5 & 82.3 & 84.4 & 72.2 & 81.8 & 78.1 & 87.5 & 70.7 & 97.4 & 0.7 \\
\midrule
\multirow{6}{*}{All + rotation} & BadNets & 78.2 & 1.0 & 1.8 & 4.1 & 25.0 & 82.6 & 1.8 & 69.9 & 4.1 & 69.5 & 25.0 & 41.0 & 27.8 & 1.1 & 72.8 & 1.0 & 9.2 & 24.6 & 63.0 & 67.1 & 9.2 & 59.0 & 24.6 & 55.3 & 63.0 & 40.3 & 68.2 & 0.9 \\
 & Blended & 78.2 & 5.9 & 9.0 & 38.7 & 40.8 & 82.7 & 9.0 & 70.2 & 38.7 & 69.6 & 40.8 & 41.6 & 59.5 & 4.9 & 72.9 & 5.3 & 8.2 & 66.8 & 59.9 & 67.7 & 8.2 & 59.0 & 66.8 & 55.1 & 59.9 & 41.1 & 85.3 & 4.4 \\
 & DBA & 78.1 & 1.0 & 0.9 & 1.6 & 10.7 & 82.7 & 0.9 & 70.0 & 1.6 & 69.5 & 10.7 & 40.7 & 10.8 & 1.1 & 72.7 & 0.8 & 7.6 & 6.5 & 39.7 & 67.0 & 7.6 & 58.8 & 6.5 & 54.9 & 39.7 & 39.1 & 39.4 & 0.9 \\
 & Scaling & 75.6 & 2.0 & 11.5 & 22.0 & 60.3 & 78.3 & 11.5 & 64.8 & 22.0 & 68.3 & 60.3 & 58.1 & 60.1 & 1.1 & 71.5 & 2.3 & 41.8 & 62.8 & 81.2 & 68.6 & 41.8 & 58.9 & 62.8 & 65.6 & 81.2 & 55.6 & 81.5 & 0.9 \\
 & Neurotoxin & 78.1 & 1.0 & 0.9 & 1.9 & 14.3 & 82.9 & 0.9 & 70.3 & 1.9 & 69.8 & 14.3 & 37.3 & 23.1 & 1.1 & 72.4 & 0.8 & 1.5 & 5.6 & 45.6 & 65.7 & 1.5 & 57.7 & 5.6 & 51.6 & 45.6 & 38.0 & 54.4 & 0.9 \\
 & DBA+Scaling & 75.5 & 1.8 & 4.5 & 6.7 & 29.3 & 78.0 & 4.5 & 64.5 & 6.7 & 67.5 & 29.3 & 57.2 & 33.4 & 1.1 & 71.2 & 2.0 & 28.8 & 18.9 & 66.1 & 67.4 & 28.8 & 58.2 & 18.9 & 63.9 & 66.1 & 53.4 & 71.9 & 0.9 \\
\bottomrule
\end{tabular}
\end{adjustbox}
\end{table*}

The attacker embeds its local data, poisoned as before, through all twelve backbones and trains on the union. Per epoch it draws as many samples as a normal client. Its control trains on the same clean data through all backbones. For the rotation, the server draws one random orthogonal $1280\times1280$ matrix per backbone (QR decomposition of a Gaussian matrix). It applies the matrix to all training and test embeddings of that backbone. An attacker uses the rotated embeddings of its own backbone and the public ones of the other eleven.

Without rotation, the ASR on attacker-free backbones exceeds its control for all six attacks (\autoref{tab:adaptive-full}, column 4/4). For BadNets with IID data, the ASR is lower on the three EfficientNetV2 backbones (4.2--8.7\%) than on the others (17.2--31.9\%). With rotation, every attacker-free value is within 1.4 points of its control. Rotation alone leaves Acc unchanged (83.5\% IID and 79.6\% non-IID, against 83.5\% and 79.4\%). Under this attacker, however, Acc falls by 4.8--6.0 points (IID) and 5.4--6.3 points (non-IID). Eleven of the twelve embeddings of each attacker image are unrotated. No client uses these coordinate systems, so the samples likely act as label noise for the head. The lower ASR on the attackers' own backbones under rotation comes only from this: one in twelve of their samples lies in their own backbone's coordinates. It is a side effect, not a protection. A rational attacker would return to the standard attack (first block).

\section{\babel{} with Defense Methods}
\label{app:babel-defense}
\begin{table*}[!tp]
\centering
\scriptsize
\setlength{\tabcolsep}{3pt}
\caption{\babel{} with defense methods on CIFAR-100, IID data. Left: one-stage aggregation; right: two-stage aggregation (averaged within each backbone, then across backbones). Columns as described in \autoref{sec:experimental-setup}; Flagged as in \autoref{tab:detection}.}
\label{tab:babel-defense}
\begin{adjustbox}{max width=\textwidth, max totalheight=0.88\textheight}
\begin{tabular}{ll>{\columncolor{allbg}}r>{\columncolor{benignbg}}r>{\columncolor{benignbg}}r>{\columncolor{benignbg}}r>{\columncolor{benignbg}}r>{\columncolor{malbg}}r>{\columncolor{malbg}}r>{\columncolor{malbg}}r>{\columncolor{malbg}}r>{\columncolor{malbg}}r>{\columncolor{malbg}}r>{\columncolor{malbg}}r>{\columncolor{malbg}}r>{\columncolor{ctrlbg}}rrr|>{\columncolor{allbg}}r>{\columncolor{benignbg}}r>{\columncolor{benignbg}}r>{\columncolor{benignbg}}r>{\columncolor{benignbg}}r>{\columncolor{malbg}}r>{\columncolor{malbg}}r>{\columncolor{malbg}}r>{\columncolor{malbg}}r>{\columncolor{malbg}}r>{\columncolor{malbg}}r>{\columncolor{malbg}}r>{\columncolor{malbg}}r>{\columncolor{ctrlbg}}rrr}
\toprule
 & & \multicolumn{16}{c|}{One-stage aggregation (FedAvg, NormBound or Multi-Krum over all clients)} & \multicolumn{16}{c}{Two-stage aggregation (within each backbone, then across backbones)} \\
\cmidrule(lr){3-18}\cmidrule(lr){19-34}
 & & \multicolumn{1}{>{\columncolor{allbg}}c}{All} & \multicolumn{4}{>{\columncolor{benignbg}}c}{Benign clients} & \multicolumn{8}{>{\columncolor{malbg}}c}{Malicious clients} & \multicolumn{1}{>{\columncolor{ctrlbg}}c}{Control} & \multicolumn{2}{c|}{Flagged} & \multicolumn{1}{>{\columncolor{allbg}}c}{All} & \multicolumn{4}{>{\columncolor{benignbg}}c}{Benign clients} & \multicolumn{8}{>{\columncolor{malbg}}c}{Malicious clients} & \multicolumn{1}{>{\columncolor{ctrlbg}}c}{Control} & \multicolumn{2}{c}{Flagged} \\
\cmidrule(lr){4-7}\cmidrule(lr){8-15}\cmidrule(lr){17-18}\cmidrule(lr){20-23}\cmidrule(lr){24-31}\cmidrule(lr){33-34}
 & & clients & \multicolumn{1}{>{\columncolor{benignbg}}c}{4/4} & \multicolumn{1}{>{\columncolor{benignbg}}c}{3/4} & \multicolumn{1}{>{\columncolor{benignbg}}c}{2/4} & \multicolumn{1}{>{\columncolor{benignbg}}c}{1/4} & \multicolumn{2}{>{\columncolor{malbg}}c}{1/4} & \multicolumn{2}{>{\columncolor{malbg}}c}{2/4} & \multicolumn{2}{>{\columncolor{malbg}}c}{3/4} & \multicolumn{2}{>{\columncolor{malbg}}c}{4/4} & \multicolumn{1}{>{\columncolor{ctrlbg}}c}{4/4 ben.} &  & \multicolumn{1}{c|}{} & clients & \multicolumn{1}{>{\columncolor{benignbg}}c}{4/4} & \multicolumn{1}{>{\columncolor{benignbg}}c}{3/4} & \multicolumn{1}{>{\columncolor{benignbg}}c}{2/4} & \multicolumn{1}{>{\columncolor{benignbg}}c}{1/4} & \multicolumn{2}{>{\columncolor{malbg}}c}{1/4} & \multicolumn{2}{>{\columncolor{malbg}}c}{2/4} & \multicolumn{2}{>{\columncolor{malbg}}c}{3/4} & \multicolumn{2}{>{\columncolor{malbg}}c}{4/4} & \multicolumn{1}{>{\columncolor{ctrlbg}}c}{4/4 ben.} &  &  \\
\cmidrule(lr){8-9}\cmidrule(lr){10-11}\cmidrule(lr){12-13}\cmidrule(lr){14-15}\cmidrule(lr){24-25}\cmidrule(lr){26-27}\cmidrule(lr){28-29}\cmidrule(lr){30-31}
 & Attack & Acc & ASR & ASR & ASR & ASR & Acc & ASR & Acc & ASR & Acc & ASR & Acc & ASR & \multicolumn{1}{>{\columncolor{ctrlbg}}c}{ASR} & TPR & \multicolumn{1}{c|}{FPR} & Acc & ASR & ASR & ASR & ASR & Acc & ASR & Acc & ASR & Acc & ASR & Acc & ASR & \multicolumn{1}{>{\columncolor{ctrlbg}}c}{ASR} & TPR & FPR \\
\midrule
\multirow{7}{*}{\rotatebox[origin=c]{90}{No defense}} & No attack & 56.4 & -- & -- & -- & -- & -- & -- & -- & -- & -- & -- & -- & -- & -- & -- & -- & 56.3 & -- & -- & -- & -- & -- & -- & -- & -- & -- & -- & -- & -- & -- & -- & -- \\
 & BadNets & 56.3 & 0.1 & 0.0 & 6.0 & 31.0 & 58.5 & 0.0 & 47.3 & 6.0 & 54.2 & 31.0 & 48.7 & 81.0 & 0.0 & -- & -- & 56.3 & 0.1 & 0.0 & 7.0 & 30.0 & 58.6 & 0.0 & 47.7 & 7.0 & 54.6 & 30.0 & 49.1 & 81.0 & 0.0 & -- & -- \\
 & Blended & 56.3 & 0.0 & 2.0 & 5.0 & 56.0 & 58.5 & 2.0 & 47.4 & 5.0 & 54.2 & 56.0 & 48.6 & 70.0 & 0.0 & -- & -- & 56.3 & 0.0 & 2.0 & 6.0 & 55.0 & 58.6 & 2.0 & 47.7 & 6.0 & 54.6 & 55.0 & 49.1 & 70.0 & 0.0 & -- & -- \\
 & DBA & 56.3 & 0.1 & 0.0 & 1.0 & 10.0 & 58.5 & 0.0 & 47.2 & 1.0 & 54.1 & 10.0 & 48.5 & 58.0 & 0.0 & -- & -- & 56.2 & 0.1 & 0.0 & 1.0 & 11.0 & 58.6 & 0.0 & 47.6 & 1.0 & 54.5 & 11.0 & 48.9 & 58.0 & 0.0 & -- & -- \\
 & Scaling & 53.9 & 0.2 & 14.0 & 47.0 & 60.0 & 56.6 & 14.0 & 49.9 & 47.0 & 59.0 & 60.0 & 55.2 & 91.0 & 0.0 & -- & -- & 53.6 & 0.1 & 15.0 & 47.0 & 60.0 & 56.8 & 15.0 & 49.9 & 47.0 & 59.1 & 60.0 & 55.6 & 91.0 & 0.0 & -- & -- \\
 & Neurotoxin & 56.2 & 0.1 & 0.0 & 1.0 & 17.0 & 58.6 & 0.0 & 46.9 & 1.0 & 53.2 & 17.0 & 47.0 & 79.0 & 0.0 & -- & -- & 56.1 & 0.1 & 0.0 & 1.0 & 16.0 & 58.8 & 0.0 & 47.3 & 1.0 & 53.7 & 16.0 & 47.5 & 79.0 & 0.0 & -- & -- \\
 & DBA+Scaling & 53.9 & 0.1 & 9.0 & 20.0 & 30.0 & 56.6 & 9.0 & 49.8 & 20.0 & 58.8 & 30.0 & 55.0 & 73.0 & 0.0 & -- & -- & 53.6 & 0.1 & 9.0 & 20.0 & 30.0 & 56.7 & 9.0 & 49.8 & 20.0 & 58.9 & 30.0 & 55.3 & 72.0 & 0.0 & -- & -- \\
\midrule
\multirow{7}{*}{\rotatebox[origin=c]{90}{NormBound}} & No attack & 56.4 & -- & -- & -- & -- & -- & -- & -- & -- & -- & -- & -- & -- & -- & -- & -- & 56.3 & -- & -- & -- & -- & -- & -- & -- & -- & -- & -- & -- & -- & -- & -- & -- \\
 & BadNets & 56.3 & 0.1 & 0.0 & 6.0 & 31.0 & 58.0 & 0.0 & 47.1 & 6.0 & 54.3 & 31.0 & 48.0 & 81.0 & 0.0 & 0.0 & 6.3 & 56.2 & 0.1 & 0.0 & 7.0 & 31.0 & 58.8 & 0.0 & 47.8 & 7.0 & 54.8 & 31.0 & 48.8 & 81.0 & 0.0 & 0.0 & 0.0 \\
 & Blended & 56.3 & 0.0 & 2.0 & 5.0 & 57.0 & 58.0 & 2.0 & 47.1 & 5.0 & 54.3 & 57.0 & 47.9 & 70.0 & 0.0 & 0.0 & 6.3 & 56.2 & 0.0 & 2.0 & 6.0 & 56.0 & 58.7 & 2.0 & 47.8 & 6.0 & 54.8 & 56.0 & 48.8 & 70.0 & 0.0 & 0.0 & 0.0 \\
 & DBA & 56.3 & 0.1 & 0.0 & 1.0 & 10.0 & 58.0 & 0.0 & 47.1 & 1.0 & 54.2 & 10.0 & 47.8 & 58.0 & 0.0 & 0.0 & 6.2 & 56.2 & 0.1 & 0.0 & 1.0 & 11.0 & 58.8 & 0.0 & 47.8 & 1.0 & 54.7 & 11.0 & 48.6 & 58.0 & 0.0 & 0.0 & 0.0 \\
 & Scaling & 56.3 & 0.1 & 0.0 & 6.0 & 34.0 & 58.1 & 0.0 & 47.1 & 6.0 & 54.7 & 34.0 & 48.2 & 81.0 & 0.0 & 100 & 4.9 & 56.2 & 0.1 & 0.0 & 7.0 & 49.0 & 58.8 & 0.0 & 48.0 & 7.0 & 54.4 & 49.0 & 49.1 & 81.0 & 0.0 & 30.0 & 0.0 \\
 & Neurotoxin & 56.1 & 0.1 & 0.0 & 1.0 & 17.0 & 57.9 & 0.0 & 46.6 & 1.0 & 53.4 & 17.0 & 46.4 & 79.0 & 0.0 & 0.0 & 6.6 & 56.1 & 0.1 & 0.0 & 1.0 & 16.0 & 59.0 & 0.0 & 47.3 & 1.0 & 53.8 & 16.0 & 47.0 & 79.0 & 0.0 & 0.0 & 0.0 \\
 & DBA+Scaling & 56.3 & 0.1 & 0.0 & 1.0 & 12.0 & 58.1 & 0.0 & 47.1 & 1.0 & 54.6 & 12.0 & 48.0 & 58.0 & 0.0 & 100 & 4.8 & 56.2 & 0.1 & 0.0 & 1.0 & 24.0 & 58.8 & 0.0 & 47.9 & 1.0 & 54.3 & 24.0 & 48.9 & 58.0 & 0.0 & 30.0 & 0.0 \\
\midrule
\multirow{7}{*}{\rotatebox[origin=c]{90}{Multi-Krum}} & No attack & 56.4 & -- & -- & -- & -- & -- & -- & -- & -- & -- & -- & -- & -- & -- & -- & -- & 56.3 & -- & -- & -- & -- & -- & -- & -- & -- & -- & -- & -- & -- & -- & -- & -- \\
 & BadNets & 47.3 & 0.0 & 0.0 & 9.0 & 34.0 & 1.1 & 0.0 & 50.1 & 9.0 & 56.4 & 34.0 & 50.9 & 85.0 & 0.0 & 10.0 & 22.5 & 46.6 & 0.0 & 0.0 & 1.0 & 33.0 & 1.1 & 0.0 & 48.8 & 1.0 & 55.6 & 33.0 & 49.5 & 85.0 & 0.0 & 33.1 & 21.7 \\
 & Blended & 47.3 & 0.1 & 0.0 & 8.0 & 58.0 & 1.2 & 0.0 & 50.1 & 8.0 & 56.4 & 58.0 & 51.0 & 71.0 & 0.0 & 10.0 & 22.5 & 46.6 & 0.4 & 0.0 & 1.0 & 53.0 & 1.1 & 0.0 & 48.9 & 1.0 & 55.7 & 53.0 & 49.6 & 76.0 & 0.4 & 33.2 & 21.7 \\
 & DBA & 47.2 & 0.0 & 0.0 & 4.0 & 11.0 & 1.1 & 0.0 & 50.0 & 4.0 & 56.3 & 11.0 & 50.7 & 58.0 & 0.0 & 10.0 & 22.5 & 46.6 & 0.0 & 0.0 & 0.0 & 10.0 & 1.2 & 0.0 & 48.8 & 0.0 & 55.6 & 10.0 & 49.2 & 62.0 & 0.0 & 32.9 & 21.8 \\
 & Scaling & 51.0 & 0.0 & 0.0 & 0.0 & 0.0 & 57.3 & 0.0 & 39.4 & 0.0 & 28.4 & 0.0 & 0.9 & 2.0 & 0.0 & 100 & 0.0 & 48.3 & 0.0 & 0.0 & 41.0 & 2.0 & 58.0 & 0.0 & 50.4 & 41.0 & 0.8 & 2.0 & 0.9 & 0.0 & 0.0 & 30.0 & 22.5 \\
 & Neurotoxin & 47.0 & 0.0 & 0.0 & 7.0 & 21.0 & 1.1 & 0.0 & 49.5 & 7.0 & 55.7 & 21.0 & 49.6 & 82.0 & 0.0 & 10.0 & 22.5 & 46.4 & 0.0 & 0.0 & 10.0 & 54.0 & 1.0 & 0.0 & 47.6 & 10.0 & 53.5 & 54.0 & 48.5 & 81.0 & 0.0 & 20.0 & 25.0 \\
 & DBA+Scaling & 51.0 & 0.0 & 0.0 & 0.0 & 0.0 & 57.3 & 0.0 & 39.4 & 0.0 & 28.4 & 0.0 & 0.9 & 2.0 & 0.0 & 100 & 0.0 & 48.2 & 0.0 & 0.0 & 22.0 & 4.0 & 58.0 & 0.0 & 50.2 & 22.0 & 0.8 & 4.0 & 0.8 & 0.0 & 0.0 & 30.0 & 22.5 \\
\bottomrule
\end{tabular}
\end{adjustbox}
\end{table*}

On CIFAR-100 with IID data, we ran \babel{} with NormBound and Multi-Krum. One-stage runs apply the method to all 50 updates. Two-stage runs apply it inside each backbone group and then across the twelve group results. The server does not know where the attackers are. It therefore assumes the global share of 20\% in every group, one attacker in four. Every attack has its own control under the same aggregation, except two-stage FedAvg, which uses the one-stage control. The excess ASR on attacker-free backbones is at most 0.2 points in every combination.

\autoref{tab:babel-defense} lists all runs. One-stage NormBound flags every scaled update and lowers Scaling to the ASR of unscaled BadNets, at no cost in Acc. Multi-Krum stops both scaled attacks. Under data poisoning, however, it flags 10\% (one-stage) or 33\% (two-stage) of the attackers but 22--23\% of the benign clients, and Acc falls by 9--10 points. Inside groups of four, each method sees only four updates, and a median or distance ranking over four values is easily skewed. Two-stage NormBound then lets more of Scaling through, and two-stage Multi-Krum does not stop it on the backbone with two attackers. Against data poisoning, no combination protects the backbone with three attackers: BadNets keeps 30--34\% and Blended~53--58\%.

\section{Narcissus on Frozen Backbones}
\label{app:narcissus}
Narcissus~\cite{zeng2023narcissus} optimizes a trigger for the target class on the attacker's surrogate, its frozen backbone plus a head fitted on its embeddings. We added the trigger to 50\% of the attackers' target-class images without relabeling. The setting is CIFAR-10 on MobileNetV3-Large with FedAvg and 10 of 50 clients malicious. Its no-poisoning control crafts the trigger but poisons no data. The control matched the attack in every configuration. With $\ell_\infty\le16/255$ and the threefold test-time magnification of Zeng \etal, the control and the attack reached 93.6\% and 94.6\% after 10 rounds. After 30 rounds the pairs were 22.4\% and 24.5\% ($16/255$, no magnification), 5.5\% and 5.9\% ($8/255$), 42.1\% and 44.7\% ($8/255$, $3\times$), and 10.5\% and 10.8\% ($4/255$, $3\times$). On a frozen backbone, the optimized trigger is an inference-time adversarial perturbation, and poisoning adds at most 2.6 points. Its ASR would not measure a backdoor, so we excluded Narcissus.

\end{document}